\pdfoutput=1
\documentclass[10pt,a4paper]{article}
\ifx\XeTeXrevision\undefined\usepackage[utf8]{inputenc}\fi
\usepackage[margin=0.75in,top=0.76in,bottom=0.78in,headheight=20pt]{geometry}
\usepackage[T1]{fontenc}
\usepackage[rgb]{xcolor}
\usepackage{lmodern,microtype,amsmath,amssymb,amsfonts,booktabs,colortbl,tabularx,enumitem,hyperref}
\ifx\pdfoutput\undefined\else
  \pdfpagesattr{/Group << /S /Transparency /I true /CS /DeviceRGB >>}
\fi
\usepackage[numbers,sort&compress]{natbib}
\usepackage{tikz,caption,array,placeins}
\usepackage[scaled=.93]{helvet}
\usepackage{titlesec,fancyhdr}
\usepackage[skins,breakable]{tcolorbox}
\usepackage{amsthm}

\definecolor{cyberblue}{HTML}{1F3A5F}
\definecolor{reportink}{HTML}{111827}
\definecolor{reportmuted}{HTML}{4B5563}
\definecolor{reportrule}{HTML}{D1D5DB}
\definecolor{reportfill}{HTML}{F8FAFC}
\definecolor{TableHeadBg}{HTML}{F3F4F6}

\titleformat{\section}{\normalfont\sffamily\large\bfseries}
  {\color{reportink}\thesection}{.75em}{\color{reportink}}[\vspace{2.5pt}{\color{reportrule}\titlerule}]
\titleformat{\subsection}{\normalfont\sffamily\normalsize\bfseries}
  {\color{reportink}\thesubsection}{.6em}{\color{reportink}}
\titleformat{\subsubsection}{\normalfont\sffamily\normalsize\bfseries}
  {\color{reportmuted}\thesubsubsection}{.5em}{\color{reportmuted}}
\titleformat{\paragraph}[runin]{\normalfont\sffamily\normalsize\bfseries}
  {}{0pt}{\color{reportink}}
\titlespacing*{\section}{0pt}{2.2ex plus .6ex minus .2ex}{1.0ex plus .2ex}
\titlespacing*{\subsection}{0pt}{1.7ex plus .4ex minus .2ex}{.6ex plus .15ex}
\titlespacing*{\subsubsection}{0pt}{1.4ex plus .3ex minus .15ex}{.45ex plus .15ex}
\titlespacing*{\paragraph}{0pt}{5.5pt plus 1.5pt minus 1pt}{.55em}

\renewcommand{\headrulewidth}{.4pt}
\renewcommand{\headrule}{\hbox to\headwidth{\color{reportrule}\leaders\hrule height \headrulewidth\hfill}}
\renewcommand{\footrulewidth}{.35pt}
\renewcommand{\footrule}{\hbox to\headwidth{\color{reportrule}\leaders\hrule height \footrulewidth\hfill}}
\makeatletter
\newcount\report@headid
\newcount\report@pgscan
\newcommand{\reporthead}[1]{%
  \par
  \global\advance\report@headid\@ne
  \expandafter\gdef\csname report@head@\the\report@headid\endcsname{#1}%
  \ifdim\pagegoal=\maxdimen
    \edef\report@tmp{\write\@auxout{\string\reportheadpage{\the\report@headid}{\noexpand\number\noexpand\numexpr\noexpand\c@page-1\relax}}}%
    \report@tmp
  \else
    \edef\report@tmp{\write\@auxout{\string\reportheadpage{\the\report@headid}{\noexpand\the\noexpand\c@page}}}%
    \ifdim\lastskip=\z@
      \report@tmp
    \else
      \@tempskipa\lastskip\vskip-\lastskip
      \report@tmp
      \vskip\@tempskipa
    \fi
  \fi}
\newcommand{\reportheadpage}[2]{%
  \expandafter\xdef\csname report@last@#2\endcsname{#1}}
\newcommand{\reportheadtext}{%
  \report@pgscan=\c@page
  \let\report@k\@empty
  \loop
    \advance\report@pgscan\m@ne
    \ifcsname report@last@\the\report@pgscan\endcsname
      \edef\report@k{\csname report@last@\the\report@pgscan\endcsname}%
    \fi
    \report@scanfalse
    \ifx\report@k\@empty\ifnum\report@pgscan>\z@\report@scantrue\fi\fi
  \ifreport@scan\repeat
  \ifcsname report@head@\report@k\endcsname
    \nouppercase{\csname report@head@\report@k\endcsname}%
  \fi}
\newif\ifreport@scan
\renewcommand{\sectionmark}[1]{}
\renewcommand{\subsectionmark}[1]{}
\AtBeginDocument{%
  \let\report@origsection\section
  \renewcommand{\section}{\@ifstar{\report@origsection*}{\report@section}}}
\newcommand{\report@section}[2][]{%
  \begingroup
    \advance\c@section\@ne
    \xdef\report@secnum{\thesection}%
  \endgroup
  \expandafter\reporthead\expandafter{\report@secnum\quad #2}%
  \report@origsection{#2}}
\makeatother
\fancypagestyle{plain}{\fancyhf{}\renewcommand{\headrulewidth}{0pt}\renewcommand{\footrulewidth}{0pt}%
  \fancyfoot[R]{\footnotesize\sffamily\color{reportmuted}\thepage}}

\usepackage{titletoc}
\titlecontents{section}[2.2em]{\addvspace{3.5pt}\sffamily\normalsize\bfseries\color{reportink}}
  {\contentslabel{2.2em}}{\hspace*{-2.2em}}{\hfill\contentspage}
\titlecontents{subsection}[4.5em]{\addvspace{0.5pt}\sffamily\small\color{reportmuted}}
  {\contentslabel{2.3em}}{\hspace*{-2.3em}}{\titlerule*[.65em]{.}\contentspage}

\newcommand{\tabhead}[1]{{\sffamily\bfseries\color{reportink}#1}}
\newcommand{\tabgroup}[2]{\multicolumn{#1}{@{}l}{\tabhead{#2}}\\}

\newtheoremstyle{reportdef}{5pt}{5pt}{\normalfont}{}
  {\sffamily\bfseries\color{reportink}}{.}{.5em}{\thmname{#1}\thmnumber{ #2}\thmnote{ (#3)}}
\theoremstyle{reportdef}

\newtheorem{proposition}{Proposition}

\newtcolorbox{rulebox}[1][]{enhanced,colback=reportfill,colframe=reportrule,
  boxrule=.45pt,arc=1.5pt,left=9pt,right=9pt,top=6pt,bottom=6pt,
  borderline west={2pt}{0pt}{reportink},
  fonttitle=\sffamily\bfseries\small,coltitle=reportink,colbacktitle=reportfill,
  attach title to upper={\par\smallskip},title={#1}}

\makeatletter
\renewcommand{\maketitle}{%
  \thispagestyle{plain}%
  \vspace*{6pt}%
  \begin{center}
  {\fontsize{19}{23}\selectfont\sffamily\bfseries\color{reportink}CyberStudio: From GPU to PPU}\\[5pt]
  {\normalsize\sffamily\color{reportmuted}A Software and Infrastructure Architecture for Physical Intelligence}\\[11pt]
  {\normalsize\sffamily\color{reportink}\@author}\\[5pt]
  {\normalsize\sffamily\bfseries\color{reportink}CyberOrigin}\\[3pt]
  {\small\sffamily\color{reportmuted}%
    \textsuperscript{\textdagger}\,Project leader\qquad
    \textsuperscript{*}\,These authors contributed equally to this work and are listed alphabetically by given name.}
  \end{center}
  \vspace{6pt}%
  \noindent{\color{reportrule}\rule{\textwidth}{0.5pt}}%
  \vspace{8pt}}

\makeatother

\renewenvironment{abstract}{%
  \noindent{\sffamily\bfseries\normalsize\color{reportink}Abstract}\par\smallskip\noindent\normalsize\ignorespaces}{\par\medskip}

\makeatletter
\AtBeginDocument{\let\ttl@savedsection\l@section}
\newcommand{\reportappendix}{%
  \par\vspace{16pt}%
  \reporthead{Appendices}%
  \appendix
  \phantomsection
  \addcontentsline{toc}{section}{Appendices}%
  \addtocontents{toc}{\protect\let\protect\l@section\protect\l@subsection
    \protect\let\protect\l@subsection\protect\@gobbletwo}%
  \titleformat{\section}{\normalfont\sffamily\large\bfseries}
    {\color{reportink}Appendix~\thesection}{.75em}{\color{reportink}}[\vspace{2.5pt}{\color{reportrule}\titlerule}]%
  \thispagestyle{fancy}%
  \noindent{\scriptsize\sffamily\bfseries\color{reportmuted}REFERENCE APPENDICES}\\[2pt]%
  \noindent{\Large\sffamily\bfseries\color{reportink}Appendices}\\[3pt]%
  \noindent{\color{reportink}\rule{\linewidth}{0.9pt}}\par\vspace{6pt}}
\makeatother
\newcommand{\appendixentry}[3]{%
  \textsf{\bfseries\color{reportink}\ref{#1}} & #2 & #3 & \pageref{#1}\\}

\usetikzlibrary{positioning,arrows.meta,calc}
\definecolor{pccink}{HTML}{111827}
\definecolor{pcchuman}{HTML}{1F6E5D}
\definecolor{pccvirtual}{HTML}{1F4B85}
\definecolor{pccrobot}{HTML}{8F4726}
\definecolor{pccevidence}{HTML}{334E68}
\tikzset{
 pcc/.style={font=\small\sffamily,text=pccink,>=Latex,
   every node/.append style={execute at begin node={\hyphenpenalty=10000\exhyphenpenalty=10000}},
   flow/.style={-{Latex[length=2mm]},draw=pccink!78,line width=.65pt},
   feedback/.style={flow,densely dashed},
   card/.style={draw=pccink!35,fill=pccink!3,rounded corners=2pt,
     align=center,text width=3.65cm,minimum height=1.16cm,inner sep=4pt},
   human/.style={card,draw=pcchuman!85,fill=pcchuman!5},
   virtual/.style={card,draw=pccvirtual!85,fill=pccvirtual!5},
   robot/.style={card,draw=pccrobot!85,fill=pccrobot!5},
   evidence/.style={card,draw=pccevidence!85,fill=pccevidence!5},
   wide/.style={card,text width=12.25cm,minimum height=.86cm},
   tag/.style={font=\footnotesize\sffamily,fill=white,inner sep=2pt}
 }
}

\tikzset{
  pics/pcc-board/.style={code={
    \filldraw[fill=pccvirtual!10,draw=pccvirtual,rounded corners=3pt]
      (0,0) rectangle (4.0,1.6);
    \filldraw[fill=pccvirtual!23,draw=pccvirtual,rounded corners=2pt]
      (1.39,.26) rectangle (2.61,1.34);
    \foreach \i in {0,1,2,3}
      \foreach \j in {0,1,2}
        \fill[pccvirtual!72] ({1.53+.23*\i},{.40+.26*\j}) rectangle ++(.15,.16);
    \foreach \x in {.23,2.83}
      \foreach \y in {.34,.96}
        \filldraw[draw=pccvirtual!50,fill=white,rounded corners=1pt]
          (\x,\y) rectangle ++(.89,.30);
    \foreach \x in {.45,.75,1.05,1.35,1.65,1.95,2.25,2.55,2.85,3.15,3.45}
      \draw[pccvirtual!70,line width=1.15pt] (\x,0) -- ++(0,-.12);
  }},
  pics/pcc-arm/.style={code={
    \filldraw[fill=pccrobot!17,draw=pccrobot,rounded corners=1pt] (0,0) rectangle (.79,.19);
    \draw[pccrobot!50,line width=7pt,line cap=round,line join=round]
      (.40,.30) -- (.61,1.13) -- (1.32,1.59) -- (2.32,1.59) -- (2.57,1.25);
    \draw[pccrobot!15,line width=3.2pt,line cap=round,line join=round]
      (.40,.30) -- (.61,1.13) -- (1.32,1.59) -- (2.32,1.59) -- (2.57,1.25);
    \foreach \pt in {(.40,.30),(.61,1.13),(1.32,1.59),(2.32,1.59),(2.57,1.25)}
      \filldraw[fill=white,draw=pccrobot] \pt circle (.075);
    \filldraw[fill=pccrobot!20,draw=pccink,rounded corners=1pt] (2.40,.95) rectangle (2.75,1.17);
    \draw[pccink,line width=1pt,line cap=round,line join=round]
      (2.44,.95) -- (2.42,.80) -- (2.49,.72)
      (2.71,.96) -- (2.72,.80) -- (2.65,.73);
    \foreach \pt in {(2.49,.72),(2.65,.73)} \fill[pcchuman] \pt circle (.035);
    \filldraw[fill=pccvirtual!22,draw=pccink] (2.49,.56) rectangle (2.65,.94);
    \filldraw[fill=pccrobot!12,draw=pccrobot]
      (1.99,0) -- (1.99,.32) -- (2.42,.32) -- (2.42,.13)
      -- (2.72,.13) -- (2.72,.32) -- (3.15,.32) -- (3.15,0) -- cycle;
    \draw[pccink!40] (-.09,0) -- (3.30,0);
  }},
  pics/pcc-camera/.style={code={
    \filldraw[draw=pcchuman,fill=pcchuman!15,rounded corners=1pt] (0,0) rectangle (.66,.38);
    \filldraw[draw=pcchuman,fill=white] (.33,.19) circle (.108);
    \fill[pcchuman] (.52,.29) circle (.037);
  }},
  pics/pcc-rack/.style={code={
    \filldraw[draw=pccvirtual,fill=pccvirtual!8,rounded corners=1pt] (0,0) rectangle (.60,.91);
    \foreach \y in {.11,.35,.59}{
      \draw[pccvirtual!60,rounded corners=.5pt] (.10,\y) rectangle ++(.40,.16);
      \fill[pccvirtual] (.40,{\y+.08}) circle (.024);
    }
  }},
  scene-note/.style={font=\footnotesize\sffamily,align=center,text=pccink},
  scene-title/.style={font=\small\sffamily\bfseries,align=center,text=pccink}
}

\tikzset{
  pics/insertion-workbench/.style={code={
    \draw[draw=#1!56,line width=.7pt] (2.60,3.19)--(2.60,2.61) (4.06,3.19)--(4.06,2.61);
    \filldraw[draw=#1!70,fill=#1!8,rounded corners=.5pt]
      (2.45,3.12) rectangle (4.21,3.28);
    \filldraw[draw=#1!80,fill=white] (2.82,3.28) rectangle (3.64,3.36);
    \draw[#1!85,line width=1.4pt] (3.23,3.36)--(3.23,3.62);
    \filldraw[draw=#1!85,fill=#1!20,line join=round]
      (2.90,3.36)--(3.56,3.36)--(3.23,3.56)--cycle;
  }},
  pics/insertion-cyberhand/.style={code={
    \filldraw[draw=#1!84,fill=#1!23,rounded corners=1pt]
      (.58,2.63) rectangle (1.16,2.75);
    \filldraw[draw=#1!84,fill=#1!15,rounded corners=1pt]
      (.75,2.75) rectangle (.99,3.02);
    \draw[#1!78,line width=4.4pt,line cap=round,line join=round]
      (.87,3.02)--(1.02,3.86)--(2.16,4.28)--(3.23,4.14);
    \draw[#1!28,line width=2pt,line cap=round,line join=round]
      (.87,3.02)--(1.02,3.86)--(2.16,4.28)--(3.23,4.14);
    \foreach \x/\y in {.87/3.02,1.02/3.86,2.16/4.28,3.23/4.14}
      \filldraw[fill=white,draw=#1!92] (\x,\y) circle (.083);
    \filldraw[draw=#1!88,fill=#1!20,rounded corners=1.5pt]
      (3.05,3.80) rectangle (3.41,4.01);
    \draw[#1!88,line width=1.5pt,line cap=round,line join=round]
      (3.10,3.80)--(3.08,3.64)--(3.15,3.56)
      (3.36,3.81)--(3.37,3.64)--(3.30,3.57);
    \draw[#1!70,line width=1.1pt,line cap=round] (3.23,3.80)--(3.23,3.74);
    \foreach \x/\y in {3.15/3.56,3.30/3.57}
      \fill[pcchuman] (\x,\y) circle (.032);
  }}
}

\newif\ifpccforcenote
\pccforcenotetrue
\tikzset{
  pcc force note/.is if=pccforcenote,
  pics/ppu-human-insertion/.style={code={
    \draw[pcchuman!38] (.58,2.61)--(4.25,2.61);
    \fill[pcchuman!10] (1.62,4.60)--(3.46,4.12)--(3.74,3.34)--cycle;
    \draw[pcchuman!49,densely dashed] (1.62,4.60)--(3.46,4.12) (1.62,4.60)--(3.74,3.34);
    \pic at (0,0) {insertion-workbench=pcchuman};
    \draw[pcchuman!81,line width=4.5pt,line cap=round,line join=round]
      (.95,3.40)--(.94,3.03)--(.83,2.69) (1.24,3.42)--(1.39,3.02)--(1.47,2.69);
    \draw[pcchuman!92,line width=3.4pt,line cap=round]
      (.82,2.66)--(1.07,2.66) (1.46,2.66)--(1.70,2.66);
    \draw[pcchuman!53,line width=2.5pt,line cap=round,line join=round]
      (1.03,4.01)--(.82,3.74)--(1.12,3.63);
    \filldraw[draw=pcchuman!87,fill=pcchuman!33,line join=round]
      (.87,3.40) .. controls (.79,3.65) and (.92,3.91) .. (1.06,4.12)
      --(1.40,4.16) .. controls (1.58,4.03) and (1.56,3.80) .. (1.36,3.55)
      --(1.30,3.38)--cycle;
    \draw[pcchuman!88,line width=2.5pt] (1.31,4.18)--(1.36,4.28);
    \filldraw[draw=pcchuman!85,fill=white,line join=round]
      (1.13,4.34) .. controls (1.02,4.52) and (1.11,4.74) .. (1.29,4.75)
      .. controls (1.48,4.78) and (1.61,4.66) .. (1.61,4.53)
      --(1.68,4.44)--(1.60,4.41) .. controls (1.62,4.25) and (1.43,4.25) .. (1.35,4.28)--cycle;
    \draw[pcchuman!86,line width=.9pt] (1.14,4.60)--(1.60,4.60);
    \pic[scale=.42] at (1.53,4.53) {pcc-camera};
    \draw[pcchuman!84,line width=3.9pt,line cap=round,line join=round]
      (1.35,4.02)--(1.99,3.71)--(2.94,3.83);
    \filldraw[draw=pcchuman!90,fill=white,line join=round]
      (2.92,3.88)--(3.08,3.96)--(3.27,3.92)--(3.35,3.84)
      --(3.31,3.79)--(3.21,3.87)--(3.14,3.86)--(3.24,3.75)
      --(3.20,3.71)--(3.08,3.80)--(2.95,3.77)--cycle;
    \draw[flow,draw=pcchuman] (3.68,3.57)--(3.68,3.96);
    \filldraw[draw=pcchuman!88,fill=pcchuman!24,line join=round,rotate around={-10:(3.23,3.65)}]
      (3.02,3.56)--(3.44,3.56)--(3.23,3.82)--cycle;
  }},
  pics/ppu-virtual-insertion/.style={code={
    \filldraw[draw=pccvirtual!33,fill=white,rounded corners=2pt]
      (.36,2.54) rectangle (4.30,4.77);
    \draw[pccvirtual!15,step=.23] (.47,2.65) grid (4.19,4.66);
    \draw[pccvirtual!32] (.53,2.61)--(4.19,2.61);
    \pic at (0,0) {insertion-workbench=pccvirtual};
    \draw[pccvirtual!65,densely dashed] (3.23,3.30)--(3.23,4.23);
    \foreach \shift in {-.28,.28}
      \draw[pccvirtual!52,densely dashed,line join=round]
        ({3.02+\shift},3.56)--({3.44+\shift},3.56)--({3.23+\shift},3.80)--cycle;
    \pic at (0,0) {insertion-cyberhand=pccvirtual};
    \filldraw[draw=pccvirtual,fill=pccvirtual!28,line join=round]
      (3.02,3.54)--(3.44,3.54)--(3.23,3.79)--cycle;
  }},
  pics/ppu-robotic-insertion/.style={code={
    \fill[pccrobot!11,rounded corners=1pt] (.36,2.55) rectangle (4.31,2.69);
    \draw[pccrobot!48] (.36,2.62)--(4.31,2.62);
    \pic at (0,0) {insertion-workbench=pccrobot};
    \pic at (0,0) {insertion-cyberhand=pccrobot};
    \filldraw[draw=pccrobot,fill=pccrobot!28,line join=round,rotate around={-12:(3.23,3.64)}]
      (3.02,3.54)--(3.44,3.54)--(3.23,3.79)--cycle;
    \fill[pccrobot] (3.26,3.58) circle (.048);
    \ifpccforcenote
      \draw[pccrobot!84,line width=.5pt] (3.55,3.46)--(3.78,4.16)--(4.17,4.16);
      \node[scene-note,text=pccrobot,anchor=south east] at (4.22,4.22) {Force sensor};
    \fi
  }}
}

\setlist{leftmargin=*,labelsep=.55em,topsep=3pt,itemsep=2pt,
  parsep=0pt,partopsep=0pt,beginpenalty=150}
\setlist[enumerate]{label=\arabic*.,align=left}
\setlist[description]{font=\sffamily\bfseries\color{reportink}}
\newcolumntype{L}[1]{>{\raggedright\arraybackslash}p{#1}}
\newcolumntype{Y}{>{\raggedright\arraybackslash}X}
\title{CyberStudio: From GPU to PPU -- A Software and Infrastructure Architecture for Physical Intelligence}
\author{%
  Peng~Yin\textsuperscript{\textdagger}\\[3pt]
  Hairong~Qu\textsuperscript{*}\quad Hongyu~Ma\textsuperscript{*}\quad Kai~Shi\textsuperscript{*}\quad Shiqi~Zhao\textsuperscript{*}\\[2pt]
  Xin~You\textsuperscript{*}\quad Yangmao~Zhang\textsuperscript{*}\quad Yongsong~Yang\textsuperscript{*}\quad Zhikang~Su\textsuperscript{*}}
\hypersetup{colorlinks=true,linkcolor=cyberblue,citecolor=cyberblue,urlcolor=cyberblue,pdftitle={CyberStudio: From GPU to PPU -- A Software and Infrastructure Architecture for Physical Intelligence},pdfauthor={Peng Yin, Hairong Qu, Hongyu Ma, Kai Shi, Shiqi Zhao, Xin You, Yangmao Zhang, Yongsong Yang, Zhikang Su},pdfsubject={CyberOrigin}}
\begin{document}
\maketitle

\begin{abstract}
CUDA gave researchers a common way to specify work on a GPU, unlocking predictable scaling laws for digital intelligence. Robotics uses that infrastructure to train models, yet deploying intelligence into factories and laboratories stalls on a deeper bottleneck: generating, verifying, and governing physical evidence. Digital computation runs on uniform silicon, whereas physical intelligence depends on three non-interchangeable sources of reality: human interaction, physics and neural simulation, and robotic execution. Moving robotics from isolated demonstrations to industrial scale demands a new foundational abstraction. We define the Physical Processing Unit (PPU) as the GPU of the physical AI era and the fundamental execution unit of future physical intelligence.

CyberStudio turns this abstraction into a programmable software and cluster architecture. Alongside GPU workers inside a Physical Compute Cluster, it unifies Human, Virtual, and Robotic PPUs under one typed workload contract, pairs them with the CyberPhysics measurement plane for simulator auditing and isolated hardware qualification, and grounds the stack in wearable tactile sensing via CyberGlove and tendon-driven dexterity via CyberDex.

Taken together, CyberStudio delivers a full-stack closed loop that anyone can use to build, verify, and deploy intelligence in the embodied AI era. At the data layer, researchers can access large-scale, high-precision multimodal real-world data, including synchronized egocentric stereo video, 3D body and hand trajectories, inertial streams, and high-rate bilateral tactile signals. CyberScribe enables developers to reconstruct these real scenes and interactions into high-fidelity 4D digital twins with contact-grounded annotations and feasible robot references. With CyberMimic, teams combine analytical physics simulation with predictive world models for high-precision simulation, reasoning, and policy training. Practitioners then deploy trained policies onto target robotic hardware through unified, zero-gap sim-to-real transfer. Across any stage of this loop, CyberAgent empowers engineers to conduct controlled-variable analysis and recursive self-improvement, continuously iterating system-wide performance to accelerate real-world deployment. By lowering the barrier from bespoke million-dollar laboratories to an open, community-accessible PPU stack, CyberStudio invites researchers, builders, and practitioners everywhere to engage in changing the world.
\end{abstract}

\noindent{\sffamily\normalsize\bfseries\color{reportink}Keywords}\quad physical intelligence; Physical Processing Unit; physical compute; CyberStudio; 4D digital twins; tactile dexterous manipulation; world models; sim-to-real transfer; recursive self-improvement

\vspace{6pt}
\noindent{\color{reportrule}\rule{\textwidth}{0.5pt}}
\vspace{4pt}
\begingroup
\setcounter{tocdepth}{2}
\setlength{\parskip}{0pt}
\linespread{0.96}\selectfont
\hypersetup{linkcolor=reportink}
\reporthead{Contents}
\tableofcontents
\endgroup
\clearpage

\section{Introduction}
\label{sec:introduction}

\subsection{From laboratory performance to field reliability}

A policy trained on demonstrations can recognize a wooden tree tier and line up its bore with the trunk dowel. The harder decision comes a moment later, when the tier stops descending. If the bore has caught on the rim, the hand should withdraw and realign it. If the tier is slipping inside the grasp, the hand must first secure it. An overhead camera can show nearly the same pose in both cases. Industrial deployment asks which condition the policy encountered, how it responded, and whether it can repeat the recovery reliably across fresh kits and production cells.

Robotics already has a powerful way to train the policy. CUDA exposes programmable GPU kernels \citep{nvidiaCudaGuide}, and shared compute budgets established empirical scaling laws linking model capacity, data, and compute \citep{kaplan2020scaling,hoffmann2022compute}. In robotics, Open X-Embodiment and DROID broaden the range of robots and scenes available for training, and $\pi_{0.5}$ evaluates manipulation in previously unseen homes \citep{oneill2023openx,khazatsky2024droid,black2025pi05}. Yet a structural bottleneck still separates promising policy checkpoints from dependable factory and field deployment. While GPU training scales smoothly in software, physical evidence generation remains fragmented, unmeasured, and largely non-reusable. Engineering teams spend months collecting brittle teleoperation demonstrations, tuning simulators by intuition, and repeating manual cell evaluations without knowing which failures stem from sensing, physics mismatch, or control. After a failed attempt, a deployment team faces a concrete resource-allocation decision: should it retrieve a human demonstration, vary clearance and friction in simulation, or reserve a scarce robot cell for a targeted physical measurement?

Three properties of physical interaction make that choice decisive. First, sensing is partial. Stand force can register contact hidden by the hand, while the tier's pose relative to the fingers reveals motion inside the grasp. Vision alone also collapses distinct contact regimes: a two-hand box lift looks simultaneous even when one hand leads contact, a steady tool squeeze hides internal loading and pre-release easing, and a bimanual handoff masks the crossover instant when load shifts between hands. Second, physical actions are stateful and irreversible. A poor grasp acquired during unpacking can cause a seating failure minutes later, and restoring the starting state consumes operator time, fixture resets, and sometimes fresh parts. Third, the marginal value of another trial depends on what uncertainty it resolves. Repeating a well-observed approach and probing a tighter clearance occupy the same robot cell yet yield sharply different learning gains, echoing manipulation scaling findings that object, environment, and trajectory diversity contribute unequally \citep{lin2024datascaling}.

Human demonstrations show how people coordinate a support hand and recover contact under occlusion \citep{grauman2023egoexo,kareer2024egomimic}. Simulation makes it possible to vary one condition, such as approach angle or bore clearance, across thousands of parallel rollouts \citep{makoviychuk2021isaac}. A physical attempt measures what the target hand, sensor mounting, and fixture actually do. Transforming robot learning from an artisanal, open-loop workflow into a scalable engineering discipline requires unifying all three sources under a common contract specifying the question asked, the evidence returned, and the full cost incurred. This is the systems and infrastructure problem that CyberStudio addresses.

\subsection{From GPU to PPU}
\label{sec:ppu-definition}

A \emph{Physical Processing Unit} (PPU) accepts a typed workload and returns auditable evidence about a physical interaction. The request declares the question, operation, eligible inputs, operating conditions, acceptance criterion, and resource ceiling. The result identifies the source interaction, records every transformation applied to it, and accounts for all compute, labor, and cell resources consumed. Anyone in the community or at a downstream factory site can then trace a recovery policy back to the human demonstration that supplied its contact reference, the clearance envelope on which a simulator screened it, and the exact physical hardware revision that qualified it.

A Human PPU can return an interval of a recorded demonstration with the source episode and its original timestamps. A Virtual PPU can replay the resulting reference under two friction settings and identify where their predictions diverge. A Robotic PPU can then measure the stand force and seating depth at one of those discriminating settings. Each answer plays a distinct operational role. Replay tells the team what the operator did, the sweep isolates where competing physical explanations disagree, and the hardware run supplies a targeted measurement at that condition.

\begin{figure}[!htbp]
\centering\input{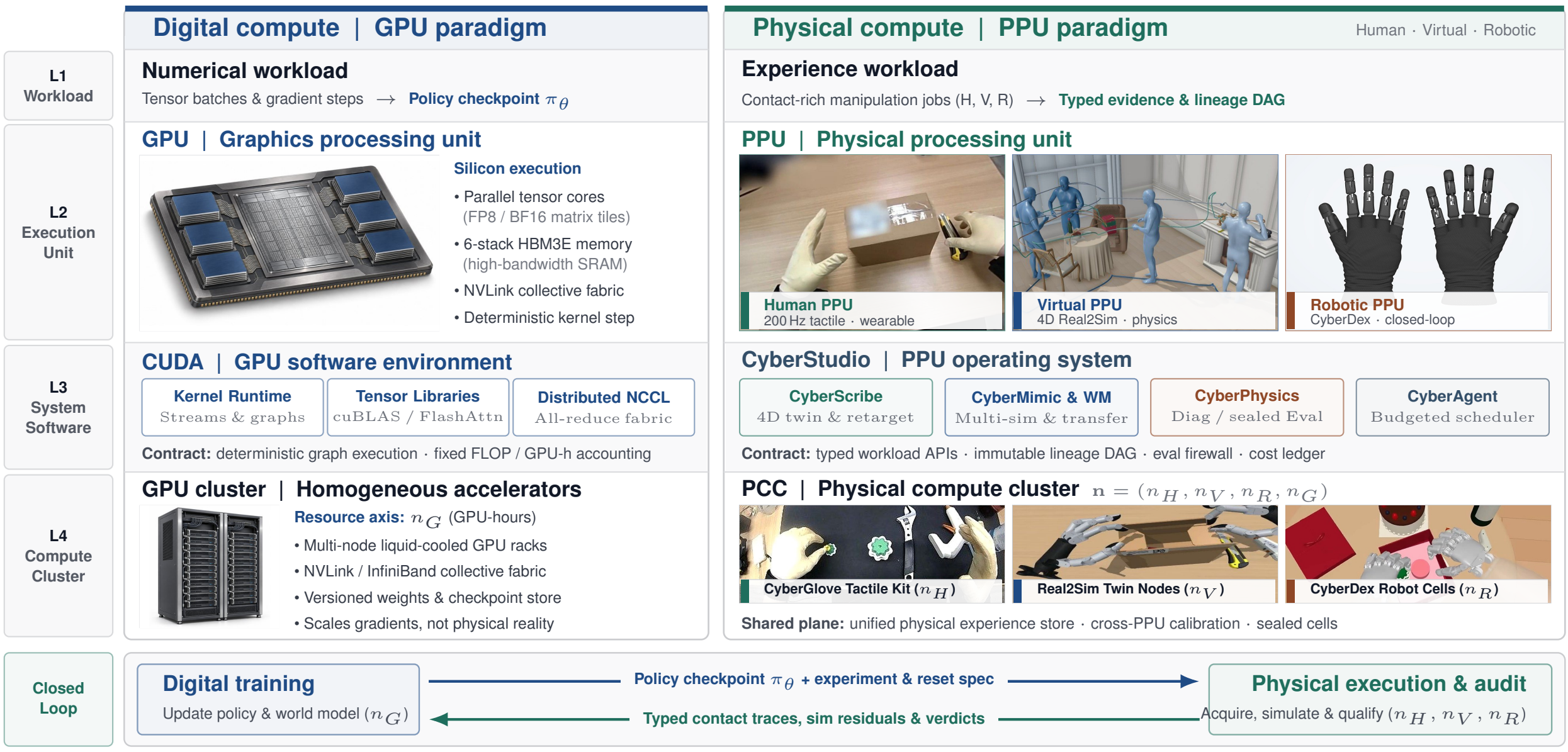}
\caption{From GPU to PPU: side-by-side four-layer architecture contrasting numerical scaling (GPU, CUDA, GPU cluster) with physical experience scaling (Human, Virtual, and Robotic PPUs under CyberStudio and the Physical Compute Cluster), coupled through a closed training--experiment evidence loop.}
\label{fig:transition}
\label{fig:report-framework}
\end{figure}

Figure~\ref{fig:transition} aligns the execution unit, software environment, and deployment infrastructure across digital and physical compute. Just as CUDA abstracted heterogeneous GPU silicon into a programmable software layer that unlocked deep-learning scaling \citep{nvidiaCudaGuide}, CyberStudio abstracts heterogeneous human capture services, physics and neural simulators, and robot cells into programmable PPU workloads. A Physical Compute Cluster (PCC) schedules GPU workers, capture and replay services, simulators, robot cells, and storage together (Section~\ref{sec:pcc-deployment}). For robot learning, this shifts the primary scaling lever from collecting ever-larger static datasets to running closed-loop, evidence-driven campaigns that maximize capability gained per dollar, GPU-hour, and robot-hour. For industry, it provides reusable cross-site experience memory, transparent capital and labor accounting, and independent hardware qualification before production release.

Under shared resource limits and an identical independent hardware test, can choosing each PPU workload according to the evidence still missing qualify a physical capability sooner than a fixed schedule?

\subsection{How CyberStudio closes the learning loop}
\label{sec:cyberstudio}

\begin{figure}[t]
\centering
\includegraphics[width=.96\linewidth]{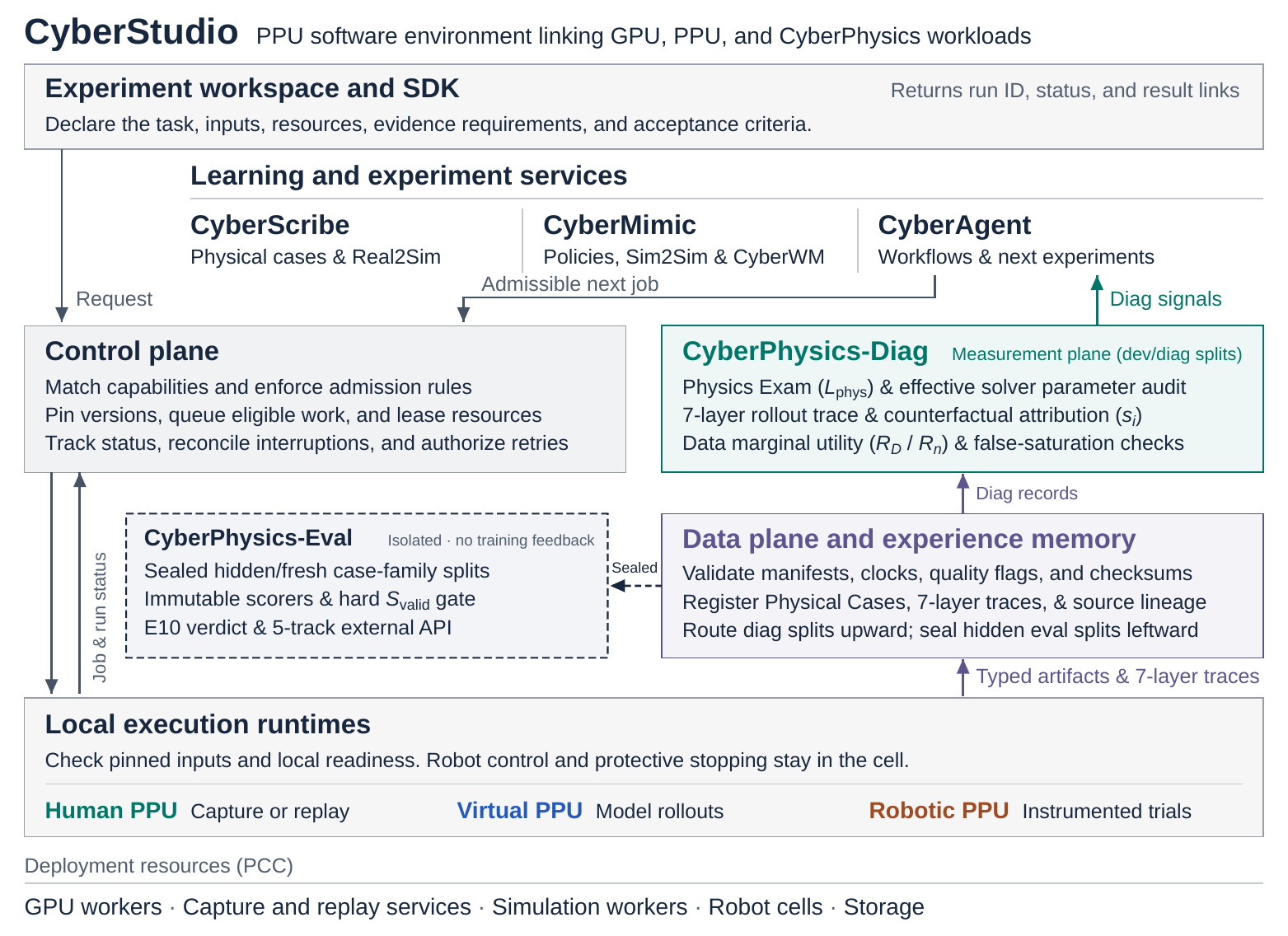}
\caption{CyberStudio dispatches workloads, registers typed Physical Interaction Cases and seven-layer traces, and separates CyberPhysics-Diag feedback for closed-loop learning from permission-isolated CyberPhysics-Eval qualification. Robot motion and protective stopping stay under local control.}
\label{fig:architecture}
\end{figure}

CyberStudio starts with a checkpoint and a question about its behavior (Figure~\ref{fig:architecture}). The control plane admits a workload when a node has the required sensors, current calibration, and permission to use the source records. At a robot cell, the local controller authorizes motion and enforces stopping limits. The data plane links the result to the physical interaction and charges setup, execution, and reset to the campaign. CyberPhysics-Diag uses development cases to choose the next test. CyberPhysics-Eval receives a frozen checkpoint and returns an independent verdict on reserved cases.

\begin{figure}[t]
\centering\input{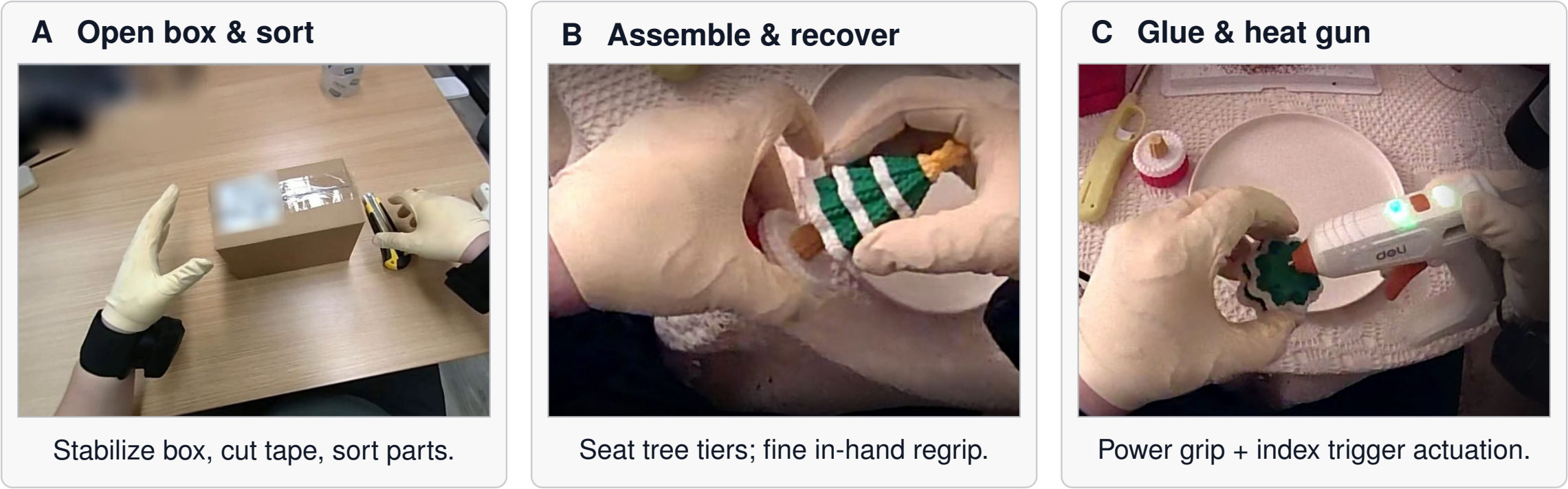}
\caption{Real egocentric CyberGlove captures of the three contact stages in the handcrafted Christmas tree workflow. A shows bimanual box stabilization and tape cutting. B shows bimanual tier seating and fine in-hand regrip on the wooden tree. C shows five-finger power grip and index-finger trigger actuation on the handheld hot-melt glue gun.}
\label{fig:contact-scenes}
\end{figure}

The assembly in Figure~\ref{fig:contact-scenes} connects three different demands on the hand. It must lift a box flap while the base stays put, maintain a grasp while aligning the tree tiers, and hold a tool steady while actuating it. Each stage inherits the result of the preceding one. A tier pinched near its edge is presented to the dowel differently from one grasped near its center. For a one-hand trial, the fixture takes the support role played by a person's other hand. The comparison records the fixture, any regrasp, and the time each takes (Table~\ref{tab:embodiment-comparison}).

A demonstration of a snag supplies more than a wrist path. The person can keep two fingers in contact with the tier while withdrawing, then move one finger to change its angle. CyberGlove records regional hand loading. Object tracking estimates when the tier turns relative to the hand. CyberScribe combines the two into a sequence of contact events attached to the object, so a different hand can attempt the same recovery with a different joint trajectory. Across the sequence, the same representation separates sub-second contact transitions that wrist pose alone conceals, including asymmetric bimanual pickup, fine in-hand regrip while seating a tier straight, and grip easing before tool withdrawal.

CyberMimic can train on several ways to execute that recovery. A Virtual PPU varies clearance and initial tilt while keeping the grasp reference fixed. CyberAgent uses disagreement between models to choose a hardware condition worth the setup time. On the stand, rising reaction force and stalled depth with a stable in-hand pose support a rim contact. Motion of the tier relative to the fingers points to grip loss. If both occur, a controlled repeat changes one factor. The resulting record links the measurements and outcome to the tested checkpoint. The next team can retrieve the original signals when a new fixture produces a similar stall (Section~\ref{sec:learning}).

By recording why each run was requested and what it measured, the loop lets later campaigns check site coverage and target only remaining evidence gaps. Six evidence rules govern which records can guide development and which can establish a claim about physical hardware.

\begin{rulebox}[Evidence rules]
\phantomsection
\label{sec:evidence-rules}
\begin{enumerate}[label=\textbf{R\arabic*},ref=R\arabic*,leftmargin=2.2em,itemsep=2pt]
\item\label{rule:replay} \textbf{Replay preserves observation IDs.} Retrieval and re-annotation keep the source IDs (Proposition~\ref{prop:conservation}).
\item\label{rule:sim} \textbf{Use simulations to select tests.} Verify real outcomes with physical measurements.
\item\label{rule:lineage} \textbf{Derivatives inherit lineage.} Keep parent IDs, processing class, and use restrictions.
\item\label{rule:independence} \textbf{Seal confirmation groups before fitting or selection.} Model within-group dependence (Equation~\eqref{eq:lineage-split-audit}).
\item\label{rule:objective} \textbf{Measure capability against the protocol.} Apply its specified tests to design targets.
\item\label{rule:safety} \textbf{Safety authority is local.} The robot cell authorizes motion and enforces protective stops.
\end{enumerate}
\end{rulebox}

\subsection{What the research program tests}
\label{sec:research-questions}

The benchmark follows a five-finger CyberDex design through the craft sequence. The primary hardware endpoint is deliberately narrow enough to repeat across sites. Given a prescribed snag, can the hand withdraw, realign the tier, and seat it within the specified time and force limits on a held-out kit? Whole-kit completion and stage outcomes describe how that recovery fits into the longer task. Three research questions connect the measurements to eight hypotheses.

\textbf{RQ1 (evidence and transfer)} asks what human capture, simulation, and robot trials each contribute to recoverable behavior. \textbf{H1} predicts higher held-out CyberDex recovery when provenance-filtered human replay or targeted virtual rollouts augment task-local robot data at matched robot-hours and training compute. \textbf{H2} predicts that a shared contact-event vocabulary over CyberGlove signals raises executable-reference yield and held-out recovery over kinematic-only retargeting and raw tactile features at equal budgets.

\textbf{RQ2 (orchestration and reuse)} asks how CyberStudio should select, preserve, and reuse evidence. \textbf{H3} predicts that robot trials chosen to expose model error improve transition calibration or recovery more than untargeted trials at equal hardware budgets. \textbf{H4} predicts that adaptive selection among eligible Robotic PPU trials yields greater held-out capability gain per allocated robot-hour than a fixed expert schedule or stratified random selection under the same safety constraints. \textbf{H5} tests whether versioned experience memory across tasks and embodiments reduces additional robot-hours to threshold relative to task-local memory alone.

\textbf{RQ3 (scaling and economics)} asks whether coordinated physical compute shortens time to verified capability and scales across cells and resource mixes. \textbf{H6} (primary) predicts that evidence-driven allocation reduces mean elapsed time from campaign release to first CyberDex recovery qualification relative to a fixed schedule under the same starting checkpoint, resource ceilings, and safety rules. Comparison \textbf{E10} credits first qualification time only if independent hardware confirmation passes by a common horizon and assigns the full horizon otherwise, reporting verdict time and total cost separately (Section~\ref{sec:e10}). \textbf{H7} tests whether adding standardized robot cells increases valid-trial throughput with sublinear growth in supervision under automated reset and a shared fixture protocol. \textbf{H8} tests for positive resource interactions and whether a mixed human, virtual, and robotic portfolio outperforms the best single-source portfolio at equal ledger cost. Table~\ref{tab:research-traceability} maps all eight hypotheses to comparisons E1--E12.

\begin{figure}[t]
\centering
\input{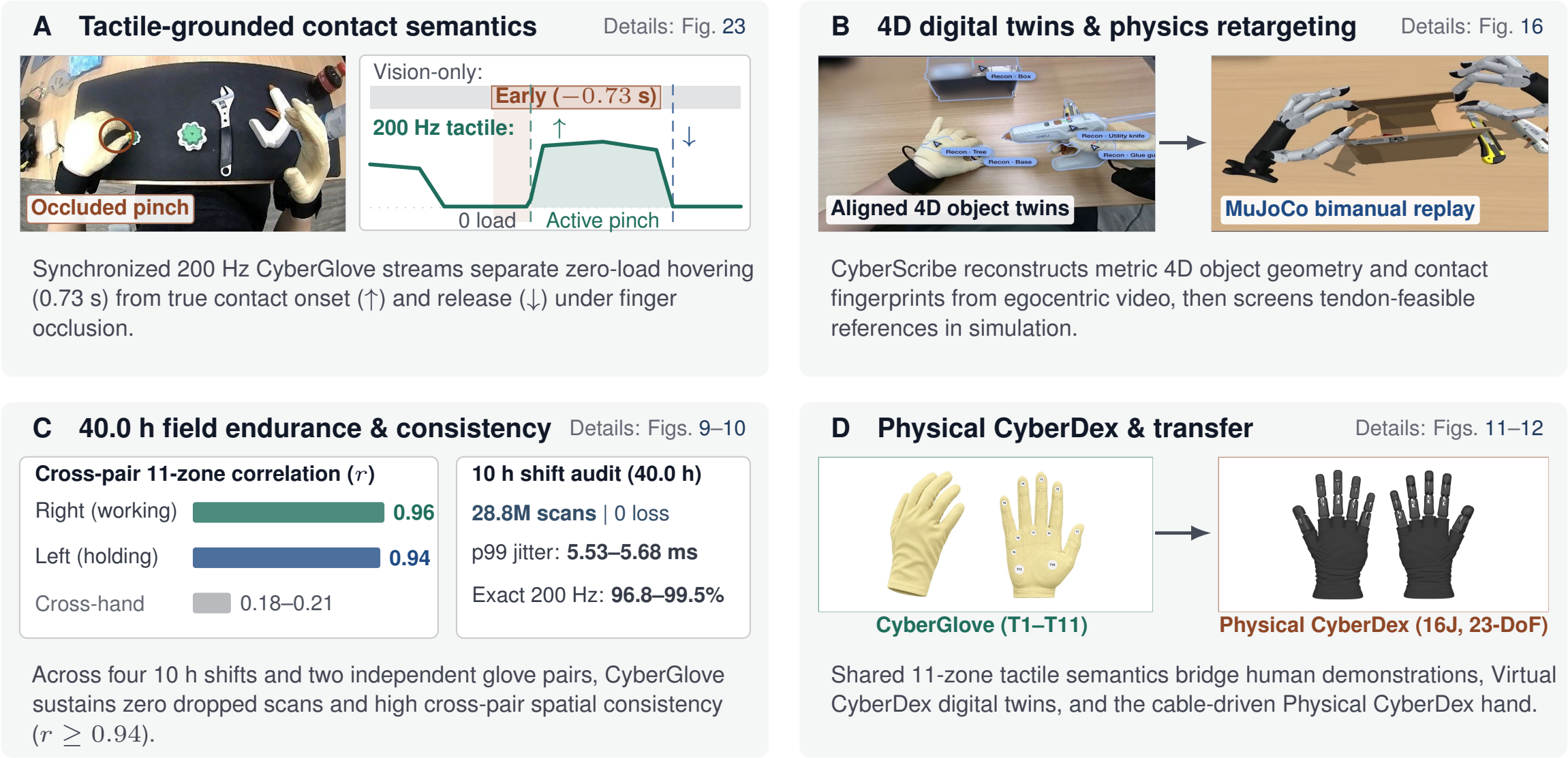}
\caption{At-a-glance preview of CyberStudio's end-to-end physical evidence stack and empirical highlights, with detailed analyses in later sections: (A)~tactile-grounded annotation resolving a 0.73~s hover interval and exact contact edges under occlusion (Figure~\ref{fig:ppu-jam-contract}); (B)~metric 4D digital-twin reconstruction and MuJoCo bimanual retargeting in CyberScribe (Figure~\ref{fig:cyberretarget-perception}); (C)~40.0~h CyberGlove endurance and cross-pair 11-zone consistency ($r = 0.94$--$0.96$, zero scan loss; Figures~\ref{fig:glove-endurance}--\ref{fig:glove-consistency}); and (D)~shared 11-zone tactile transfer to the 16-joint, 23-DoF Physical CyberDex hand (Figures~\ref{fig:cyberhand-mapping}--\ref{fig:cyberglove-triangle}).}
\label{fig:fullstack-preview}
\end{figure}

Figure~\ref{fig:fullstack-preview} previews four representative artifacts and empirical benchmarks across this stack---tactile-grounded contact semantics, 4D Real2Sim reconstruction, 40.0~h field sensing consistency, and Physical CyberDex hardware transfer---each examined in detail in Sections~\ref{sec:ppu}--\ref{sec:experiments}. Validation advances through three gates (Appendix~\ref{sec:staged-validation}): a repository-backed replay-to-simulation trace on a synthetic recovery episode checking schema, lineage, and ledger integrity; contact-event timing against independent annotations on authorized CyberGlove recordings; and robot-cell qualification for repeatable setup, sensing, reset, and stopping, before testing recovery on sealed hardware. Table~\ref{tab:component-status} records each component's evidence.

\section{Related Work}
\label{sec:related}

Building a closed-loop physical compute stack intersects three fast-moving areas: capturing contact-rich human interaction, translating real behavior into verified simulation and robotic control, and automating experimental iteration across digital and physical resources. Table~\ref{tab:related-positioning} contrasts prevailing approaches across these three pillars with the mechanisms CyberStudio introduces and tests.

\begin{table}[!htbp]
\centering
\caption{Positioning CyberStudio across the three core pillars of physical intelligence research.}
\label{tab:related-positioning}
\small
\setlength{\tabcolsep}{4pt}
\begin{tabular}{@{}>{\raggedright\arraybackslash}p{.18\linewidth}
                >{\raggedright\arraybackslash}p{.37\linewidth}
                >{\raggedright\arraybackslash}p{.39\linewidth}@{}}
\toprule
\rowcolor{TableHeadBg}\tabhead{Research pillar} & \tabhead{Prevailing approaches} & \tabhead{CyberStudio distinctive capability \& test} \\
\midrule
Egocentric multimodal data & Vision-centric egocentric corpora (Ego4D, Ego-Exo4D, HOI4D, ARCTIC), gripper/kinematic wearables (UMI, EgoMimic, DexCap), and isolated or task-specific tactile skins (GelSight, AnySkin, OSMO). & Hardware-synced 6-camera stereo headset + 300~Hz IMU + bilateral 22-channel 200~Hz CyberGlove (40.0~h zero-loss shifts); shared 5-state contact semantics across human, virtual, and robot hands with lineage accounting (E1--E3). \\
Real2Sim and physics transfer & Kinematic retargeting and teleoperation (AnyTeleop, Open-TeleVision, HumanPlus), workspace/physics Real2Sim (SPIDER, RialTo), parallel solvers and amplification (Isaac, MuJoCo, DexMimicGen), world models (SuperMimic, MOPO), and sim-real correlation benchmarks (SIMPLER). & Full-information 4D Semantic-Physical Twin ($\mathcal W_{\rm twin}$); tendon-feasible retargeting + Zero-RL Physics Fast Gate; dual-backend Sim2Sim + tactile-geometric CyberWM with pessimistic horizon; Physics Exam ($L_{\rm phys}$) and 7-layer traces (E3--E7). \\
Physical AutoResearch & Multi-fidelity optimization (Marco et al.), shared hardware queues (Real Robot Challenge, AutoEval), digital/sim AutoResearch (Eureka, The AI Scientist, SimEX, ASPIRE), and static scaling studies (Lin et al., DROID, $\pi_{0.5}$). & Multi-PPU orchestration across Human, Virtual, GPU, and non-idempotent Robotic nodes under one ledger; 5-sub-agent CyberAgent + CyberMemory with counterfactual attribution and sandbox tool synthesis; local safety and isolated CyberPhysics-Eval firewall (E8--E12). \\
\bottomrule
\end{tabular}
\end{table}

\subsection{Egocentric multimodal data}
\label{sec:related-ego}

\paragraph{Existing modalities and capture ecosystems.}
Large-scale egocentric corpora have established human video as a primary window into everyday manipulation. Ego4D records unscripted first-person activity across diverse environments, while Ego-Exo4D pairs first- and third-person cameras to capture skilled tasks \citep{grauman2021ego4d,grauman2023egoexo}. HOI4D and ARCTIC enrich egocentric recordings with 3D hand and articulated-object geometry, capturing bimanual coordination \citep{liu2022hoi4d,fan2023arctic}. To narrow the kinematic gap to robotic embodiments, wearable capture interfaces have moved closer to robot action spaces: UMI mounts a camera on a handheld parallel gripper so demonstrations directly trace tool-center-point trajectories \citep{chi2024umi}, EgoMimic aligns human and robot action coordinates for co-training \citep{kareer2024egomimic}, and DexCap pairs tracked fingers and wrists with point-cloud scene observations for dexterous imitation \citep{wang2024dexcap}.

Because vision suffers from severe self-occlusion during tight grasps and insertions, tactile sensing supplies a complementary physical channel. Sensorized gloves such as Sundaram et al.\ map pressure distributions across a human hand \citep{sundaram2019learning}, optical elastomers like GelSight resolve fine local surface deformation on robot fingertips \citep{yuan2017gelsight}, and magnetic skins like AnySkin emphasize replaceability \citep{bhirangi2024anyskin}. OSMO provides a particularly close precedent by mounting the same tactile glove design on both human and robot hands and using normal and shear signals to regulate wiping pressure \citep{yin2026osmo}.

\paragraph{CyberStudio modalities and what is unique.}
Human PPU acquisition integrates \textbf{CyberCap} (a six-camera hardware-triggered headset synchronized within $<100~\mu$s, pairing front $2\times 1080$p stereo, downward $2\times 720$p stereo, and side views with a 300~Hz IMU and audio) with bilateral 22-channel, 200~Hz \textbf{CyberGlove} streams and \textbf{CyberScribe} tactile-anchored annotation. Three properties distinguish this data stack from prior corpora:
\begin{enumerate}[leftmargin=1.6em,itemsep=1pt,topsep=2pt]
\item \textbf{Shift-scale, high-rate tactile reliability.} Rather than short laboratory clips or vision-only sequences, CyberGlove has been audited across two ten-hour industrial electronics-assembly shifts (40.0 glove-hours, 28.82~million scans at 200~Hz with zero dropped packets), exposing sub-second bimanual role specialization (left-palm support vs.\ right-fingertip manipulation) and wearing-preload regimes that short demos conceal (Section~\ref{sec:cyberglove}).
\item \textbf{Cross-embodiment contact semantics over raw channels.} Mounting the same glove on human tissue and a tendon-driven robotic hand changes substrate compliance, preload, and friction. Rather than regressing raw ADC values across hands, CyberStudio calibrates each installation separately (E1), keeps validity and saturation masks explicit, and maps human, simulated, and robotic signals into a shared five-state contact-semantic vocabulary anchored to the manipulated object (E2--E3).
\item \textbf{Provenance-conserving replay and permission hygiene.} Existing datasets rarely track how many synthetic variants derive from one human episode or whether consent revocation invalidates downstream checkpoints. CyberData attaches canonical session IDs, source-family split keys, and executable permission masks so replay never inflates observation counts (\ref{rule:replay}, \ref{rule:lineage}).
\end{enumerate}

\subsection{Real2Sim and physics-grounded transfer}
\label{sec:related-real2sim}

\paragraph{Existing Real2Sim, simulation, and transfer techniques.}
Transferring dexterous skills onto anthropomorphic hands such as the Shadow Hand or LEAP Hand \citep{openai2018hand,shaw2023leaphand} depends heavily on how human motion and contact are translated into robot commands. Teleoperation and kinematic retargeting frameworks---including AnyTeleop, Open-TeleVision, and HumanPlus---map tracked human poses into robot arm--hand trajectories \citep{qin2023anyteleop,cheng2024opentelevision,fu2024humanplus}. More recent Real2Sim pipelines incorporate scene geometry and dynamics: RialTo reconstructs real workspaces to train policies from sparse demonstrations \citep{torne2024rialto}, while SPIDER searches over simulated physics trajectories starting from human kinematics to preserve the underlying interaction \citep{pan2025spider}.

On the simulation side, MuJoCo and GPU-parallel engines such as Isaac Gym and Isaac Lab scale rigid-body rollouts to thousands of concurrent environments \citep{todorov2012mujoco,makoviychuk2021isaac,mittal2025isaaclab}. Domain randomization widens training coverage \citep{tobin2017domain}, SimOpt updates simulation parameter distributions from hardware trajectories \citep{chebotar2019closing}, and MimicGen and DexMimicGen synthesize broad trajectory families from a handful of demonstrations \citep{mandlekar2023mimicgen,jiang2025dexmimicgen}. Learned world models provide a complementary path: UniSim generates action-conditioned visual rollouts, Dreamer optimizes policies in latent imagination, SuperMimic and Dex SuperMimic differentiate through short predicted dynamics for humanoid and in-hand control, and MOPO penalizes model rollouts by epistemic uncertainty \citep{yang2024unisim,hafner2023worldmodels,liao2026supermimic,dexsupermimic2026,yu2020mopo}. Finally, simulation benchmarks such as RLBench, LIBERO, BEHAVIOR-1K, RoboCasa, and ManiSkill3 standardize task suites \citep{james2020rlbench,liu2023libero,li2023behavior1k,nasiriany2024robocasa,tao2025maniskill3}, while SIMPLER evaluates whether simulated policy rankings correlate with real-world success \citep{li2024simpler}.

\paragraph{CyberStudio's unique Real2Sim techniques.}
Prevailing Real2Sim pipelines either lose tactile and structural context after kinematic fitting, trust one physics engine's contact approximations, or rely on visual ranking correlation rather than physical trace fidelity. CyberStudio introduces four coupled mechanisms:
\begin{enumerate}[leftmargin=1.6em,itemsep=1pt,topsep=2pt]
\item \textbf{Full-information 4D Semantic-Physical Twin ($\mathcal W_{\rm twin}$).} Instead of discarding perception context after pose fitting, CyberScribe compiles metric 4D object geometry and signed-distance fields, object-frame contact fingerprints, aligned 200~Hz tactile traces, and hierarchical subtask graphs into one immutable twin, explicitly tagging each physical parameter by identifiability (directly measured, identifiable, weakly identifiable, or unknown).
\item \textbf{Tendon-feasible retargeting and Zero-RL Physics Fast Gate.} Candidate references for CyberDex are optimized in object-relative contact space subject to 16-joint, 23-DoF kinematics and unilateral tendon limits, then screened open-loop inside Virtual CyberDex before committing GPU reinforcement-learning compute. Downstream CyberMimic amplification filters generated variations for semantic equivalence against the source subtask graph (E3, E5).
\item \textbf{Dual-backend Sim2Sim and tactile-geometric CyberWM.} Analytical engines often disagree on penetration and slip at tight clearances. Virtual PPUs therefore cross-check candidate policies across distinct analytical solvers (Sim2Sim) and pair them with CyberWM, a hybrid residual world model that combines analytical kinematics and tendon limits with learned local tactile-contact dynamics and a pessimistic epistemic-uncertainty bound (E6).
\item \textbf{Physics Exam and seven-layer Rollout Intelligence.} Unlike benchmarks that check only task-level rank correlation, CyberPhysics audits simulators directly on reference contact invariants (free fall, sliding, articulated resistance, compliant grasp/snag) via masked physical residuals ($L_{\rm phys}$) and effective-runtime parameter snapshots, exposing geometry, parameter, model, and numerical error separately (E7).
\end{enumerate}

\subsection{Physical AutoResearch and autonomous experiment orchestration}
\label{sec:related-autoresearch}

\paragraph{Development of AutoResearch, robot scaling, and experiment orchestration.}
Automating scientific iteration rests on three lineages. First, optimal experimental design and multi-fidelity Bayesian optimization select the next measurement by expected information gain per unit cost \citep{lindley1956information,snoek2012practical}; Marco et al.\ demonstrated choosing dynamically between simulated and physical controller trials on a cart-pole system \citep{marco2017virtual}. Second, distributed systems and robotics infrastructure provide execution substrates: MapReduce, Borg, and Ray schedule fault-tolerant digital jobs \citep{dean2004mapreduce,verma2015borg,moritz2018ray}; ROS~2 and LeRobot standardize robot messaging and policy pipelines \citep{macenski2022ros2,cadene2026lerobot}; and the Real Robot Challenge and AutoEval expose physical robot cells as shared or automated evaluation services \citep{bauer2022challenge,zhou2025autoeval}. Third, scaling laws and generalist policies---from digital compute-optimal curves \citep{kaplan2020scaling,hoffmann2022compute} and manipulation data-scaling analyses \citep{lin2024datascaling} to large-scale robot datasets and policies including QT-Opt, Open X-Embodiment, DROID, RT-2, OpenVLA, $\pi_0/\pi_{0.5}$, Gemini Robotics, ACT, Diffusion Policy, and HIL-SERL \citep{kalashnikov2018qtopt,oneill2023openx,khazatsky2024droid,brohan2023rt2,kim2024openvla,black2024pi0,black2025pi05,gemini2025robotics,parada2026gemini25,zhao2023aloha,chi2023diffusion,luo2025hilserl}---demonstrated strong policy backbones while exposing how steeply physical data diversity and hardware testing govern deployment.

Recently, agentic \emph{AutoResearch} systems have begun closing the hypothesis-to-code loop autonomously. Eureka evolves reward functions through LLM-guided search \citep{ma2024eureka}, and The AI Scientist executes end-to-end digital machine-learning experiments from ideation through verification \citep{lu2024aiscientist}. Moving toward robotics, SimEX updates simulators from real trials to screen policy repairs \citep{hu2026simex}, and ASPIRE inspects execution traces to accumulate reusable program repairs \citep{lu2026aspire}.

\paragraph{Distinctive features of CyberStudio's physical AutoResearch.}
Digital AutoResearch assumes that reruns are cheap, stateless, and idempotent, and that an automated benchmark score can be queried freely inside the optimization loop. Physical intelligence breaks every one of those assumptions: hardware attempts alter workpieces, consume operator setup and reset time, carry force and thermal safety risks, and suffer from cross-source data leakage when human, virtual, and robotic records are mixed carelessly. CyberStudio and \textbf{CyberAgent} extend AutoResearch to physical compute through four distinctive design commitments:
\begin{enumerate}[leftmargin=1.6em,itemsep=1pt,topsep=2pt]
\item \textbf{Heterogeneous multi-PPU portfolio scheduling.} Rather than optimizing one simulator or one policy loop, CyberStudio selects at each step among Human replay or capture, Virtual sweeps or CyberWM rollouts, GPU training, and Robotic hardware trials under one shared campaign budget that explicitly accounts for setup, changeover, resets, and supervision (E8, E10--E12).
\item \textbf{Five-sub-agent orchestration over persistent CyberMemory.} CyberAgent decomposes physical research across a lead orchestrator and five specialized sub-agents---Data, Retarget (with isolated sandbox capability synthesis), Mimic, Diagnosis, and Audit---sharing a lineage-tracked CyberMemory of verified capabilities, findings, and negative results. Counterfactual diagnostics separate perception error, reference mismatch, physics error, and multi-stage handoff-state shift before committing hardware hours (Section~\ref{sec:cyberagent}, E9).
\item \textbf{Non-idempotent hardware fault reconciliation and local safety.} Unlike digital workers restarted automatically after preemption, Robotic PPUs are strictly non-preemptible during contact or energized tool operation. Interrupted trials enter explicit \texttt{RECONCILING} recovery under local cell safety authority before re-admission (\ref{rule:safety}).
\item \textbf{Audited fairness and permission-isolated qualification.} An independent Audit Agent rejects unequal-budget or leaked ablations before promotion to CyberMemory, while a hard permission firewall isolates CyberPhysics-Diag from sealed CyberPhysics-Eval hardware confirmation. Comparison E10 directly tests whether this end-to-end physical AutoResearch loop shortens time to independently confirmed qualification relative to a fixed expert schedule under identical resource ceilings.
\end{enumerate}

\section{Foundations of Physical Compute}
\label{sec:foundations}

A PPU (Section~\ref{sec:ppu-definition}) returns evidence whose origin, applicability, and cost must be auditable. \emph{Physical control}, the choice and execution of actions that change a real system under stated constraints, acts at two levels: within a Robotic PPU trial, a local controller selects commands; between trials, CyberStudio selects the next eligible PPU job and thereby which evidence becomes available. Separating these two levels keeps trial safety, observation provenance, and experimental decision value distinct. Appendix~\ref{sec:formal-details} collects the full mathematical formalisms, Propositions~\ref{prop:safety}--\ref{prop:observation-value}, and proofs supporting this section.

\subsection{Physical experience as an operational resource}

At campaign stage $t$, $\mathcal D_t$ denotes the accessible experience. Acquisition expands the stock of original physical observations ($\mathcal A_t^{\rm obs}$), replay improves access to existing records without adding new observations, and simulation broadens modeled coverage. As new acquisitions enter and revoked records are withdrawn, canonical session identifiers deduplicate repeated imports while tracking human and robotic observations separately (Equation~\eqref{eq:experience-stock} in Appendix~\ref{sec:formal-dynamics}). Evaluation groups account for statistical dependence by participant, object, site, or campaign.

\subsection{Partially observed interaction}

For embodiment $b$, physical interaction unfolds through a real transition kernel $\mathcal F_{\rm real}$ subject to unmodeled disturbances $\xi_t$, paired with partial, sensor-conditioned observations $y_t$, whereas simulation advances a parameterized model $\mathcal F_{\rm sim}(\cdot;\theta)$ conditional on its pinned calibration parents (\ref{rule:sim}; Equations~\eqref{eq:real}--\eqref{eq:belief} in Appendix~\ref{sec:formal-dynamics}). Because sensing is partial, the controller reasons over a belief $\beta_t$ spanning latent contact conditions \citep{kaelbling1998pomdp}. Across long-horizon handcrafted Christmas tree assembly, that latent state includes box-lid latch resistance, tier orientation inside the grasp, wood--felt friction, glue-gun trigger compliance, contact mode, and tendon tension. Reconstructed motion is always tagged as inferred, while force is tagged as measured only where calibrated sensing provides it.

\subsection{Physical control as constrained action}
\label{sec:physical-control}

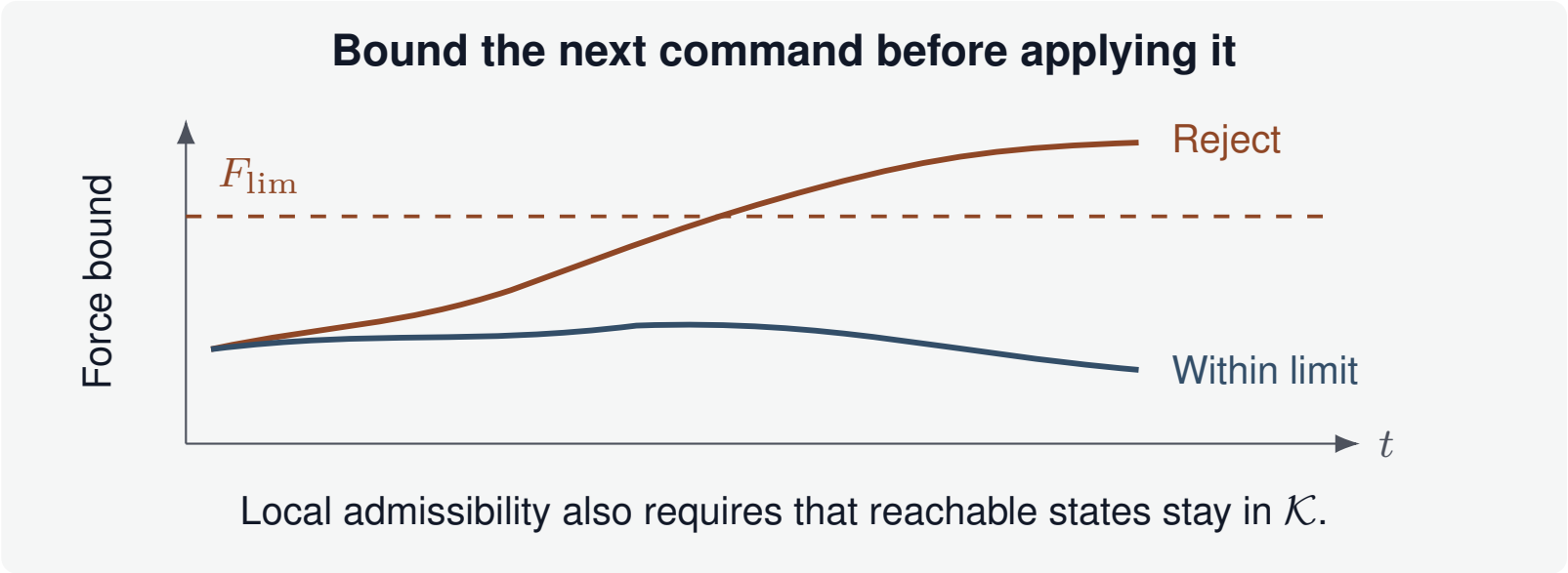
\begin{figure}[t]
\centering\begin{tikzpicture}[pcc,x=1cm,y=1cm]
  \fill[pccink!4,rounded corners=3pt] (0,0) rectangle (10.60,3.88);
  \node[scene-title] at (5.30,3.52) {Bound the next command before applying it};
  \draw[->,pccink!75] (1.25,.88)--(9.20,.88) node[anchor=west,font=\footnotesize\sffamily] {$t$};
  \draw[->,pccink!75] (1.25,.88)--(1.25,3.08);
  \node[scene-note,rotate=90] at (.65,1.98) {Force bound};
  \draw[pccrobot,dashed,line width=.7pt] (1.25,2.42)--(9.05,2.42);
  \node[scene-note,anchor=south west,text=pccrobot] at (1.34,2.45) {$F_{\lim}$};
  \draw[pccrobot,line width=1.1pt] (1.42,1.52) to[out=12,in=198] (3.45,1.92)
    to[out=20,in=195] (5.55,2.62) to[out=15,in=182] (7.70,2.92);
  \node[scene-note,anchor=west,text=pccrobot] at (7.80,2.92) {Reject};
  \draw[pccevidence,line width=1.1pt] (1.42,1.52) to[out=7,in=187] (4.30,1.68)
    to[out=2,in=175] (7.70,1.38);
  \node[scene-note,anchor=west,text=pccevidence] at (7.80,1.38) {Within limit};
  \node[scene-note] at (5.30,.40) {Local admissibility also requires that reachable states stay in $\mathcal K$.};
\end{tikzpicture}
\caption{Local admissibility of a recovery command after the dowel-collar snag of Figure~\ref{fig:contact-scenes}B. A command is admissible only if a conservative bound covers the whole control interval, including any fallback transition. Goal attainment, elapsed time, and peak force are scored separately from admission.}
\label{fig:physical-control}
\end{figure}

Within a trial, index control intervals by $j$ and let $h_j$ be the measured history at the start of interval $j$. A policy proposes $u_j=\pi(h_j)$, and $X_j$ denotes the set of states compatible with $h_j$ under declared sensing bounds. Let $\mathcal K$ be a verified operating region (excluding nozzle no-go zones during tool use), $\mathcal K_{\rm seat}\subseteq\mathcal K$ the seating goal, and $\mathcal U_b$ the available actions. Let $\Phi_j(X,u)$ be a conservative reachable-state enclosure over the entire control interval, $F_j^+(X,u)$ a conservative bound on peak contact and tendon force, and $T_j^+(X,u)$ a conservative bound on active-tool thermal exposure (identically zero for unpowered tasks), each covering the declared disturbance, sensing, actuation, and latency envelope. The admissible commands are
\begin{equation}
 \mathcal U_{\rm adm}(X_j)=
 \{u\in\mathcal U_b:\ \Phi_j(X_j,u)\subseteq\mathcal K,\
                        F_j^+(X_j,u)\le F_{\lim},\
                        T_j^+(X_j,u)\le T_{\lim}\}.
 \label{eq:control-admissibility}
\end{equation}
The cell's local controller evaluates Equation~\eqref{eq:control-admissibility} and hardware dead-man interlocks before authorizing motion (\ref{rule:safety}). Under a sound state estimator and a certified family of state estimates $\mathcal X_{\rm cert}$ with verified safe-stop fallbacks, conditional interval safety and recursive command availability hold throughout execution (Proposition~\ref{prop:safety} and proof in Appendix~\ref{sec:proofs}). Seating in $\mathcal K_{\rm seat}$ remains a separate capability endpoint under Equation~\eqref{eq:insertion-acceptance} (Figure~\ref{fig:physical-control}).

\subsection{A common experience representation and typed operators}
\label{sec:experience-record}

Every PPU exposes a single typed operator contract:
\begin{equation}
 \mathsf{Op}_{k}(\omega;\nu)
 \longrightarrow (\mathcal E,\mathbf r,\sigma), \qquad
 k\in\{\mathrm{H},\mathrm{V},\mathrm{R}\}.
 \label{eq:operator}
\end{equation}
Executing operation $o$ of workload $\omega$ under versioned configuration $\nu$ returns typed experience records $\mathcal E$, a measured resource ledger $\mathbf r$, and a terminal status $\sigma$. Each record $e\in\mathcal E$ binds a stable identifier, source type $k$, embodiment $b$, time-aligned trajectory $\tau$, outcome $z$, validity mask $m$, lineage $\mathcal P$, and permission scope $\varpi$ (Equations~\eqref{eq:record} and~\eqref{eq:multimodal-record} in Appendix~\ref{sec:formal-record}). Every field carries one of four evidence classes---\emph{measured}, \emph{inferred}, \emph{annotated}, or \emph{generated}---so replay never silently elevates inferred or simulated fields to raw physical measurements, and absent channels stay explicitly masked. Table~\ref{tab:typed-ppu} links each PPU operation to the claim its output supports.

\subsection{Cross-PPU contact semantics as a consistency bridge}
\label{sec:contact-consistency}

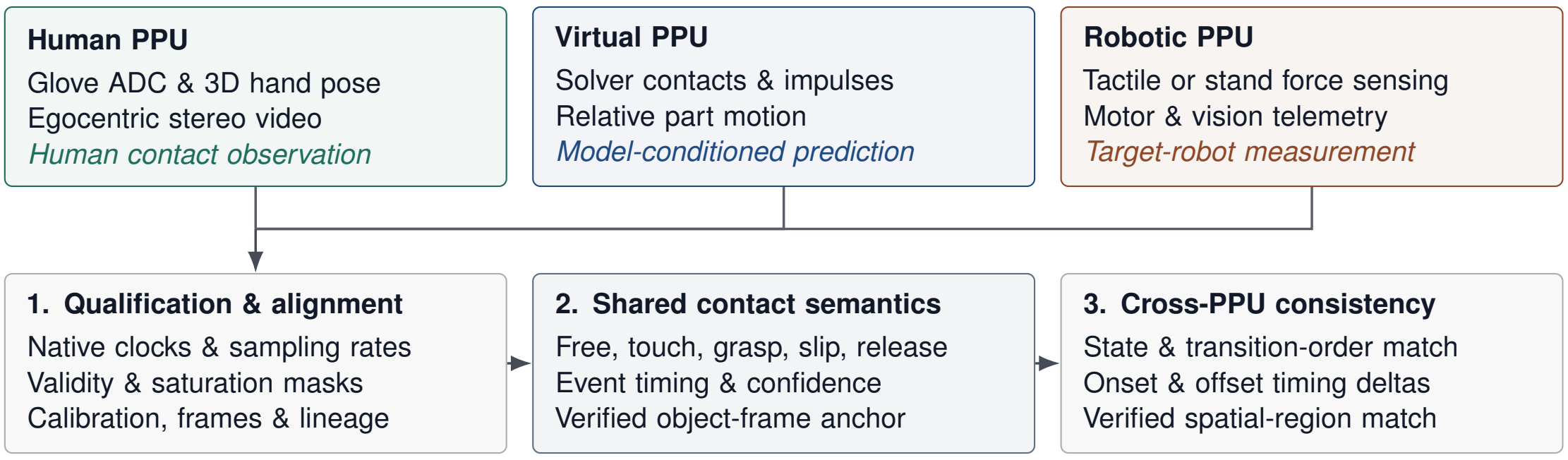
\begin{figure}[t]
\centering
\begin{tikzpicture}[pcc,x=1cm,y=1cm,
  col/.style={card,align=left,text width=4.28cm,minimum height=1.68cm,
    inner xsep=6pt,inner ysep=5pt,font=\footnotesize\sffamily}]
  \node[human,col,draw=pcchuman,fill=pcchuman!6] (h) at (2.30,2.50)
    {\textbf{Human PPU}\\[2pt]
     Glove ADC \& 3D hand pose\\
     Egocentric stereo video\\
     \textcolor{pcchuman}{\textit{Human contact observation}}};
  \node[virtual,col,draw=pccvirtual,fill=pccvirtual!6] (v) at (7.25,2.50)
    {\textbf{Virtual PPU}\\[2pt]
     Solver contacts \& impulses\\
     Relative part motion\\
     \textcolor{pccvirtual}{\textit{Model-conditioned prediction}}};
  \node[robot,col,draw=pccrobot,fill=pccrobot!6] (r) at (12.20,2.50)
    {\textbf{Robotic PPU}\\[2pt]
     Tactile or stand force sensing\\
     Motor \& vision telemetry\\
     \textcolor{pccrobot}{\textit{Target-robot measurement}}};

  \node[col] (s1) at (2.30,0)
    {\textbf{1. Qualification \& alignment}\\[2pt]
     Native clocks \& sampling rates\\
     Validity \& saturation masks\\
     Calibration, frames \& lineage};
  \node[col,draw=pccevidence!80,fill=pccevidence!6] (s2) at (7.25,0)
    {\textbf{2. Shared contact semantics}\\[2pt]
     Free, touch, grasp, slip, release\\
     Event timing \& confidence\\
     Verified object-frame anchor};
  \node[col] (s3) at (12.20,0)
    {\textbf{3. Cross-PPU consistency}\\[2pt]
     State \& transition-order match\\
     Onset \& offset timing deltas\\
     Verified spatial-region match};

  \coordinate (bus) at (2.30,1.26);
  \draw[pccink!70,line width=.65pt] (h.south) -- (bus);
  \draw[pccink!70,line width=.65pt] (v.south) |- (bus);
  \draw[pccink!70,line width=.65pt] (r.south) |- (bus);
  \draw[flow] (bus) -- (s1.north);
  \draw[flow] (s1.east) -- (s2.west);
  \draw[flow] (s2.east) -- (s3.west);
\end{tikzpicture}
\caption{Tactile contact consistency across Human, Virtual, and Robotic PPUs. Each qualified source maps to shared contact events; evaluation compares event labels and timing and keeps the original sensor or simulator records.}
\label{fig:contact-consistency}
\end{figure}

Human glove and pose traces, simulator contact impulses, and robot telemetry differ in native representation, compliance, and mounting preload. To bridge them without overfitting raw sensor readings, a source-specific encoder maps each observation window $y^k_{t-w:t}$ and calibration metadata $c^k$ ($k\in\{\mathrm H,\mathrm V,\mathrm R\}$) to a distribution over a shared five-state vocabulary of functional contact states:
\begin{equation}
 \mathbf p_t^k =
 \phi_k(y^k_{t-w:t};c^k)
 \in\Delta(\mathcal C),\qquad
 \mathcal C=\{\text{free},\text{touch},\text{stable},\text{slip},\text{release}\}.
 \label{eq:contact-semantic-encoder}
\end{equation}
Each encoded event retains its native timestamps, uncertainty, validity mask, and provenance. Across aligned valid windows of the same interaction, CyberStudio scores cross-PPU contact consistency ($\mathcal L_{\mathrm{contact}}$, Equation~\eqref{eq:contact-consistency} in Appendix~\ref{sec:formal-contact}) by combining Jensen--Shannon state divergence with event onset/offset timing, transition-order validity, and object-relative region agreement. Human--Virtual pairs audit reconstructed references, Virtual--Robotic pairs audit simulator predictions, and Human--Robotic pairs measure functional transfer (Figure~\ref{fig:contact-consistency}).

Table~\ref{tab:insertion-contact-sequence} traces this contact vocabulary across the handcrafted Christmas tree assembly workflow, from box opening and tier seating through handheld tool operation. Section~\ref{sec:cyberglove} details the shared CyberGlove interface and its 40.0-hour field audit.

\begin{table}[tbp]
\centering
\caption{Expected contact-event sequence for the CyberDex handcrafted Christmas tree toy assembly example, with contact states from the vocabulary $\mathcal C$ of Equation~\eqref{eq:contact-semantic-encoder}. Entries list the evidence each source contributes.}
\label{tab:insertion-contact-sequence}
\small
\begin{tabular}{@{}>{\raggedright\arraybackslash}p{.13\linewidth}
                >{\raggedright\arraybackslash}p{.16\linewidth}
                >{\raggedright\arraybackslash}p{.19\linewidth}
                >{\raggedright\arraybackslash}p{.19\linewidth}
                >{\raggedright\arraybackslash}p{.21\linewidth}@{}}
\toprule
\rowcolor{TableHeadBg}\tabhead{Phase} & \tabhead{Grasp state} & \tabhead{Human PPU} & \tabhead{Virtual PPU} & \tabhead{Robotic PPU} \\
\midrule
Box open \& pick & touch $\rightarrow$ stable & Lid-pry \& part-grasp onset; hand pose & Multi-finger lid/block contact pairs & Robot-side glove onset; tendon tension \\
Approach & stable & Stable activation; block/tier motion in video & Predicted block/tier pose & Glove baseline; wrist pose \\
Collar snag & stable or slip & Activation change; seating height from video & Dowel--bore contact pair; predicted snag & Stand force rises; depth stalls; glove change \\
Withdraw \& realign & stable & Withdrawal in video; glove context & Swept recovery offsets & Measured recovery path and force \\
Seat \& tool fasten & stable (individuated) & Seated pose; palm grip + index trigger load & Predicted seating; tool-trigger contact & Seating signal; handle vs.\ trigger force; thermal gate \\
Release & release $\rightarrow$ free & Glove offset & Contact pairs end & Robot-side glove offset \\
\bottomrule
\end{tabular}
\end{table}

\subsection{Experience transformation, embodiment, and provenance}

Every versioned transformation $\Gamma_\nu$ (segmentation, pose reconstruction, object tracking, or cross-embodiment retargeting $\Gamma_{b_h\to b_r}$) links its output back to parent record IDs and model versions (Equations~\eqref{eq:derivative}--\eqref{eq:reference-map} in Appendix~\ref{sec:formal-record}). A simulator calibrated on robot runs cites them as calibration parents while keeping the virtual source class (\ref{rule:lineage}).

CyberStudio organizes immutable artifacts in a directed acyclic provenance graph. Measured events carry canonical identifiers shared across synchronized streams and repeated imports. Let $\mathcal N(v)$ denote the event identifiers directly acquired when producing vertex $v$, with $\mathcal N(v)=\varnothing$ for replay, reconstruction, retargeting, learning, and simulation. A robotic run acquires a new event even when executing a learned policy, and its observation support accumulates both:
\begin{equation}
 \mathcal O(v)=\mathcal N(v)\cup\bigcup_{p\in\operatorname{pa}(v)}\mathcal O(p),
 \qquad
 \mathcal O(\mathcal V)=\bigcup_{v\in\mathcal V}\mathcal O(v),
 \label{eq:observation-lineage}
\end{equation}
where $\operatorname{pa}(v)$ are immediate parents and $\mathcal V$ is an artifact set. Appending any chain of replay, retargeting, or simulated derivatives ($\mathcal N(v)=\varnothing$) therefore leaves the underlying physical observation support $\mathcal O(\mathcal V)$ strictly conserved (Proposition~\ref{prop:conservation} in Appendix~\ref{sec:proofs}; \ref{rule:replay}). Figure~\ref{fig:experience-semantics} illustrates this conservation across one human demonstration and one diagnostic robot run. Before issuing a capability claim, a release audit verifies that no artifact influencing policy training or selection shares a splitting group with the sealed confirmation manifest (Equation~\eqref{eq:lineage-split-audit} in Appendix~\ref{sec:formal-split-audit}; \ref{rule:independence}).

\begin{figure}[t]
\centering
\begin{tikzpicture}[pcc,x=1cm,y=1cm,
  artifact/.style={card,text width=4.05cm,minimum height=1.22cm,inner sep=4pt,font=\footnotesize\sffamily},
  observed/.style={artifact,draw=pcchuman,fill=pcchuman!6},
  measured/.style={artifact,draw=pccrobot,fill=pccrobot!6},
  derived/.style={artifact,draw=pccevidence,fill=pccevidence!6},
  simulated/.style={artifact,draw=pccvirtual,fill=pccvirtual!6}]
  \fill[pccink!4,rounded corners=3pt] (0,0) rectangle (14.50,4.02);
  \node[observed] (h) at (2.40,3.10) {\textbf{Human capture}\\Measured event $\iota_{\rm H}$};
  \node[derived] (ref) at (7.25,3.10) {\textbf{Retargeted reference}\\Support $\{\iota_{\rm H}\}$};
  \node[simulated] (sim) at (12.10,3.10) {\textbf{Virtual rollout}\\Support $\{\iota_{\rm H}\}$};
  \node[derived] (policy) at (12.10,1.46) {\textbf{Policy checkpoint}\\Support $\{\iota_{\rm H}\}$};
  \node[measured] (robot) at (7.25,1.46) {\textbf{Robotic execution}\\New event $\iota_{\rm R}$, support $\{\iota_{\rm H},\iota_{\rm R}\}$};
  \node[simulated] (next) at (2.40,1.46) {\textbf{Calibrated rollout}\\Support $\{\iota_{\rm H},\iota_{\rm R}\}$};
  \draw[flow] (h) -- (ref);
  \draw[flow] (ref) -- (sim);
  \draw[flow] (sim) -- (policy);
  \draw[flow] (policy) -- (robot);
  \draw[flow] (robot) -- (next);
  \node[scene-note] at (7.25,.36) {Observation support is a set of source-event IDs. Only human capture and robotic execution add a measured event.};
\end{tikzpicture}
\caption{Provenance for one Human PPU session (event $\iota_{\rm H}$) and one Robotic PPU run (event $\iota_{\rm R}$). Arrows are versioned dependencies. Replay and simulation expand the artifact set but retain the single observed event $\iota_{\rm H}$. The robot run adds $\iota_{\rm R}$; a simulation calibrated on that run records the dependency and stays virtual.}
\label{fig:experience-semantics}
\end{figure}
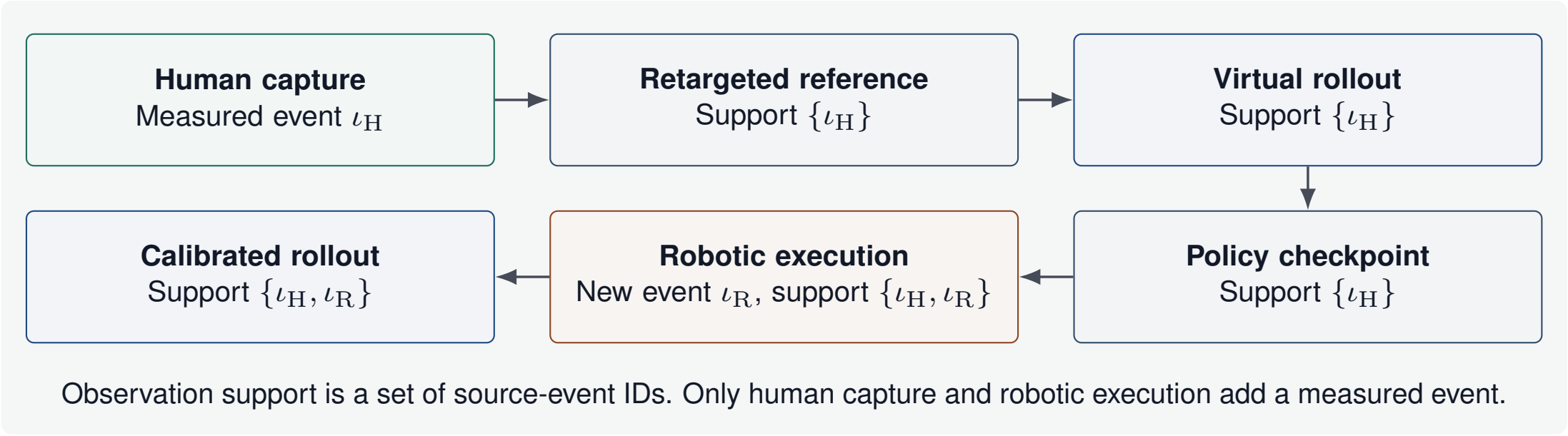

\subsection{Information gain, learning utility, and the physical-compute frontier}

Not every informative measurement improves a policy, and not every replay adds new physical evidence. Formally, expected information gain ($\operatorname{EIG}(a)$, Equation~\eqref{eq:eig} in Appendix~\ref{sec:formal-information}) quantifies how much a prospective workload reduces uncertainty over an unknown physical parameter $\Theta$ \citep{lindley1956information,cover2006information}. Because replay and unmeasured simulation depend only on existing data and independent random seeds, they add zero new conditional mutual information about unknown real-world dynamics beyond what is already in the full evidence set (Equation~\eqref{eq:no-new-evidence} in Appendix~\ref{sec:formal-information}): sweeps reveal model sensitivity and identify where competing hypotheses diverge, whereas a targeted physical trial resolves real-world ambiguity.

To prioritize jobs that advance policy capability rather than merely reducing parameter variance, scheduling scores each eligible workload $a$ by its expected marginal utility under a fixed evaluation protocol $\mathcal T$ and fixed learning procedure $\mathbb L$:
\begin{equation}
 V_{\mathcal T}(a\mid\mathcal D)=
 \mathbb E_{Y_a\mid\mathcal D,a}
 \big[U_{\mathcal T}(\mathbb L(\mathcal D\cup\{Y_a\}))
       -U_{\mathcal T}(\mathbb L(\mathcal D))\big],
 \label{eq:workload-value}
\end{equation}
where $U_{\mathcal T}(\pi)$ is expected held-out task score (Equation~\eqref{eq:physical-utility} in Appendix~\ref{sec:formal-information}) and $\{Y_a\}$ is the admissible record set returned by workload $a$. Safety is enforced separately through Equation~\eqref{eq:control-admissibility}, and $V_{\mathcal T}$ is estimated exclusively on development partitions (\ref{rule:independence}). While an ideal Bayes-optimal observation has nonnegative gross value of information (Proposition~\ref{prop:observation-value} and Table~\ref{tab:control-value} in Appendix~\ref{sec:formal-information}), a finite learner can lose net utility when embodiment mismatch, model bias, or setup overhead outweighs marginal gain.

Dividing marginal utility by weighted resource cost yields a per-job efficiency diagnostic $\eta_{\mathcal T}$, and optimizing admissible schedules over a campaign budget $\mathbf B$ traces the physical-compute frontier $F_{\mathcal T}(\mathbf B)$ (Equations~\eqref{eq:experience-efficiency}--\eqref{eq:physical-frontier} in Appendix~\ref{sec:formal-frontier}). In tier-seating recovery, this foundation ties the entire loop together: the retargeted reference retains its demonstration ID (Equation~\eqref{eq:observation-lineage}), a virtual sweep nominates a discriminating robot trial ranked by Equation~\eqref{eq:workload-value}, the local cell checks motion admissibility (Equation~\eqref{eq:control-admissibility}), and the measured outcome updates both model and schedule (Section~\ref{sec:hybrid}).

\section{PPU Architecture}
\label{sec:ppu}

The PPU contract specifies compatible inputs, reproducible execution, and typed results across human capture services, simulators, and robot cells.

\subsection{Design principles and node boundary}
A PPU implementation satisfies six requirements.
\begin{enumerate}
\item \textbf{Workload specificity.} Each request states the question, operation, inputs, outputs, and acceptance criteria.
\item \textbf{Capability declaration.} A node advertises its embodiments, modalities, operating conditions, actions, and service limits.
\item \textbf{Typed evidence.} Measured, inferred, annotated, and generated fields stay distinguishable, and absent fields are masked (Section~\ref{sec:experience-record}).
\item \textbf{Versioned reproducibility.} Inputs, calibration, software, models, protocols, and configuration are pinned to immutable versions.
\item \textbf{Explicit resource accounting.} The node records resource use and elapsed time, including setup, reset, invalid runs, and human intervention.
\item \textbf{Local constraints.} Use restrictions and safety constraints are enforced at the node boundary.
\end{enumerate}

\subsection{The shared workload and capability contract}
A workload request is
\begin{equation}
 \omega=(g,o,\mathcal I,\mathcal Y,\chi,\kappa,\mathbf B),
 \label{eq:ppu-workload}
\end{equation}
where $g$ is the learning or experimental goal, $o$ the requested operation (capture, replay, reconstruction, simulation, physical execution, scoring, or export), $\mathcal I$ the input artifact identifiers and versions, $\mathcal Y$ the required output schema, $\chi$ the task conditions and constraints, including the target embodiment $b(\omega)$ and the required calibration state $\mathrm{Cal}(\omega)$, $\kappa$ the acceptance and evaluation rules, and $\mathbf B$ the resource and time budget.

Each node publishes a versioned capability manifest $\mathcal M_i$ declaring its PPU type, supported embodiments, output modalities, operations, operating domain, calibration and software state, resource profile, and permission and safety limits. Admission checks compatibility field by field---covering operations, embodiment, domain, calibration currency, output schema, units, coordinate frames, and permissions---before dispatching a workload (Equations~\eqref{eq:ppu-manifest}--\eqref{eq:ppu-eligibility} in Appendix~\ref{sec:workload-inputs}).

The operator returns records, a ledger, and terminal status (Equation~\eqref{eq:operator}). Outputs preserve the field classes and masks in Section~\ref{sec:experience-record}.

\begin{figure}[!b]
\centering
\begin{tikzpicture}[pcc,x=1cm,y=1cm,
  band/.style={card,align=left,text width=14.12cm,inner xsep=6pt,inner ysep=5pt,font=\footnotesize\sffamily},
  ppu card/.style={card,align=left,text width=4.30cm,minimum height=68pt,inner xsep=5pt,inner ysep=5pt,font=\footnotesize\sffamily},
  lifecycle step/.style={card,fill=white,text width=1.80cm,minimum height=18pt,inner sep=2pt,font=\footnotesize\sffamily},
  step arrow/.style={-{Latex[length=1.4mm]},draw=pccink!80,line width=.55pt}]
  \node[band] (contract) at (0,0)
    {\textbf{Shared workload contract:} \quad
     Goal, operation, eligible inputs, output schema, operating constraints, acceptance rule, and resource budget.};

  \node[human,ppu card,anchor=north] (human) at (-4.95,-0.82)
    {\textbf{Human PPU}\\[2pt]
     Multimodal capture or replay\\
     Check consent \& use policy\\
     Mark inferred states\\[3pt]
     \textcolor{pcchuman}{\textbf{Observation or derived replay}}};
  \node[virtual,ppu card,anchor=north] (virtual) at (0,-0.82)
    {\textbf{Virtual PPU}\\[2pt]
     Generate simulated trajectories\\
     Pin model, assets \& seeds\\
     Retain calibration lineage\\[3pt]
     \textcolor{pccvirtual}{\textbf{Model-conditioned prediction}}};
  \node[robot,ppu card,anchor=north] (robot) at (4.95,-0.82)
    {\textbf{Robotic PPU}\\[2pt]
     Run controlled physical trial\\
     Check local safety \& reset\\
     Read platform sensors\\[3pt]
     \textcolor{pccrobot}{\textbf{New physical measurement}}};

  \filldraw[fill=pccink!3,draw=pccink!35,rounded corners=2pt] (-7.25,-4.92) rectangle (7.25,-3.68);
  \node[font=\footnotesize\sffamily\bfseries,anchor=west] at (-7.08,-3.94) {Common node execution lifecycle};
  \foreach \x/\name in {-6.00/Requested,-3.60/Validated,-1.20/Prepared,1.20/Running,3.60/Checked,6.00/Committed} {
    \node[lifecycle step] (s\name) at (\x,-4.48) {\name};
  }
  \foreach \from/\to in {Requested/Validated,Validated/Prepared,Prepared/Running,Running/Checked,Checked/Committed} {
    \draw[step arrow] (s\from.east) -- (s\to.west);
  }

  \node[band,draw=pccevidence!80,fill=pccevidence!5,anchor=north] (record) at (0,-5.36)
    {\textbf{Typed result, provenance, and resource ledger:} \quad
     Source type; measured, inferred, or generated field tags; parent IDs; resource cost; and terminal status.};

  \foreach \source in {human,virtual,robot} {
    \draw[flow] (\source.north |- contract.south) -- (\source.north);
  }
  \draw[pccink!70,line width=.65pt] (human.south) -- (-4.95,-3.44) -- (4.95,-3.44) -- (robot.south);
  \draw[flow] (virtual.south) -- (0,-3.68);
  \draw[flow] (6.00,-4.92) -- (6.00,-5.36);
\end{tikzpicture}
\caption{Shared workload contract and execution lifecycle across the three PPU types. Validation and accounting are shared; each result records its source and the evidence class of each field.}
\label{fig:ppu-lifecycle}
\end{figure}
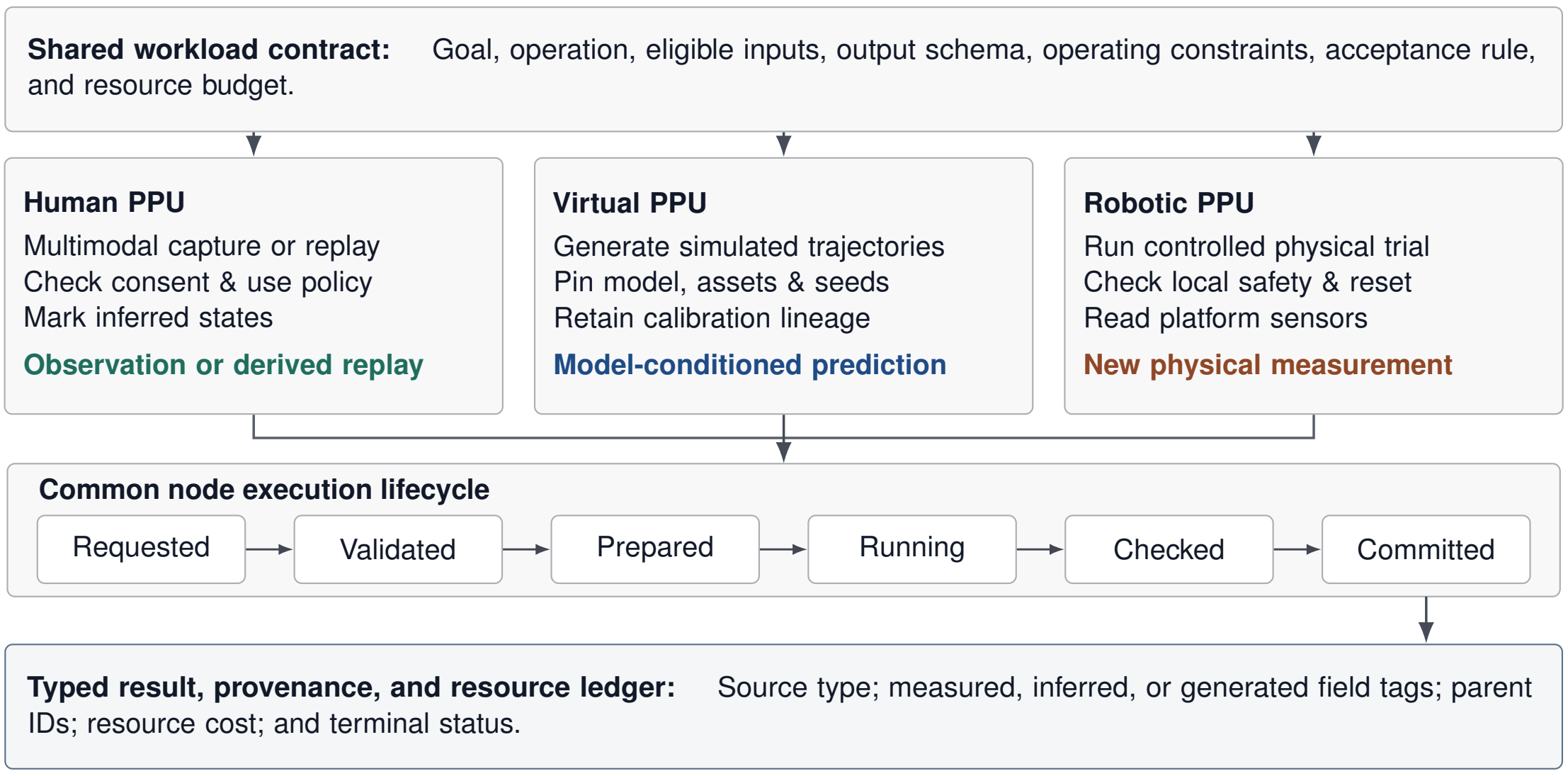

\paragraph{Execution lifecycle.}
Each node validates the request, prepares resources, executes, and commits after post-run checks (Figure~\ref{fig:ppu-lifecycle}). Task failures can inform learning. Safety aborts and invalid runs stay in the resource ledger. Appendix~\ref{sec:workload-lifecycle} defines terminal states, retries, and the result envelope.

\subsection{Human PPU: acquiring and processing human physical experience}
A Human PPU acquires new human recordings or processes an eligible corpus through three coordinated frontend services: \textbf{CyberCap} (an egocentric headset with six hardware-triggered cameras synchronized within $<100~\mu$s---front stereo $2\times 1080$p at 30~Hz, downward stereo $2\times 720$p, and side views---plus a 300~Hz IMU, synced audio, and bilateral 200~Hz CyberGlove capture), \textbf{CyberScribe} (evidence-constrained, recoverable annotation, hand/head/body extraction, and retargeting; Section~\ref{sec:cyberretarget}), and \textbf{CyberData} (deduplicated, permission-checked episode replay). Across capture tiers, deliveries progress from synchronized egocentric video, IMU, and task labels through calibrated metric 6-DoF head and 3D hand trajectories and 22-channel tactile contact streams to paired human--robot executions in standard open robotics formats.

\paragraph{Inputs.}
Capture requests declare task, participant protocol, modalities, duration, and quality criteria. CyberData replay queries eligible intervals; source permissions govern retrieval, export, and derivative use (\ref{rule:lineage}).

\paragraph{Execution.}
CyberCap synchronizes multimodal streams and logs sensor health and missing modalities. Reconstruction and CyberScribe annotation fuse visual tracks with 200~Hz tactile edges to resolve occluded contact boundaries while keeping canonical session IDs for coverage and splits (\ref{rule:replay}).

\paragraph{Outputs and claims.}
The versioned \texttt{HumanEpisode} carries object motion, tactile-anchored contact events, and CyberScribe task structure with source intervals, modality masks, confidence, and permissions. Unobserved fields remain masked. DPoser-X, WiLoR, and MANO support the perception baseline \citep{lu2025dposerx,potamias2024wilor,romero2017embodiedhands}. Appendix~\ref{sec:cyberretarget-perception} specifies the contract.
\subsection{Virtual PPU: dual-backend simulation, Sim2Sim, and CyberWM}
A Virtual PPU runs parallel model-conditioned workloads over a dual-backend contract uniting GPU-parallel analytical physics solvers (such as Isaac Gym and MuJoCo \citep{makoviychuk2021isaac,todorov2012mujoco}) and a learned Tactile-Geometric Residual World Model (\textbf{CyberWM}, Section~\ref{sec:cybermimic}).

\paragraph{Inputs.}
A virtual workload ingests a verified 4D Semantic-Physical Twin $\mathcal W_{\rm twin}$ or scene bundle and pins the solver or CyberWM checkpoint hash, assets, contact and actuator parameters, solver settings, initial-state distribution, policy or reference checkpoint, random seeds, and calibration parents, stating which parameters are fixed, sampled, or estimated (Appendix~\ref{sec:workload-inputs}).

\paragraph{Execution.}
Analytical sweeps vary lateral and tilt offset, bore clearance, wood--felt friction, and tendon compliance under domain randomization \citep{tobin2017domain}, while CyberWM runs short-horizon branched rollouts grounded in 200~Hz tactile dynamics. Cross-backend \textbf{Sim2Sim} verification replays candidate policies across distinct analytical solvers and reconciles rigid-body trajectories against CyberWM predictions to flag solver-specific exploits and high-uncertainty contact regimes before hardware exposure. The manifest records the seed and runtime configuration for repeated runs.

\paragraph{Outputs and claims.}
Generated trajectories, predicted contacts and tactile waveforms, epistemic uncertainty, solver diagnostics, and resource use support sensitivity analysis, policy synthesis, and test selection (\ref{rule:sim}). Regardless of backend fidelity, every Virtual PPU output remains model-conditioned; calibration parents are linked, and separate physical observations estimate real-world error (\ref{rule:independence}).

\subsection{Robotic PPU: conducting controlled physical experiments}
A Robotic PPU executes a declared task on an identified embodiment and measures the interaction.

\paragraph{Inputs.}
A physical workload pins the target embodiment, hardware and firmware versions, tool and fixture identifiers, sensor calibration, policy or reference checkpoint, initial-state protocol, action and observation interfaces, success criteria, and safety limits.

\paragraph{Execution.}
The local controller applies Equation~\eqref{eq:control-admissibility} and executes the approved fallback or stop when necessary (\ref{rule:safety}). Appendix~\ref{sec:workload-inputs} specifies reset, health checks, and interruption handling.

\paragraph{Outputs and claims.}
A run returns measured observations, score, force, timing, and status linked to the policy, robot, fixture, calibration, and protocol. Distributed datasets illustrate the value of varied robot experience \citep{khazatsky2024droid,oneill2023openx}.

\subsection{CyberGlove: a shared tactile interface}
\label{sec:cyberglove}
CyberGlove is a 25~g wearable tactile glove that samples 11 regions on each hand (22 channels bilaterally) at a nominal 200~Hz alongside an integrated 6-axis IMU and 3-axis magnetometer streaming wirelessly to the CyberCap host. Human and robot installations share the packet layout while keeping raw ADC counts explicitly distinguished from calibrated physical units until linked to a versioned calibration record. Each installation has its own surface map, preload, and calibration. A virtual installation predicts the corresponding signals from simulated contacts. The common unit of comparison is an event such as maintained grasp or release (Section~\ref{sec:contact-consistency}).

\begin{figure}[t]
\centering
\input{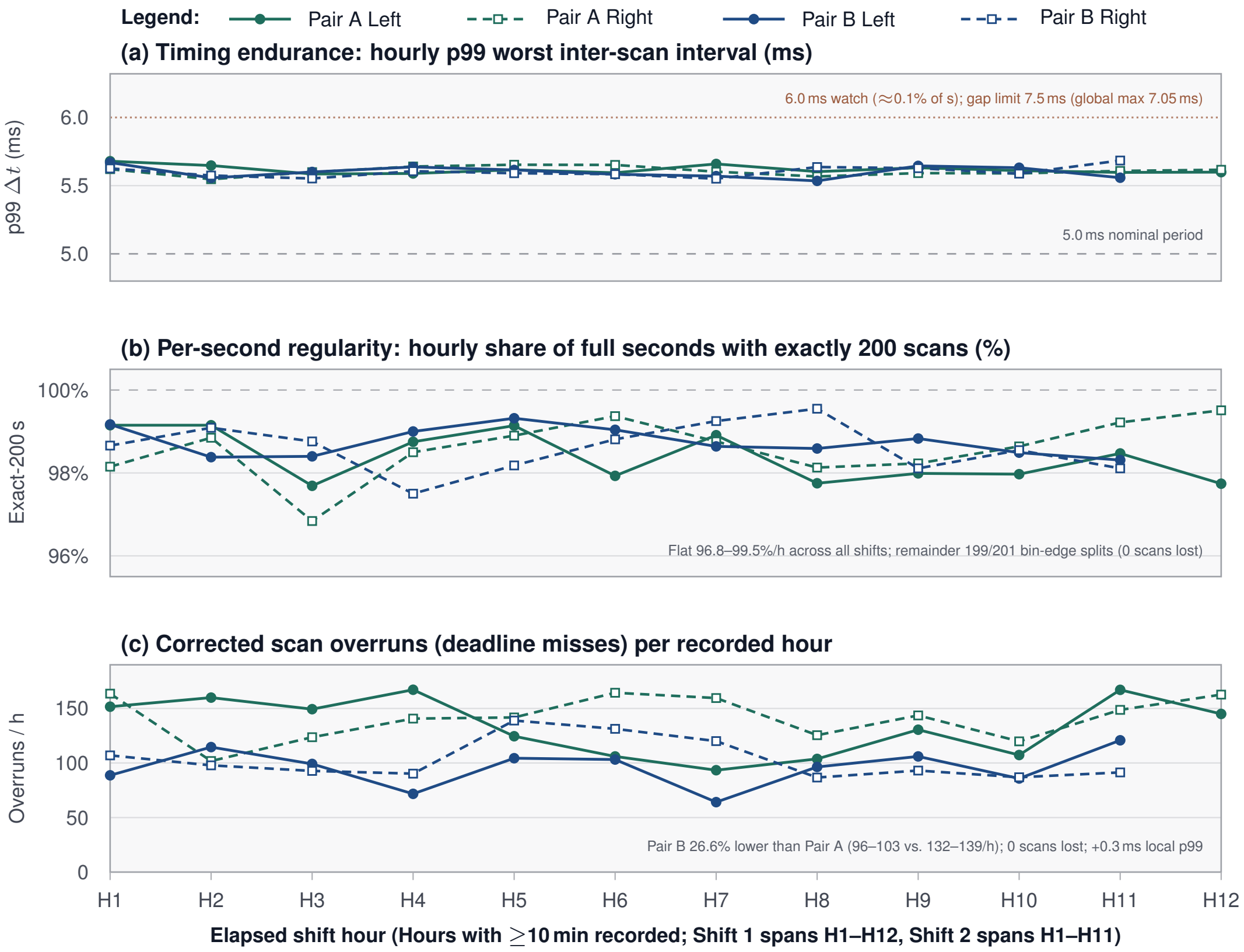}
\caption{Ten-hour shift endurance across all four CyberGlove glove-days (40.0~h, 28,815,581 scans): (a)~hourly p99 worst inter-scan interval stays flat within 5.53--5.68~ms against the 5.0~ms nominal period and 7.5~ms gap limit; (b)~hourly exact-200-scan share stays within 96.8--99.5\% with zero scan loss; (c)~corrected scan overruns remain flat over time and run 26.6\% lower on Pair~B than on Pair~A.}
\label{fig:glove-endurance}
\end{figure}

Two ten-hour electronics-assembly shifts provide a first empirical audit of the human-side interface. Across four glove streams (40.0 glove-hours), all 28,815,581 scans arrived in sequence with zero packet loss and flat hourly timing precision (p99 worst inter-scan interval 5.53--5.68~ms against the 5.0~ms nominal period; Figure~\ref{fig:glove-endurance}). Both glove pairs reproduced the same bimanual functional signature: the holding left hand engaged palm zones ch7--ch10 for 33--76\% of each shift ($r=0.94$ across pairs), while the working right hand engaged fingertips ch1--ch3 for 73--81\% of each shift ($r=0.96$ across pairs), versus low cross-hand correlation ($r=0.18$--$0.21$; Figure~\ref{fig:glove-consistency}). These measurements motivate tracking support and working hands separately and using segment-start hands-free tares to remove wearing preload. E1 tests how reliably each installation locates contact events; Appendix~\ref{sec:glove-audit} reports the full 22-item inspection ledger, and Appendix~\ref{sec:cyberglove-implementation} defines the observation model.

\subsection{CyberDex: a tendon-driven target embodiment}
\label{sec:cyberhand}
\begin{figure}[t]
\centering
\input{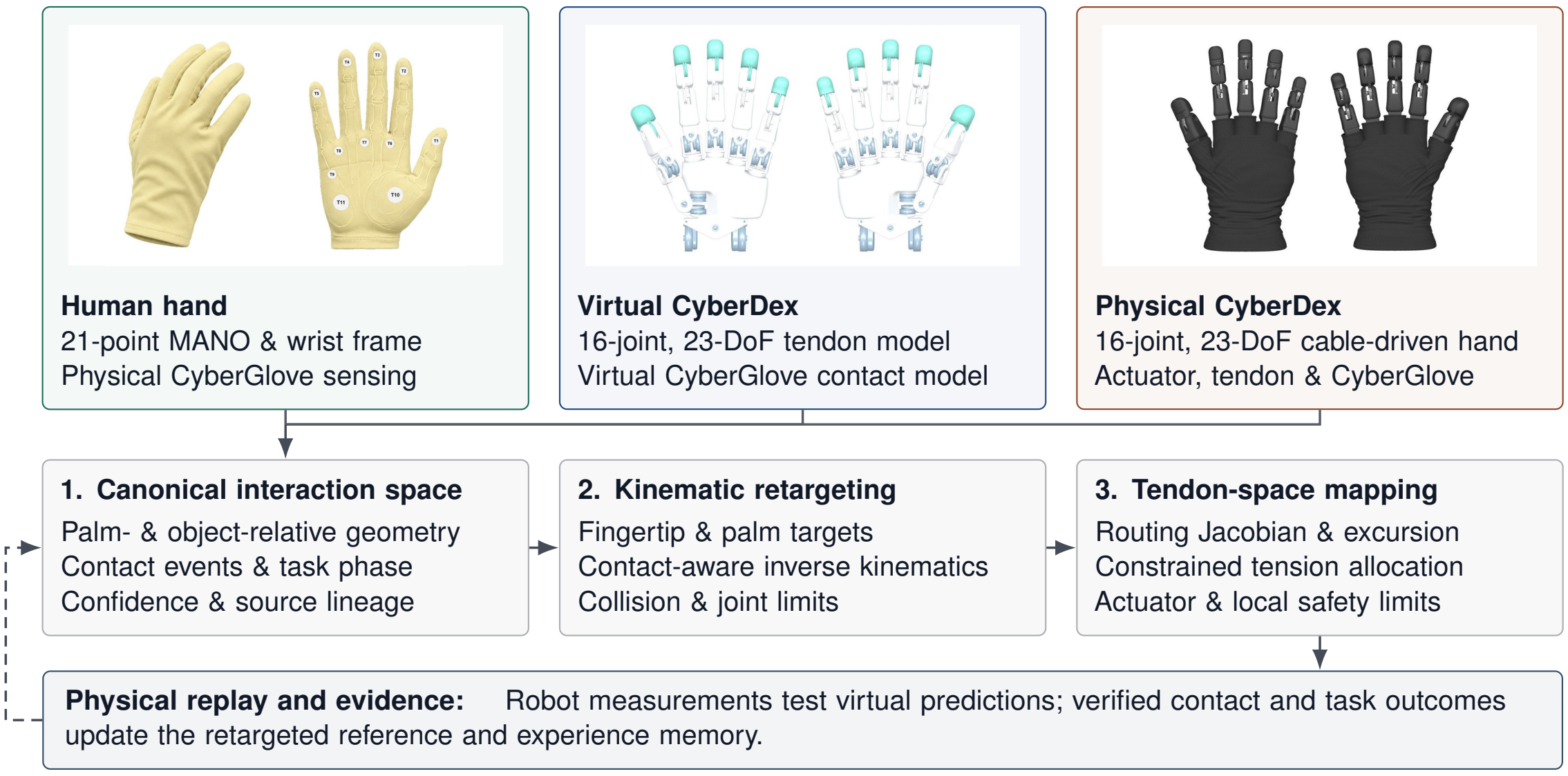}
\caption{Human-to-CyberDex mapping across Human, Virtual, and Robotic PPUs, highlighting the 16-joint, 23-DoF CyberDex digital twin and physical hand renders. The shared representation preserves source provenance, and the dashed arrow returns measured outcomes to update the interaction reference.}
\label{fig:cyberhand-mapping}
\end{figure}

CyberDex is a five-finger cable-driven hand with 16 physical joints and 23 degrees of freedom---a 2-DoF wrist joint, 3 thumb joints spanning 5 DoF, and 3 joints spanning 4 DoF on each of the four fingers---mapped to unilateral tendon commands under tension limits. Its simulation digital model decomposes those 16 physical joints into 23 orthogonal revolute axes across 24 CAD-inertia rigid links with convex-decomposed collision geometry portable across standard physics engines, while unmeasured joint limits and torque bounds remain explicitly flagged as placeholders pending hardware calibration (Appendix~\ref{sec:cyberhand-hardware}). Figure~\ref{fig:cyberhand-mapping} illustrates how Human PPU recordings, Virtual CyberDex, and physical CyberDex connect through canonical object-relative geometry, kinematic retargeting, and constrained tendon allocation. In the craft task, a finger can shift the tier's contact point while other digits support it, or actuate a tool trigger while the palm stabilizes the handle. Table~\ref{tab:embodiment-comparison} specifies ways to attempt the same operations with different end effectors, recording external supports, sensor coverage, regrasp count, and elapsed time for each configuration. Appendix~\ref{sec:cyberhand-implementation} gives the tendon-routing kinematics, allocation equations, and transfer protocol.

\begin{figure}[t]
\centering
\input{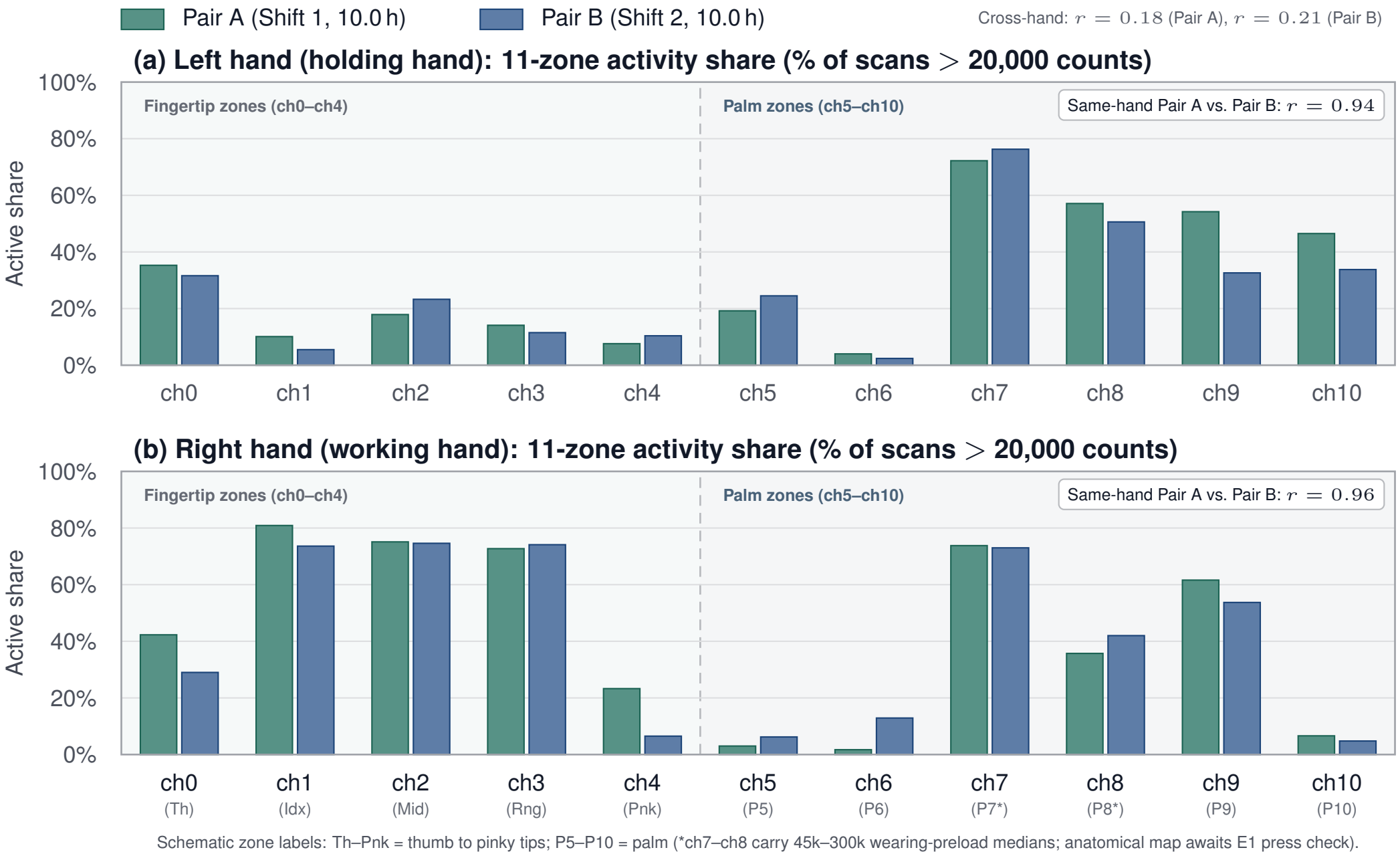}
\caption{Cross-pair 11-zone contact consistency across two glove pairs and 40.0 glove-hours of tool-assisted electronics assembly (share of scans exceeding 20,000 raw ADC counts): (a)~holding left hand ($r = 0.94$ between Pair~A and Pair~B); (b)~working right hand ($r = 0.96$ between Pair~A and Pair~B), compared with low cross-hand correlation ($r = 0.18$--$0.21$).}
\label{fig:glove-consistency}
\end{figure}

\begin{table}[!tb]
\centering
\caption{Candidate ways to perform and sense the same craft operations. Each comparison specifies its hand, attachments, fixtures, and sensors before testing.}
\label{tab:embodiment-comparison}
\small
\setlength{\tabcolsep}{4pt}
\begin{tabular}{@{}>{\raggedright\arraybackslash}p{.21\linewidth}
                >{\raggedright\arraybackslash}p{.24\linewidth}
                >{\raggedright\arraybackslash}p{.24\linewidth}
                >{\raggedright\arraybackslash}p{.25\linewidth}@{}}
\toprule
\rowcolor{TableHeadBg}\tabhead{Craft requirement} & \tabhead{2-finger parallel gripper} & \tabhead{3-finger underactuated hand} & \tabhead{5-finger CyberDex (16 joints, 23 DoF)} \\
\midrule
Box opening and picking & Retain the box in a fixture and pinch the flap & Use opposed contacts for a flap or loose part & Brace the base and lift the flap with a thumb--finger pinch \\
Tier realignment & Support the tier on the stand for a regrasp & Test a pivot within the enclosing grasp & Shift one contact while other digits support the tier \\
Tool actuation & Grip a handle with a trigger linkage or dock & Test how coupled finger motion affects the switch & Stabilize the handle and move the index finger to the control \\
Grasp and task sensing & Record available jaw channels and tier pose & Record instrumented finger pads and tier pose & Align 11 glove channels with tier pose and independent stand force \\
\bottomrule
\end{tabular}
\end{table}

\paragraph{From bimanual human capture to single-hand fixtures and dual-CyberDex cells.}
The electronics-assembly recordings show sustained left-palm activity and frequent right-fingertip activity (Figure~\ref{fig:glove-consistency}, Appendix~\ref{sec:glove-audit}). The craft protocol makes those roles explicit. In a single-hand trial a fixture restrains the box base or stand. CyberScribe assigns the demonstrator's working-hand reference to CyberDex and records the fixture contact that replaces the support hand. In a two-hand trial the second hand takes that contact and must maintain it as the working hand moves. The manifest (Equation~\eqref{eq:ppu-manifest}) records which arrangement produced each trial, so the transfer analysis can attribute a gain to the hand, the support, or their coordination.

\subsection{Evidence classes and cross-PPU handoff}
\label{sec:ppu-handoff}
Figure~\ref{fig:cyberglove-triangle} summarizes how Human, Virtual, and Robotic PPUs share the CyberGlove contact interface while keeping embodiment-specific calibration and evidence classes distinct. Table~\ref{tab:ppu-evidence} maps the PPU types to their principal operations and the claim each output supports.

\begin{figure}[t]
\centering
\input{figures/cyberglove-triangle}
\caption{CyberGlove shared interface across Human, Virtual, and Robotic PPUs. Human and robot hands wear the same glove design while the Virtual PPU generates corresponding observations through a virtual sensor model. Calibration and registration are embodiment-specific, and each pairwise comparison retains its source types and evidence classes.}
\label{fig:cyberglove-triangle}
\end{figure}

\begin{table}[tbp]
\centering
\caption{PPU operations, returned records, and supported claims.}
\label{tab:ppu-evidence}
\label{tab:typed-ppu}
\small
\begin{tabular}{@{}>{\raggedright\arraybackslash}p{.15\linewidth}>{\raggedright\arraybackslash}p{.23\linewidth}>{\raggedright\arraybackslash}p{.27\linewidth}>{\raggedright\arraybackslash}p{.25\linewidth}@{}}
\toprule
\rowcolor{TableHeadBg}\tabhead{PPU type} & \tabhead{Principal operations} & \tabhead{Typical outputs} & \tabhead{Claim supported by the output} \\
\midrule
Human capture & Capture, synchronize, segment, qualify & New egocentric streams, glove channels, hand/body estimates & Observed human behavior under the capture conditions \\
Human replay & Retrieve, reconstruct, annotate & Selected or reconstructed existing episodes, task and contact events & Reorganized prior observations; replay adds no event (\ref{rule:replay}) \\
Virtual & Simulate, sweep, predict, optimize & Model-conditioned trajectories, predicted contacts, solver outcomes & Behavior predicted under the pinned model and scenario assumptions (\ref{rule:sim}) \\
Robotic & Execute, measure, reset, evaluate & Sensor traces, physical outcomes, human-intervention and safety records & Target-embodiment performance under the tested protocol and conditions (\ref{rule:objective}) \\
\bottomrule
\end{tabular}
\end{table}

Choose the PPU that resolves the open question. Human replay supplies a recovery strategy, a virtual sweep tests offset sensitivity, and a robot trial measures recovery on the instrumented tree stand. Appendix~\ref{sec:handoff-example} traces the diagnostic handoff.

Handoffs preserve parent versions and field classes (\ref{rule:lineage}). Equation~\eqref{eq:observation-lineage} deduplicates original event IDs across derived records. Equation~\eqref{eq:lineage-split-audit} checks that fitting and selection dependencies stay outside confirmation groups.

\section{CyberStudio: Orchestrating GPU and PPU Workloads}
\label{sec:pcc}

\subsection{CyberStudio software architecture}
\label{sec:cyberstudio-software}
CyberStudio implements the Figure~\ref{fig:transition} loop through five coordinated planes (Figure~\ref{fig:architecture}). Each plane carries a strict authority boundary so that orchestration, storage, learning, and qualification scale independently without silently conflating evidence classes:
\begin{enumerate}
\item \textbf{SDK and workspace.} Exposes declarative programming primitives and adapter contracts to author, submit, and track Equation~\eqref{eq:ppu-workload} workloads, returning run IDs, structured status streams, and versioned artifact links.
\item \textbf{Control plane.} Discovers heterogeneous nodes via Equation~\eqref{eq:ppu-manifest}, enforces admission and multi-timescale quotas, batches shared physical setups, and reconciles leases, retries, and cancellations.
\item \textbf{Data plane.} Transfers large multimodal payloads separately from control manifests, indexes 4D twins and seven-layer traces, enforces edge privacy redaction and use permissions $\varpi$, and executes lineage-wide revocation across Physical Interaction Cases and derived records.
\item \textbf{Learning services.} Compose CyberScribe retargeting, CyberMimic policy and CyberWM world-model training, CyberAgent experiment planning and algorithm composition, and Experience Memory retrieval through the workload contract (Section~\ref{sec:learning}).
\item \textbf{Measurement plane (CyberPhysics).} Audits simulator credibility ($L_{\rm phys}$), policy validity ($S_{\rm valid}$), and marginal data value ($U(\Delta D)$) over one shared trace protocol, split into two permission-isolated operating modes: \textbf{CyberPhysics-Diag} operates over development and diagnostic partitions to feed physical residuals, counterfactual failure attribution, and data-value signals into Learning Services, whereas \textbf{CyberPhysics-Eval} operates over sealed hidden and fresh case-family partitions with immutable scorer hashes to issue independent E10 qualification verdicts and multi-track external benchmarks (\ref{rule:independence}).
\end{enumerate}

Table~\ref{tab:cyberstudio-hierarchy} summarizes component roles and the current evidence for each.

\begin{table}[tbp]
\centering
\caption{Component roles and evidence. \emph{Existing} identifies an implementation or audit artifact. \emph{Proposed} identifies a design specification.}
\label{tab:cyberstudio-hierarchy}
\label{tab:component-status}
\footnotesize
\renewcommand{\arraystretch}{1.06}
\begin{tabular}{@{}>{\raggedright\arraybackslash}p{.21\linewidth}
                >{\raggedright\arraybackslash}p{.31\linewidth}
                >{\raggedright\arraybackslash}p{.11\linewidth}
                >{\raggedright\arraybackslash}p{.27\linewidth}@{}}
\toprule
\rowcolor{TableHeadBg}\tabhead{Component} & \tabhead{Role} & \tabhead{Status} & \tabhead{Scope of evidence} \\
\midrule
\tabgroup{4}{Software environment and infrastructure}
CyberStudio control and data planes & Open-source software environment: SDK/adapters, typed workload contracts, multi-timescale scheduling, provenance DAG, privacy-gated registry & Proposed & Versioned Stage~1 verifier in repository; full runtime and SDK released progressively with hardware milestones \\
CyberPhysics measurement plane & Dual-mode measurement plane: Physics Exam, 7-layer rollout trace, counterfactual attribution (Diag), and isolated sealed qualification \& multi-track API (Eval) & Planned & Three-target scoring ($L_{\rm phys}$, $S_{\rm valid}$, $U(\Delta D)$), structured multi-part case schema with cross-field validation, and planned craft-snag reference case (Section~\ref{sec:experiments}) \\
PCC & Deployment infrastructure of heterogeneous digital and physical resources & Not constructed & Deployment resources described as requirements \\
GPU & Training, inference, optimization, and simulation & Existing & Commodity hardware \\
\addlinespace
\tabgroup{4}{Human PPU}
CyberGlove acquisition & Shared 11-channel, 200~Hz tactile interface, human installation & Existing & Two ten-hour bilateral shifts, 40.0 glove-hours, 28,815,581 scans with no sequence loss. E1 covers force and channel registration (Appendix~\ref{sec:glove-audit}) \\
CyberCap, CyberScribe annotation, and CyberData & Synchronized capture, evidence-constrained annotation, and deduplicated replay & Existing & Capture/replay schema and 18-recording (4.18~h) visual-only CyberScribe annotation audit; tactile-fused grounding in integration \\
Body and hand reconstruction & Perception baseline for human episodes & Existing & Stereo DPoser-X/SMPL-H and WiLoR/MANO pipelines with descriptive quality contracts \\
\addlinespace
\tabgroup{4}{Virtual and Robotic PPUs}
Virtual CyberDex and Virtual CyberGlove & Analytical digital twin, Sim2Sim screening, and sensor model run as a Virtual PPU & R\&D preview & 16-joint, 23-DoF CyberDex simulation model (23 revolute axes across 24 CAD-inertia links, convex-decomposed collision geometry); limits/torques pending hardware calibration \\
CyberWM & Tactile-geometric residual world model (R2S2R) with embodiment adapter $e_b$ & Proposed & Hybrid physics-skeleton and neural residual specification \\
CyberDex and robot-side CyberGlove & Target embodiment for dexterous manipulation & Lab & 16-joint, 23-DoF cable-driven hand under internal validation; robot-side glove calibration planned (E1) \\
\addlinespace
\tabgroup{4}{Learning services}
CyberScribe downstream stages & Full-information Real2Sim compilation, $\mathcal W_{\rm twin}$, and Zero-RL Fast Gate & Proposed & R02--R09 pipeline: 4D alignment, contact anchors, tendon feasibility, Fast Gate \\
CyberMimic & Semantic-guided trajectory amplification, Sim2Sim verification, and dexterous RL & Proposed & Amplification objective and learner contract \\
CyberAgent & Lead orchestrator + 5 specialized sub-agents (Data, Retarget/Sandbox, Mimic, Diagnosis, Audit) over shared CyberMemory & R\&D preview & Multi-agent simulation concept workflow and bounded RSI governance contract (Section~\ref{sec:cyberagent}) \\
Experience memory & Multimodal indexed, versioned, provenance-aware evidence store with cross-task contact retrieval & Proposed & Part of the data-plane registry \\
\bottomrule
\end{tabular}
\end{table}

\subsection{Programming model, SDK primitives, and adapter contracts}
\label{sec:cyberstudio-sdk}
Just as CUDA exposes kernels, streams, and device memory over heterogeneous GPU hardware \citep{nvidiaCudaGuide}, CyberStudio exposes a compact programming model over Human, Virtual, and Robotic PPUs so both human engineers and CyberAgent author reproducible physical-AI pipelines without binding to one simulator, policy backbone, or robot controller. Table~\ref{tab:cyberstudio-sdk} defines the four core SDK primitives and three community adapter interfaces.

\begin{table}[tbp]
\centering
\caption{CyberStudio SDK programming primitives and pluggable adapter contracts.}
\label{tab:cyberstudio-sdk}
\small
\setlength{\tabcolsep}{4pt}
\begin{tabular}{@{}>{\raggedright\arraybackslash}p{.20\linewidth}
                >{\raggedright\arraybackslash}p{.26\linewidth}
                >{\raggedright\arraybackslash}p{.25\linewidth}
                >{\raggedright\arraybackslash}p{.23\linewidth}@{}}
\toprule
\rowcolor{TableHeadBg}\tabhead{Primitive / Adapter} & \tabhead{Declared inputs} & \tabhead{Typed outputs} & \tabhead{Enforced invariant} \\
\midrule
\tabgroup{4}{Core SDK primitives}
\texttt{Workload} & Goal $g$, op $o$, pinned $\mathcal I$, conditions $\chi$, budget $\mathbf B$ & Run ID, records $\mathcal E$, measured ledger $\mathbf r$, status $\sigma$ & Manifest match (Equation~\eqref{eq:ppu-eligibility}) and source tagging (\ref{rule:sim}) \\
\texttt{WorkflowGraph} & Typed DAG of PPU workloads, data edges, budget cap & Reproducible graph hash, lineage DAG, stage ledgers & Acyclic provenance (\ref{rule:lineage}); no replay double-count (\ref{rule:replay}) \\
\texttt{EvidenceGate} & Acceptance predicate $\kappa$, split ID, scorer hash & Pass/fail verdict, uncertainty interval, audit digest & Split isolation (\ref{rule:independence}); $S_{\rm valid}$ hard physical gate \\
\texttt{ArtifactRef} & Content hash, schema version, \texttt{source\_family\_id}, mask $m$ & Immutable URI, permission scope $\varpi$, lineage parents & Non-mutating reads; cascade invalidation on revocation \\
\addlinespace
\tabgroup{4}{Community adapter interfaces}
\texttt{PolicyAdapter} & Standardized observation window, embodiment $b$, control rate & Action chunk or joint/tendon target, auxiliary confidence & Zero write access to scorers; identical sensor/rate envelope \\
\texttt{SimulatorAdapter} & 4D twin $\mathcal W_{\rm twin}$, parameter vector $\theta$, seed, protocol & 7-layer Rollout Intelligence trace, effective solver snapshot & Physics Exam audit ($L_{\rm phys}$); virtual provenance tag (\ref{rule:sim}) \\
\texttt{CellDriverAdapter} & Verified trajectory/policy ref, fixture/tool ID, safety profile & Measured telemetry, intervention log, terminal status & Local admissibility check (Equation~\eqref{eq:control-admissibility}, \ref{rule:safety}) \\
\bottomrule
\end{tabular}
\end{table}

\paragraph{Declarative cross-PPU workflow execution.}
A researcher in the community studying a snag starts with a \texttt{WorkflowGraph}. Its replay job, \texttt{human.replay}, retrieves intervals permitted under CyberData access policies. The compilation job, \texttt{scribe.compile}, turns each recovery into a versioned twin and tests its feasibility before policy training. The workflow runs \texttt{virtual.physics\_exam} to check its simulator against reference interactions, then uses \texttt{virtual.sim2sim} to compare contact predictions across engines. CyberPhysics-Diag receives the traces and identifies a condition for a physical trial. The local cell admits and logs that trial through \texttt{robotic.execute}. When the development protocol reaches its qualification threshold, \texttt{physics\_eval.submit} hands the frozen checkpoint to the independent evaluator. Other contributors in the community can substitute their own simulator or policy at the corresponding adapter, reuse the permitted case records, and attribute the new result to the component they changed.

\subsection{Deployment resources, heterogeneous scheduling, and fault recovery}
\label{sec:pcc-deployment}
The PCC supplies GPU workers, capture and replay services, simulation workers, robot cells, and storage. Report qualified workload capacity by resource type and site.

\begin{figure}[t]
\centering\begin{tikzpicture}[pcc,x=1cm,y=1cm,
  column title/.style={font=\sffamily\footnotesize\bfseries},
  tile/.style={card,text width=4.65cm,minimum height=56pt,
    inner sep=4pt,font=\footnotesize\sffamily},
  band/.style={wide,text width=15.63cm,inner sep=5pt,
    font=\footnotesize\sffamily},
  job link/.style={<->,>=Latex,draw=pccink!75,line width=.65pt},
  artifact link/.style={flow,draw=pccevidence!80!black}]
  \node[band] at (0,0)
    {\textbf{Workload request: diagnose an offset-sensitive Christmas tree tier snag}\\
     Pin the reference or policy, craft-stand version, initial offsets, budget, and acceptance rule};

  \node[column title] at (-5.47,-1.28) {Control plane: dispatch and status};
  \node[column title] at (0,-1.28) {Execution site};
  \node[column title,text=pccevidence] at (5.47,-1.28) {Data plane: artifact return};

  \node[tile] (human-control) at (-5.47,-2.45)
    {Check consent and access\\Pin the source episode\\Return replay status\\\textit{Budget: capture or replay hours}};
  \node[tile,draw=pcchuman!65,fill=pcchuman!5] (human) at (0,-2.45)
    {\textbf{Human PPU: replay service}\\Retrieve the egocentric snag clip\\Align glove and video clocks};
  \node[tile,draw=pccevidence!55,fill=pccevidence!4] (human-artifact) at (5.47,-2.45)
    {Aligned clip and tactile segment\\Episode ID and clock map\\Permission and source ID\\Invalid and clipped flags};

  \node[tile] (virtual-control) at (-5.47,-4.57)
    {Queue a compatible GPU\\Pin assets and random seeds\\Track each scenario\\\textit{Budget: GPU-hours, scenarios}};
  \node[tile,draw=pccvirtual!65,fill=pccvirtual!5] (virtual) at (0,-4.57)
    {\textbf{Virtual PPU: GPU worker}\\Sweep modeled initial offsets\\Replay the recovery reference};
  \node[tile,draw=pccevidence!55,fill=pccevidence!4] (virtual-artifact) at (5.47,-4.57)
    {Predicted contact and seating\\Scenario, seed, and model versions\\Calibration ID and GPU time};

  \node[tile] (robot-control) at (-5.47,-6.69)
    {Book cell, craft stand, operator\\Issue a run ID and lease\\Reconcile before retry\\\textit{Budget: cell-hours, staffing}};
  \node[tile,draw=pccrobot!65,fill=pccrobot!5] (robot) at (0,-6.69)
    {\textbf{Robotic PPU: test cell}\\Verify stand, tools, and sensing\\Local controller enforces limits};
  \node[tile,draw=pccevidence!55,fill=pccevidence!4] (robot-artifact) at (5.47,-6.69)
    {Measured stand force and seating\\Embodiment and policy IDs\\Hardware and calibration IDs\\Outcome, stops, interventions};

  \foreach \source in {human,virtual,robot} {
    \draw[job link] (\source-control.east) -- (\source.west);
    \draw[artifact link] (\source.east) -- (\source-artifact.west);
  }

  \node[band,draw=pccevidence,fill=pccevidence!6] (registry) at (0,-8.50)
    {\textbf{Experience registry}\\
     Check manifests, timestamps, and checksums. Index parent IDs, evidence class, quality flags, admissible uses, and terminal status.};
  \coordinate[right=7pt of human-artifact.east] (upload);
  \foreach \source in {human,virtual,robot} {
    \draw[pccevidence!80!black,line width=.65pt]
      (\source-artifact.east) -- (\source-artifact.east -| upload);
  }
  \draw[artifact link] (upload) |- (registry.east);
\end{tikzpicture}
\caption{CyberStudio dispatch, budgets, and artifact return for a Christmas tree tier snag diagnosis. Each row is a workload option with its own budget and source-specific metadata. Bidirectional arrows carry job requests and status; single-headed arrows carry typed artifacts to the data plane.}
\label{fig:planes}
\label{fig:allocation}
\end{figure}
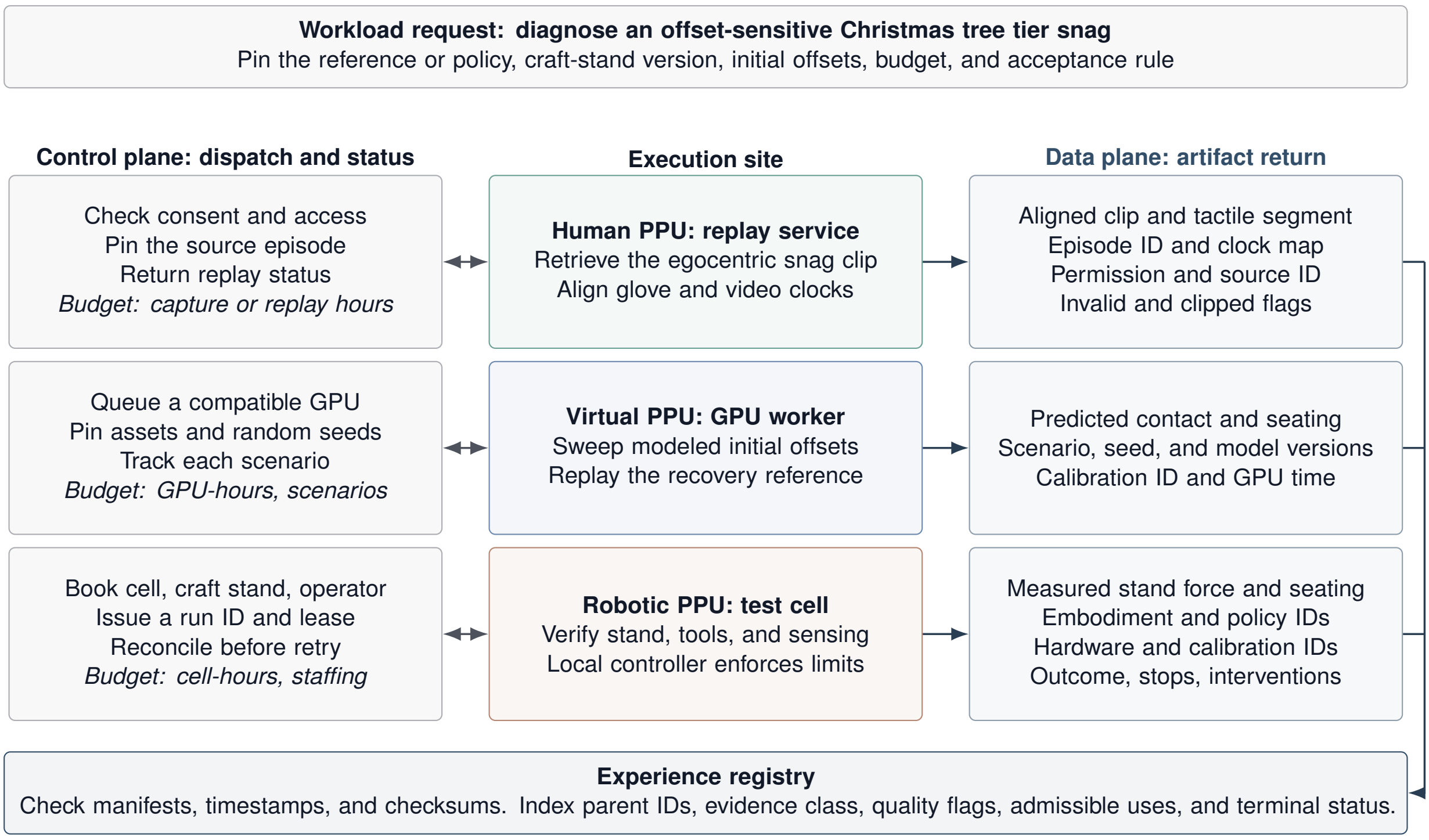

Figure~\ref{fig:planes} separates dispatch and status from artifact return. Adaptive and fixed schedules use the same admission and registration rules.

\paragraph{Multi-timescale queues, quotas, and safe preemption.}
The time to interrupt a job depends on what it controls. A training worker can resume from a checkpoint. A craft cell partway through a seating motion has to bring the hand and part to a known state before the next job starts. The control plane therefore maintains a queue for each resource class and charges reservations and changeovers to the campaign.
\begin{itemize}[leftmargin=1.5em,itemsep=1pt,topsep=2pt]
 \item \textbf{Admission and capacity reservation.} Before ranking jobs, admission verifies manifest compatibility (Equation~\eqref{eq:ppu-eligibility}), calibration currency, permission scope $\varpi$, and local safety profiles. A reserved confirmation slice protects CyberPhysics-Eval cell hours from starvation by exploratory development queues.
 \item \textbf{Setup-aware batching.} Physical jobs sharing a craft kit, tool dock, or glove calibration are co-scheduled into contiguous fixture blocks so setup, warm-up, and teardown overhead amortize across valid trials while still being charged truthfully to the resource ledger.
 \item \textbf{Asymmetric preemption.} GPU training and Virtual PPU sweeps support priority preemption at checkpoint boundaries. Robotic PPU executions are strictly non-preemptible during active contact or energized tool use; cancellation requests trigger a graceful transition to a verified safe stop and reset boundary under local controller authority (\ref{rule:safety}).
\end{itemize}

\paragraph{Lease management and idempotent fault recovery.}
Dispatch issues an immutable run ID and time-bounded worker lease. If a Virtual PPU worker disconnects, the Control Plane safely re-dispatches the deterministic seed on another healthy worker while logging the wasted GPU-seconds. If a Robotic PPU cell loses network connectivity, trips a force/thermal interlock, or triggers an operator emergency stop, the Control Plane never auto-retries the physical command: the local cell runtime enforces safe shutdown, commits its local telemetry buffer, and transitions the cell into a \texttt{RECONCILING} state. Re-admission requires reconciling the terminal status from local logs, verifying tool de-energization and fixture reset tolerances, and issuing a fresh run and physical event identifier for any subsequent trial (Appendix~\ref{sec:run-reconciliation}).

\paragraph{Declaring a workload.}\label{sec:workload-declaration}
The declaration specifies the required evidence and resource ceilings. CyberStudio matches it to an eligible node (Equation~\eqref{eq:ppu-eligibility}). Table~\ref{tab:workload-spec} gives the full tier-snag declaration.

\subsection{Data plane, lineage revocation, and privacy governance}
\label{sec:cyberstudio-data-privacy}
\begin{figure}[t]
\centering
\input{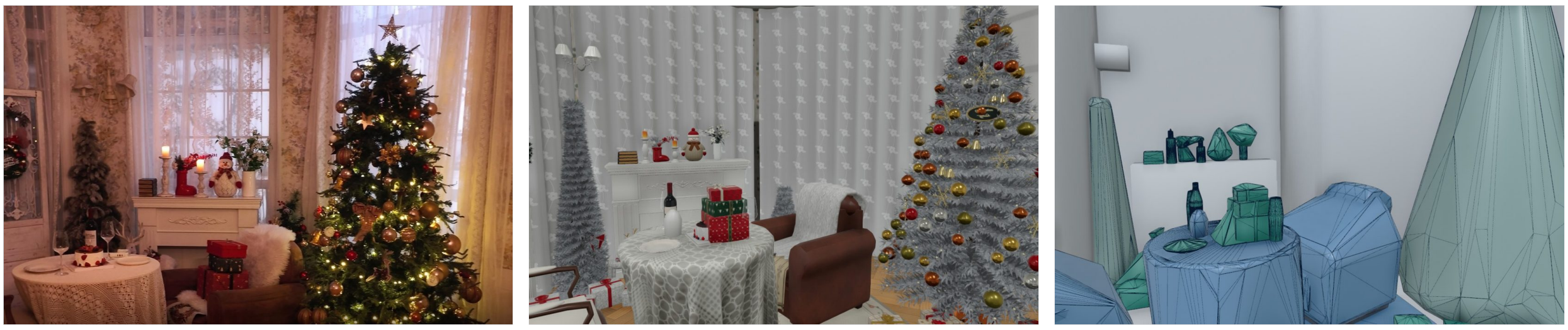}
\caption{CyberStudio Data Plane Real2Sim scene bundle for a calibrated indoor environment: (a)~raw camera capture of the physical room; (b)~reconstructed textured 3D scene twin containing 292 geometries rendered from the matched camera viewpoint; (c)~matched-camera overlay of aligned rigid-body collision proxies and envelopes registered in the physics manifest (59 active rigid bodies and 78 collision primitives).}
\label{fig:dataplane-assets-demo}
\end{figure}

Physical intelligence workloads combine high-bandwidth raw streams with strict statistical and regulatory hygiene. The Data Plane enforces three structural mechanisms across Human, Virtual, and Robotic artifacts:
\begin{itemize}[leftmargin=1.5em,itemsep=1pt,topsep=2pt]
 \item \textbf{Tiered multimodal storage and indexing.} High-volume binary streams (egocentric stereo video, 200~Hz CyberGlove packets, 4D mesh/SDF twins, and seven-layer Rollout Intelligence traces) reside in immutable content-addressed object storage, decoupled from a relational/graph metadata store that indexes canonical session IDs, \texttt{source\_family\_id} groups, modality masks $m$, calibration hashes, and compact contact-event fingerprints for querying and filtering eligible replay.
 \item \textbf{Lineage DAG invalidation and revocation.} Every derivative record registers its parent IDs and transformation version (Equations~\eqref{eq:derivative} and \eqref{eq:observation-lineage}). When a participant revokes consent ($\mathcal W_t^{\rm obs}$ in Equation~\eqref{eq:experience-stock}) or a hardware audit discovers calibration drift or a defective fixture, forward graph traversal deterministically marks all descendant twins, training views, and cached diagnostic slices as quarantined, triggering mandatory re-verification before affected checkpoints can advance to confirmation.
 \item \textbf{Edge privacy redaction and executable permission masks.} Wearable Human PPU deployments run on-capture or ingest-boundary redaction---blurring faces, employee badges, screens, and bystanders---before raw video enters shared storage. Every \texttt{ArtifactRef} binds a machine-readable permission policy $\varpi$ specifying allowed uses (internal diagnostic, model training, cross-embodiment export, or sealed evaluation); the Data Plane enforces $\varpi$ at query, replay, and export time, checking both project authorization and split membership (\ref{rule:lineage}, \ref{rule:independence}).
\end{itemize}
Figure~\ref{fig:dataplane-assets-demo} shows a registered Data Plane Real2Sim scene bundle bridging raw camera capture to simulation-ready geometry: an unedited camera frame of the indoor workspace, the reconstructed textured 3D digital twin, and its aligned rigid-body collision proxies registered in the physics manifest (59 active rigid bodies, 78 collision primitives, 15 passive colliders, and 11 calibrated lights).

\subsection{Workload allocation across GPU and PPU resources}
\label{sec:hybrid}
Each path in Figure~\ref{fig:allocation} carries a distinct budget. A virtual sweep can narrow the clearance range for the next robot test, whose result updates the value of later jobs.

Let $\mathcal J_t$ be the set of eligible jobs given current safety, permissions, equipment state, and available evidence; $\hat{\mathbf r}_a$ the predicted resource vector of job $a$; and $\mathbf B_t$ the remaining budget. The batch rule is
\begin{equation}
 \mathcal X_t^\star \in \arg\max_{\substack{\mathcal X\subseteq\mathcal J_t\\
  \sum_{a\in \mathcal X}\hat{\mathbf r}_a\leq\mathbf B_t}}
 \left\{
 V_{\mathcal T}(\mathcal X\mid\mathcal D_t) -
 \boldsymbol\lambda^\top \sum_{a\in \mathcal X}\hat{\mathbf r}_a
 \right\},
 \label{eq:hybrid}
\end{equation}
$V_{\mathcal T}(\mathcal X\mid\mathcal D_t)$ extends Equation~\eqref{eq:workload-value} to a batch using development data. Resource weights $\boldsymbol\lambda$ follow Equation~\eqref{eq:experience-efficiency}. Jobs sharing a fixture, operator, or tool-dock setup use a joint resource prediction $\hat{\mathbf r}_{\mathcal X}$ that accounts for changeover amortization rather than summing independent setup costs. After execution, the measured ledger replaces the prediction and the scheduler updates job values. Equation~\eqref{eq:eig} supplies the score for information-seeking jobs, while CyberAgent (Section~\ref{sec:cyberagent}) translates diagnostic failure traces into the candidate job set $\mathcal J_t$ and modular pipeline graphs evaluated under Equation~\eqref{eq:hybrid}.

\section{CyberStudio Learning Services}
\label{sec:learning}

\begin{figure}[t]
\centering\begin{tikzpicture}[pcc,x=1cm,y=1cm,
  loopnode/.style={card,text width=3.52cm,minimum height=1.08cm,inner sep=4pt,font=\footnotesize\sffamily}]
  \node[wide,draw=pccink!45,fill=pccink!5,text width=12.60cm,minimum height=.88cm,font=\footnotesize\sffamily]
    (agent) at (6.95,5.32)
    {\textbf{CyberAgent \textbar\ Outer research loop} \quad---\quad
     Diagnose via CyberPhysics-Diag and compose the next workload};

  \node[loopnode,draw=pcchuman,fill=pcchuman!6] (human) at (2.30,3.62)
    {\textbf{Human PPU}\\Capture or replay};
  \node[loopnode] (ret) at (6.95,3.62)
    {\textbf{CyberScribe}\\Physical case \& Real2Sim};
  \node[loopnode,draw=pccvirtual,fill=pccvirtual!6] (mimic) at (11.60,3.62)
    {\textbf{CyberMimic}\\Policy \& CyberWM};

  \node[loopnode,draw=pccevidence,fill=pccevidence!6] (memory) at (2.30,1.88)
    {\textbf{Experience memory}\\Case family \& 7-layer trace};
  \node[loopnode,draw=pccrobot,fill=pccrobot!6] (robot) at (6.95,1.88)
    {\textbf{Robotic PPU}\\Stand force, grasp, tools};
  \node[loopnode,draw=pccvirtual,fill=pccvirtual!6] (virtual) at (11.60,1.88)
    {\textbf{Virtual PPU}\\Physics Exam \& Sim2Sim};

  \draw[flow] (human.east) -- (ret.west);
  \draw[flow] (ret.east) -- (mimic.west);
  \draw[flow] (mimic.south) -- (virtual.north);
  \draw[flow] (virtual.west) -- (robot.east);
  \draw[flow] (robot.west) -- (memory.east);

  \draw[flow] (virtual.south) -- ++(0,-.34) -| (memory.south);
  \node[tag,anchor=north] at (7.80,1.02) {modeled outcomes retained separately ($L_{\rm phys}$)};

  \draw[feedback,draw=pccevidence!90!black] (memory.west) -- ++(-.42,0) |- (agent.west);
  \node[tag,text=pccevidence!90!black,rotate=90] at (-.22,3.62) {CyberPhysics-Diag ($s_i$, $R_D/R_n$)};
  \draw[feedback] (agent.south) -- (6.95,4.52) -- (2.30,4.52) -- (human.north);
  \node[tag,anchor=south] at (4.62,4.54) {request via workload admission};

  \draw[flow,draw=pccvirtual] (virtual.east) -- ++(.45,0) |- (mimic.east);
  \node[tag,text=pccvirtual,rotate=90] at (14.22,2.75) {Inner policy refinement};

  \node[wide,draw=pccink!40,fill=pccink!3,text width=12.60cm,minimum height=.64cm,font=\footnotesize\sffamily]
    (eval) at (6.95,.22)
    {\textbf{CyberPhysics-Eval (isolated):} sealed case-family splits \& $S_{\rm valid}$ gate for independent verdicts};
  \draw[flow,draw=pccink!80] (memory.south west) -- ++(-.28,-.30) |- (eval.west);
\end{tikzpicture}
\caption{Policy refinement and experiment selection for CyberDex handcrafted Christmas tree toy assembly. The dashed path returns evidence to CyberAgent for its next workload request and modular algorithm composition.}
\label{fig:loop}
\end{figure}
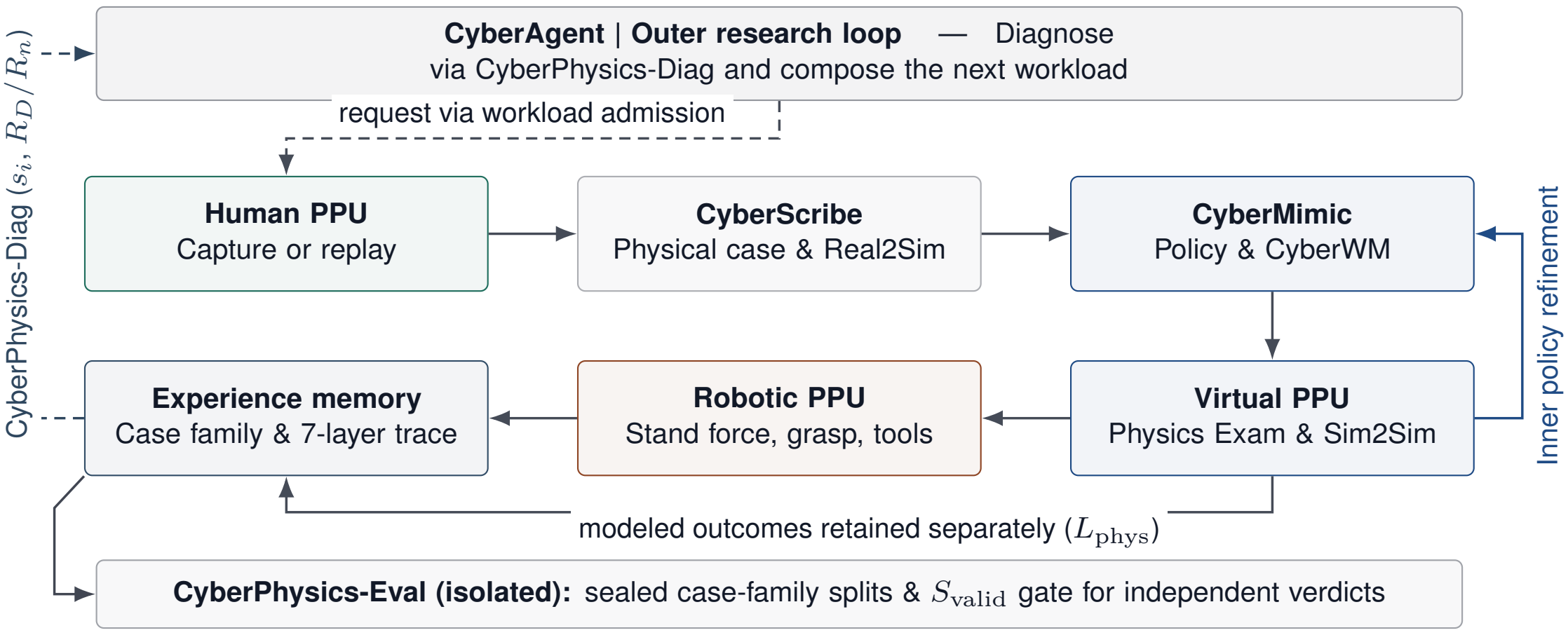

A person seats a wooden tier on the trunk dowel, feels it catch, lifts it, and tries again from a different angle. To learn from this sequence, CyberDex needs to know what the person changed and whether the same change frees the tier in its own grasp. CyberScribe reconstructs the contact sequence from the recording (Real2Sim). CyberMimic trains on variations and compares their behavior across models (Sim2Sim). The robot cell tests a selected policy on hardware (Sim2Real). Experience Memory links the three records so CyberAgent can use a development trial to choose the next experiment (Figure~\ref{fig:loop}).

\subsection{CyberScribe: full-information Real2Sim to CyberDex references}
\label{sec:cyberretarget}
CyberScribe reconstructs the interaction in two stages (Figure~\ref{fig:cyberretarget-perception}; R01--R09 in Appendix~\ref{sec:retarget-pipeline}). First, it uses the stationary scene to correct camera drift and estimates the pose of the moving part relative to its support surface \citep{ravi2024sam2,wen2024foundationpose}. As a hand obscures the wooden tier, CyberScribe annotation supplies the labeled interval and CyberGlove supplies the time course of activation. Visible part motion and changes in fingertip and palm activation help distinguish a tier resting on the stand ($S_0$), sliding on the surface ($S_1$), or supported by the grasp ($S_2$). The reconstruction carries the uncertainty in these boundaries through occlusions.

\begin{figure}[t]
\centering
\input{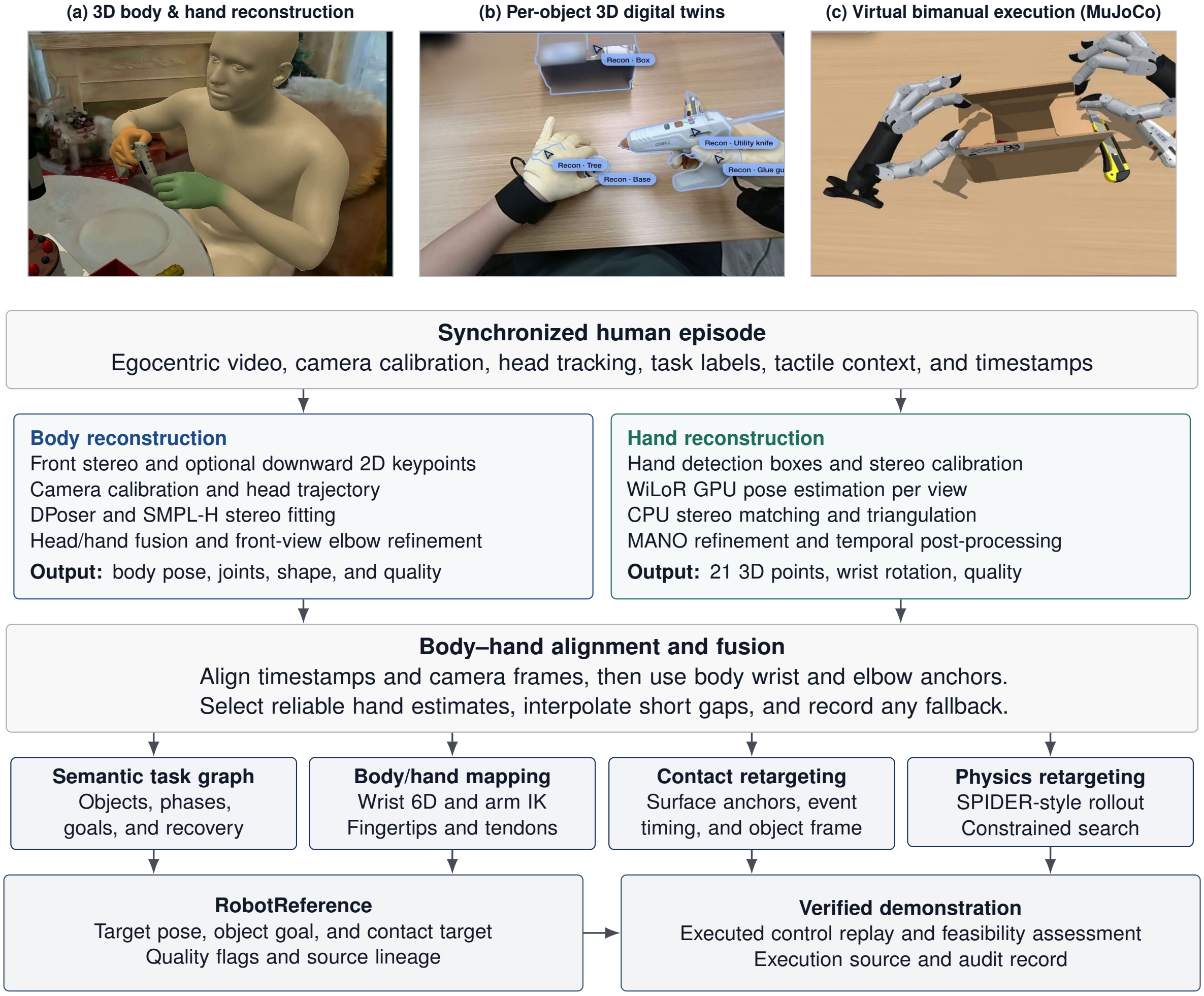}
\caption{CyberScribe perception-to-retargeting pipeline illustrated with captured frames from the Christmas craft workflow: (a)~3D SMPL-H body and MANO hand reconstruction, (b)~per-object 3D digital twins aligned to egocentric CyberGlove capture, and (c)~retargeted bimanual execution in MuJoCo simulation. The robot reference specifies a target; executed replay supplies transition supervision, with provenance distinguishing simulator predictions from physical measurements.}
\label{fig:cyberretarget-perception}
\end{figure}

Second, CyberScribe fits a confidence-weighted, temporally smooth CyberDex trajectory to the reconstructed part motion and contacts (Equation~\eqref{eq:retarget} in Appendix~\ref{sec:retarget-stages}). A fingertip that steadies the rim is specified in the tier's own frame, so its target moves with the part as the wrist turns. Optimization stays inside the feasible set $\mathcal U_b$ enforcing collision clearance, active grasp constraints \citep{murray1994mathematical}, and the 16-joint, 23-DoF CyberDex tendon limits (Appendix~\ref{sec:hand-mapping}). Virtual CyberDex replays the reference open loop and checks for penetration, unstable contacts, and infeasible tension before policy training. Comparison E3 measures the fraction of references that pass this Fast Gate.

The Physical Interaction Case links that reference to a versioned 4D Semantic-Physical Twin $\mathcal W_{\rm twin}=(\mathcal G_{\rm 4D},\mathcal F_{\rm contact},\mathbf T_{0:T}^{\rm 11ch},\mathcal G_{\rm sem})$. Its fields hold the moving geometry, object-relative contact patches, eleven tactile channels per instrumented hand, and the CyberScribe subtask graph. Each carries a modality mask and the source family of its recording (\ref{rule:lineage}). The case also records how each physical parameter was obtained. For example, several combinations of mass, applied force, and friction yield the same observed sliding acceleration. Available measurements determine whether a parameter enters the twin as a direct measurement, an identifiable estimate, a weakly identifiable range, or an unknown.

\paragraph{Contact as a learning signal.}
The same eleven-zone glove layout on a person and an instrumented CyberDex provides comparable signals for estimating contact onset and release. Each device uses its own baseline, channel registration, and validity mask. The learner aligns eligible human events, virtual predictions, and measured robot events through Equation~\eqref{eq:contact-consistency}. For a hand equipped only with vision and proprioception, tactile supervision enters the teacher during training and the deployed student uses the sensors installed on that hand. Comparisons E2 and E3 test event timing and executable-reference yield under H2 (Appendix~\ref{sec:retarget-stages}).

\subsection{CyberMimic, cross-backend Sim2Sim, and CyberWM}
\label{sec:cybermimic}

CyberMimic learns policies from the references that pass the Fast Gate. It supports demonstration-based training and trajectory generation \citep{mandlekar2023mimicgen}, parallel physics rollouts \citep{makoviychuk2021isaac}, learned dynamics for tracking \citep{liao2026supermimic,dexsupermimic2026}, and human-guided refinement on robot hardware \citep{luo2025hilserl}. The training record links each checkpoint to its learner, settings, and source cases.

\paragraph{Which variations teach the same skill?}
During a tier recovery, the important sequence is to unload the snagged edge, realign the tier, and seat it. The distance lifted and the grip used to steady the tier vary with dowel offset and finger placement. CyberMimic takes these variations from a perturbation distribution $q(\xi)$ over object pose, geometry, friction, and tendon compliance. It checks each resulting trajectory $\tau_m$ against the source subtask graph $\mathcal G_{\rm sem}^{(i)}$ and the tendon envelope. A trajectory that passes through the dowel or simply drops the tier cannot teach the recovery, even when its end pose matches the demonstration.

Given a declared target perturbation distribution $p_{\rm env}$ and a proposal distribution $q$ covering its support, CyberMimic retains only trajectories passing semantic equivalence ($\operatorname{SemEq}=1$), geometry clearance, and tendon checks, weighting accepted samples by $p_{\rm env}(\xi_m)/q(\xi_m)$ in the conditional training loss (Equation~\eqref{eq:sem-amp} in Appendix~\ref{sec:formal-frontier}). A batch with zero accepted weight yields no policy update. CyberMimic records acceptance fraction, perturbation coverage, and parent case so every generated recovery traces back to the observed recovery that seeded it. E5 compares this selection with unguided randomization and an update-matched replay control.

\paragraph{Physics Exam, cross-backend Sim2Sim, and Rollout Intelligence.}
A policy that seats the tier in one engine can fail in a second because their contact solvers allow different amounts of penetration at the dowel. CyberPhysics-Diag first runs a Physics Exam on reference motions, including inclined sliding, impact, articulated resistance, and compliant grasp and slip. Equation~\eqref{eq:sim-error-decomp} groups discrepancies by source. Geometry error, for example, changes the contact at which friction parameters are tested.

\begin{equation}
 \varepsilon_{\rm sim} \approx \varepsilon_{\rm geometry} + \varepsilon_{\rm parameter} + \varepsilon_{\rm model} + \varepsilon_{\rm numerical} + \varepsilon_{\rm observation},
 \label{eq:sim-error-decomp}
\end{equation}
The simulator adapter records the quantities actually used at run time, including units, coupled mass and inertia, step size, iteration count, and joint limits. A reference replay scores the unit-normalized residual $\ell_j$ for each observed channel (state, contact, event, force, or constraint), with predeclared weight $w_j$ and measurement mask $m_j$ in Equation~\eqref{eq:lphys}.

\begin{equation}
 L_{\rm phys} = \frac{\sum_{j=1}^{J} w_j\, m_j\, \ell_j}{\sum_{j=1}^{J} w_j\, m_j},
 \label{eq:lphys}
\end{equation}
A score requires at least one observed channel with positive weight. Each score reports the measured channels and their coverage $\sum_j m_j/J$. Comparisons rank backends on the same cases, weights, and masks, so removing a difficult measurement cannot improve a backend's rank. Virtual PPUs then replay the same initial condition and commands in distinct analytical engines, such as Isaac Gym and MuJoCo \citep{makoviychuk2021isaac,todorov2012mujoco}. A disagreement in seating depth motivates inspection of clearance and solver settings. A disagreement in the timing of release motivates inspection of the tactile transition. Each run returns the observation, action, dynamics, contact, numerical diagnostics, outcome, and provenance layers under its declared replay, diagnostic, or evaluation protocol (Appendix~\ref{sec:rollout-trace}).

\begin{figure}[t]
\centering\begin{tikzpicture}[pcc,
  wm/.style={card,align=left,text width=4.15cm,minimum height=1.8cm,
             font=\small\sffamily,inner sep=5pt}]
\node[wm,draw=pcchuman,fill=pcchuman!7] (window) at (0,0)
  {\textbf{Recorded contact window}\\Hand motion and part pose\\Glove activation and slope\\Contact phase and masks};
\node[wm,draw=pccvirtual,fill=pccvirtual!7] (model) at (5.2,0)
  {\textbf{Action-conditioned model}\\Check geometry and tendons\\Predict part motion, glove\\channels and contact phase};
\node[wm,draw=pccvirtual,fill=pccvirtual!7] (rollout) at (10.4,0)
  {\textbf{Virtual policy branch}\\Test a change in hand motion\\Score short rollouts with\\ensemble disagreement};
\draw[flow] (window.east)--(model.west);
\draw[flow] (model.east)--(rollout.west);
\node[robot,text width=4.15cm,align=left,font=\small\sffamily,inner sep=5pt] (cell) at (10.4,-2.65)
  {\textbf{Robot development trial}\\Measure the part and glove\\response at a selected contact};
\node[wm,minimum height=1cm] (adapter) at (5.2,-2.65)
  {\textbf{Embodiment adapter} $e_b$\\Fit the CyberDex response\\with the shared predictor fixed};
\draw[feedback] (rollout.south)--(cell.north);
\draw[flow] (cell.west)--(adapter.east);
\draw[feedback] (adapter.north)--(model.south);
\end{tikzpicture}
\caption{CyberWM follows a contact window from human recording to robot calibration. The same local motion and glove channels describe both hands. Physical development trials supply target-hand measurements for the adapter and subsequent prediction checks.}
\label{fig:cyberwm}
\end{figure}
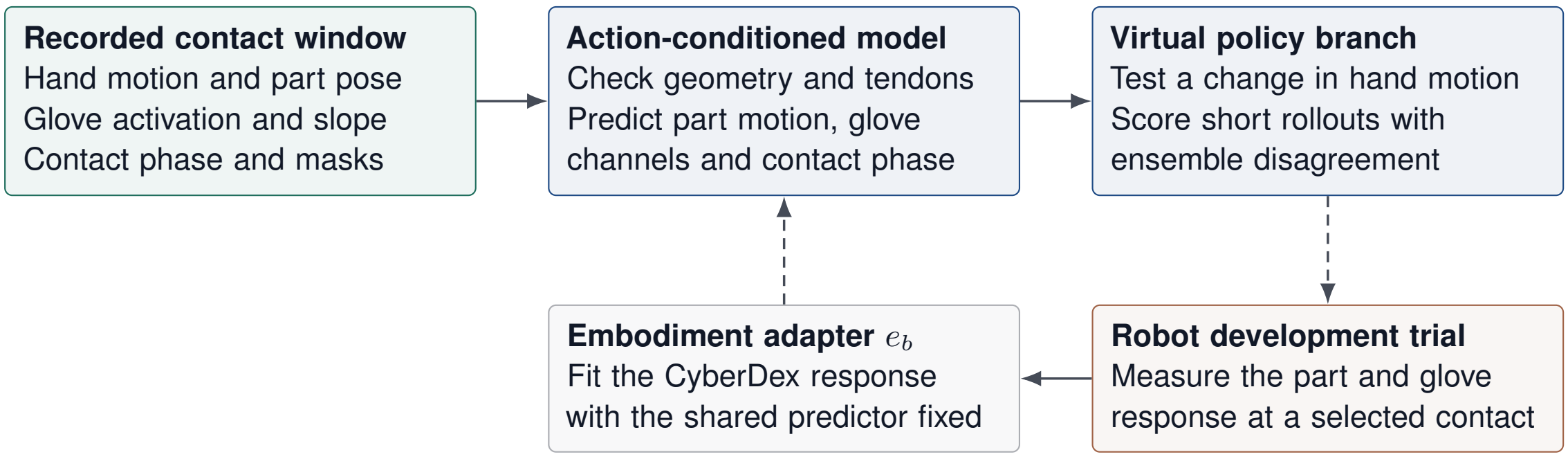

\paragraph{CyberWM predicts the next contact.}
\phantomsection\label{sec:cyberwm}
CyberWM models what happens to the tier when the hand changes its grip. Given the current part pose, support geometry, and recent tactile activity, it predicts the next object-pose increment, the eleven-channel glove signal, and probabilities of contact events for a specified hand motion (Figure~\ref{fig:cyberwm}). The hand model computes 16-joint, 23-DoF forward kinematics and checks clearance from static surfaces and unilateral tendon limits. A learned residual models contact-dependent motion and tactile response, including compliant loading and the onset of slip.

The predictor expresses hand and part geometry in a local frame. Alongside these two inputs, it encodes a 50--100~ms window of 200~Hz baseline-relative glove activations and their slopes, and a latent context inferred from recent motion and contact history \citep{kumar2021rma}. Context summarizes how this grasp responds to motion, even when several friction and compliance settings explain the observations. A short local fingertip or joint displacement conditions the prediction. Human demonstrations provide that displacement through reconstructed motion. Robot development trials pair commanded displacements with measured responses. After pretraining on human recordings, a lightweight embodiment adapter $e_b$ learns the target hand's response with the shared predictor held fixed.

\paragraph{How far to trust a rollout.}
Predictions start from a recorded contact window and branch over a short control horizon $H_{\rm wm}$, with an ensemble estimating epistemic disagreement $\sigma_{\rm epi}(s_t,a_t)$ at each step. Under a calibrated one-step total-variation error envelope, discounting cumulative disagreement along imagined trajectories yields a pessimistic lower bound $\widetilde J_{\rm pess}(\pi)$ on real-world return (Equation~\eqref{eq:wm-pessimistic} in Appendix~\ref{sec:formal-frontier}). Outside that calibrated envelope, disagreement acts as a ranking signal: CyberMimic terminates a virtual branch whenever $\sigma_{\rm epi}$ crosses its threshold or a feasibility check fails, and CyberAgent can request a targeted physical development trial at that contact state. E6 compares analytical training with this learned-model route at matched budgets, reporting contact-onset timing, tactile waveform correlation, and pose error separately from held-out hardware recovery.

\subsection{CyberAgent: multi-agent orchestration, capability synthesis, and bounded RSI}
\label{sec:cyberagent}
\begin{figure}[t]
\centering\begin{tikzpicture}[pcc,x=1cm,y=1cm]
\tikzset{
  leadbox/.style={rounded corners=3pt,draw=pccink!85,fill=pccink!4,line width=.8pt,
    align=center,font=\footnotesize\sffamily,inner sep=4.5pt},
  subbox/.style={rounded corners=2.5pt,fill=white,line width=.7pt,
    align=center,font=\scriptsize\sffamily,inner sep=3.4pt,
    text width=2.48cm,minimum height=2.45cm},
  membox/.style={rounded corners=2.5pt,draw=pccevidence!85,fill=pccevidence!5,line width=.7pt,
    align=center,font=\scriptsize\sffamily,inner sep=3.8pt},
  gatebox/.style={rounded corners=2.5pt,line width=.7pt,
    align=center,font=\scriptsize\sffamily,inner sep=3.8pt}
}

\node[leadbox,text width=14.66cm,minimum height=1.22cm] (lead) at (7.50,7.55)
  {\textbf{\small CyberAgent Lead Orchestrator}\enspace
   \textcolor{pccink!75}{(MCP / SDK entry; \texttt{ExperimentSpec} \& multi-stage task graph)}\\[2pt]
   \scriptsize Queries Capability Map \& CyberMemory (capability search), detects capability gaps,
   routes typed sub-goals across PPU nodes, and ranks batches by EIG \& $U(\Delta D)$ vs.\ $\boldsymbol\lambda^\top\hat{\mathbf r}_a$ (Eq.~\eqref{eq:hybrid}).};

\node[subbox,draw=pcchuman!90] (a1) at (1.38,4.68)
  {\textbf{\textcolor{pcchuman}{1. Data Agent}}\\[2pt]
   Artifact search;\\
   head, hand, stage \&\\
   tactile annotation;\\
   quality check \&\\
   inferred-gap flags (\ref{rule:replay})};

\node[subbox,draw=pccvirtual!90] (a2) at (4.44,4.68)
  {\textbf{\textcolor{pccvirtual}{2. Retarget Agent}}\\[2pt]
   \textbf{Sandbox} tool synthesis\\
   (unit test + review);\\
   per-object 3D twins;\\
   retarget comparison\\
   \& \texttt{RobotReference}};

\node[subbox,draw=pccvirtual!75!black] (a3) at (7.50,4.68)
  {\textbf{\textcolor{pccvirtual!80!black}{3. Mimic Agent}}\\[2pt]
   Matched-budget runs\\
   (PPO, SuperMimic,\\
   MPC); chained\\
   multi-stage rollout\\
   \& stage drop-off};

\node[subbox,draw=pccrobot!90] (a4) at (10.56,4.68)
  {\textbf{\textcolor{pccrobot}{4. Diagnosis Agent}}\\[2pt]
   CyberPhysics-Diag;\\
   competing causal\\
   hypotheses (e.g.\ stage\\
   handoff-state shift);\\
   controlled ablations};

\node[subbox,draw=pccink!85] (a5) at (13.62,4.68)
  {\textbf{\textcolor{pccink}{5. Audit Agent}}\\[2pt]
   Independent protocol\\
   \& fairness audit;\\
   \textbf{rejects invalid arms}\\
   (e.g.\ unequal budget)\\
   before promotion};

\draw[draw=pccink!70,line width=.65pt] (7.50,6.92) -- (7.50,6.44);
\draw[draw=pccink!70,line width=.65pt] (1.38,6.44) -- (13.62,6.44);
\foreach \n in {a1,a2,a3,a4,a5}{
  \draw[flow,draw=pccink!75] (\n.north |- 0,6.44) -- (\n.north);
}
\draw[flow] (a1.east) -- (a2.west);
\draw[flow] (a2.east) -- (a3.west);
\draw[flow] (a3.east) -- (a4.west);
\draw[flow] (a4.east) -- (a5.west);
\draw[feedback,draw=pccrobot] ([xshift=-0.18cm]a5.south) -- (13.44,3.04) -- (10.56,3.04) -- (a4.south);
\node[font=\scriptsize\sffamily,fill=white,inner sep=1.5pt,text=pccrobot] at (12.02,3.04) {send back if invalid};

\node[membox,text width=8.70cm,minimum height=1.82cm] (mem) at (4.50,1.16)
  {\textbf{\footnotesize CyberMemory}\enspace\textcolor{pccevidence!85!black}{(shared lineage-tracked Experience Memory)}\\[3pt]
   \setlength{\tabcolsep}{4pt}\begin{tabular}{@{}>{\raggedright\arraybackslash}p{2.62cm}>{\raggedright\arraybackslash}p{2.62cm}>{\raggedright\arraybackslash}p{2.62cm}@{}}
   \textbf{Capabilities} & \textbf{Findings} & \textbf{Failures}\\
   Registered sandbox-tested modules \& tools & Audited causal attributions \& specs & Rejected hypotheses \& audit returns
   \end{tabular}};

\node[gatebox,draw=pccvirtual!85,fill=pccvirtual!5,text width=5.14cm,minimum height=0.80cm] (adm) at (12.24,1.67)
  {\textbf{Control Plane Admission (\ref{rule:safety})}: typed \texttt{WorkflowGraph} DAG; local safety at cell boundary};

\node[gatebox,draw=pccrobot,fill=pccrobot!4,densely dashed,text width=5.14cm,minimum height=0.80cm] (fw) at (12.24,0.64)
  {\textbf{\textcolor{pccrobot}{Firewall $\times$ CyberPhysics-Eval (\ref{rule:independence})}}: frozen checkpoint only; zero scorer write / split read};

\draw[draw=pccevidence!80,line width=.65pt] (1.38,2.62) -- (7.50,2.62);
\foreach \n in {a1,a2,a3}{
  \draw[flow,draw=pccevidence!80] (\n.south) -- (\n.south |- 0,2.62);
}
\draw[flow,draw=pccevidence!85] (4.50,2.62) -- (mem.north);
\draw[flow,draw=pccink!75] ([xshift=0.18cm]a5.south) -- (13.80,2.38) -| (adm.north);
\draw[feedback,draw=pccevidence!90!black] (mem.west) -- ++(-0.34,0) |- (lead.west);
\node[font=\scriptsize\sffamily,text=pccevidence!90!black,fill=white,inner sep=1.2pt,rotate=90] at (-0.18,4.68) {reuse across campaigns};
\end{tikzpicture}
\caption{Multi-agent architecture of CyberAgent. A lead orchestrator coordinates five specialized sub-agents (\textbf{Data}, \textbf{Retarget}, \textbf{Mimic}, \textbf{Diagnosis}, and \textbf{Audit}) over a shared lineage-tracked \textbf{CyberMemory} storing Capabilities, Findings, and Failures. Invalid attributions are sent back by the Audit Agent before promotion, while CyberPhysics-Eval remains isolated behind a permission firewall.}
\label{fig:cyberagent-arch}
\end{figure}
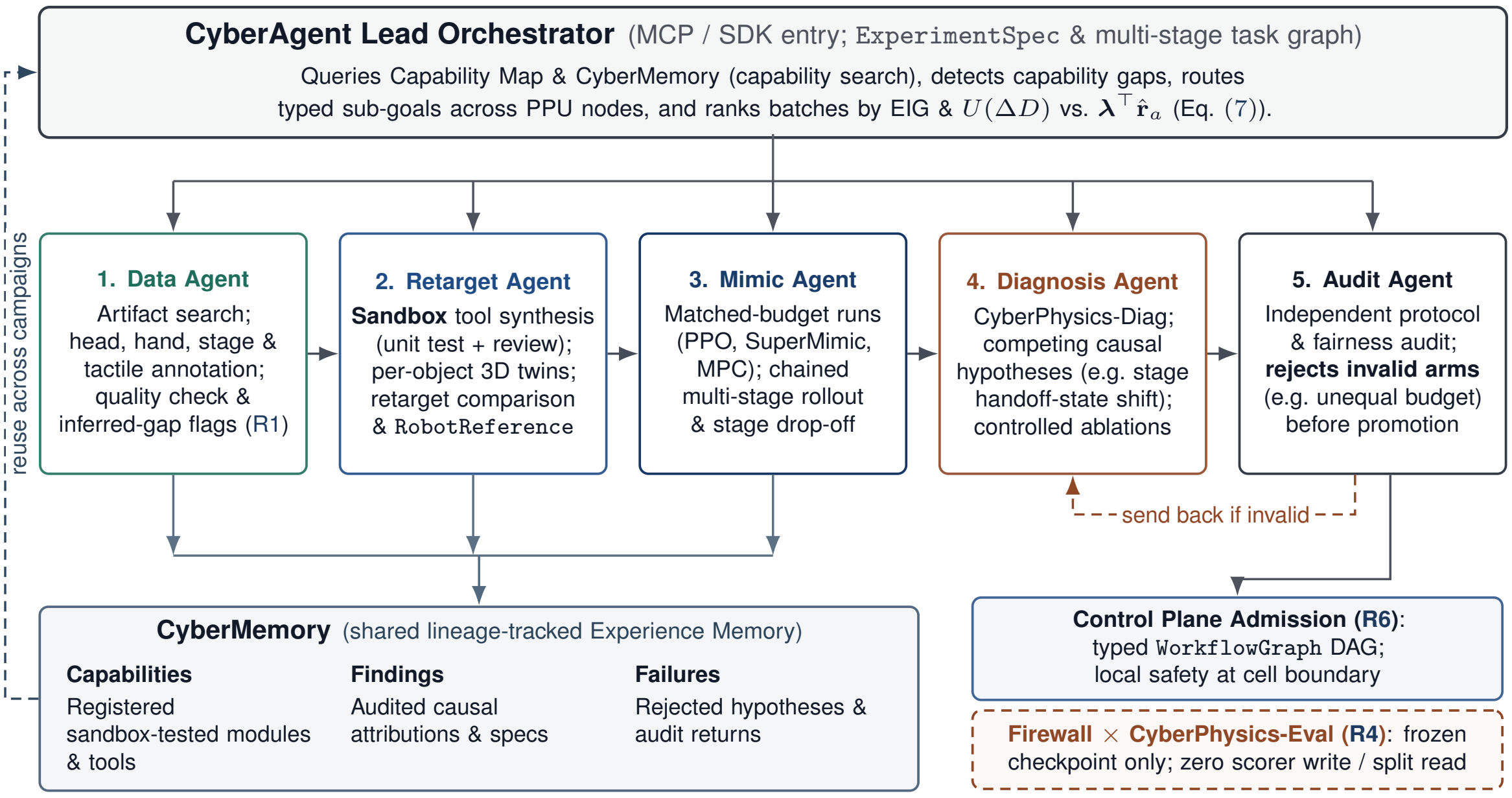

CyberAgent selects both the next experiment and the software modules that execute it through a lead orchestrator and five specialized sub-agents sharing a persistent \textbf{CyberMemory} (Figure~\ref{fig:cyberagent-arch}). Accessible through an MCP or SDK interface, the lead orchestrator parses a declarative \texttt{ExperimentSpec} and multi-stage task graph, queries the Capability Map and CyberMemory (\texttt{capability\_search}), detects capability gaps, and maintains campaign state $\mathcal S_t^{\rm ag}=(\mathcal D_t^{\rm dev},\mathcal H_t,\mathcal R_{\rm mod},\mathbf B_t,\{\mathcal M_i\})$ over development cases, tested hypotheses, admitted modules, remaining budgets, and node manifests.

\paragraph{Five specialized sub-agents and sandbox capability synthesis.}
\begin{enumerate}[leftmargin=1.6em,itemsep=1pt,topsep=2pt]
 \item \textbf{Data Agent (CyberScribe / CyberData).} Searches eligible \texttt{HumanEpisode} archives (\texttt{artifact\_search}), runs head, hand, stage, and 200~Hz tactile annotation, and executes \texttt{quality\_check}. Repaired or occluded intervals are explicitly flagged as \emph{inferred} rather than directly observed (\ref{rule:replay}, \ref{rule:lineage}).
 \item \textbf{Retarget Agent (CyberScribe / Real2Sim).} When \texttt{capability\_search} exposes a capability gap (such as per-object 3D digital-twin reconstruction), the Retarget Agent writes and tests a candidate tool inside an isolated \textbf{Sandbox} (unit tests followed by independent review) before calling \texttt{register\_capability}. It spawns per-object reconstruction workers, compares retargeting methods (kinematic, inverse-kinematics, and trajectory optimization), and emits verified \texttt{RobotReference} trajectories via simulator replay (Table~\ref{tab:cyberagent-modules}).
 \item \textbf{Mimic Agent (CyberMimic).} Submits matched-budget comparisons across policy learners (e.g., PPO, SuperMimic, and sampling MPC), chains per-stage policies end-to-end without intermediate resets, and logs stage-by-stage rollout drop-off across Virtual PPU backends.
 \item \textbf{Diagnosis Agent (CyberPhysics-Diag).} Performs counterfactual root-cause attribution across chained stages, formulates competing causal hypotheses---such as an undertrained policy, a reference error, or a \emph{handoff-state shift} in which identical actions yield different landing poses between consecutive stages---and schedules equal-budget targeted ablations ranked by expected information gain and marginal data utility against setup and execution cost (Equation~\eqref{eq:hybrid}).
 \item \textbf{Audit Agent (independent protocol and governance gate).} Audits experimental validity before any finding, capability, or checkpoint is promoted to CyberMemory. If comparison arms violate fairness or protocol rules---for example, unequal training iterations or leaked evaluation splits---the Audit Agent marks the attribution invalid and sends it back for matched-budget reruns. Every accepted update keeps its parent hashes, budget cap, stopping rule, and rollback target, while negative results remain logged with their tested conditions.
\end{enumerate}

\begin{table}[tbp]
\centering
\caption{CyberAgent modular capability registry and sub-agent action space across five functional layers.}
\label{tab:cyberagent-modules}
\small
\setlength{\tabcolsep}{4pt}
\begin{tabular}{@{}>{\raggedright\arraybackslash}p{.17\linewidth}
                >{\raggedright\arraybackslash}p{.25\linewidth}
                >{\raggedright\arraybackslash}p{.29\linewidth}
                >{\raggedright\arraybackslash}p{.23\linewidth}@{}}
\toprule
\rowcolor{TableHeadBg}\tabhead{Layer (owner)} & \tabhead{Admitted / sandboxed modules} & \tabhead{Triggering diagnostic signal} & \tabhead{Audit \& promotion gate} \\
\midrule
1. Data \& perception (Data Agent) & Stereo DPoser-X / WiLoR, SAM~2 + FoundationPose, quality repair & High $\varepsilon_{\rm observation}$, occlusion dropout, or oracle-state gap & Reprojection residual, \texttt{quality\_check}, inferred-gap flag \\
2. Tactile-semantic annotation (Data Agent) & Visual-only vs.\ 200~Hz CyberGlove-fused CyberScribe segmentation & Boundary jitter or elevated revisited intervals in $\mathcal G_{\rm sem}$ & Contact-event F1 \& timing check (E2) \\
3. Real2Sim \& retargeting (Retarget Agent) & Sandbox object recon, kinematic / IK / contact-semantic + tendon QP & Capability gap, low Fast Gate yield, or grasp-fingerprint drift & Sandbox unit test, verifier review, Fast Gate (E3) \\
4. Policy \& world model (Mimic Agent) & Imitation, semantic amplification (Eq.~\eqref{eq:sem-amp}), PPO / MPC, CyberWM R2S2R & Cross-solver Sim2Sim divergence, chained drop-off, or high $\sigma_{\rm epi}$ & Matched-budget Sim2Sim \& dev $S_{\rm valid}$ check (E4--E6) \\
5. Attribution \& physical trials (Diagnosis + Audit) & Counterfactual ablations, handoff-state retraining, targeted Robotic PPU trials & High sensitivity $s_i$ (Eq.~\eqref{eq:sensitivity}), handoff shift, or real--sim gap & Audit Agent fairness check, dev $L_{\rm phys}$ \& cell gate (E7--E8) \\
\bottomrule
\end{tabular}
\end{table}

\paragraph{A five-step experiment on a chained stage failure.}
Consider a development campaign in which individual craft stages succeed in isolation but end-to-end execution stalls at tier seating or gluing. CyberAgent executes a bounded five-step recursive self-improvement cycle:
\begin{enumerate}[leftmargin=1.6em,itemsep=1pt,topsep=2pt]
 \item \textbf{Diagnose.} The Diagnosis Agent aligns stage drop-off, seating depth, stand force if measured, and glove activity across rollouts to separate perception error, contact mismatch, and stage handoff-state shift.
 \item \textbf{Compose.} Keeping the starting checkpoint fixed, the lead orchestrator dispatches equal-budget ablation arms (testing extra training, reference repair, and handoff-state initialization) and synthesizes any missing helper module inside the Retarget Agent sandbox.
 \item \textbf{Execute.} The Control Plane admits the typed \texttt{WorkflowGraph} and charges each PPU node to its resource ledger; for physical trials, the local cell driver enforces force, tendon, and tool limits (\ref{rule:safety}).
 \item \textbf{Audit and verify.} The Audit Agent checks matched budgets, provenance, and split isolation before accepting attribution; any unequal-budget arm is sent back. Policies entering hardware follow cross-backend rehearsal, unpowered shadow checks, and local authorization, while independent qualification receives a frozen checkpoint through CyberPhysics-Eval (\ref{rule:independence}).
 \item \textbf{Refine and register.} Confirmed findings, rejected hypotheses, and sandbox-verified capabilities are written into \textbf{CyberMemory}, enabling subsequent campaigns---such as transferring the workflow onto a new tendon-driven CyberDex hand---to reuse verified tools immediately rather than rebuilding from scratch.
\end{enumerate}
\begin{figure}[t]
\centering
\input{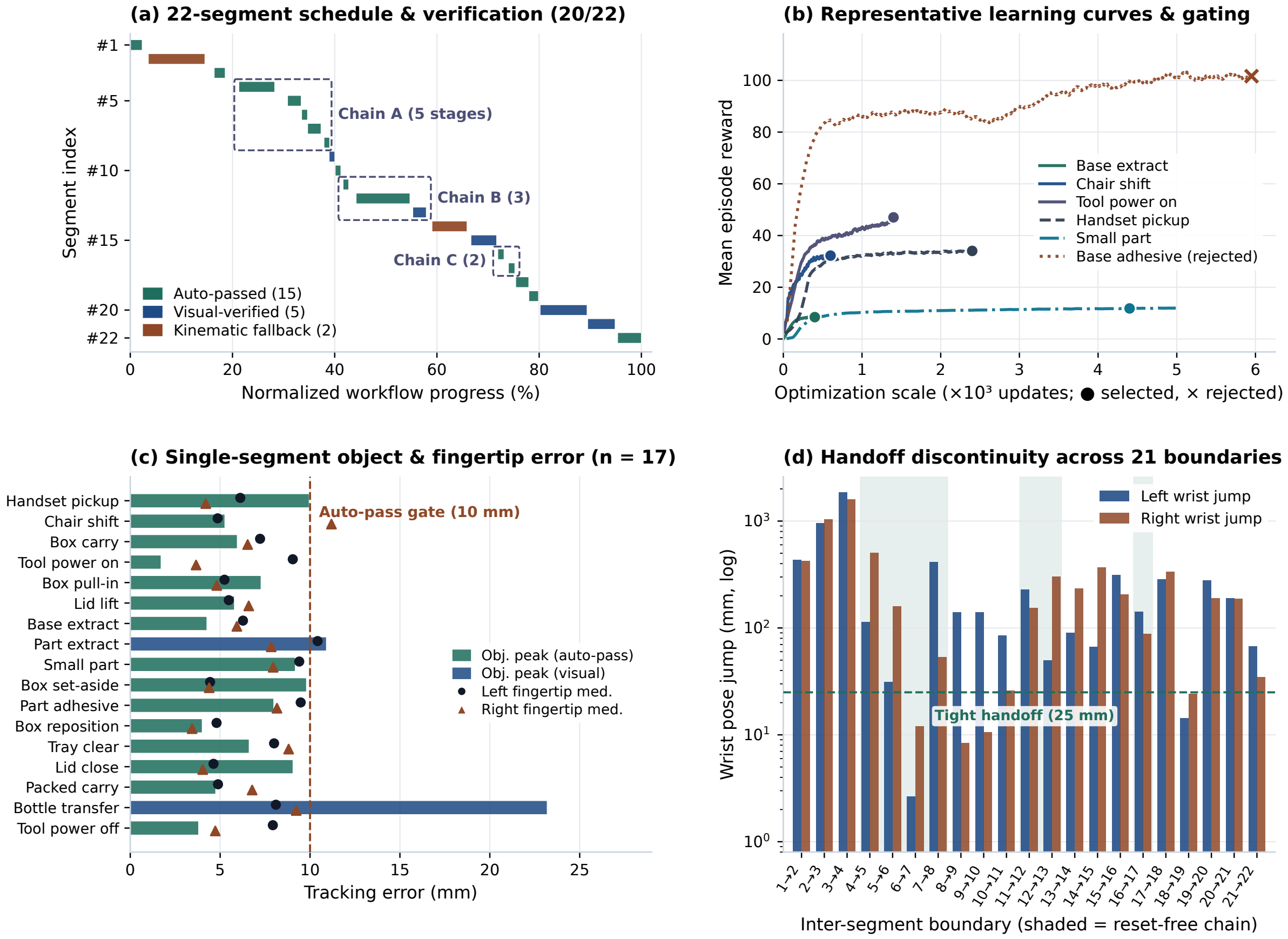}
\caption{CyberAgent orchestration audit across a 22-segment bimanual workflow: (a)~normalized schedule showing 20/22 verified policies (15 auto-passed, 5 visually verified, 2 fallbacks) and three reset-free chains; (b)~representative learning curves and checkpoint gating across optimization updates; (c)~per-segment object peak vs.\ bilateral fingertip error ($n=17$); (d)~wrist pose jumps across 21 inter-segment boundaries isolating handoff repair targets.}
\label{fig:cyberagent-workflow-demo}
\end{figure}

Figure~\ref{fig:cyberagent-workflow-demo} audits this loop across a 22-segment bimanual workflow via four coupled views that directly drive CyberAgent scheduling:
\begin{itemize}[leftmargin=1.5em,itemsep=1pt,topsep=2pt]
 \item \textbf{(a)~Workflow schedule \& chaining.} Twenty of 22 segments pass verification (15 auto-passed under 10~mm, 5 visually verified), forming three reset-free chains (5, 3, and 2 stages), while 2 hard-contact segments fall back kinematically to Diagnosis.
 \item \textbf{(b)~Learning curves \& gating.} Routine transfers (\emph{Base extract}, \emph{Chair shift}) clear gating early (circles), whereas high reward still fails physical verification on \emph{Base adhesive} (cross), confirming that promotion must gate on physical tracking rather than reward alone.
 \item \textbf{(c)~Object vs.\ fingertip error ($n=17$).} Contrasting primary object peak against bilateral fingertip medians separates tight grasps (15 below 10~mm) from loose transport (\emph{Bottle transfer}), locating residual error at the object or fingers.
 \item \textbf{(d)~Inter-segment handoff jumps (21 seams).} Reset-free chains succeed across low-jump seams near the 25~mm band (shaded), while $>10^2$~mm jumps pinpoint boundaries needing seam smoothing or bridge references.
\end{itemize}
E7 tests targeted calibration, and E8 tests whether this selection improves recovery per robot-hour (H3 and H4).

\paragraph{Community experiments through the adapter contracts.}
Contributors in the community testing a new policy supply a \texttt{PolicyAdapter} with its observation channels, control rate, and output commands, request the same eligible tier-recovery references, and compare the new checkpoint against the baseline under matched initial conditions, contact model, cell limits, and resource caps. To test a new simulator, they hold the policy adapter fixed and replace the \texttt{SimulatorAdapter}; the returned trace includes effective solver settings and the measurements needed for $L_{\rm phys}$. The \texttt{CellDriverAdapter} returns measured events under the site's own motion authority. Each substitution changes one link in an experiment that anyone in the community can reconstruct from its workload and artifact hashes (Table~\ref{tab:cyberstudio-sdk}).

\paragraph{Counterfactual attribution and governance isolation.}
CyberPhysics-Diag tests one change at a time on pinned initial states, checkpoints, and seeds. Parameter sweeps probe local sensitivity $s_i$ to friction or clearance (Equation~\eqref{eq:sensitivity} in Appendix~\ref{sec:formal-frontier}), replacing visual estimates with reference states isolates perception error, and changing only the integrator or step size isolates numerical sensitivity. CyberAgent uses $s_i$ and its uncertainty interval to rank follow-up measurements while keeping competing explanations attached whenever multiple parameters produce similar effects. The local cell controller enforces motion limits (Equation~\eqref{eq:control-admissibility}), and the evaluation service controls the scorer and sealed case partitions so composition and rollback rely exclusively on CyberPhysics-Diag development cases (\ref{rule:independence}, \ref{rule:safety}).

\subsection{Experience memory: multimodal indexing, cross-task retrieval, and lineage}
\label{sec:memory}
Experience Memory links a case's source interval, reconstructed twin, generated variations, physical trials, and resulting checkpoints. Two indices serve different queries.
\begin{itemize}[leftmargin=1.5em,itemsep=1pt,topsep=2pt]
 \item \textbf{Contract and lineage.} The session ID, source family, embodiment, calibration hash, modality mask, split, and permitted use identify which records a workload can read. Related clips and virtual variations retain their common source (\ref{rule:replay}, \ref{rule:lineage}).
 \item \textbf{Task and contact.} CyberScribe subtask graphs, local object geometry, contact-phase sequences (Equation~\eqref{eq:contact-semantic-encoder}), and baseline-relative glove signatures identify interactions that may transfer to a new part.
\end{itemize}

\begin{figure}[t]
\centering
\input{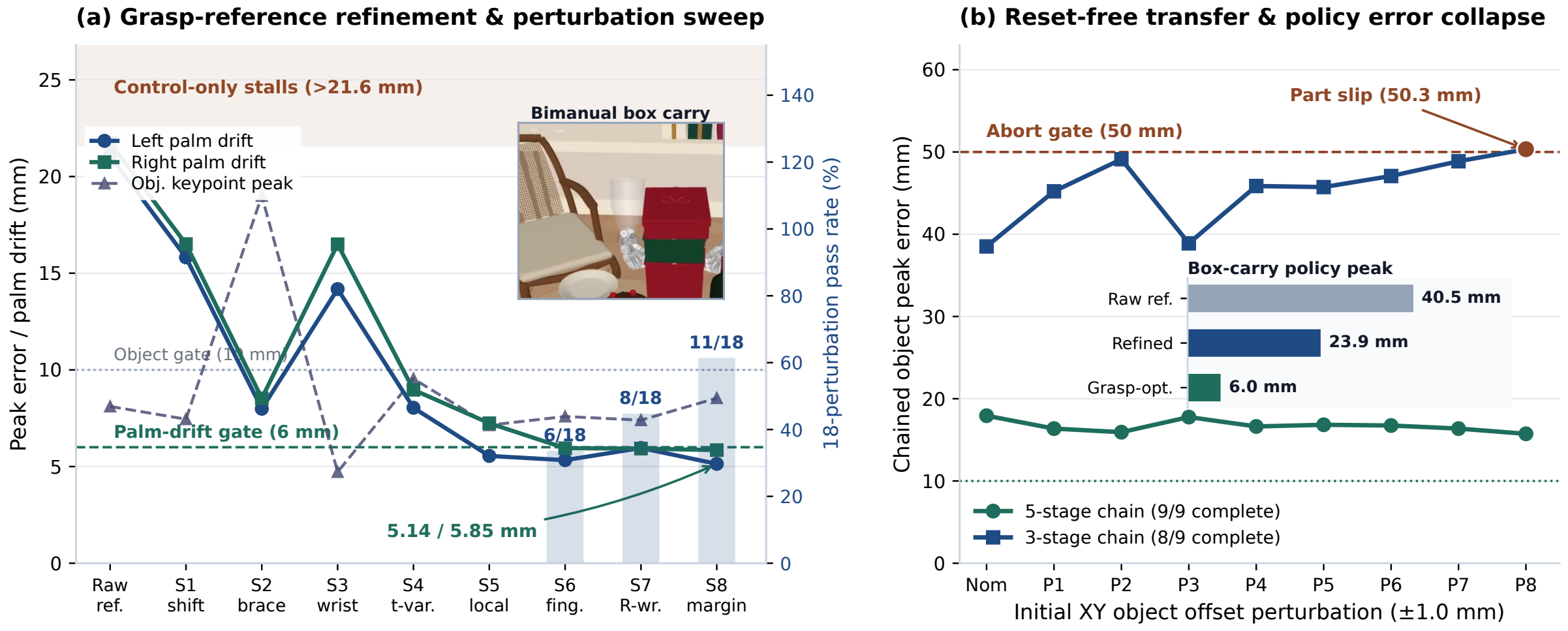}
\caption{Reference-first grasp refinement and reset-free transfer on dual dexterous hands: (a)~staged grasp-reference refinement on bimanual box carry (inset) lowers peak palm drift from 21.74~mm to 5.14/5.85~mm within the 6.0~mm gate while lifting 18-perturbation mass/friction pass rate from 6/18 to 11/18, whereas control-only tuning stalls above 21.6~mm; (b)~reset-free multi-stage replay under $\pm 1.0$~mm initial XY object offsets completes 9/9 on the 5-stage chain and 8/9 on the 3-stage chain, while grasp-searched references cut box-carry policy peak error from 40.5~mm to 6.0~mm (inset).}
\label{fig:real2sim-cyberdex-demo}
\end{figure}

\paragraph{Two-stage cross-task retrieval.}
For a new craft kit, a query might request recoveries in which a hand steadies a wooden part while easing it off an obstruction. Memory first filters by purpose, split, lineage, embodiment, and the calibration required by the query. It ranks eligible records by subtask overlap, contact sequence, and geometry. The result contains \texttt{ArtifactRef} handles to specific intervals with their source types and masks. A downstream learner can thus reuse refined grasp references across perturbations and chained stages (Figure~\ref{fig:real2sim-cyberdex-demo}).

\paragraph{Outcome stratification and cascade invalidation.}
An eligible attempt that fails to seat the tier under valid test conditions provides a policy training example. A loose fixture or disconnected sensor calls for a cell check. A safety abort enters the safety and cost ledgers and is excluded from the policy training view. Each record retains its terminal state and associated cost. If a participant withdraws a recording or a calibration is invalidated, traversing the recorded parent links identifies the affected twins, training views, and checkpoints for quarantine. E9 tests H5 by comparing task-local memory, unfiltered replay, and this indexed retrieval on the additional robot-hours required to reach a common recovery threshold on later tasks.

\section{Scaling Laws and Measurement}
\label{sec:scaling}

\subsection{Resource axes and response surfaces}
RQ3 compares resource allocations at a common capability threshold. Rather than collapsing heterogeneous physical compute into a single sample count, CyberStudio tracks an effective four-axis resource vector separating human coverage, modeled coverage, physical trials, and training compute:
\begin{equation}
 \mathbf n=(n_H,n_V,n_R,n_G),
 \label{eq:resources}
\end{equation}
where $n_H$ counts eligible unique human sessions under a declared diversity and quality protocol, $n_V$ counts qualifying scenarios under a fixed simulator and sampling design, $n_R$ counts usable robot episodes or blocked episode groups that are independent by design, and $n_G$ measures training GPU-hours on a fixed hardware class. Each effective count is reported alongside its correlated cluster sizes and raw total, while simulation GPU-hours are tracked separately from $n_G$ in the cost ledger. Appendix~\ref{sec:formal-scaling} specifies the candidate additive power-law response surface $L_{\mathcal T}(\mathbf n)$ (Equation~\eqref{eq:scaling}) and model-selection protocol comparing monotone, saturation, and interaction alternatives with parameter uncertainty and out-of-budget prediction error.

\subsection{Wearable acquisition capacity and evidence yield}
\label{sec:wearable-scaling}
\begin{figure}[t]
\centering
\input{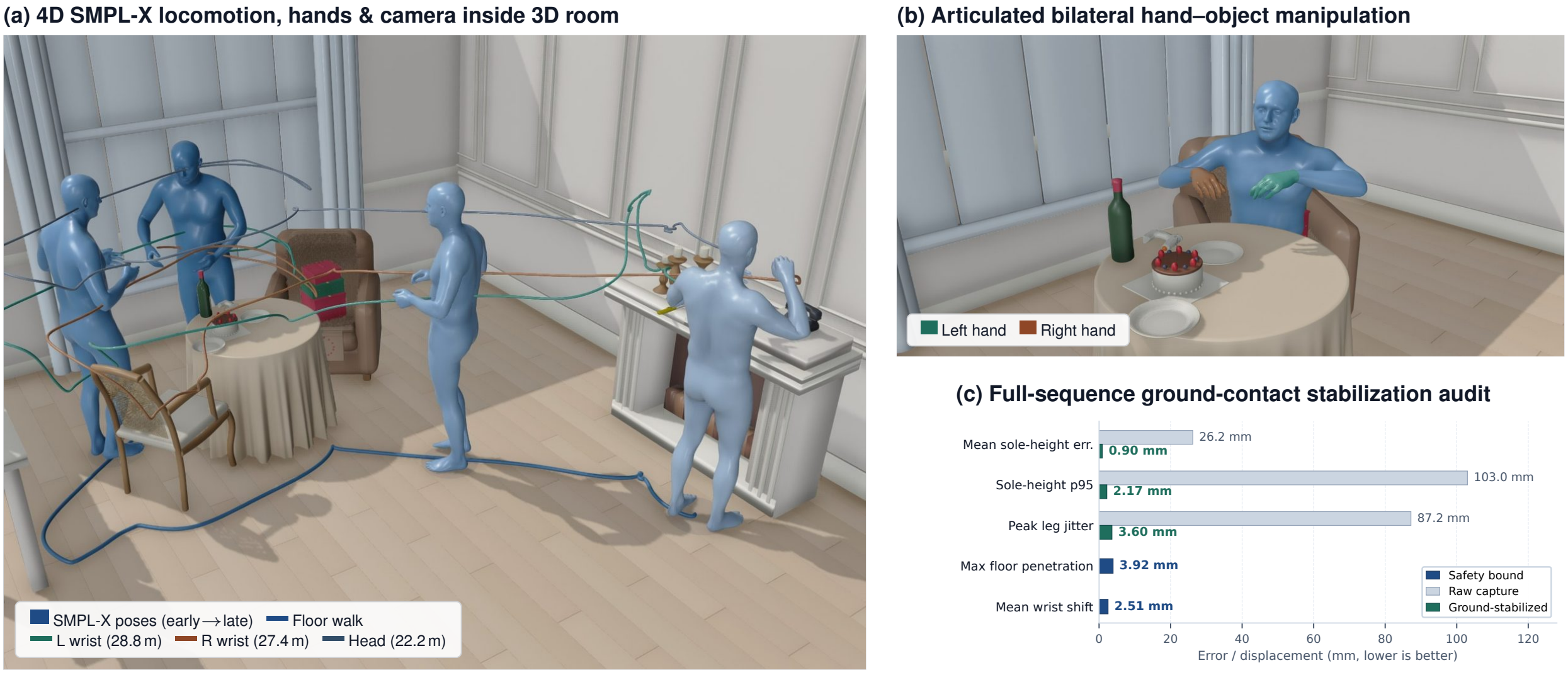}
\caption{Continuous 4D wearable Human PPU trajectory reconstruction and stabilization audit supporting Sections~\ref{sec:wearable-scaling}--\ref{sec:data-value-saturation}. (a)~World-anchored SMPL-X walking and manipulation keyframes grounded inside the reconstructed 3D indoor room ($2.9~\mathrm{m}\times 3.6~\mathrm{m}$ workspace, 14.9~m pelvis path), paired with floor locomotion, left/right wrist (28.8~m / 27.4~m), and egocentric head-camera (22.2~m) trajectories. (b)~Close-up PBR view of articulated bilateral hands (teal left, bronze-rust right) manipulating tabletop objects in the same calibrated world frame. (c)~Full-sequence ground-contact stabilization audit, cutting mean sole-height discrepancy from 26.2~mm to 0.90~mm (p95: $103.0\to 2.17$~mm) and peak leg jitter from 87.2~mm to 3.60~mm while keeping floor penetration below 3.92~mm and mean wrist shift at 2.51~mm.}
\label{fig:wearable-multitask-demo}
\end{figure}

For $N$ active, consented CyberGlove sets recording $h$ hours per day over $d$ days at quality-pass fraction $\eta_q$, eligible human capture capacity scales as $\mathrm{Hours}_{\rm elig}=Nhd\,\eta_q$ (Equation~\eqref{eq:glove-capacity} in Appendix~\ref{sec:formal-scaling}). In bimanual capture, both glove streams contribute the shared session duration once, while device-hours separately record hardware load and replay adds processing cost without creating new sessions. Figure~\ref{fig:wearable-multitask-demo} illustrates a continuous wearable Human PPU capture reconstructing whole-body SMPL-X meshes, articulated bilateral hands, and world-anchored egocentric camera motion across a multi-station workspace, audited for ground-contact stability before entering training views. Along the human axis of H8, E12 fits held-out capability against normalized experience volume ($x_{\rm vol}$), regime diversity ($x_{\rm div}$), and independent E2 contact-event quality ($x_{\rm con}$) under a fixed learner and compute budget (Equation~\eqref{eq:wearable-scaling} in Appendix~\ref{sec:formal-scaling}), testing power-law scaling against additive, saturation, and interaction alternatives.

\subsection{Data marginal value, diversity reallocation, and false-saturation audit}
\label{sec:data-value-saturation}

Repeated demonstrations and new object or environment regimes yield sharply different returns at the same collection budget \citep{lin2024datascaling}. Fixing regime definitions before collection, CyberStudio summarizes regime coverage by the effective number of represented regimes $D_{\rm eff}$ (exponential Shannon entropy over regime shares; Equation~\eqref{eq:deff} in Appendix~\ref{sec:formal-scaling}). To decide whether the next acquisition budget should deepen existing regimes or broaden coverage, CyberPhysics-Diag compares two matched additions to the same starting dataset under fixed learner, compute, and evaluation rules: repeat collection yields cost-normalized score gain $R_n$, diversity expansion yields $R_D$, and general marginal data utility is scored as $U(\Delta D)$ (Equation~\eqref{eq:data-utility} in Appendix~\ref{sec:formal-scaling}). Uncertainty intervals resample independent source groups with their derived clips and virtual variants intact. Cheaper screening tiers (frozen-encoder probes and short policy updates) direct collection only after verifying rank agreement with closed-loop execution on development data.

Whenever a scaling curve appears flat, CyberStudio executes a five-check false-saturation audit before concluding that data supply is exhausted: (i) add underrepresented regimes to separate true coverage saturation from repetitive sampling; (ii) scale model capacity or optimization steps to rule out learner underfitting; (iii) collect independent physical measurements to detect simulator error ceilings; (iv) introduce harder exam slices to rule out evaluation-metric saturation; and (v) verify reference action feasibility to rule out retargeting bottlenecks.

\subsection{Complementarity, throughput, and cost}
Let $U$ increase with held-out physical capability. A finite factorial contrast measures complementarity between resource axes $i$ and $j$ around a baseline mix $\mathbf n$:
\begin{equation}
 I_{ij}=U(\mathbf n+\delta_i\mathbf e_i+\delta_j\mathbf e_j)
       -U(\mathbf n+\delta_i\mathbf e_i)
       -U(\mathbf n+\delta_j\mathbf e_j)+U(\mathbf n).
 \label{eq:interaction}
\end{equation}
A positive $I_{ij}$ indicates complementarity on the chosen utility scale over the tested interval; a negative value indicates substitution or interference. The factorial contrast holds the remaining axes fixed, whereas equal-cost portfolio comparisons trade one resource class for another under an identical total ledger budget. E12 estimates $I_{ij}$ and compares equal-cost single-source and mixed portfolios under H8.

Throughput reporting covers valid robot trials per cell-hour and per calendar hour, supervision minutes per valid trial (the primary endpoint of E11 under H7), reset latency, and invalid-run fraction, paired with domain coverage and quality metrics for Human and Virtual PPUs. At the campaign level, total spend $C_{\mathcal S}(t)$ sums compute, labor, capital depreciation, and operations (including maintenance, resets, consumables, and aborted runs), and first scheduled qualification time $T_{\mathcal S}^\star$ records the earliest look at which the lower confidence bound $\underline U_{\mathcal S}(t)$ clears the predeclared threshold $u_\star$ under all safety gates (Equations~\eqref{eq:cost}--\eqref{eq:threshold} in Appendix~\ref{sec:formal-scaling}). Equation~\eqref{eq:e10-time} binds $T_{\mathcal S}^\star$ to independent hardware confirmation and the common campaign horizon $H$.

\section{Experimental Framework}
\label{sec:experiments}

Table~\ref{tab:research-traceability} links the twelve comparisons to their hypotheses and endpoints. E1 qualifies CyberGlove for H2. E10 is the primary test of H6. Appendix~\ref{sec:protocol-details} gives the full protocols.

\begin{table}[!htbp]
\centering
\caption{Research questions, hypotheses, the twelve controlled comparisons, and their primary endpoints. Hyp.: hypothesis; Prereq.: prerequisite. Appendix~\ref{sec:module-experiments} lists the factors held fixed and the secondary measures.}
\label{tab:research-traceability}
\small
\renewcommand{\arraystretch}{1.12}
\begin{tabular}{@{}>{\raggedright\arraybackslash}p{.05\linewidth}
                    >{\raggedright\arraybackslash}p{.08\linewidth}
                    >{\raggedright\arraybackslash}p{.44\linewidth}
                    >{\raggedright\arraybackslash}p{.35\linewidth}@{}}
\toprule
\rowcolor{TableHeadBg}\tabhead{ID} & \tabhead{Hyp.} & \tabhead{Arms} & \tabhead{Primary endpoint} \\
\midrule
\tabgroup{4}{RQ1. Evidence and transfer}
E1 & Prereq.\ (H2) & CyberGlove qualification: signal audit; mounting study on a rigid backing, a human hand, and CyberDex & Channel detection F1; onset and offset error \\
E2 & H2 & Five tactile representations, from no tactile input to the contact-semantic objective & Contact-event precision, recall, F1; timing error \\
E3 & H2 & Kinematic-only (landmark, feature), raw-tactile, contact-semantic, and contact-semantic tendon-aware retargeting & Fraction of eligible segments with an executable reference; after hardware qualification, held-out CyberDex recovery \\
E4 & H1 & Task-local robot data; plus human replay; compute-matched repeat sampling & Held-out CyberDex recovery at matched robot-hours and training compute \\
E5 & H1 & Task-local robot data; plus targeted virtual rollouts; plus untargeted rollouts; update-matched control & Held-out CyberDex recovery at matched robot-hours and training compute \\
E6 & H1 & Robot-only refinement; human-derived imitation, targeted virtual refinement, and physical post-training; same without the virtual stage & Held-out recovery within time and force limits at matched budgets \\
\addlinespace
\tabgroup{4}{RQ2. Orchestration}
E7 & H3 & Residual- or information-guided versus stratified random calibration trials & Held-out transition prediction error \\
E8 & H4 & CyberAgent selection of robot trials; fixed expert schedule; stratified-random schedule & Held-out capability gain per allocated robot-hour \\
E9 & H5 & Shared memory; task-local memory; shared replay without relevance filtering & Additional robot-hours of physical data to threshold \\
\addlinespace
\tabgroup{4}{RQ3. Scaling and economics}
E10 & H6 & Evidence-driven workload selection versus a fixed allocation & Time to first qualification with confirmation by the horizon; horizon otherwise \\
E11 & H7 & Planned robot-cell counts from one cell upward, with automated reset and a shared fixture protocol & Supervision minutes per valid trial versus cell count, against a declared scaling margin \\
E12 & H8 & Factorial human, virtual, and robotic levels; equal-cost mixed and single-source portfolios & Interaction contrasts, Equation~\eqref{eq:interaction}; mixed versus best single-source capability at equal ledger cost \\
\bottomrule
\end{tabular}
\end{table}

\subsection{Benchmark and evidence partitions}
The benchmark follows one craft kit from its folded box to a finished Christmas tree. The hand opens the box and sorts the parts, seats blocks and foliage tiers on a trunk dowel, then operates the glue gun and heat gun to attach the decorations. Each stage changes the initial conditions for the next. A tilted block changes the approach to the next tier. A poorly seated tier shifts the target for the glue bead. The embodiment comparison records the fixtures, regrasp opportunities, and tool adaptations available to each hand (Table~\ref{tab:embodiment-comparison}).

The full-assembly score counts kits that pass all three stages among all kits assigned. The scorer checks the sorted parts against the kit inventory and the seated tiers against depth tolerances. After the tools return to their dock, the ornaments and star must remain in their specified positions through a prescribed dwell after release. Stage reports give both the number that reached the stage and the number that passed. A separate controlled task starts at the dowel collar with a prescribed grasp and pose offset. It tests recovery from a snag across kit variants at the same point in the assembly. E10 uses this recovery task for qualification. Equation~\eqref{eq:insertion-acceptance} gives its trial score $S$ for the utility in Equation~\eqref{eq:physical-utility}.

Development data support model fitting and diagnosis. Human records are grouped by the prespecified participant or session, virtual variants by their parent case, and robot runs by fixture and condition group. Qualification and confirmation each have their own reserved hardware groups (\ref{rule:independence}). The campaign fixes resource ceilings, decision margins, sample sizes, and the operating envelope before selection (Appendix~\ref{sec:protocol-reporting}).

\subsection{Primary experiment E10: time to confirmed qualification}
\label{sec:e10}

E10 randomizes matched campaign blocks to evidence-driven selection or a fixed schedule. Both arms begin with the same checkpoint, eligible jobs, resource ceilings, and local safety limits. The campaign clock starts at release and includes queues, setup, resets, and development work. Both arms check the same recovery threshold at the same scheduled looks. At the first qualifying look, the evaluator freezes the checkpoint and tests it once on the reserved confirmation hardware groups. Only development and diagnostic observations enter the next workload decision.

For a campaign on schedule $\mathcal S$, let $H$ be the common preregistered horizon and $T_{\mathcal S}^{\rm conf}$ the elapsed time to the independent verdict, with $+\infty$ if no verdict is reached. The primary analysis includes every assigned campaign:
\begin{equation}
 T_{\mathcal S}^{\rm E10} =
 \begin{cases}
 T_{\mathcal S}^\star & \text{if it is confirmed and } T_{\mathcal S}^{\rm conf}\leq H,\\
 H & \text{otherwise}.
 \end{cases}
 \label{eq:e10-time}
\end{equation}
Here $T_{\mathcal S}^\star$ is the first scheduled qualification time (Equation~\eqref{eq:threshold}). H6 predicts a lower mean $T_{\mathcal S}^{\rm E10}$ in the adaptive arm. Report elapsed time to verdict with pass/fail status and the share with no verdict by $H$. Report attainment and total spend by arm, including confirmation and unsuccessful campaigns (Appendix~\ref{sec:designs-rq3}).

\subsection{End-to-end physical acceptance}
\label{sec:hardware-acceptance}

Cell qualification establishes repeatable reset, sensing, timing, local stopping, and calibrated limits for the fixture and hand. Both arms receive the same distribution of kit families and starting conditions. Nominal approaches establish a reference rate. For E10, the independent evaluator scores each assigned recovery trial $i$ from its prescribed offset to flush seating under the frozen checkpoint and scorer:

\begin{equation}
 \begin{aligned}
 Y_i=\mathbf{1}\bigl\{&\text{tier seated by }t_{\max},\
       F_{i,\max}\leq F_{\lim},\
       \text{no grasp loss before completion},\\
       &\text{no thermal/safety abort or unplanned human intervention}\bigr\}.
 \end{aligned}
 \label{eq:insertion-acceptance}
\end{equation}
A calibrated depth measurement establishes flush seating. An independent tier pose trace tests whether the object stays in the grasp. Preregister the force statistic, filtering window, depth tolerance, and recovery condition mix. Protective stops and unplanned human assistance count as failures. Instrumentation defects follow the prespecified exclusion and rerun rules (Appendix~\ref{sec:protocol-reporting}). The first qualifying time receives credit only when the lower confidence bound on independent recovery success reaches the threshold within the horizon and the safety and coverage criteria hold. Appendix~\ref{sec:cyberhand-benchmark} specifies further transfer tasks.

\subsection{CyberPhysics measurement plane: Physical Interaction Case and Physics Exam}
\label{sec:cyberphysics-plane}

\begin{figure}[tbp]
\centering
\begin{tikzpicture}[pcc,x=1cm,y=1cm]
\tikzset{
  cpbox/.style={rounded corners=2.5pt,align=center,font=\scriptsize\sffamily,
    inner sep=3.2pt,minimum height=2.12cm,text width=2.44cm},
  cpsub/.style={rounded corners=2.5pt,align=center,font=\scriptsize\sffamily,
    inner sep=4pt,minimum height=2.24cm,text width=2.98cm},
  cptitle/.style={font=\footnotesize\sffamily\bfseries,anchor=west},
  cpfoot/.style={font=\scriptsize\sffamily,anchor=west}
}

\draw[rounded corners=3pt,draw=pccevidence!75,fill=pccevidence!4,line width=.65pt]
  (0.00,0.00) rectangle (3.62,9.04);
\node[cptitle,text=pccevidence!90!black] at (0.18,8.70) {Shared substrate};

\node[cpsub,draw=pccevidence,fill=white] (picase) at (1.81,6.84)
  {\textbf{Physical Interaction Case}\\[3pt]
   4D twin $\mathcal W_{\rm twin}$, contact\\
   fingerprints, 200~Hz tactile,\\
   4-tier param identifiability,\\
   source-family ID};

\node[cpsub,draw=pccevidence,fill=white] (trace) at (1.81,2.82)
  {\textbf{7-Layer Rollout Trace}\\[3pt]
   Observation, Action, Dynamics,\\
   Contact, Numerical (effective\\
   runtime params), Outcome,\\
   Provenance};

\node[font=\scriptsize\sffamily,align=center,text=pccevidence!85!black] at (1.81,0.74)
  {Experience Memory\\(immutable hashes \& masks)};

\draw[densely dotted,draw=pccink!45,line width=.7pt] (4.44,0.00) -- (4.44,9.04);
\node[rounded corners=2pt,draw=pccink!65,fill=white,font=\scriptsize\sffamily\bfseries,
      align=center,inner sep=3.5pt] (gate) at (4.44,4.52) {Split\\gate};

\draw[flow,draw=pccevidence!85!black] (picase.east) -- (3.92,6.84) |- (gate.west);
\draw[flow,draw=pccevidence!85!black] (trace.east) -- (3.92,2.82) |- (gate.west);

\draw[rounded corners=3pt,draw=pcchuman,fill=pcchuman!5,line width=.75pt]
  (5.26,5.06) rectangle (14.00,9.04);
\node[cptitle,text=pcchuman!90!black] at (5.44,8.72)
  {CyberPhysics-Diag \textnormal{\scriptsize(dev/diag splits; coupled to Learning)}};

\node[cpbox,draw=pcchuman!80,fill=white] (d1) at (6.76,7.06)
  {\textbf{1. Simulator Credibility}\\[3pt]
   Physics Exam, 5-term $\varepsilon_{\rm sim}$,\\
   masked residual $L_{\rm phys}$,\\
   effective-runtime audit};

\node[cpbox,draw=pcchuman!80,fill=white] (d2) at (9.63,7.06)
  {\textbf{2. Root-Cause Attribution}\\[3pt]
   Single-factor counterfactual\\
   sweeps ($s_i$), retarget /\\
   vision / solver ablations};

\node[cpbox,draw=pcchuman!80,fill=white] (d3) at (12.50,7.06)
  {\textbf{3. Marginal Data Value}\\[3pt]
   Effective diversity $D_{\rm eff}$,\\
   $R_n$ vs.\ $R_D$, $U(\Delta D)$,\\
   5-source saturation audit};

\node[cpfoot,text=pcchuman!90!black] at (5.44,5.36)
  {Feeds \textbf{CyberAgent} for workload ranking and algorithm composition.};

\draw[densely dashed,draw=pccrobot,line width=.9pt] (5.26,4.52) -- (14.00,4.52);
\node[fill=white,draw=pccrobot!75,rounded corners=2pt,font=\scriptsize\sffamily,
      text=pccrobot!90!black,inner xsep=4pt,inner ysep=2pt] at (9.63,4.52)
  {\textbf{Firewall:} no training feedback $\cdot$ no scorer write $\cdot$ no sealed-split read};

\draw[rounded corners=3pt,draw=pccink!85,fill=pccink!4,densely dashed,line width=.8pt]
  (5.26,0.00) rectangle (14.00,3.98);
\node[cptitle,text=pccink] at (5.44,3.66)
  {CyberPhysics-Eval \textnormal{\scriptsize(isolated; frozen checkpoints, sealed splits)}};

\node[cpbox,draw=pccink!75,fill=white] (e1) at (6.76,2.00)
  {\textbf{1. Hard Validity Gate}\\[3pt]
   $S_{\rm valid}$ rejects penetration,\\
   illegal impulses, divergence;\\
   path-agnostic valid passes};

\node[cpbox,draw=pccink!75,fill=white] (e2) at (9.63,2.00)
  {\textbf{2. Multi-Track Exams}\\[3pt]
   One real case $\to$ 5 tracks\\
   (Reason, Predict, Agent,\\
   Control, Learn); L1--L5};

\node[cpbox,draw=pccink!75,fill=white] (e3) at (12.50,2.00)
  {\textbf{3. Audit \& Certification}\\[3pt]
   5-stage item admission,\\
   4 tiers (Verified / Reprod.\ /\\
   Community / Private); E10};

\node[cpfoot,text=pccink] at (5.44,0.30)
  {Emits independent verdict $T_{\mathcal S}^{\rm conf}$ (Equation~\eqref{eq:e10-time}) and tier badges.};

\draw[flow,draw=pcchuman!90!black] (gate.north) -- (4.44,7.06) -- (5.26,7.06);
\node[tag,text=pcchuman!90!black,align=center] at (4.44,7.80) {dev / diag\\splits};

\draw[flow,draw=pccink] (gate.south) -- (4.44,2.00) -- (5.26,2.00);
\node[tag,text=pccink,align=center] at (4.44,1.22) {sealed /\\fresh splits};

\end{tikzpicture}
\caption{CyberPhysics dual-mode measurement plane. Shared Physical Interaction Cases and seven-layer traces route across a source-family split gate into CyberPhysics-Diag (coupled to CyberAgent on development splits) and permission-isolated CyberPhysics-Eval (frozen checkpoints on sealed splits).}
\label{fig:cyberphysics-plane}
\end{figure}
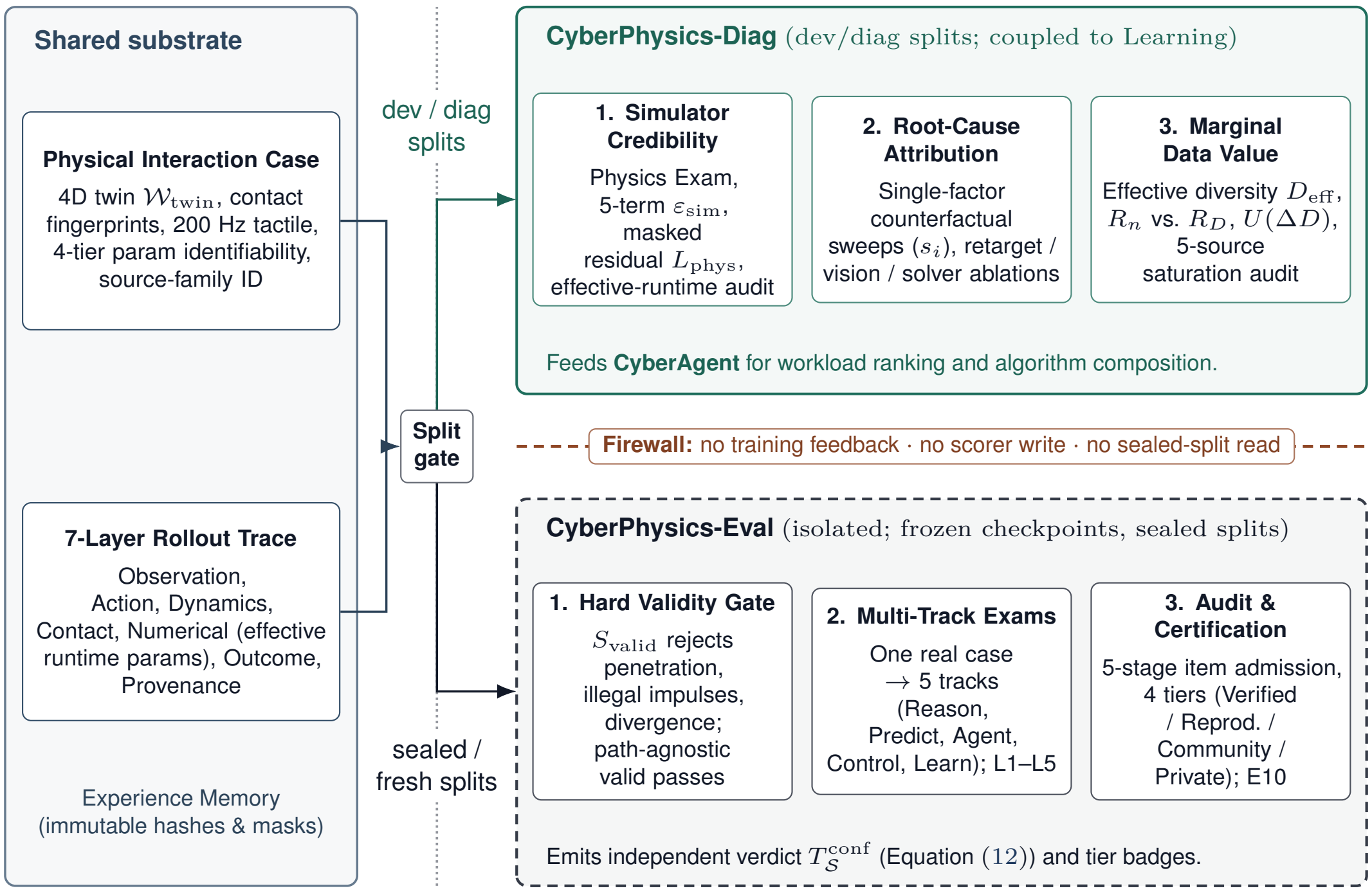

A stalled tier poses two questions. Did the simulator predict contact at the right depth and force? Did the policy recover on the stand? CyberPhysics-Diag answers the first with reference measurements from development cases and sends CyberAgent the next informative condition. CyberPhysics-Eval answers the second on sealed case families with a frozen policy and scorer. Both read Physical Interaction Cases and their seven-layer rollout traces from experience memory (Figure~\ref{fig:cyberphysics-plane}). Only the evaluator reads the confirmation set.

\paragraph{Three targets for the same interaction.}
The first measure scores the simulator by its residual $L_{\rm phys}$ against observed quantities (Equation~\eqref{eq:lphys}). The second measures how often a policy succeeds under the physical validity checks, $S_{\rm valid}$ (Equation~\eqref{eq:svalid}). The third, $U(\Delta D)$, measures the change in held-out score after learning from the additional data, divided by their cost (Equation~\eqref{eq:data-utility}). The case records which quantities were directly measured, identifiable under the model, weakly identifiable, or unknown (Section~\ref{sec:cyberretarget}). For a tier snag, a caliper reading supplies a bore diameter. A force peak on the stand could arise from several combinations of grasp angle and friction. The evaluator reports the range consistent with the available pose and load measurements.

\paragraph{Machine-verifiable Physical Interaction Cases.}
To keep Physical Interaction Cases reproducible across capture, simulation, robot trials, and evaluation, CyberStudio structures each case under a unified multi-part schema covering case specification, contact events, physical parameters, rollouts, skill phases, evaluation items, and provenance, checked by automated schema and cross-field validation. In the illustrative Christmas-tree tier snag case, this representation separates the competing hypotheses (collar snag versus fingertip slip), orders the six skill phases and expected contact transitions, tags physical parameters by identifiability (measured bore geometry and clearance, identifiable initial offset and tendon stiffness, and weakly identifiable surface friction), and binds diagnostic and held-out evaluation items across L1--L5 without counting synthetic or replayed records as new physical observations (Appendix~\ref{sec:workload-example}; \ref{rule:replay}).

\paragraph{Physics Exam and solver audit.}
The four reference interactions in Table~\ref{tab:physics-exam} test different parts of the dynamics. The run records the solver's effective settings. A wrong rebound time calls for checking the time step and contact response. A misplaced first contact calls for checking geometry, pose registration, and their uncertainty (Equation~\eqref{eq:sim-error-decomp}). E7 compares residual-guided and random calibration using the same held-out cases, observable channels, time windows, and weights. Report the residual on that common support alongside per-channel coverage and the number of eligible cases. A missing force trace leaves force error unscored. An empty mask leaves the case without a residual. Report both conditions even when the visible pose trajectory agrees closely.

\begin{table}[tbp]
\centering
\caption{CyberPhysics Physics Exam reference benchmark suite, dominant error terms (Equation~\eqref{eq:sim-error-decomp}), and effective-runtime audit signals.}
\label{tab:physics-exam}
\small
\setlength{\tabcolsep}{4pt}
\begin{tabular}{@{}>{\raggedright\arraybackslash}p{.20\linewidth}
                >{\raggedright\arraybackslash}p{.26\linewidth}
                >{\raggedright\arraybackslash}p{.25\linewidth}
                >{\raggedright\arraybackslash}p{.23\linewidth}@{}}
\toprule
\rowcolor{TableHeadBg}\tabhead{Exam regime} & \tabhead{Observable invariants} & \tabhead{Primary error terms} & \tabhead{Effective-runtime audit} \\
\midrule
Free fall \& impact & Ballistic trajectory, rebound height, impulse timing & $\varepsilon_{\rm numerical}$, $\varepsilon_{\rm parameter}$ & Gravity, units, restitution, step size, energy conservation \\
Inclined sliding & Stick--slip onset angle, deceleration, stopping distance & $\varepsilon_{\rm parameter}$, $\varepsilon_{\rm model}$ & Static/dynamic friction, surface normal, solver iterations \\
Articulated resistance & Joint torque--velocity curve, backlash, damping decay & $\varepsilon_{\rm parameter}$, $\varepsilon_{\rm model}$, $\varepsilon_{\rm geometry}$ & Mass--inertia tensor, joint limits, damping, compliance \\
Compliant grasp \& tier--dowel contact & Tactile contact onset, micro-slip, stand-force peak, bore clearance & $\varepsilon_{\rm geometry}$, $\varepsilon_{\rm model}$, $\varepsilon_{\rm observation}$ & SDF clearance, penetration depth, tendon bounds, cross-solver drift \\
\bottomrule
\end{tabular}
\end{table}

\subsection{CyberPhysics-Diag: counterfactual attribution, Rollout Intelligence, and data-value diagnostics}
\label{sec:cyberphysics-diag}

CyberPhysics-Diag pairs development rollouts to find where competing explanations predict different outcomes. The follow-up measurement uses the conditions at which they disagree.

\begin{figure}[t]
\centering
\input{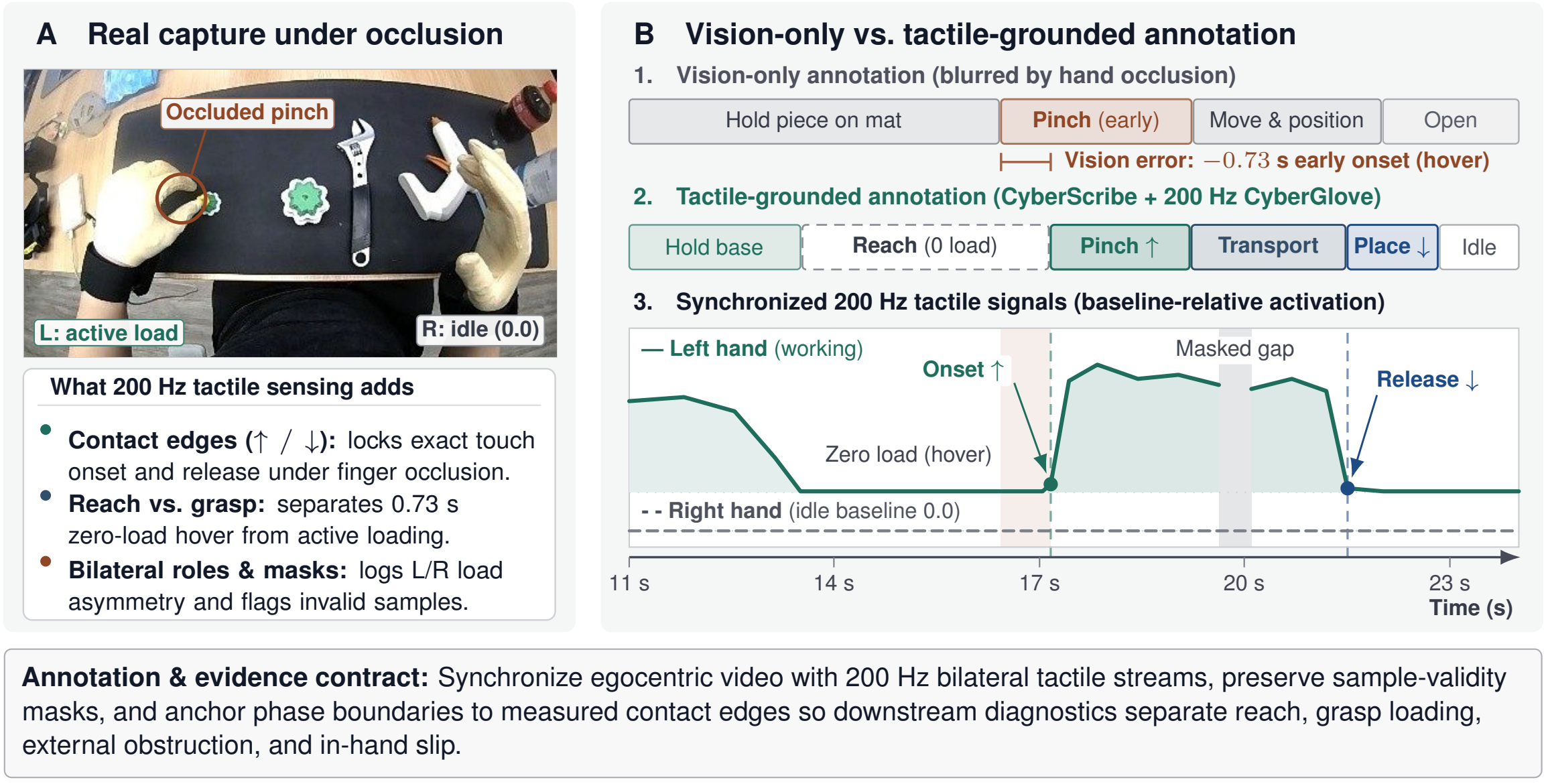}
\caption{Tactile-grounded annotation and multimodal contact sensing on a real bimanual CyberGlove capture. Panel~A highlights visual occlusion ambiguity at the working fingertips and summarizes the contact information gained from 200~Hz bilateral tactile sensing. Panel~B contrasts vision-only segmentation against CyberScribe tactile-grounded annotation aligned to the synchronized left- and right-hand tactile streams, resolving a 0.73~s non-contact reach interval, sharp contact onset ($\uparrow$) and release ($\downarrow$) edges, and explicit sample-validity masks.}
\label{fig:ppu-jam-contract}
\end{figure}

\paragraph{Controlled changes.}
For a continuous physical parameter, Equation~\eqref{eq:sensitivity} gives local sensitivity around the fitted value. For a solver, observation source, or reference change, the comparison is the paired score difference at matched initial states and seeds (Table~\ref{tab:counterfactual-matrix}). Report uncertainty and identify hypotheses that still fit the observed response. Figure~\ref{fig:ppu-jam-contract} illustrates why tactile-grounded annotation and synchronized contact traces are essential for this attribution on a real bimanual CyberGlove sequence: whereas vision alone merges non-contact reaching into a premature grasp label under hand occlusion, 200~Hz bilateral tactile streams lock sub-second contact onset and release boundaries, quantify bilateral load asymmetry, and preserve sample-validity masks so downstream diagnostics separate reach, grasp loading, external obstruction, and in-hand slip (Appendix~\ref{sec:handoff-example}). A numerical divergence triggers an audit of the trace and its effective settings.

\begin{table}[tbp]
\centering
\caption{Paired diagnostic rollouts and the workloads they select.}
\label{tab:counterfactual-matrix}
\small
\setlength{\tabcolsep}{4pt}
\begin{tabular}{@{}>{\raggedright\arraybackslash}p{.18\linewidth}
                >{\raggedright\arraybackslash}p{.25\linewidth}
                >{\raggedright\arraybackslash}p{.26\linewidth}
                >{\raggedright\arraybackslash}p{.25\linewidth}@{}}
\toprule
\rowcolor{TableHeadBg}\tabhead{Change} & \tabhead{Held fixed} & \tabhead{Diagnostic signal} & \tabhead{CyberAgent dispatch} \\
\midrule
Physics sweep ($\theta$) & Checkpoint, initial state, seed & Parameter sensitivity $s_i$ (Equation~\eqref{eq:sensitivity}) over $p(\theta\mid D)$ & Targeted Robotic PPU calibration (E7) or CyberWM adapter $e_b$ \\
Retargeting swap & Physics engine, object geometry, policy & Reference feasibility drop, contact-fingerprint shift & CyberScribe tendon/contact refinement (E3) \\
Oracle-state substitution & Physics, controller, embodiment & Gap between vision/tactile policy and oracle-state score & CyberGlove contact-semantic or perception upgrade (E2) \\
Actuation relaxation & Physics, sensing, reference & Gain under relaxed torque, speed, or tendon limits & Review tendon routing and limits with the cell owner \\
Solver / backend sweep & Policy, assets, initial state & Cross-backend Sim2Sim discrepancy, penetration delta & Cross-solver Sim2Sim or CyberWM R2S2R hardening (E5) \\
\bottomrule
\end{tabular}
\end{table}

\paragraph{Tracking an error across stages.}
A tilted base block can shift the glue target several actions later. CyberPhysics-Diag starts the same fastening policy from two development states: the state left by the preceding assembly stage, and a registered reset with the base and tiers aligned. A large paired difference identifies sensitivity to the incoming state. A second comparison varies the base tilt while holding the tool pose fixed. The CyberScribe subtask graph records which boundary condition changed. CyberAgent uses the paired result to select a physical check of tier alignment.

\paragraph{Rollout protocols and prediction horizons.}
Reference Replay compares object response under specified boundary conditions. Diagnostic Rollout changes one factor on development cases. Evaluation Rollout executes frozen checkpoints on sealed cases. Each protocol uses the trace in Appendix~\ref{sec:rollout-trace}. Figure~\ref{fig:real2sim-contact-demo} shows Diagnostic Rollout and Reference Replay separating policy over-correction from reference-limited grasp failure ($n=12$ pinned environments per arm). A one-step test asks whether the model predicts initial contact from a measured state. An open-loop rollout asks when errors accumulate during a withdrawal. Closed-loop execution tests whether the controller can use the resulting observations to realign and seat the tier.

\begin{figure}[t]
\centering
\input{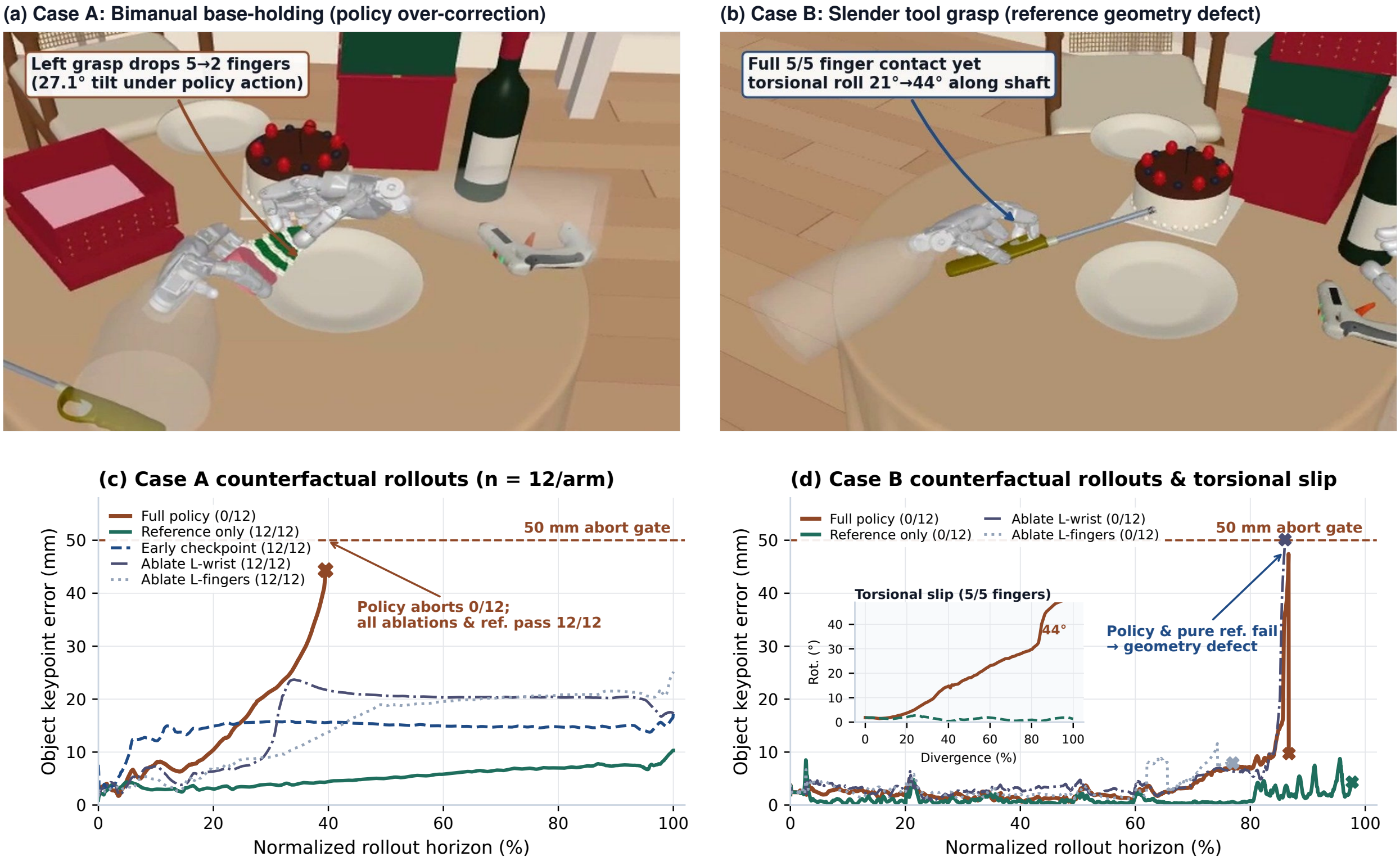}
\caption{Visual failure grounding and counterfactual diagnostic rollouts in CyberPhysics-Diag ($n=12$/arm, 50~mm abort gate): (a)~Case~A bimanual base-holding scene where policy over-correction drops left-hand support from five to two fingers ($27.1^{\circ}$ tilt); (b)~Case~B slender tool grasp maintaining full five-finger contact yet undergoing $21^{\circ}\to 44^{\circ}$ torsional roll along the shaft; (c)~Case~A counterfactual rollouts confirming that Reference Replay (10.4~mm), an early checkpoint (17.5~mm), and left-hand ablations all recover 12/12 while the full policy aborts 0/12; (d)~Case~B counterfactual rollouts showing both policy and Reference Replay failing 0/12 alongside the torsional slip trace (inset), isolating a grasp-reference geometry defect.}
\label{fig:real2sim-contact-demo}
\end{figure}

\paragraph{The next acquisition.}
If failures concentrate in narrow-clearance kits, CyberPhysics-Diag compares another recording of a common kit with a recording from that clearance band. Both batches use the same starting learner, evaluation distribution, and cost boundary. The cost-normalized returns, their uncertainty, and the five checks for apparent saturation (Section~\ref{sec:data-value-saturation}) feed CyberAgent's development schedule. E8 measures gain per allocated robot-hour. E12 evaluates the source mix at equal ledger cost.

\subsection{CyberPhysics-Eval: multi-track exams, L1--L5 generalization, and governance}
\label{sec:cyberphysics-eval}

CyberPhysics-Eval uses a binary task criterion for each of the $M$ eligible assigned attempts. Each attempt must reach the goal, satisfy the physical validity checks for its execution source, and stay within budget:

\begin{equation}
 S_{\rm valid} = \frac{1}{M}\sum_{i=1}^{M}\mathbf{1}\bigl[\mathrm{goal}_i \wedge \mathrm{valid\_physics}_i \wedge \mathrm{budget}_i\bigr],
 \label{eq:svalid}
\end{equation}
In a simulated trial, $\mathrm{valid\_physics}_i$ checks penetration, constraint residuals, and numerical stability against registered tolerances. In a hardware trial, the cell supplies the applicable motion, force, and safety measurements, including a protective stop. A failed validity check during an eligible attempt scores zero and stays in $M$. The metric credits any trajectory that meets the goal and the physical and resource criteria.

\paragraph{One real case, multiple exams.}
A tier snag supports several questions, depending on the evidence available (Table~\ref{tab:cyberphysics-tracks}). The Reason track can ask which observation would distinguish a snag from grasp slip. Predict can ask for the next contact event given the same prefix. Agent can ask a planner to select a bounded recovery skill. An item enters a track once its target answer or outcome has an independent scoring rule. Calibrated recordings support these first three tracks. Physical Control and Learn confirmation use the qualified robot cell and sealed hardware trials.

\begin{table}[tbp]
\centering
\caption{CyberPhysics-Eval multi-track benchmark matrix derived from a shared Physical Interaction Case family.}
\label{tab:cyberphysics-tracks}
\small
\setlength{\tabcolsep}{4pt}
\begin{tabular}{@{}>{\raggedright\arraybackslash}p{.11\linewidth}
                >{\raggedright\arraybackslash}p{.24\linewidth}
                >{\raggedright\arraybackslash}p{.31\linewidth}
                >{\raggedright\arraybackslash}p{.28\linewidth}@{}}
\toprule
\rowcolor{TableHeadBg}\tabhead{Track} & \tabhead{Target models} & \tabhead{Fair-comparison controls} & \tabhead{Primary scoring axes} \\
\midrule
Reason & Frontier VLMs / LLMs & Matched observation, prompt, reasoning budget & Verifiable physical cause, feasibility, calibrated uncertainty \\
Predict & VLMs, world models & Matched context window and rollout horizon & Multi-step state trajectory and contact-event error \\
Agent & Tool-using planners & Fixed low-level skill library and interaction budget & Executable plan validity, recovery rate, step cost \\
Control & VLAs, robot policies & Fixed embodiment, sensors, control frequency & $S_{\rm valid}$ (Equation~\eqref{eq:svalid}), worst-group robustness, recovery \\
Learn & Trainable policy teams & Fixed starting state, data budget, compute ceiling & Cost-normalized held-out gain $U(\Delta D)$ on sealed case families \\
\bottomrule
\end{tabular}
\end{table}

\paragraph{Generalization ladder, item admission, and certification governance.}
A result names the shift it tests, from a new initial pose to a new combination of contact conditions and recovery demands (Table~\ref{tab:cyberphysics-governance}). Admission checks case provenance, physical consistency, solvability on the target embodiment, scorer integrity, and discrimination across models. Cases sharing a source family enter one split together (Equation~\eqref{eq:lineage-split-audit}). The evaluator records the checkpoint, scorer, case-family manifest, and budget at each certification tier. In E10 its sealed hardware verdict sets $T_{\mathcal S}^{\rm conf}$ (Equation~\eqref{eq:e10-time}).

\begin{table}[tbp]
\centering
\caption{CyberPhysics-Eval generalization stratification (L1--L5) and result certification tiers.}
\label{tab:cyberphysics-governance}
\small
\setlength{\tabcolsep}{4pt}
\begin{tabular}{@{}>{\raggedright\arraybackslash}p{.16\linewidth}
                >{\raggedright\arraybackslash}p{.35\linewidth}
                >{\raggedright\arraybackslash}p{.43\linewidth}@{}}
\toprule
\rowcolor{TableHeadBg}\tabhead{Level / Tier} & \tabhead{Definition} & \tabhead{Audit and reporting requirement} \\
\midrule
\tabgroup{3}{Generalization stratification (L1--L5)}
L1 State & New initial pose, grasp offset, or clearance within nominal family & Per-slice $S_{\rm valid}$ and confidence bounds \\
L2 Object & Unseen object instance or geometry within task class & Source-family holdout across physical objects \\
L3 Context & Unseen background, lighting, fixture layout, or camera viewpoint & Cross-session split; invariant contact metrics \\
L4 Physics & Unseen but physically plausible mass, friction, or compliance & Posterior-calibrated range; zero unphysical parameter draws \\
L5 Compositional & Combined multi-factor perturbation and mid-trial snag recovery & Recovery rate, worst-group $S_{\rm valid}$, intervention count \\
\addlinespace
\tabgroup{3}{Result certification tiers}
Verified & Independent execution on sealed hidden/fresh splits under pinned budgets & Locked checkpoint hash, full 7-layer trace, public audit log \\
Reproduced & Independent third-party replication with locked configuration hashes & Matching artifact checksums and variance interval \\
Community & Self-reported execution on public benchmark splits & Public config, seed list, and split manifest \\
Private & Internal diagnostic runs on private or development partitions & Never auto-published; excluded from external leaderboards \\
\bottomrule
\end{tabular}
\end{table}

\subsection{Interpretation}
An earlier qualifying look, a higher recovery rate, and a lower cost per completed kit answer different questions. Report each with its comparison arm, unit of randomization, uncertainty, and resource ledger. E10 tests the timing of independently confirmed recovery. The full-assembly score shows whether that recovery fits into a sequence that starts with a closed kit and ends with a finished tree.

\section{Discussion and Conclusion}
\label{sec:discussion}

\subsection{Industrial implications}
Consider a team in the community moving a trained assembly policy to a second site. The new stand uses a different collar and its load cell reports force in a different frame. The receiving team needs to know which part of the earlier result travels with the checkpoint. A human demonstration can supply the order of contact and release. A measured load curve belongs to the fixture and calibration that produced it. The PPU record lets the receiving team recover both dependencies and specify the local measurement still needed. Setup, operator time, and failed attempts accrue to the same campaign as successful trials.

A keyed wiring-harness connector offers a concrete transfer question for a later site. A withdrawal that unloads the rim of a wooden tier may help realign the connector with its socket. Full seating has a different meaning when a latch must engage. A connector campaign would therefore define a new acceptance check for latch engagement and qualify the socket fixture. It could then compare a policy initialized from tier-recovery experience with a task-local baseline under the same robot-hour ceiling. Recovery on the wooden stand motivates this comparison. Its outcome would measure which part of the strategy transfers.

\subsection{CyberGlove recordings and permitted reuse}
The field recordings capture electronics assembly with circuit modules, cables, and hand tools. Across two ten-hour shifts, left-palm activity and right-fingertip activity followed different patterns. The continuous 200~Hz streams make it possible to select short contact intervals for closer examination (Appendix~\ref{sec:glove-audit}). A separate review of 18 egocentric recordings compared two visual annotation configurations on the same 4.18 hours. The configurations revisited 7 and 202 intervals, respectively. The counts measure review behavior. E2 uses independently adjudicated boundaries to ask whether adding tactile timing improves the labels at occluded contacts.

The same interval may be available for internal timing analysis while its video is ineligible for export. CyberStudio records those permissions on the source and its derivatives. When a participant withdraws a recording, the data plane can trace the affected task labels, twins, and training views, quarantine their further use, and identify checkpoints that need review (Section~\ref{sec:cyberstudio-data-privacy}). This makes a permission change actionable even after a site has copied an eligible derivative into another campaign.

\subsection{Hand design and the support provided by a fixture}
Opening the box leaves a critical detail unspecified. A clamp can hold the base, a second hand can brace it, or the working hand can stabilize it while lifting the flap. Each arrangement gives the policy a different problem. The embodiment comparison records where the support comes from and how many regrasps it costs (Table~\ref{tab:embodiment-comparison}). On a tool task, it records whether the fingers actuate the control directly or the setup supplies a linkage. Reporting those choices makes the comparison between a gripper and a five-finger CyberDex interpretable.

The one-hand cell in Stage~2 puts the support role in the fixture. A later two-hand test would replace that known boundary condition with a second moving hand. Both hands would need registered glove channels, a common time base, and a stop policy covering their shared workspace. A new failure could then be attributed to the timing of the handoff as well as to the working hand's grasp.

\subsection{Threats to validity}
\begin{itemize}
\item \textbf{Resource imbalance.} Match source ceilings across arms and charge setup, changeover, reset, and aborted runs to the ledger in E8 and E10.
\item \textbf{Evaluation leakage.} Check lineage against sealed confirmation groups (Equation~\eqref{eq:lineage-split-audit}) and enforce the CyberAgent--CyberPhysics-Eval permission firewall.
\item \textbf{Glove mounting.} Randomize glove units and mounting order in E1. Compare contact events across embodiments.
\item \textbf{Cross-stage error masking.} Apply paired stage-boundary resets (Section~\ref{sec:cyberphysics-diag}) so the effect of part presentation after unpacking can be separated from seating or tool-control errors.
\item \textbf{Operator effects.} Log operators and human interventions. Randomize policy order within cell and day blocks.
\item \textbf{Multiple comparisons.} Preregister primary endpoints, margins, and multiplicity control (Appendix~\ref{sec:protocol-reporting}).
\end{itemize}
Record calibration drift, wear, thermal interlocks, and invalid or aborted runs to audit selective trial completion.

\subsection{Open-source platform and roadmap}
The open reference verification bundle gives the community a concrete starting point. Contributors across the community can run the versioned synthetic episode, inspect the parent IDs, and reproduce the clearance sweep (Appendix~\ref{sec:staged-validation}). The next release targets the interfaces for submitting a policy, registering a simulator, and describing a cell. A contributor supplying another physics backend can run the same input case and return its effective settings, predicted contact, and elapsed compute. A changed result can then be traced to the backend and its assumptions before anyone reserves a robot.

Three measurements determine what to release next. E1--E3 establish event timing and executable-reference yield across glove installations and hands. E7 measures whether residual-guided calibration improves held-out physical predictions. Once a cell qualifies for repeatable setup, sensing, and reset, E10 compares scheduling policies under common resource ceilings. These measurements give a second site concrete checks for deciding whether to adopt an adapter, repeat a calibration, or run a fresh hardware comparison.

\subsection{Conclusion}
The coming wave of embodied intelligence should not belong exclusively to a handful of institutions able to fund massive proprietary robot fleets. For too long, contributing to physical AI has required millions of dollars in bespoke hardware, closed tooling, and private laboratory infrastructure---leaving most researchers, engineers, makers, and domain experts on the outside looking in.

CyberStudio is built to break open that barrier and give everyone in the community a direct on-ramp into the embodied AI wave. Through a unified, open platform, a contributor does not need a million-dollar robotics lab to move the frontier: wearing accessible Human PPU capture kits, anyone can contribute real-world dexterity and everyday physical skill; using Virtual PPUs, builders and researchers anywhere can construct digital twins, refine physics models, and test policies reproducibly before reserving hardware; and across shared Robotic PPUs, teams can validate and compound each other's capabilities under one transparent evidence standard.

Physical intelligence will ultimately be shaped by the breadth of human experience, craft, and ingenuity that enters the loop. Our goal with CyberStudio is simple: to turn embodied AI from a closed privilege into an open, participatory movement. Whether you bring a pair of hands, a simulator, a policy, or a robot cell, this platform is built so that \emph{you can engage in changing the world}.

\numberwithin{equation}{section}
\numberwithin{figure}{section}
\numberwithin{table}{section}
\reportappendix
The appendices collect the reference material behind the main text: notation, proofs, component details, audited hardware ledgers, the workload interface, and full experimental protocols. Each appendix opens by stating which section it supports.

\begingroup
\small
\renewcommand{\arraystretch}{1.22}
\noindent\begin{tabular}{@{}>{\raggedright\arraybackslash}p{.07\linewidth}>{\raggedright\arraybackslash}p{.51\linewidth}>{\raggedright\arraybackslash}p{.27\linewidth}>{\raggedleft\arraybackslash}p{.07\linewidth}@{}}
\toprule
\rowcolor{TableHeadBg}\tabhead{Appx.} & \tabhead{Content} & \tabhead{Supports} & \tabhead{Page}\\
\midrule
\appendixentry{sec:notation}{Notation and conventions, abbreviations}{All sections}
\appendixentry{sec:formal-details}{Propositions 1--3 and proofs; dynamics, contact, split-audit, learning, and scaling formalisms}{Sections~\ref{sec:foundations}, \ref{sec:learning}, \ref{sec:scaling}}
\appendixentry{sec:cyberretarget-perception}{Human PPU contract, CyberGlove 40.0\,h field audit, reconstruction, fusion, CyberScribe pipeline}{Sections~\ref{sec:ppu}, \ref{sec:learning}}
\appendixentry{sec:cyberglove-implementation}{CyberGlove observation model, digital twin, cross-PPU consistency, tactile information}{Sections~\ref{sec:ppu}, \ref{sec:scaling}}
\appendixentry{sec:cyberhand-implementation}{CyberDex hardware layers, cell configuration, hand mapping, transfer benchmark}{Section~\ref{sec:ppu}}
\appendixentry{sec:workload-details}{Workload inputs, example declaration, execution lifecycle, run reconciliation, worked handoff}{Section~\ref{sec:pcc}}
\appendixentry{sec:protocol-details}{Designs of E1--E12, worked protocol, staged validation plan, reporting rules}{Section~\ref{sec:experiments}}
\bottomrule
\end{tabular}
\endgroup
\vspace{10pt}
\section{Notation and Conventions}
\label{sec:notation}
Table~\ref{tab:abbreviations} lists abbreviations. Tables~\ref{tab:notation} and~\ref{tab:notation-scaling-hand} list the principal symbols and where they are defined.

\paragraph{Conventions.}
Source-type subscripts $\mathrm H$, $\mathrm V$, and $\mathrm R$ denote Human, Virtual, and Robotic PPUs. Calligraphic letters denote sets, bold lowercase letters denote vectors, and a star marks an optimized or threshold quantity. Single-derivation symbols are defined in place. Evidence rules are cited as R1--R6 (Section~\ref{sec:evidence-rules}). Record fields are \emph{measured}, \emph{inferred}, \emph{annotated}, or \emph{generated}; absent fields are masked; replay is an operation, not a class (Section~\ref{sec:experience-record}). Tables marked \emph{illustrative} use stipulated values; Figures~\ref{fig:transition}, \ref{fig:contact-scenes}, \ref{fig:cyberretarget-perception}, \ref{fig:cyberglove-triangle}, \ref{fig:cyberhand-mapping}, and~\ref{fig:ppu-jam-contract} incorporate captured workflow frames, hardware renders, or simulation views alongside architectural diagrams, and Figures~\ref{fig:glove-endurance}--\ref{fig:glove-consistency} plot the 40.0~h field-audit measurements.

\begin{table}[!ht]
\centering
\caption{Abbreviations.}
\label{tab:abbreviations}
\small
\begin{tabular}{@{}>{\raggedright\arraybackslash}p{.16\linewidth}>{\raggedright\arraybackslash}p{.30\linewidth}>{\raggedright\arraybackslash}p{.14\linewidth}>{\raggedright\arraybackslash}p{.30\linewidth}@{}}
\toprule
\rowcolor{TableHeadBg}\tabhead{Term} & \tabhead{Meaning} & \tabhead{Term} & \tabhead{Meaning} \\
\midrule
PPU & Physical Processing Unit & ADC & Analog-to-digital converter \\
PCC & Physical Compute Cluster & DoF & Degree of freedom \\
GPU & Graphics processing unit & MANO & Parametric hand model \\
RQ & Research question & NTP & Network Time Protocol \\
H$n$, E$n$ & Hypothesis, controlled comparison & R$n$ & Evidence rule \\
SDF & Signed distance field & Sim2Sim & Cross-backend virtual transfer \\
R2S2R & Real$\to$Neural/Physics Sim$\to$Real & RSI & Recursive Self-Improvement \\
\bottomrule
\end{tabular}
\end{table}

\begin{table}[htbp]
\centering
\caption{Principal notation, grouped by topic.}
\label{tab:notation}
\small
\begin{tabular}{@{}>{\raggedright\arraybackslash}p{.24\linewidth}>{\raggedright\arraybackslash}p{.50\linewidth}>{\raggedright\arraybackslash}p{.20\linewidth}@{}}
\toprule
\rowcolor{TableHeadBg}\tabhead{Symbol} & \tabhead{Meaning} & \tabhead{Defined in} \\
\midrule
\tabgroup{3}{Physical interaction and sensing}
$x_t,\ u_t,\ \xi_t$ & Physical state, command, unmodeled conditions & Equation~\eqref{eq:real} \\
$\theta$ & Simulator or learned-model parameters & Equation~\eqref{eq:sim} \\
$y_t,\ c_t,\ b$ & Observation, sensor and environment configuration, embodiment & Equation~\eqref{eq:kernel} \\
$\beta_t$ & Belief over the augmented state & Equation~\eqref{eq:belief} \\
$\mathcal C,\ \mathbf p_t^k$ & Contact vocabulary, contact distribution & Equation~\eqref{eq:contact-semantic-encoder} \\
$\Pi,\ w_{kk'}$ & Source pairs, weights & Equation~\eqref{eq:contact-consistency} \\
\addlinespace
\tabgroup{3}{Records, operators, and workloads}
$k\in\{\mathrm H,\mathrm V,\mathrm R\}$ & PPU source type & Equation~\eqref{eq:record} \\
$e,\ i,\ \tau,\ z,\ m,\ \mathcal P,\ \varpi$ & Record, identifier (subscript: node), trajectory, outcome, mask, lineage, permitted use & Equation~\eqref{eq:record} \\
$\mathsf{Op}_k,\ \nu$ & PPU operator for source type $k$, versions and configuration & Equation~\eqref{eq:operator} \\
$\mathcal E,\ \mathbf r,\ \sigma$ & Output records, measured resource ledger, terminal status & Equation~\eqref{eq:operator} \\
$\omega=(g,o,\mathcal I,\mathcal Y,\chi,\kappa,\mathbf B)$ & Workload: goal, operation, inputs, outputs, conditions, acceptance, budget & Equation~\eqref{eq:ppu-workload} \\
$b(\omega),\ \mathrm{Cal}(\omega)$ & Target embodiment and required calibration declared in $\chi$ & Equation~\eqref{eq:ppu-eligibility} \\
$\mathcal M_i$ & Capability manifest of node $i$ & Equation~\eqref{eq:ppu-manifest} \\
\addlinespace
\tabgroup{3}{Evidence and provenance}
$\mathcal D_t$ & Accessible evidence at stage $t$ & Section~\ref{sec:foundations} \\
$\mathcal A_t^{\rm obs},\ \mathcal N_t^{\rm obs},\ \mathcal W_t^{\rm obs}$ & Observation stock, acquisitions, withdrawals & Equation~\eqref{eq:experience-stock} \\
$\mathcal N(v),\ \mathcal O(v),\ \mathcal V$ & Acquired events, observation support, artifact set & Equation~\eqref{eq:observation-lineage} \\
$\Gamma_\nu,\ \Gamma_{b_h\rightarrow b_r}$ & Versioned transformation; map from human $b_h$ to robot $b_r$ & Equations~\eqref{eq:derivative}, \eqref{eq:reference-map} \\
\addlinespace
\tabgroup{3}{Control}
$j,\ h_j,\ X_j$ & Control interval, measured history, compatible state set & Section~\ref{sec:physical-control} \\
$\mathcal U_b,\ \Phi_j,\ F_j^+$ & Available actions, reachable-state enclosure, peak-force bound & Equation~\eqref{eq:control-admissibility} \\
$\mathcal K,\ \mathcal K_{\rm seat},\ \mathcal U_{\rm adm},\ F_{\lim},\ T_{\lim}$ & Operating region, seating goal, admissible commands, force and thermal limits & Equation~\eqref{eq:control-admissibility} \\
$T_j^+$ & Conservative active-tool thermal-exposure bound over interval $j$ & Equation~\eqref{eq:control-admissibility} \\
$\mathcal X_{\rm cert}$ & Certified family of state estimates for recursive availability & Proposition~\ref{prop:safety} \\
\addlinespace
\tabgroup{3}{Information, utility, and allocation}
$\Theta,\ \operatorname{EIG}(a)$ & Unknown, expected information gain & Equation~\eqref{eq:eig} \\
$\mathcal T,\ U_{\mathcal T},\ S,\ \zeta$ & Evaluation protocol, utility, task score, held-out conditions & Equation~\eqref{eq:physical-utility} \\
$\mathbb L,\ V_{\mathcal T}(a\mid\mathcal D)$ & Learner, marginal value of workload $a$ & Equation~\eqref{eq:workload-value} \\
$\mathcal A_{\rm dec},\ \psi,\ \mathrm{VoI}(a)$ & Decision set, bounded payoff, gross value of information & Equation~\eqref{eq:control-observation-value} \\
$\hat{\mathbf r}_a,\ \boldsymbol\lambda,\ \eta_{\mathcal T}$ & Predicted resources, utility weights, value-to-cost ratio & Equation~\eqref{eq:experience-efficiency} \\
$\mathcal J_t,\ \mathcal X_t^\star$ & Eligible jobs, selected batch & Equation~\eqref{eq:hybrid} \\
\bottomrule
\end{tabular}
\end{table}

\begin{table}[htbp]
\centering
\caption{Principal notation for scaling, CyberDex, Real2Sim, CyberWM, and CyberPhysics.}
\label{tab:notation-scaling-hand}
\small
\begin{tabular}{@{}>{\raggedright\arraybackslash}p{.24\linewidth}>{\raggedright\arraybackslash}p{.50\linewidth}>{\raggedright\arraybackslash}p{.20\linewidth}@{}}
\toprule
\rowcolor{TableHeadBg}\tabhead{Symbol} & \tabhead{Meaning} & \tabhead{Defined in} \\
\midrule
\tabgroup{3}{Resources and scaling}
$\mathcal S,\ \mathfrak S(\mathbf B),\ F_{\mathcal T}(\mathbf B)$ & Schedule, schedules within budget $\mathbf B$, frontier & Equation~\eqref{eq:physical-frontier} \\
$\mathbf n=(n_H,n_V,n_R,n_G)$ & Effective resource vector & Equation~\eqref{eq:resources} \\
$I_{ij}$ & Factorial interaction contrast & Equation~\eqref{eq:interaction} \\
$C_{\mathcal S}^\star,\ T_{\mathcal S}^\star$ & Cost and elapsed time at first scheduled qualification & Equation~\eqref{eq:threshold} \\
$H,\ T_{\mathcal S}^{\rm conf},\ T_{\mathcal S}^{\rm E10}$ & Campaign horizon, elapsed time to independent verdict, primary endpoint & Equation~\eqref{eq:e10-time} \\
\addlinespace
\tabgroup{3}{CyberDex, Real2Sim, and CyberWM}
$q_R,\ \rho,\ \ell$ & Joint configuration, tendon routing, tendon excursion & Equation~\eqref{eq:tendon-routing-jacobian} \\
$\mathbf f_\ell,\ \mathbb T_{\rm safe}$ & Tendon tension, verified safe set & Equation~\eqref{eq:tendon-allocation} \\
$\mathcal W_{\rm twin},\ \mathcal G_{\rm sem}$ & Full-info 4D Semantic-Physical Twin, CyberScribe subtask graph & Section~\ref{sec:cyberretarget} \\
$\mathcal T_{\rm amp},\ \operatorname{SemEq}$ & Amplified virtual trajectory family, semantic equivalence filter & Equation~\eqref{eq:sem-amp} \\
$e_b,\ \sigma_{\rm epi},\ \widetilde J_{\rm pess}$ & CyberWM embodiment adapter, epistemic uncertainty, pessimistic bound & Equation~\eqref{eq:wm-pessimistic} \\
$\mathcal S_t^{\rm ag},\ \mathcal H_t,\ \mathcal R_{\rm mod}$ & CyberAgent campaign state, hypothesis ledger, admitted module registry & Section~\ref{sec:cyberagent} \\
\addlinespace
\tabgroup{3}{CyberPhysics measurement plane}
$\varepsilon_{\rm sim},\ L_{\rm phys}$ & Five-term simulator error decomposition, masked physical residual & Equations~\eqref{eq:sim-error-decomp}, \eqref{eq:lphys} \\
$s_i,\ S_{\rm valid}$ & Counterfactual parameter sensitivity, physically valid success rate & Equations~\eqref{eq:sensitivity}, \eqref{eq:svalid} \\
$D_{\rm eff},\ R_n,\ R_D,\ U(\Delta D)$ & Effective diversity, repeat/diversity cost returns, marginal data utility & Equations~\eqref{eq:deff}, \eqref{eq:data-utility} \\
\bottomrule
\end{tabular}
\end{table}

\section{Formal Details and Proofs}
\label{sec:formal-details}

This appendix collects the complete mathematical formalisms, Propositions~\ref{prop:safety}--\ref{prop:observation-value}, proofs, and secondary derivations supporting Sections~\ref{sec:foundations}, \ref{sec:learning}, and~\ref{sec:scaling}.

\subsection{Experience stock and partially observed dynamics}
\label{sec:formal-dynamics}

Let $\mathcal A_t^{\rm obs}$ be the set of eligible original observation identifiers at campaign stage $t$. With new eligible acquisitions $\mathcal N_t^{\rm obs}$ and withdrawals $\mathcal W_t^{\rm obs}$, the physical observation stock evolves as
\begin{equation}
 \mathcal A_{t+1}^{\rm obs}
 =(\mathcal A_t^{\rm obs}\cup\mathcal N_t^{\rm obs})
 \setminus\mathcal W_t^{\rm obs}.
 \label{eq:experience-stock}
\end{equation}
For embodiment $b$, let $x_t$ describe the mechanism, object, contact, and relevant environment, and let $u_t$ be a feasible command. The physical and simulated transitions are
\begin{align}
 x_{t+1}&=\mathcal F_{\mathrm{real}}(x_t,u_t,\xi_t),\label{eq:real}\\
 \hat x_{t+1}&=\mathcal F_{\mathrm{sim}}(x_t,u_t;\theta),\label{eq:sim}
\end{align}
where $\xi_t$ collects unmodeled conditions and disturbances and $\theta$ denotes simulator or learned-model parameters. The stochastic transition and observation kernels extend Equation~\eqref{eq:real}:
\begin{equation}
 x_{t+1}\sim P_b^{\mathrm{real}}(\,\cdot\mid x_t,u_t), \qquad
 y_{t+1}\sim Q_b(\,\cdot\mid x_{t+1},c_t),
 \label{eq:kernel}
\end{equation}
where $c_t$ specifies the sensor and environment configuration and the predictive kernel $\widehat P_{b,\theta}$ is conditional on model and calibration parents (\ref{rule:sim}). Following partially observable decision processes \citep{kaelbling1998pomdp}, the belief over an augmented state spanning latent dynamics and persistent conditions $\xi_t$ is
\begin{equation}
 \beta_t(x)=p(x_t=x\mid y_{0:t},u_{0:t-1},b,c_{0:t}).
 \label{eq:belief}
\end{equation}

\subsection{Propositions and proofs}
\label{sec:proofs}

\begin{proposition}[Conditional safety]\label{prop:safety}
\textit{Interval safety.} If $x_j\in X_j$, the enclosures in Equation~\eqref{eq:control-admissibility} are valid over the declared envelope, and the applied command is in $\mathcal U_{\rm adm}(X_j)$, the physical trajectory stays in $\mathcal K$ and respects $F_{\lim}$ and $T_{\lim}$ throughout interval $j$.

\textit{Recursive availability.} Suppose $X_0\in\mathcal X_{\rm cert}$ and $x_0\in X_0$. For every continuing interval, assume the state estimator retains the true successor for every permitted observation. For each set in $\mathcal X_{\rm cert}$, require an admissible fallback that, under every permitted disturbance and observation, reaches a verified safe stop or returns the next estimate to $\mathcal X_{\rm cert}$. The controller accepts a proposal only under the same conditions and otherwise applies the fallback. Then an admissible command is available at each reached decision, and interval safety holds up to termination.
\end{proposition}

\begin{proof}[Proof of Proposition~\ref{prop:safety} (Conditional safety)]
For interval safety, soundness at $x_j\in X_j$ places the trajectory in $\Phi_j(X_j,u_j)$, its peak force at or below $F_j^+(X_j,u_j)$, and its active-tool thermal load at or below $T_j^+(X_j,u_j)$. Equation~\eqref{eq:control-admissibility} then guarantees all bounds throughout interval $j$.

For recursive availability, induct on the invariant $x_j\in X_j\in\mathcal X_{\rm cert}$. It holds initially. At a continuing decision the fallback assumption gives an admissible option. The chosen command meets the interval bounds. If it stops, those bounds cover the full transient to the verified stop (including tool de-energization and retraction). Otherwise the estimator contains the true successor, and the command's robust successor condition puts $X_{j+1}$ in $\mathcal X_{\rm cert}$. This restores the invariant for every permitted observation. The induction relies on membership of the entire successor estimate in the certified family.
\end{proof}

Qualify the enclosure, estimator, and fallback over the declared hardware envelope before relying on Proposition~\ref{prop:safety} (\ref{rule:sim}).

\begin{proposition}[Conservation under derivation]\label{prop:conservation}
Given complete parent links and canonical event identifiers, appending to the provenance graph any sequence of vertices with $\mathcal N(v)=\varnothing$ whose ancestors lie in the graph leaves $\mathcal O(\mathcal V)$, the observation support of its vertex set $\mathcal V$ in Equation~\eqref{eq:observation-lineage}, unchanged.
\end{proposition}

\begin{proof}[Proof of Proposition~\ref{prop:conservation} (Conservation under derivation)]
Process the new vertices in topological order. Since $\mathcal N(v)=\varnothing$, Equation~\eqref{eq:observation-lineage} gives $\mathcal O(v)$ as the union of its parents' sets. For the first new vertex, every parent is in the existing graph, so its support lies in the graph's observation set. Each later vertex has parents that are existing vertices or already processed derivatives, so the same containment holds by induction. Taking the union with these supports leaves the original set unchanged.
\end{proof}

\begin{proposition}[Value of information; standard]\label{prop:observation-value}
Let $\Theta$ be the unknown condition, $\mathcal D$ the current evidence, $\mathcal A_{\rm dec}$ a finite set of admissible decisions, and $\psi(d,\Theta)$ a bounded payoff. Suppose observing $Y_a$ leaves $\mathcal A_{\rm dec}$ available and the decision-maker may ignore the outcome. With a fixed probabilistic model, the gross expected value of the observation is
\begin{equation}
 \mathrm{VoI}(a)=
 \mathbb E_{Y_a\mid \mathcal D,a}
   \!\left[\max_{d\in\mathcal A_{\rm dec}}\mathbb E[\psi(d,\Theta)\mid \mathcal D,a,Y_a]\right]
 -\max_{d\in\mathcal A_{\rm dec}}\mathbb E[\psi(d,\Theta)\mid \mathcal D,a]
 \ \geq\ 0 .
 \label{eq:control-observation-value}
\end{equation}
\end{proposition}

\begin{proof}[Proof of Proposition~\ref{prop:observation-value} (Value of information)]
In each posterior, the maximum in Equation~\eqref{eq:control-observation-value} is at least the posterior payoff of a fixed prior-optimal decision $d^\star$. Averaging the latter over $Y_a$ recovers the prior expected payoff of $d^\star$ by the law of total expectation. The ability to retain $d^\star$ gives the bound.
\end{proof}

\subsection{Record structure, transformations, and workload semantics}
\label{sec:formal-record}

An experience record returned by Equation~\eqref{eq:operator} is the typed tuple
\begin{equation}
 e = (i,k,b,\omega,\tau,z,m,\mathcal P,\varpi),
 \label{eq:record}
\end{equation}
where $i$ is a stable identifier, $k\in\{\mathrm H,\mathrm V,\mathrm R\}$ is the source type, $b$ the embodiment, $\omega$ the workload request, $z$ the outcome, $m$ the availability mask, $\mathcal P$ the lineage, and $\varpi$ the permitted use. Its trajectory component $\tau$ is
\begin{equation}
 \tau=\{(t_j,y_j,\widetilde x_j,\widetilde u_j,\widetilde\kappa_j,
              m_j,\gamma_j)\}_{j=0}^{J},
 \label{eq:multimodal-record}
\end{equation}
where $y_j$ are measured streams; $\widetilde x_j$, $\widetilde u_j$, and $\widetilde\kappa_j$ are the reconstructed or inferred state, command, and contact descriptor; $m_j$ records availability and measurement status; and $\gamma_j$ is the estimation uncertainty when available. Metadata carries sampling frequencies, units, coordinate frames, synchronization error, calibration versions, and the evidence class of each field (Section~\ref{sec:experience-record}).

Let $\Gamma_{\nu}$ be a versioned transformation such as segmentation, pose reconstruction, object tracking, or retargeting. A derivative of record $e$ and a cross-embodiment reference map from human $b_h$ to robot $b_r$ satisfy
\begin{align}
 e'&=\Gamma_{\nu}(e), \qquad \mathcal P(e')\supseteq\{i(e)\}, \label{eq:derivative}\\
 r_{0:T}&=\Gamma_{b_h\rightarrow b_r}(e;\nu). \label{eq:reference-map}
\end{align}
Each output in the provenance graph of Equation~\eqref{eq:observation-lineage} records the operation and its version, input versions, configuration, applicable rights, and run identifier. Table~\ref{tab:typed-ppu} in Section~\ref{sec:ppu-handoff} lists the evidentiary scope of each operation of Equation~\eqref{eq:operator}.

\subsection{Contact-semantic consistency details}
\label{sec:formal-contact}

\paragraph{Encoded event attributes.}
Besides the distribution $\mathbf p_t^k\in\Delta(\mathcal C)$ of Equation~\eqref{eq:contact-semantic-encoder}, each encoded event carries onset and offset estimates, relative intensity, uncertainty, validity masks, native sampling metadata, provenance, and optional region and object-frame anchors. A channel-space glove response maps to a named anatomical or object-surface location only after its channel map and registration are verified.

\paragraph{Consistency objective.}
For aligned, valid windows of the same event across paired sources $(k,k')\in\Pi\subseteq\{(\mathrm H,\mathrm V),(\mathrm V,\mathrm R),(\mathrm H,\mathrm R)\}$, the contact-consistency objective is
\begin{align}
 \mathcal L_{\mathrm{contact}}={}&
 \lambda_s\!\!\sum_{(k,k')\in\Pi}
 w_{kk'}\,D_{\mathrm{JS}}(\mathbf p_t^k,\mathbf p_t^{k'})
 +\lambda_{\rm on}\mathcal L_{\mathrm{on/off}}
 \nonumber\\
 &+\lambda_o\mathcal L_{\mathrm{order}}
 +\lambda_r\mathcal L_{\mathrm{region}},
 \label{eq:contact-consistency}
\end{align}
where $w_{kk'}$ derives from declared confidence and validity, $D_{\mathrm{JS}}$ is Jensen--Shannon divergence, $\mathcal L_{\mathrm{on/off}}$ compares event boundaries within timestamp uncertainty, $\mathcal L_{\mathrm{order}}$ penalizes inconsistent transition order such as release before touch, and $\mathcal L_{\mathrm{region}}$ is active only when both sides have a validated compatible region or object-frame representation. Independent labels and physical outcomes rule out a trivial constant representation. Comparisons are masked by validity, clock confidence, calibration, and source comparability; native timestamps and rates are retained, with interpolated values explicitly tagged as inferred.

\subsection{Release split audit}
\label{sec:formal-split-audit}

For a final capability claim, disjoint splitting groups (participants, fixture instances, or acquisition blocks) are fixed before segmentation or model fitting. Let $\mathcal V_{\rm select}$ contain every artifact that influences the frozen policy or its selection, and let $g_{\rm split}(\mathcal O)$ be the set of declared group identifiers attached to an event set $\mathcal O$, with $\mathcal O(\cdot)$ as in Equation~\eqref{eq:observation-lineage}. The release audit checks
\begin{equation}
 g_{\rm split}\bigl(\mathcal O(\mathcal V_{\rm select})\bigr)
        \cap \mathcal G_{\rm final} = \varnothing ,
 \label{eq:lineage-split-audit}
\end{equation}
where $\mathcal G_{\rm final}$ is the sealed confirmation manifest of groups (\ref{rule:independence}). The audit catches a calibration dependency on a held-out fixture even when the calibration run has a distinct event identifier, and is accepted only after the selection manifest is frozen and every parent and split key is resolved. Withdrawn source rights trigger re-evaluation of affected descendants. Invalid runs and protective stops keep their identifiers and audit entries; eligibility rules decide only whether they are scored.

\subsection{Information value, learning utility, and an illustrative decision example}
\label{sec:formal-information}

\paragraph{Expected information gain and conditional information in replay and simulation.}
Let $\Theta$ be an unresolved parameter or hypothesis and $\mathcal D$ the available evidence. For an eligible workload $a$ with outcome $Y_a$, the expected information gain under its declared observation model is
\begin{equation}
 \operatorname{EIG}(a)=
 \mathbb E_{Y_a\mid\mathcal D,a}
 \left[D_{\mathrm{KL}}\!\left(
 p(\Theta\mid\mathcal D,Y_a,a)\,\Vert\,p(\Theta\mid\mathcal D)
 \right)\right].
 \label{eq:eig}
\end{equation}
Let $\Theta_{\rm real}$ describe unknown real dynamics and $\mathcal D_{\rm full}$ contain original evidence, all model inputs, and the fixed fitted model. For a replay transformation or simulation $Z=f(\mathcal D_{\rm full},a,\varepsilon)$ generated without new physical measurement using randomness $\varepsilon$ conditionally independent of $\Theta_{\rm real}$ given $\mathcal D_{\rm full}$ and $a$, averaging over $\varepsilon$ yields
\begin{equation}
 p(Z\mid\Theta_{\rm real},\mathcal D_{\rm full},a)
 =p(Z\mid\mathcal D_{\rm full},a),
 \qquad
 I(\Theta_{\rm real};Z\mid\mathcal D_{\rm full},a)=0,
 \label{eq:no-new-evidence}
\end{equation}
consistent with the data-processing inequality \citep{cover2006information}. A new physical measurement adds information beyond $\mathcal D_{\rm full}$ when the design and observation model make the target quantity identifiable.

\paragraph{Ambiguous measurements and separating protocols.}
Suppose two candidate causes $\theta_1,\theta_2$ of dowel-collar snagging induce identical outcome distributions $P_{\theta_1}^{a}=P_{\theta_2}^{a}$ under protocol $a$. Their likelihood ratio is one on the common support, so the outcome leaves their prior odds unchanged. If a second admissible protocol $a'$ yields different outcome laws, the expected log likelihood ratio under $\theta_1$ is $D_{\mathrm{KL}}(P_{\theta_1}^{a'}\Vert P_{\theta_2}^{a'})>0$ when finite. Appendix~\ref{sec:jam-protocol} applies this separation rule to snag diagnosis.

\paragraph{Policy utility and fixed-learner marginal value.}
For a fixed evaluation protocol $\mathcal T$, the utility of policy $\pi$ on the target embodiment is
\begin{equation}
 U_{\mathcal T}(\pi)=
 \mathbb E_{\zeta\sim p_{\mathcal T}}
 [S(\pi,\zeta)],
 \label{eq:physical-utility}
\end{equation}
where $\zeta$ specifies held-out task conditions and $S$ is a predeclared task score. Equation~\eqref{eq:workload-value} holds the learning procedure $\mathbb L$ fixed; an operation changing $\mathbb L$ itself specifies baseline and intervention procedures separately and accounts for the added development cost.

\paragraph{Illustrative decision example.}
Table~\ref{tab:control-value} compares revising a tree-tier seating reference with recalibrating a contact model under Proposition~\ref{prop:observation-value}. A discriminating signal of accuracy $0.80$ raises expected payoff from $0.50$ to $0.80$ before test cost.

\begin{table}[htbp]
\centering
\caption{Value of information with stipulated, illustrative values. Two equally likely causes favor different actions. Payoff is one for choosing the action matching the cause and zero otherwise. The test has symmetric classification accuracy $p_{\rm acc}\geq 0.5$.}
\label{tab:control-value}
\small
\begin{tabular}{@{}>{\raggedright\arraybackslash}p{.30\linewidth}>{\raggedright\arraybackslash}p{.34\linewidth}>{\raggedleft\arraybackslash}p{.16\linewidth}>{\raggedleft\arraybackslash}p{.12\linewidth}@{}}
\toprule
\rowcolor{TableHeadBg}\tabhead{Available signal} & \tabhead{Decision rule} & \tabhead{Expected payoff} & \tabhead{Gross gain} \\
\midrule
Existing evidence only & Choose either action & $0.50$ & $0$ \\
Uninformative signal ($p_{\rm acc}=0.50$) & Retain the current choice & $0.50$ & $0$ \\
Discriminating signal ($p_{\rm acc}=0.80$) & Follow the signal & $0.80$ & $0.30$ \\
\bottomrule
\end{tabular}
\end{table}

\subsection{Resource efficiency, physical-compute frontier, and learning-service objectives}
\label{sec:formal-frontier}

\paragraph{Per-job efficiency and campaign frontier.}
Let $\hat{\mathbf r}_a$ be the predicted resource vector of workload $a$ (replaced by the measured ledger $\mathbf r$ of Equation~\eqref{eq:operator} after execution). Shared GPU execution is charged once, and invalid runs and safety aborts stay in the ledger. With nonnegative utility weights $\boldsymbol\lambda$, a positive-cost workload has the value-to-cost diagnostic
\begin{equation}
 \eta_{\mathcal T}(a\mid\mathcal D)=
 \frac{V_{\mathcal T}(a\mid\mathcal D)}{\boldsymbol\lambda^\top\hat{\mathbf r}_a}.
 \label{eq:experience-efficiency}
\end{equation}
Batch selection (Equation~\eqref{eq:hybrid}) additionally accounts for prerequisites, shared setup, and complementarity. At the campaign level, over admissible schedules $\mathfrak S(\mathbf B)$ within budget $\mathbf B$, the physical-compute frontier is
\begin{equation}
 F_{\mathcal T}(\mathbf B)=
 \sup_{\mathcal S\in\mathfrak S(\mathbf B)}
 \mathbb E[U_{\mathcal T}(\pi_{\mathcal S})],
 \label{eq:physical-frontier}
\end{equation}
which is nondecreasing in $\mathbf B$ whenever larger budgets retain the feasible schedules of smaller budgets.

\paragraph{Semantic-equivalence trajectory amplification (CyberMimic).}
For a declared target perturbation distribution $p_{\rm env}(\xi)$ and sampling distribution $q(\xi)$ covering its support, CyberMimic filters variations $\tau_m$ of twin $i$ against the source subtask graph $\mathcal G_{\rm sem}^{(i)}$ and physical/tendon constraints (Section~\ref{sec:cybermimic}):
\begin{equation}
\begin{aligned}
 \mathcal T_{\rm amp}^{(i)} &= \{\tau_m : \operatorname{SemEq}(\tau_m,\mathcal G_{\rm sem}^{(i)})=1,\;
                \text{geometry and tendon checks pass}\},\\
 \widehat{\mathcal R}_{\rm amp}(\pi) &=
 \frac{\sum_{m:\,\tau_m\in\mathcal T_{\rm amp}^{(i)}} w_m\,\ell(\pi;\tau_m)}
      {\sum_{m:\,\tau_m\in\mathcal T_{\rm amp}^{(i)}} w_m},
 \qquad w_m=\frac{p_{\rm env}(\xi_m)}{q(\xi_m)} .
\end{aligned}
\label{eq:sem-amp}
\end{equation}
If a batch has zero accepted weight, it produces no policy update.

\paragraph{Pessimistic return bound for CyberWM branched rollouts.}
Consider real dynamics $P_{\rm real}$ and CyberWM $\widehat P_\theta$ sharing initial distribution, reward $|r|\le r_{\max}$, discount $\gamma$, horizon $H_{\rm wm}$, and policy $\pi$. Assuming a one-step error envelope $D_{\rm TV}(P_{\rm real},\widehat P_\theta)\le c\,\sigma_{\rm epi}$ over the visited region, each one-step transition error alters expected future return by at most $2V_{\max}$ times its total variation, where $V_{\max}=r_{\max}/(1-\gamma)$. Summing discounted errors along the model trajectory distribution $d_{\pi,t}^{\widehat P}$ yields
\begin{equation}
 J_{\rm real}(\pi)\;\ge\;\widehat J_{\rm WM}(\pi)-\beta\sum_{t=0}^{H_{\rm wm}-1}\gamma^t\,\mathbb E_{(s_t,a_t)\sim d_{\pi,t}^{\widehat P}}\!\bigl[\sigma_{\rm epi}(s_t,a_t)\bigr]\;\equiv\;\widetilde J_{\rm pess}(\pi),
 \label{eq:wm-pessimistic}
\end{equation}
with $\beta=2\gamma c V_{\max}$. CyberMimic optimizes $\widetilde J_{\rm pess}(\pi)$ on development data and terminates virtual branches whenever $\sigma_{\rm epi}$ crosses a calibrated threshold, triggering targeted hardware measurements.

\paragraph{Counterfactual parameter sensitivity (CyberPhysics-Diag).}
For a continuous physical parameter $\theta_i$ and expected policy score $\mathbb E[S(\pi,\theta)]$ on pinned initial states and seeds, local sensitivity is
\begin{equation}
 s_i = \frac{\partial\,\mathbb E\!\bigl[S(\pi,\theta)\bigr]}{\partial \theta_i}.
 \label{eq:sensitivity}
\end{equation}
CyberAgent uses Equation~\eqref{eq:sensitivity} and its uncertainty interval to prioritize follow-up measurements across development runs (Section~\ref{sec:cyberagent}, Table~\ref{tab:counterfactual-matrix}).

\subsection{Scaling response surfaces, diversity metrics, and cost-threshold formulations}
\label{sec:formal-scaling}

This subsection collects the mathematical forms supporting Section~\ref{sec:scaling}.

\paragraph{Additive scaling surface and wearable capacity.}
Over the effective resource vector $\mathbf n=(n_H,n_V,n_R,n_G)$ of Equation~\eqref{eq:resources}, one testable response surface for held-out real-world loss $L_{\mathcal T}$ is
\begin{equation}
 L_{\mathcal T}(\mathbf n)=L_\infty+
  \sum_{j\in\{H,V,R,G\}} A_j(1+n_j/n_{0j})^{-\alpha_j},
 \label{eq:scaling}
\end{equation}
with reference scales $n_{0j}$ making each ratio dimensionless. Along the wearable human capture axis, for $N$ active glove sets, $h$ recorded hours per day, $d$ days, and quality-pass fraction $\eta_q$, eligible capture hours and the candidate three-factor wearable capability model are
\begin{align}
 \mathrm{Hours}_{\rm elig}&=Nhd\,\eta_q, \label{eq:glove-capacity}\\
 U(x_{\rm vol},x_{\rm div},x_{\rm con})&=U_\infty-A_{\rm W}\,x_{\rm vol}^{-\alpha_{\rm vol}}x_{\rm div}^{-\alpha_{\rm div}}x_{\rm con}^{-\alpha_{\rm con}}, \label{eq:wearable-scaling}
\end{align}
where $x_{\rm vol}$, $x_{\rm div}$, and $x_{\rm con}$ denote normalized volume, regime diversity, and independent E2 contact-event F1.

\paragraph{Effective regime diversity and cost-normalized data utility.}
Given declared regime shares $p_i$ at a fixed sampling unit and binning, the effective number of represented regimes is
\begin{equation}
 D_{\rm eff} = \exp\!\Bigl(-\sum_i p_i \ln p_i\Bigr).
 \label{eq:deff}
\end{equation}
For matched repeat ($n$) and diversity-expanding ($D$) additions yielding score gains $\Delta S_n,\Delta S_D$ at costs $\Delta C_n,\Delta C_D$, and a general dataset increment $\Delta D$ at cost $C(\Delta D)$, the cost-normalized returns are
\begin{equation}
 R_n = \frac{\Delta S_n}{\Delta C_n},\qquad
 R_D = \frac{\Delta S_D}{\Delta C_D},\qquad
 U(\Delta D) = \frac{S(\pi_{D+\Delta D}) - S(\pi_D)}{C(\Delta D)}.
 \label{eq:data-utility}
\end{equation}

\paragraph{Campaign cost and scheduled qualification threshold.}
For a campaign on schedule $\mathcal S$ with predeclared qualification threshold $u_\star$ on the reserved qualification partition and lower confidence bound $\underline U_{\mathcal S}(t)$ across scheduled looks,
\begin{align}
 C_{\mathcal S}(t)&=C_{\mathrm{compute}}(t)+C_{\mathrm{labor}}(t)
 +C_{\mathrm{capital}}(t)+C_{\mathrm{operations}}(t),\label{eq:cost}\\
 T_{\mathcal S}^\star&=\inf\{t: \underline U_{\mathcal S}(t)\ge u_\star
 \text{ and safety criteria are met}\},\qquad
 C_{\mathcal S}^\star=C_{\mathcal S}(T_{\mathcal S}^\star),\label{eq:threshold}
\end{align}
with $T_{\mathcal S}^\star=+\infty$ if the threshold is never cleared; Equation~\eqref{eq:e10-time} pairs $T_{\mathcal S}^\star$ with independent confirmation and horizon $H$.

\section{Human Perception and Retargeting Details}
\label{sec:cyberretarget-perception}

This appendix supports the Human PPU of Section~\ref{sec:ppu} and CyberScribe in Section~\ref{sec:cyberretarget}. It specifies the Human PPU capture and replay contract, the recording audit of the human-side CyberGlove, the existing body- and hand-reconstruction pipelines that form the perception baseline, and the task-, contact-, and robot-specific transformations built on them; the component contracts define outputs and quality signals, not a single 3D ground-truth accuracy figure across capture conditions.

\subsection{Human PPU capture and replay contract}
\label{sec:human-ppu-contract}

\paragraph{Streams and manifest.}
The Human PPU organizes acquisition, annotation, and replay across three modular services: \textbf{CyberCap} captures synchronized egocentric stereo-RGB video, wrist inertial streams, and bilateral 200~Hz CyberGlove signals; \textbf{CyberScribe annotation} produces evidence-constrained, recoverable task and action-boundary annotations anchored to visual and tactile events; and \textbf{CyberData} serves deduplicated, permission-checked episode intervals while preserving canonical session identifiers (\ref{rule:replay}). The manifest declares which fields are measured, inferred, or annotated, together with sampling rates, synchronization tolerance, calibration, and blind spots. Under the CyberData delivery contract, each package explicitly tags its evidence class (real human capture, human replay, simulation-derived, or robot trial), lists absent streams explicitly rather than zero-filling them, reports synchronization error with an explicit definition separating frame--IMU association age from hardware trigger accuracy, distinguishes uncalibrated raw glove ADC exports from calibrated physical units, and keeps raw video, visual review overlays, and machine-readable 3D joint trajectories separate.

\paragraph{Permissions.}
The permission record of each session states consent, permitted purposes, retention, and whether annotation or training is allowed; its derivatives inherit it (\ref{rule:lineage}). Access control applies before retrieval or export, and a withdrawal marks the source and, through provenance, its derivatives. The contract makes restrictions enforceable; legal compliance remains with the surrounding service.

\paragraph{Acquisition and processing records.}
Acquisition attaches participant, session, environment, and protocol identifiers to each episode and records interruptions, occlusions, dropped frames, uncertain reconstruction, and missing modalities. Processing covers hand and body reconstruction, object tracking, temporal segmentation, semantic annotation, tactile-context alignment, and conversion into a task-level interaction representation.

\paragraph{Output fields and the replay contract.}
Each output is returned with source session identifiers, time intervals, modality masks, coordinate frames, reconstruction confidence, annotation provenance, permission metadata, and processing-model versions. The Human PPU exposes the human-side reconstructions of Appendices~\ref{sec:human-reconstruction} and~\ref{sec:human-fusion} as a versioned \texttt{HumanEpisode} record with synchronized source intervals, reconstruction masks, confidence, and permitted uses; Appendix~\ref{sec:retarget-interaction} lists its contents. CyberScribe uses these records to propose target references, which remain candidates until a separate check establishes physical feasibility.

\subsection{CyberGlove 200~Hz inspection report and CyberScribe annotation audit}
\label{sec:glove-audit}

\paragraph{Collection scope and automated inspection protocol.}
A full-shift field inspection characterizes the 11-channel/hand CyberGlove hardware (five fingertip zones ch0--ch4 and six palm zones ch5--ch10 per hand; 22 channels bimanually) during live hands-on electronics assembly (handling circuit modules, routing cables, and operating screwdrivers and pliers). Two independent glove pairs completed two full 10.0-hour working shifts---Shift~1 on Pair~A (20 segments of roughly 30~min) and Shift~2 on Pair~B (21 segments)---yielding 20.0 hours of bilateral activity, 40.0 glove-hours and 28,815,581 scans at 200~Hz alongside zero-loss 30~fps head and bilateral wrist video. Six automated checks characterized packet integrity, scan-clock precision, per-second regularity, inter-scan timing, scan overruns, and channel health (Table~\ref{tab:glove-criteria}). Raw samples are signed 24-bit ADC codes (full scale 8,388,607), not calibrated force in newtons, and the schematic zone layout remains uncertified until per-channel press tests verify physical registration on each glove build.

\begin{table}[tbp]
\centering
\caption{Automated Stage-0 inspection checks, pass criteria, and aggregate outcomes across two bilateral shifts (40.0 glove-hours, 28,815,581 scans).}
\label{tab:glove-criteria}
\small
\setlength{\tabcolsep}{4pt}
\begin{tabular}{@{}>{\raggedright\arraybackslash}p{.17\linewidth}
                >{\raggedright\arraybackslash}p{.29\linewidth}
                >{\raggedright\arraybackslash}p{.22\linewidth}
                >{\raggedright\arraybackslash}p{.26\linewidth}@{}}
\toprule
\rowcolor{TableHeadBg}\tabhead{Inspection check} & \tabhead{Measurement method} & \tabhead{Pass criterion} & \tabhead{40.0~h audit outcome} \\
\midrule
Completeness and integrity & Sequence continuity, queue drop counter, null and validity masks & 0 missing, 0 drops, 0 null, 0 invalid & Pass: 0 gaps, 0 drops, 0 null, 0 invalid across 28.82\,M scans \\
Scan-clock accuracy & Scans divided by scan-clock span per segment and shift & Within $\pm 100$~ppm of 200~Hz & Pass: 199.997--199.998~Hz ($-11$ to $-16$~ppm crystal offset) \\
Per-second regularity & Scans per full 1~s publish-time bin (segment edges excluded) & 199--201 scans/s & 98.41--98.73\% at 200/s. One startup bin at 196 fell outside the target with continuous sequence numbers. \\
Inter-scan timing precision & Scan-to-scan $\Delta t$ from scan clock; per-second worst $\Delta t$ & No interval $>7.5$~ms ($1.5\times$ period) & Pass: p50 5.26--5.27~ms, p99 5.60--5.62~ms, max 7.05~ms \\
Scan overruns (corrected) & Incremental events from cumulative deadline-miss counter & Reported; monitor timing impact (0 loss) & 96--139/h (0.013--0.019\%); Pair~B 26.6\% lower; $+0.3$~ms p99 \\
Saturation and channel health & Full-scale ADC $= 8{,}388{,}607$; active share $>20{,}000$; low-variance flags & No hardware dead channel; localized clipping & Pass: 44/44 channels active; $\le 0.013\%$ clipping (palm 9--10 only) \\
\bottomrule
\end{tabular}
\end{table}

\paragraph{Head-to-head field scorecard.}
Table~\ref{tab:glove-field-ledger} compares all four glove-days side by side across completeness, timing precision, corrected scan overruns, and dynamic-range headroom. Sequence numbers were continuous on all four devices. Across 143,994 full seconds, per-second worst inter-scan intervals measure 5.26--5.27~ms at median (p50), 5.60--5.62~ms at p99, and 5.90--5.97~ms at p99.9, with global extremes bounded between 3.27~ms and 7.05~ms (well under the 7.5~ms gap threshold). Only 26--35 seconds per 10-hour shift ($\approx 0.1\%$) contain any interval above 6.0~ms. Pair~B recorded 26.6\% fewer scan overruns and 88.4\% fewer full-scale palm clips than Pair~A.

\begin{table}[tbp]
\centering
\caption{Head-to-head Stage-0 CyberGlove 200~Hz inspection scorecard across two ten-hour bilateral electronics-assembly shifts (40.0 glove-hours, 28,815,581 scans).}
\label{tab:glove-field-ledger}
\footnotesize
\setlength{\tabcolsep}{3.5pt}
\begin{tabular}{@{}>{\raggedright\arraybackslash}p{.275\linewidth}
                >{\raggedleft\arraybackslash}p{.165\linewidth}
                >{\raggedleft\arraybackslash}p{.165\linewidth}
                >{\raggedleft\arraybackslash}p{.165\linewidth}
                >{\raggedleft\arraybackslash}p{.165\linewidth}@{}}
\toprule
\rowcolor{TableHeadBg}\tabhead{Metric} & \tabhead{Pair~A Left} & \tabhead{Pair~A Right} & \tabhead{Pair~B Left} & \tabhead{Pair~B Right} \\
\midrule
\tabgroup{5}{Completeness and integrity}
Recorded duration / segments & 10.005~h / 20 & 10.005~h / 20 & 10.006~h / 21 & 10.006~h / 21 \\
Total tactile scans & 7,203,415 & 7,203,201 & 7,204,546 & 7,204,419 \\
Seq.\ gaps / drops / null / invalid & 0 / 0 / 0 / 0 & 0 / 0 / 0 / 0 & 0 / 0 / 0 / 0 & 0 / 0 / 0 / 0 \\
\addlinespace
\tabgroup{5}{Clock accuracy, regularity, and timing precision}
Mean scan rate (offset) & 199.9976~Hz ($-11.8$\,ppm) & 199.9978~Hz ($-11.0$\,ppm) & 199.9968~Hz ($-15.8$\,ppm) & 199.9972~Hz ($-14.0$\,ppm) \\
Exact-200\,s / 199--201\,s share & 98.41\% / 100.0\% & 98.57\% / 100.0\% & 98.73\% / 100.0\% & 98.59\% / 99.997\% \\
Worst $\Delta t$/s: p50 / p99 / p99.9 & 5.27 / 5.62 / 5.95\,ms & 5.27 / 5.61 / 5.90\,ms & 5.27 / 5.60 / 5.93\,ms & 5.26 / 5.61 / 5.97\,ms \\
Global min / max $\Delta t$ & 3.46 / 6.91\,ms & 3.31 / 6.80\,ms & 3.27 / 7.05\,ms & 3.41 / 6.58\,ms \\
Seconds with $\Delta t > 6.0$\,ms & 30 (0.08\%) & 26 (0.07\%) & 31 (0.09\%) & 35 (0.10\%) \\
\addlinespace
\tabgroup{5}{Scan overruns (deadline misses, counter-corrected)}
Corrected events (raw sum) & 1,323 (1,998) & 1,393 (2,075) & 963 (1,816) & 1,030 (1,877) \\
Overrun rate / scan share & 132.2/h (0.018\%) & 139.2/h (0.019\%) & 96.2/h (0.013\%) & 102.9/h (0.014\%) \\
p99 $\Delta t$: overrun vs.\ normal s & 5.99 / 5.60\,ms & 5.88 / 5.60\,ms & 5.94 / 5.59\,ms & 5.92 / 5.60\,ms \\
Seconds $>6$\,ms with overrun & 12 of 30 & 10 of 26 & 8 of 31 & 7 of 35 \\
\addlinespace
\tabgroup{5}{Signal headroom and channel health}
Full-scale sat.\ samples (runs) & 943 (22) & 31 (1) & 113 (3) & 0 (0) \\
Saturated share (zones) & 0.013\% (ch9--10) & $<$0.001\% (ch9--10) & 0.002\% (ch9--10) & 0.000\% (none) \\
Active zones / hardware faults & 11/11 / 0 & 11/11 / 0 & 11/11 / 0 & 11/11 / 0 \\
\bottomrule
\end{tabular}
\end{table}

\paragraph{Endurance, boundary balancing, and scan-overrun audit.}
Hour-by-hour trajectories show zero temporal degradation from the first shift hour to the last on any glove-day (Figure~\ref{fig:glove-endurance}): hourly p99 worst intervals stay flat within 5.53--5.68~ms, hourly exact-200-scan shares remain within 96.8--99.5\%, and every hour records zero lost scans. Outside exact-200 bins, 199- and 201-scan seconds balance across publish-time bin edges: 35--41\% of 199-scan seconds sit adjacent to a 201-scan second, and the small net surplus of 199- over 201-scan seconds (44--82 per shift) matches the crystal oscillator offset. The single 196-scan second on Pair~B Right occurred in the second full second of a segment start alongside a matching 296/300 wrist-IMU bin with unbroken sequence continuity, confirming a recorder start-up bin edge rather than packet loss.

Auditing raw per-segment logs uncovered a counter-accounting bug in the ingestion summaries: \texttt{deadline\_misses} is a cumulative counter that resets only every one to three segments, so naive per-segment summation overstated overrun totals by 49--89\% (7,766 raw vs.\ 4,709 actual events across 40.0 glove-hours). Counting incremental events yields 96--139 overruns per hour (0.013--0.019\% of scans; Pair~B 26.6\% lower than Pair~A). The audit recorded zero dropped scans. In overrun seconds the local worst interval increased by roughly 0.3~ms at p99 (5.88--5.99~ms in overrun seconds versus 5.59--5.60~ms in unaffected seconds), and most intervals above 6.0~ms occur without an overrun (only 7--12 of 26--35 per shift). Two minor diagnostic events also appeared without data loss: one 30-minute segment on Pair~B showed a simultaneous $+19$ to $+25$~ppm scan-clock step on both hands while publish-time scan rate stayed 199.998~Hz and wrist cameras stayed 30.000~Hz (indicating a shared time-source adjustment), and seven transient segment-channel low-variance flags reflected untouched zones during those specific segments while all 44/44 channels responded over the shifts.

\paragraph{Cross-pair consistency, wearing preload, and baselines.}
Both hardware pairs reproduced the same bimanual functional signature across independent shifts (Figure~\ref{fig:glove-consistency}). On the holding left hand, palm zones ch7--ch10 stayed active for 33--76\% of each shift while fingertips ch1--ch4 stayed below 25\% (same-hand inter-pair Pearson correlation $r = 0.94$). On the working right hand, index, middle, and ring fingertips (ch1--ch3) stayed active for 73--81\% of each shift (same-hand $r = 0.96$). By contrast, left-versus-right cross-hand correlations stayed low ($r = 0.18$ on Pair~A, $r = 0.21$ on Pair~B). Because the two shifts used distinct glove pairs during free-form assembly, inter-pair agreement reflects combined hardware repeatability and task-mix similarity rather than controlled bench repeatability alone.

Channel medians expose systematic wearing preload: palm zones ch7 and ch8 sit at median ADC values of 160k--299k and 46k--199k across all four gloves (versus 111--1,483 on lightly loaded channels), so a fixed 20,000-count activity threshold flags those zones even at rest. Raw ADC codes therefore enter downstream pipelines only after a 10-second segment-start hands-free tare paired with per-sample validity and saturation masks. Full-scale clipping affected at most 0.013\% of scans per glove-day and occurred exclusively on palm zones ch9--ch10, confirming headroom while remaining right-censored rather than measured force maxima. Earlier mixed-rate captures (40~Hz on day~1 and 200~Hz on day~2 over 20.01~h / 41 segments / 334.5~GB MCAP on distinct clock domains) stay tagged by native rate and clock source and are resampled explicitly before pooling. Qualitative multimodal segmentation demonstrations further illustrate that fusing 200~Hz CyberGlove streams with egocentric video resolves finer contact-bounded action transitions than vision alone on the same timeline; this reflects finer temporal granularity rather than validated accuracy, which Comparison~E2 measures against independent human references (\ref{rule:objective}).

\paragraph{Validation-protocol readiness check.}
To separate already-verified acquisition reliability from remaining qualification work, the four glove streams were audited against a 22-item tactile-glove validation protocol covering glove data exports (D1), synchronized video (D2), scripted manipulation primitives (Tasks~0--4), don/doff and hand-size repeatability (Task~5), and endurance/multi-task operation (Task~6). Table~\ref{tab:glove-gap-summary} summarizes the audit: 4 requirements are met, 4 are partially met, 13 are not met, and 1 is not assessed. The open items concern unrecorded scripted protocols or missing export fields (a recorded segment-start tare and offset vector, per-taxel layout registration, measured camera-to-glove synchronization error, scripted Tasks~0--5, and a single continuous 1--2~h pilot). Until those recordings, per-channel press tests, and traceable reference-load calibrations complete (Comparison~E1), the production feature remains baseline-relative channel activation with validity and saturation masks, not calibrated force in newtons or certified anatomical contact sites.

\begin{table}[tbp]
\centering
\caption{Readiness audit of the Stage-0 field corpus (40.0 glove-hours) against a 22-item tactile-glove validation protocol (0 hardware/metric failures; open items require scripted capture or export additions).}
\label{tab:glove-gap-summary}
\small
\setlength{\tabcolsep}{3.5pt}
\begin{tabular}{@{}>{\raggedright\arraybackslash}p{.20\linewidth}
                >{\raggedleft\arraybackslash}p{.055\linewidth}
                >{\raggedleft\arraybackslash}p{.05\linewidth}
                >{\raggedleft\arraybackslash}p{.065\linewidth}
                >{\raggedleft\arraybackslash}p{.05\linewidth}
                >{\raggedleft\arraybackslash}p{.05\linewidth}
                >{\raggedright\arraybackslash}p{.40\linewidth}@{}}
\toprule
\rowcolor{TableHeadBg}\tabhead{Protocol group} & \tabhead{Items} & \tabhead{Met} & \tabhead{Partial} & \tabhead{Not} & \tabhead{N/A} & \tabhead{Established evidence vs.\ open gap} \\
\midrule
D1: Glove data & 5 & 1 & 2 & 2 & 0 & Raw 200~Hz zone ADC met; tare vector and per-taxel map open \\
D2: Video & 4 & 2 & 1 & 0 & 1 & 0-loss 30~fps head/wrist video met; sync error \& visibility open \\
Tasks 0--4: Primitives & 8 & 0 & 0 & 8 & 0 & Free-form work only; scripted pinch, cup, cable, load tasks open \\
Task 5: Repeatability & 2 & 0 & 0 & 2 & 0 & Doff/re-don re-tare and two-hand-size trials open \\
Task 6: Endurance & 3 & 1 & 1 & 1 & 0 & Multi-session 10~h shifts met; 1--2~h continuous pilot open \\
\midrule
Total & 22 & 4 & 4 & 13 & 1 & 0 failed checks; reliability proven, scripted E1 suite pending \\
\bottomrule
\end{tabular}
\end{table}

\paragraph{CyberScribe visual-only annotation audit.}
Two visual-only CyberScribe annotation configurations processed the same 18 egocentric recordings, about 4.18 hours per configuration (37 runs including a rerun). One configuration revisited 7 intervals and the other revisited 202, or 1.68 and 48.36 revisits per hour. During occluded onsets, releases, and handovers, review sometimes left the event boundary unresolved. This audit identifies intervals for the E2 comparison. On independently labeled recordings, E2 compares visual boundaries with those inferred after adding synchronized tactile channels and reports timing error with clock uncertainty.

\subsection{Body and hand reconstruction}
\label{sec:human-reconstruction}

\paragraph{Body: stereo observations, DPoser fitting, and articulated-body fusion.}
The fitting stage consumes front-view 2D body keypoints, camera calibration, and centered head tracking; downward-view keypoints are optional. The fit uses a DPoser prior and an SMPL-H body model. A two-view reprojection objective requires the fitted 3D skeleton to explain observations in both front fisheye cameras, while the body prior regularizes articulation \citep{lu2025dposerx,romero2017embodiedhands}.

The fitting output contains body translation, root orientation, body pose, 3D joints, and shape parameters. A merge stage combines this result with raw head and hand tracking and front-view elbow observations. It refines the upper-body configuration, connects the hand observations to the fitted body, and exports a final body record and a centered hand record. The body output stores, for each of $N$ frames, a 52-joint world-frame pose with a quaternion and position per joint. Shoulder refinement is disabled, so downward-view keypoints are not an active shoulder-refinement input.

\paragraph{Hand: WiLoR, stereo triangulation, and MANO refinement.}
The hand path is a split GPU--CPU pipeline. A hand-detection bounding-box prior and calibrated front stereo video feed the GPU stage, which runs WiLoR on cropped hand observations across frames and views. The CPU stage performs egocentric gating, stereo correspondence, triangulation, alignment, temporal smoothing, MANO refinement, compact export, and conversion into the centered hand coordinate convention. The fused implementation remains a fallback to the split pipeline. WiLoR supplies per-view localization and a parametric 3D hand estimate, which CyberOrigin's stereo post-processing reconciles across views \citep{potamias2024wilor,romero2017embodiedhands}.

The centered output exposes, per hand and frame, 21 three-dimensional keypoints, a frame-level validity mask, wrist/global orientation, timestamps, and MANO pose and shape metadata where available. The split implementation also records a shared MANO shape estimate per hand as metadata without rewriting the frame-level tracking data. Retargeting thus receives a time-indexed 3D hand configuration with a declared validity signal, but not the target robot's joint angles, tendon lengths, actuator commands, or measured contact forces.

\subsection{Body--hand fusion and quality contracts}
\label{sec:human-fusion}

\paragraph{Body quality check.}
The body quality check reprojects into the front stereo pair using independent 2D detections and calibration, reporting completeness, coverage, and upper-body (shoulder, elbow, wrist) reprojection errors. It checks consistency with image evidence, not against 3D motion-capture ground truth, and does not certify the metric accuracy of every joint.

\paragraph{Hand quality contract.}
The hand quality contract (version 1) reports four descriptive axes on the left/right validity intersection: detection completeness, temporal continuity, stereo consistency, and wrist-distance plausibility. Its default frame-mask gates cover missing detections, invalid bounding-box or WiLoR observations, wrist distance above 0.8~m, stereo reprojection inconsistency above 12~pixels, and wrist jumps above 1.5~m/s; the continuity metric bridges only interior gaps of at most five frames. These are data-quality rules, not robot-execution acceptance thresholds, and version 1 assigns no hand-level pass/warn/unusable verdict. CyberScribe carries the raw mask, invalid reasons, four metrics, and configuration version as confidence and eligibility metadata instead of collapsing them into a new binary gate.

\paragraph{Body--hand fusion and source-aware reconstruction.}
The body and hand streams are converted into compatible centered camera coordinates and aligned by timestamp. The production merge compares the observed hand wrist with the fitted body wrist, applies a trust decision, fills missing samples from neighboring valid observations, and interpolates short interior gaps. Longer or boundary gaps use an explicit fallback. The connected hand record carries source-coded validity, with distinct codes for real observations, interpolated samples, and body-substituted samples. A separate graft utility uses a different source-coding scheme, and the two encodings are kept separate.

Measured, interpolated, and body-substituted poses can all serve visualization or initialization but differ in evidentiary status. CyberScribe therefore stores the original hand validity mask, the fusion source code, the wrist alignment residual, and the reconstruction confidence as separate fields, and keeps the per-frame hand-quality report accessible after fusion. Interpolated or body-substituted samples are never relabeled as directly observed hand configurations (\ref{rule:lineage}).

Table~\ref{tab:existing-perception} summarizes the perception components and their outputs for CyberScribe.

\begin{table}[tbp]
\centering
\caption{Existing body and hand perception components and their outputs. Entries are implementation contracts, not uniform ground-truth accuracy.}
\label{tab:existing-perception}
\small
\begin{tabular}{@{}>{\raggedright\arraybackslash}p{.19\linewidth}>{\raggedright\arraybackslash}p{.39\linewidth}>{\raggedright\arraybackslash}p{.32\linewidth}@{}}
\toprule
\rowcolor{TableHeadBg}\tabhead{Component} & \tabhead{Current implementation path} & \tabhead{Output available to CyberScribe} \\
\midrule
Body fitting & Stereo 2D keypoints, calibration, head trajectory, DPoser prior, SMPL-H model & Body parameters, 3D joints, root trajectory, shape and fit diagnostics \\
Body merge & Head/hand tracking fusion and front-view elbow refinement & World-frame 52-joint pose record and centered connected-hand record \\
Hand pose & WiLoR per-view reconstruction followed by stereo matching, triangulation and MANO refinement & Per-frame 21-point 3D hand, wrist orientation, pose/shape metadata and validity \\
Body--hand fusion & Wrist trust selection, short-gap interpolation and explicit fallback source codes & Aligned body/hand trajectories with auditable source and confidence metadata \\
Quality reports & Body reprojection QC and descriptive hand quality axes & Completeness, coverage, reprojection, stereo consistency, continuity and plausibility signals \\
\bottomrule
\end{tabular}
\end{table}

\subsection{Interaction representation and retargeting outputs}
\label{sec:retarget-interaction}

\paragraph{From recognized motion to an interaction representation.}
The recognition stack supplies a structured \texttt{HumanEpisode}: synchronized egocentric observations, body and hand trajectories, head and camera poses, calibration, timestamps, tactile channels, semantic annotations, and quality, missingness, and provenance fields. Rather than copying the human skeleton into robot joint space, CyberScribe constructs an \texttt{InteractionSpec} or Human Interaction Graph relating task phase, manipulated object, body motion, hand configuration, contact events, and recovery conditions. The semantic task graph uses available task labels and video-derived object estimates; object identity and six-dimensional object pose stay uncertain or missing when the visual pipeline has not established them.

\paragraph{Body and hand retargeting.}
The body retargeter takes the recognized 6D wrist trajectory and upper-body configuration as task-space references and solves target-arm inverse kinematics subject to workspace, joint limits, collision constraints, bimanual coordination, and temporal smoothness. The hand retargeter maps the 21-point human hand configuration into target-robot fingertip directions, grasp configuration, and a feasible region in the robot's joint or tendon-controllable space. The mapping is functional: human finger joint angles are not robot actuator commands, and for a tendon-driven hand the output respects the coupling and reachable set of the tendon mechanism.

\paragraph{Contact retargeting.}
Contact retargeting adds information that pose cannot supply. After calibration and drift handling, the 22 tactile channels support time-localized regional contact events, relative intensity, and confidence, but a regional response does not identify a unique 3D contact point or force vector. An object-local contact anchor additionally requires an estimated object pose and a registered hand/object surface; without them, the record keeps a hand-region contact event in the sensor or hand-local frame.

The contact graph represents contact regions, onset and release times, confidence, object-relative anchors when available, and sub-second transitions such as asymmetric bimanual contact lead, pre-release grip easing, in-hand regrip, and bimanual load-transfer crossover. SPIDER-style physics retargeting optimizes a control sequence under the target robot's kinematic, contact, tendon, and actuator constraints. A fast path produces kinematic and regional-contact references at scale; a slower path runs physics-based trajectory optimization for higher-value control demonstrations. Both paths are evaluated by controller replay, not by a visualization that writes simulator state directly.

\paragraph{Full-information twin, Fast Gate, and transitions.}
Rather than discarding frontend context after kinematic fitting, CyberScribe packages each verified compilation as an immutable \textbf{4D Semantic-Physical Twin} $\mathcal W_{\rm twin}=(\mathcal G_{\rm 4D},\mathcal F_{\rm contact},\mathbf T_{0:T}^{\rm 11ch},\mathcal G_{\rm sem})$, uniting metric 4D scene and object geometry with signed-distance fields (SDFs), object-frame contact fingerprints, aligned 11-channel 200~Hz tactile traces, and the CyberScribe hierarchical subtask graph. Every candidate \texttt{RobotReference} traverses an open-loop \textbf{Zero-RL Physics Fast Gate} inside Virtual CyberDex to reject unphysical penetrations, unstable contacts, or tendon-infeasible trajectories before committing GPU reinforcement-learning compute, emitting \texttt{VerifiedDemonstration} records only for replays that pass. Only a robot model or physical robot executing an action and producing a state transition creates a \texttt{RobotTransition} for world-model supervision, preserving the protocol boundary of Section~\ref{sec:foundations}.

\subsection{Tactile event estimation}
\label{sec:retarget-tactile}

\paragraph{Tactile event estimation.}
The contact-event probability is conditioned on normalized tactile observations, hand--object distance, relative motion, and recent interaction history:
\begin{equation}
 p_t^{\mathrm{contact}} =
 P(c_t=1\mid \mathbf T_t,d_t,\mathbf v_t,h_t),
 \label{eq:cyberretarget-contact}
\end{equation}
where $\mathbf T_t$ is the baseline-corrected tactile feature vector in channel space, with validity-masked samples treated as missing and saturation-masked samples as right-censored; $d_t$ is the estimated hand--object distance, $\mathbf v_t$ is relative motion, and $h_t$ is a short temporal history. The probability is an event-level estimate, not a force reconstruction. It is trained and evaluated against independently annotated contact events (\ref{rule:independence}), reporting precision, recall, and F1, with confidence masks for occlusion, sensor drift, uncertain clock alignment, and unknown object geometry. A region label or object-local anchor is enabled only after a per-channel press test and surface registration establish that mapping.

\paragraph{From events to shared contact semantics.}
The nodes share contact semantics rather than an 11-channel layout: CyberScribe maps the estimated events into the vocabulary of Equation~\eqref{eq:contact-semantic-encoder}. Appendix~\ref{sec:formal-contact} defines the masked cross-source comparison, and Appendix~\ref{sec:glove-cross-ppu} lists the evidence each PPU type contributes (Table~\ref{tab:ppu-contact-consistency}).

\paragraph{Implementation order.}
The implementation order is: (1) preserve each glove's native 200~Hz stream (tagging native rate for any legacy 40~Hz archive), raw 24-bit ADC values, validity and saturation masks, sequence counters, and timestamp fields; (2) normalize clock domains into a synchronized view with explicit offset uncertainty, since NTP does not prove frame-level alignment; (3) compute baseline-relative activation from the 10-second segment-start hands-free tare; (4) estimate five-state contact-event probabilities from tactile derivatives, hand--object distance, relative motion, and temporal context; (5) fuse them with body/hand perception and CyberScribe annotations into the R03 Semantic-Physical Interaction Graph; and (6) audit cross-PPU consistency against Virtual PPU contact predictions and, where calibrated, Robotic PPU measurements.

\subsection{Component pipeline and integration boundary}
\label{sec:retarget-pipeline}

\paragraph{Component tree.}
Table~\ref{tab:cyberretarget-components} decomposes the retargeting sequence into nine engineering components, R01--R09. The semantic task graph is primarily R03; body and hand inverse kinematics are R04 and R05; contact graph construction spans R02 and R06; physics optimization is R07; and verified references and demonstrations are R08. R01 supplies the synchronized inputs, and R09 closes the loop through reusable interaction memory.

\begin{table}[!tb]
\centering
\caption{CyberScribe component tree (R01--R09). The last column names remaining integration work; status is in Table~\ref{tab:component-status}.}
\label{tab:cyberretarget-components}
\small
\begin{tabular}{@{}l >{\raggedright\arraybackslash}p{.25\linewidth}
  >{\raggedright\arraybackslash}p{.45\linewidth}
  >{\raggedright\arraybackslash}p{.17\linewidth}@{}}
\toprule
\rowcolor{TableHeadBg}\tabhead{ID} & \tabhead{Component} & \tabhead{Principal responsibilities} & \tabhead{Remaining work} \\
\midrule
R01 & Multimodal adapter & CyberCap stereo-RGB/IMU, DPoser-X/SMPL-H body, WiLoR/MANO hands, 200~Hz tactile streams, calibration and sync & Existing inputs; unified adapter integration \\
R02 & Tactile \& semantic sync & 10~s tare, baseline-relative activation, validity/saturation masks, $p_t^{\mathrm{contact}}$, and CyberScribe action boundaries & Field-audited stream; E1 calibration open \\
R03 & Semantic-physical graph & Stage-1 metric 4D alignment, causal phases ($S_0/S_1/S_2$), object-frame contact fingerprints, CyberScribe subtask graph & Real2Sim Stage-1 integration \\
R04 & Body retargeting & Wrist 6D references, arm IK, bimanual coordination, workspace, collision avoidance and trajectory smoothing & Robot-specific integration \\
R05 & Hand retargeting & 16-joint, 23-DoF fingertip/orientation mapping $q_R^\star$, joint limits, and unilateral tendon allocation $\mathbf f_\ell^\star\in\mathbb T_{\rm safe}$ & Robot-specific integration \\
R06 & Contact retargeting & Hand-surface registration, object-frame contact anchors, contact timing, and regrasp constraints & Integration and validation \\
R07 & Physics retargeting & SPIDER-style sampling, mode-agnostic force closure, outer-shell SDF clearance, and dynamics constraints & Research integration \\
R08 & Verified 4D twin & Full-info 4D Semantic-Physical Twin $\mathcal W_{\rm twin}$, Zero-RL Physics Fast Gate, and replay verification & Reference path; Fast Gate verification \\
R09 & Interaction memory & Grasp patterns, contact sequences, task templates, successful retargets, failure cases and cross-embodiment retrieval & Experience-memory link (Section~\ref{sec:memory}) \\
\bottomrule
\end{tabular}
\end{table}

\paragraph{Integration boundary.}
Figure~\ref{fig:cyberretarget-perception} shows where reconstruction, fusion, and retargeting meet. Body fitting, hand tracking, the body--hand merge, and their quality contracts are operational inputs; the stages from R02 onward are downstream CyberScribe work. The Human PPU exposes the recognition outputs through a stable \texttt{HumanEpisode} adapter rather than reimplementing the recognition models inside CyberScribe. Each downstream component exposes its own version, input lineage, confidence, and acceptance tests. R09 stores successful and failed retargeting attempts so that later campaigns can retrieve prior grasp and contact patterns; retrieval adds no physical observation (\ref{rule:replay}).

\paragraph{Reproducibility.}
For reproducibility, pin the perception and fusion versions and archive the episode schema and quality contract with the experiment manifest. Check model weights and dependencies against their version-specific upstream terms before deployment \citep{potamias2024wilor}.

\subsection{Retargeting stages and training interfaces toward CyberDex}
\label{sec:retarget-stages}

\paragraph{Mapping and validation path.}
Given an interaction reference $r_{0:T}$ from Equation~\eqref{eq:reference-map}, CyberScribe fits a confidence-weighted, temporally smooth trajectory for target embodiment $b$ by solving
\begin{equation}
 \hat u_{0:T-1}=\arg\min_{u_{0:T-1}\in \mathcal U_b}
  \sum_{t=0}^{T} w_t\,d\!\left(f_b(x_t),r_t\right)
  +\lambda_u\sum_{t=1}^{T-1}\|u_t-u_{t-1}\|^2 ,
 \label{eq:retarget}
\end{equation}
where $f_b$ expresses part motion and object-relative contact geometry, $w_t$ weights each time point by reconstruction confidence, $\lambda_u$ regularizes command changes, and $\mathcal U_b$ enforces collision clearance, active grasp constraints, and tendon limits. The kinematic and transmission stages that map Human PPU hand landmarks, body context, and CyberGlove contact events to CyberDex's 16 physical joints and 23 DoF are specified in Appendix~\ref{sec:hand-mapping} (Equations~\eqref{eq:hand-kinematic-map} and~\eqref{eq:tendon-allocation}). Infeasible or weakly observed segments receive a reason code and go to review. References run first on the Virtual CyberDex, then on the Robotic PPU after calibration and local safety checks.

\paragraph{Contact targets in training.}
In training, glove-derived contact features are privileged inputs to a teacher, critic, or auxiliary contact-prediction head. Where the robot-side CyberGlove is not installed and calibrated, a student distilled from the teacher uses deployment-available observations (vision, joint state, tendon and motor telemetry), and the sensor-availability gap is reported. The training manifest tags each contact target as human-measured, simulated, or robot-measured, with calibration and confidence masks.

\section{CyberGlove Measurement and Information Models}
\label{sec:cyberglove-implementation}
This appendix supports Section~\ref{sec:cyberglove} and the contact-consistency objective of Section~\ref{sec:contact-consistency}. It gives the CyberGlove observation model and digital twin, the pairwise comparison across PPU types, and the information measures that define what tactile sensing adds.

\subsection{Observation model and digital twin}
\label{sec:glove-observation-model}
The shared design fixes interface fields: channel IDs, packet schema, native timestamps, and quality masks. Each installation calibrates response to reference loads and registers sensing regions. Cross-embodiment trials compare contact phase, object response, and task completion.

For embodiment $b$, channel $i$ and time $t$, the candidate observation model is
\begin{align}
 F_{b,i}(t)&=\int_{\Omega_{b,i}}p_n(x,t)\,dA,\\
 Y_{b,i}(t)&=\mathcal Q_i\!\left(g_{\theta_i,\xi_b}
 (F_{b,i}(t),h_t)+\epsilon_{b,i}(t)\right),
 \label{eq:glove-observation}
\end{align}
where $\Omega_{b,i}$ is a registered sensing region, $p_n$ is normal pressure, $\theta_i$ denotes sensor parameters, $\xi_b$ denotes installation, preload and substrate effects, $h_t$ is loading history, and $\mathcal Q_i$ represents quantization and clipping. Discrete rigid-body solvers approximate the integral by aggregating contact forces over registered regions rather than producing a continuous pressure field.

\paragraph{CyberGlove digital twin and neural tactile conditioning.}
The Virtual CyberGlove uses separate surface maps and mounting parameters for human and robot hands. It aggregates model contact forces by registered region, applies the calibrated sensor response and clipping model, and emits generated channels with validity metadata. CyberWM takes a 50--100~ms window of baseline-relative activations and slopes $(\mathbf T_t,\dot{\mathbf T}_t)$ alongside hand and object geometry to predict the next contact (Section~\ref{sec:cybermimic}). Retain native samples as well as aligned task phases. Fit sensor parameters on controlled loads and score the predictions on held-out loads and poses.

\paragraph{Operational implications of the 200~Hz field inspection.}
Two ten-hour bilateral shifts yielded 40.0 glove-hours and 28,815,581 scans (Tables~\ref{tab:glove-criteria}--\ref{tab:glove-gap-summary}). Sequence numbers were continuous. The maximum inter-scan interval was 7.05~ms and the hourly p99 of the worst interval per second ranged from 5.53 to 5.68~ms (Figure~\ref{fig:glove-endurance}). These statistics describe the sensor clock. Timing a contact against a camera frame also requires measuring the offset between the devices. Clipping was localized to two palm channels, and the two shifts showed elevated medians on palm channels 7 and 8. Equation~\eqref{eq:glove-observation} therefore retains a per-installation baseline and a censoring flag for saturated samples. E1 measures how these choices affect event timing and the response to known loads.

\subsection{Cross-PPU consistency}
\label{sec:glove-cross-ppu}
Figure~\ref{fig:cyberglove-triangle} defines source pairs for Equation~\eqref{eq:contact-consistency}. Appendix~\ref{sec:formal-contact} specifies alignment and masks. Table~\ref{tab:ppu-contact-consistency} identifies the native signals and supported comparisons. Score shared contact semantics and task outcome under the physical constraints.

\begin{table}[tbp]
\centering
\caption{Native tactile signals and comparable contact events across the three PPU types.}
\label{tab:ppu-contact-consistency}
\small
\begin{tabular}{@{}>{\raggedright\arraybackslash}p{.13\linewidth}>{\raggedright\arraybackslash}p{.29\linewidth}>{\raggedright\arraybackslash}p{.28\linewidth}>{\raggedright\arraybackslash}p{.21\linewidth}@{}}
\toprule
\rowcolor{TableHeadBg}\tabhead{PPU source} & \tabhead{Native evidence} & \tabhead{Shared contact features} & \tabhead{Limitation} \\
\midrule
Human & Glove ADC channels, hand/body pose, video and task context & Contact onset/offset, relative activation, event phase, confidence & No force calibration; channel map unverified \\
Virtual & Solver contact pairs, impulses, normal/tangential quantities, relative motion & Predicted contact state, timing, slip and object-relative contact & Conditional on simulator and parameterization \\
Robotic & Target-hand tactile/force sensing, motor and kinematic telemetry, vision & Measured contact transition, stability, slip and task outcome & Sensor and embodiment calibration required \\
\bottomrule
\end{tabular}
\end{table}

\subsection{Task-relevant information from tactile sensing}
\label{sec:shared-tactile-information}
Hold electronics, channel identifiers, and acquisition protocol fixed. Measure how anatomy, compliance, fit, preload, contact area, and actuation affect each installation.

Let $X$ denote the latent physical state relevant to a task, $Y_V$ visual observations, $Y_K$ kinematic observations, and $Y_T$ tactile observations. The additional information supplied by tactile sensing is
\begin{equation}
 \Delta I_T=I(X;Y_T\mid Y_V,Y_K)
 =H(X\mid Y_V,Y_K)-H(X\mid Y_V,Y_K,Y_T).
 \label{eq:glove-information}
\end{equation}
Use the entropy difference when both entropies are defined. For a task variable $Z$, such as contact onset or grasp stability, estimate $I(Z;Y_T\mid Y_V,Y_K)$ from independent labels or held-out probabilistic predictions.

For local differentiable observation models $Y_s=\mu_s(X)+\epsilon_s$, $s\in\{V,K,T\}$, with conditionally independent Gaussian noise of fixed positive-definite covariance $R_s$ and Jacobian $J_s$, the incremental Fisher information is
\begin{equation}
 \Delta\Lambda_T=J_T^\top R_T^{-1}J_T\succeq0.
 \label{eq:glove-fisher}
\end{equation}
Combining the visual-kinematic precision $\Sigma_{VK}^{-1}=\Sigma_0^{-1}+J_V^\top R_V^{-1}J_V+J_K^\top R_K^{-1}J_K$ with $\Delta\Lambda_T\succeq 0$ contracts the local posterior covariance in the Loewner order,
\begin{equation}
 \Sigma_{\rm post}=\bigl(\Sigma_{VK}^{-1}+J_T^\top R_T^{-1}J_T\bigr)^{-1}\preceq\Sigma_{VK}.
 \label{eq:glove-posterior}
\end{equation}
When the hand occludes the object, the visual Jacobian can lose sensitivity to motion along the contact normal. A registered tactile channel adds information only in directions to which its response is sensitive. The 200~Hz scan clock fixes the nominal interval between samples at 5~ms. The uncertainty of an event time also depends on synchronization, sensor response, and the event detector. E1 estimates that uncertainty against an independent reference. Correlated sensor noise requires a joint covariance model, and abrupt contact transitions require checking the local linearization.

\paragraph{From observation to decision value.}
For loss $\operatorname{loss}(d,Z)$ and a decision $d$, define the Bayes risks
\begin{equation}
 R_0=\inf_f\mathbb E[\operatorname{loss}(f(Y_V,Y_K),Z)],\quad
 R_T=\inf_f\mathbb E[\operatorname{loss}(f(Y_V,Y_K,Y_T),Z)].
\end{equation}
If the tactile-informed decision class can ignore its new input, $R_T\le R_0$, and $R_0-R_T$ is the ideal gross decision value before instrumentation and processing costs. A finite trained model can do worse because of bias, missing data or domain shift, so the experiments in Section~\ref{sec:experiments} measure both perception quality and independent physical outcomes.

\section{CyberDex Execution and Transfer Protocol}
\label{sec:cyberhand-implementation}
This appendix supports Section~\ref{sec:cyberhand} and the CyberDex mapping of Section~\ref{sec:cyberretarget}. It gives the hardware layers and interfaces, the handcrafted Christmas tree toy assembly cell configuration, the cross-embodiment mapping and tendon models, and the transfer benchmark.

CyberDex is the Robotic PPU's five-finger tendon-driven hand design with 16 physical joints and 23 degrees of freedom (1 two-axis wrist joint, 3 thumb joints spanning 5 DoF, and 3 joints spanning 4 DoF on each of the four fingers). CyberGlove supplies tactile sensing, and Virtual CyberDex models the mechanism with Virtual CyberGlove. The hardware specification records tendon routing, actuator count, and operating limits separately from joint DoF. Task trials measure dexterity (\ref{rule:objective}).

\subsection{Hardware layers and interfaces}
\label{sec:cyberhand-hardware}
The hardware has five functional layers: (i) an articulated hand mechanism and its joint coordinate convention; (ii) a tendon transmission with versioned routing geometry and pretension configuration; (iii) actuators and their command and feedback interface; (iv) CyberGlove sensing with native channel, timestamp and quality metadata; and (v) a local runtime that coordinates kinematic commands, tendon constraints, tactile observations and safety actions. The manifest records the actual hardware revision, joint limits, transmission calibration, glove installation, firmware and controller versions. Any change to routing, glove mounting or actuator configuration creates a new hardware/calibration version.

\paragraph{Simulation digital model.}
The CyberDex simulation model decomposes the 16 physical joints into 23 orthogonal revolute axes corresponding 1:1 to the 23 physical degrees of freedom---2 wrist axes, 5 thumb axes (CMC rotation and abduction, MCP flexion and abduction, IP), and 4 axes on each of the four fingers (MCP flexion and abduction, PIP, DIP)---across 24 rigid links carrying CAD mass and inertia properties. To avoid spurious palm--finger contacts caused by coarse bounding hulls, collision geometry uses fine convex decomposition across every link with zero-pose self-overlap filtering and collision-checked canonical grasp poses, packaged consistently for MuJoCo, Isaac, PyBullet, and ROS. Joint travel bounds, wrist limits, and torque ceilings remain explicitly marked as placeholders pending physical hardware characterization (\ref{rule:objective}).

\paragraph{Human-like dexterity as a measurable objective.}
The dexterity benchmark covers precision pinch, power and tripod grasp, finger individuation, in-hand reorientation, contact transfer, release, and slip recovery. Report objects, task conditions, success criteria, repeatability, and safety limits.

\paragraph{Kinematic and tendon-space interfaces.}
The local controller converts a feasible CyberScribe reference $q_R^\star$ into tendon commands using the versioned routing map $\ell(q_R;\rho)$ and verified tension set $\mathbb T_{\rm safe}$ (Appendix~\ref{sec:hand-mapping}). Reject or re-optimize references outside the feasible set. The controller enforces joint, tendon, actuator, thermal, and stop limits (\ref{rule:safety}).

\paragraph{CyberGlove as the robotic tactile interface.}
Because robotic finger substrates differ from soft tissue in compliance, curvature, mounting preload and contact mechanics, the robotic glove has its own calibration, baseline, surface registration and validity profile. The installation is evaluated for changes in friction, effective fingertip geometry, range of motion and tendon load. Robot-side observations keep their own source type and hardware revision even when the packet schema matches the human side.

Figure~\ref{fig:cyberhand-mapping} (Section~\ref{sec:cyberhand}) illustrates how the three PPU types contribute to a shared interaction reference. The Virtual CyberDex produces model-conditioned joint, tendon, contact and virtual-glove outputs; physical CyberDex runs produce embodiment-specific measurements with new physical event identifiers. The PPU record keeps these evidence classes separate.

\subsection{Handcrafted Christmas tree toy assembly cell configuration}
\label{sec:cyberhand-cell}
A positioning arm carries CyberDex between a box station, an instrumented tree stand, and a tool dock. The box station supports the base as the hand lifts the lid. At the stand, the hand aligns blocks and tiers with the central dowel. The tool dock houses the glue gun and heat gun. The local controller checks tool state, power, and thermal interlocks before admitting a tool action (\ref{rule:safety}).

The cell measures each side of an interaction separately. For a tier snag, glove and tendon readings describe the grasp. Tracked tier pose and depth describe the part, and the stand measures the reaction force. For a tool operation, handle motion describes the grasp while switch state and thermal status describe the tool. The manifest identifies any stand, trigger attachment, or other support used by the end effector in Table~\ref{tab:embodiment-comparison}. Table~\ref{tab:insertion-contact-sequence} gives the expected sequence, and Appendix~\ref{sec:handoff-example} shows how the signals guide diagnosis.

\subsection{Cross-embodiment hand mapping and tendon feasibility}
\label{sec:hand-mapping}
Map reconstructed 3D landmarks, MANO pose, wrist pose, and tactile events into shared geometric and contact features. Then fit the target joint configuration and tendon commands.

Let $P_H(t)\in\mathbb R^{21\times3}$ denote reconstructed human hand landmarks, $G_H(t)$ the wrist and palm frame, $X_O(t)$ the object state, and $\mathbf p_t^{\mathrm H}$ the glove-derived contact distribution of Equation~\eqref{eq:contact-semantic-encoder}. A canonical descriptor is
\begin{equation}
 \Psi_H(t)=\big(G_H^{-1}P_H,\ X_O,\ \mathbf p_t^{\mathrm H},\ s_t,\ \Sigma_H\big),
 \label{eq:human-hand-descriptor}
\end{equation}
where $s_t$ is task phase and $\Sigma_H$ summarizes reconstruction and alignment uncertainty. Coordinates are expressed relative to the palm and, when reliably estimated, the object frame. Source masks and provenance are preserved.

For CyberDex, let $q_R\in\mathcal Q_R\subset\mathbb R^{23}$ be its joint configuration and $\mathrm{FK}_R(q_R)$ its forward-kinematic feature map, including comparable fingertip positions, palm pose and selected finger directions. A kinematic reference is
\begin{equation}
 q_R^\star(t)=\arg\min_{q_R\in\mathcal Q_R}
 \left[\lambda_p L_{\rm fingertip}+\lambda_o L_{\rm orientation}
 +\lambda_c L_{\rm contact}+\lambda_x L_{\rm object}
 +\lambda_s L_{\rm smooth}\right].
 \label{eq:hand-kinematic-map}
\end{equation}
The loss compares task features under target joint, collision, workspace, and contact constraints. If the feasible set is empty, return a reason or a reduced task objective.

Evaluate tendon feasibility using the versioned routing configuration $\rho$:
\begin{equation}
 \ell=\ell(q_R;\rho),\qquad
 J_\ell(q_R;\rho)=\frac{\partial\ell}{\partial q_R}.
 \label{eq:tendon-routing-jacobian}
\end{equation}
For tendon tension vector $\mathbf f_\ell$, the generalized tendon torque under the chosen excursion convention is
\begin{equation}
 \boldsymbol\tau_{\rm tendon}=-J_\ell(q_R;\rho)^\top \mathbf f_\ell.
 \label{eq:tendon-torque-map}
\end{equation}
The sign follows the definition of tendon excursion and is fixed by the calibrated transmission model. A tension allocation is
\begin{equation}
 \mathbf f_\ell^\star=\arg\min_{\mathbf f_\ell\in\mathbb T_{\rm safe}(q_R,\dot q_R)}
 \left\|J_\ell^\top \mathbf f_\ell+\boldsymbol\tau^\star\right\|_W^2+\lambda_f\|\mathbf f_\ell\|^2,
 \label{eq:tendon-allocation}
\end{equation}
where $\boldsymbol\tau^\star$ is the generalized torque required by the joint reference and $\mathbb T_{\rm safe}$ encodes the verified unilateral tendon, pretension, tension, length, motor, speed, thermal and safety constraints of the actual hardware. Numerical limits come from hardware specifications and calibration; none are assumed here. Redundant transmissions admit multiple tension vectors for similar generalized torques, which makes regularization and safety constraints part of the control design.

A generic joint-space dynamics model is
\begin{equation}
 M(q_R)\ddot q_R+C(q_R,\dot q_R)\dot q_R+g(q_R)+\boldsymbol\tau_f
 =\boldsymbol\tau_{\rm tendon}+J_c(q_R)^\top f_c,
 \label{eq:cyberhand-dynamics}
\end{equation}
where $f_c$ is the contact wrench and $J_c$ the contact Jacobian. The Virtual PPU uses a versioned instance of this model to test reachability and contact behavior; the Robotic PPU identifies its residuals from actuator, tendon and object observations.

The three mappings are
\begin{align}
 X_V^\star&=\Gamma_{\mathrm H\rightarrow \mathrm V}(\Psi_H;\theta_V),\\
 X_R^\star&=\Gamma_{\mathrm V\rightarrow \mathrm R}(X_V^\star;\theta_R),\\
 X_{R,\mathrm{direct}}^\star&=\Gamma_{\mathrm H\rightarrow \mathrm R}(\Psi_H;\theta_R).
 \label{eq:three-hand-maps}
\end{align}
$\theta_V$ and $\theta_R$ denote model and hardware calibration. Use the direct Human-to-Robotic map as the baseline under the same feasibility and safety gates. Compare the two paths in task and contact feature space:
\begin{equation}
 L_{\rm path}=D_{\Psi}\left(\Psi_R(X_R^\star),
 \Psi_R(X_{R,\mathrm{direct}}^\star)\right),
 \label{eq:hand-path-consistency}
\end{equation}
$\Psi_R$ extracts the robot task, contact, and object features corresponding to $\Psi_H$. The loss measures preservation of those features under target constraints.

\subsection{Human-to-CyberDex transfer benchmark}
\label{sec:cyberhand-benchmark}
This benchmark evaluates the mapping from the Human PPU hand representation to CyberDex, separating geometric reconstruction, tendon feasibility, tactile correspondence and task-level transfer. The DoF specification is a design input; dexterity is measured in Stage D.

\paragraph{Stage A: hardware and transmission qualification.}
Record the actual hand revision, joint coordinate convention and limits, tendon-routing version, actuator and controller versions, calibration state, and CyberGlove installation. Identify joint zero and direction, forward kinematics, tendon excursion versus actuator command, and repeatability over the approved operating range. Where instrumentation permits, characterize tendon tension, hysteresis, slack, friction and actuator response. Establish local stop conditions and a supervised low-energy commissioning envelope before contact tasks.

\paragraph{Stage B: kinematic and tendon-space mapping.}
E3 uses held-out Human PPU episodes partitioned by original session and participant (Appendix~\ref{sec:designs-rq1}, \ref{rule:independence}). Report orientation error, collision rate, tendon excursion, and measured tension-limit violations.

\paragraph{Stage C: CyberGlove cross-embodiment qualification.}
Run the robotic stage of E1 (Appendix~\ref{sec:module-experiments}) on the qualified hand: calibrate the robot-side installation separately from the human one, apply reference loads at registered sensor locations, and compare matched CyberDex tasks with and without the glove. Until this stage passes, compare masked baseline-relative features and contact-event semantics rather than raw channel values.

\paragraph{Stage D: task-level transfer.}
An E3 secondary analysis extends the hardware endpoint beyond tree-tier seating to ornament pinch, stable grasp, contact transfer, reorientation, controlled slip and release, and recovery. The Robotic PPU executes both direct transfer and transfer through Virtual CyberDex and Virtual CyberGlove. Report task success, contact-event F1 and timing with clock uncertainty, object pose error, recovery, execution time, human interventions, and cost. Include failures and uncertainty intervals.

\paragraph{Matched ablations and evidence boundary.}
On the same held-out tasks and objects, add human tactile events, virtual contact and tendon dynamics, and robot-side tactile feedback in turn at matched budgets. Score physical task success on robot runs (\ref{rule:sim}). Report the task suite, objects, operating envelope, and repetition count with any dexterity claims.

\section{Workload Specification and Execution Lifecycle}
\label{sec:workload-details}

A workload declares which question a node will answer and what it can spend (Section~\ref{sec:ppu}). This appendix follows a development request for a tier snag through node execution, run reconciliation, and selection of a follow-up measurement.

\subsection{Capability manifest, eligibility, and type-specific inputs}
\label{sec:workload-inputs}

\paragraph{Node capability manifest and admission predicate.}
Each PPU node $i$ publishes a versioned capability manifest
\begin{equation}
 \mathcal M_i=(k_i,\mathrm{Emb}_i,\mathrm{Out}_i,\mathrm{Ops}_i,
 \mathrm{Dom}_i,\mathrm{Cal}_i,\mathrm{Res}_i,\mathrm{Lim}_i),
 \label{eq:ppu-manifest}
\end{equation}
declaring its PPU type $k_i$, supported embodiments $\mathrm{Emb}_i$, provided output fields $\mathrm{Out}_i$, supported operations $\mathrm{Ops}_i$, declared operating domain $\mathrm{Dom}_i$, calibration and software state $\mathrm{Cal}_i$, resource profile $\mathrm{Res}_i$, and permission/safety constraints $\mathrm{Lim}_i$. A workload request $\omega$ (Equation~\eqref{eq:ppu-workload}) is eligible for node $i$ when
\begin{equation}
 \begin{aligned}
 \operatorname{Eligible}(\omega,i)=
 \mathbf 1\bigl[&o\in\mathrm{Ops}_i,\ %
 b(\omega)\in\mathrm{Emb}_i,\ %
 \chi\subseteq\mathrm{Dom}_i,\\
 &\mathrm{Cal}_i\succeq\mathrm{Cal}(\omega),\ %
 \mathcal Y\subseteq\mathrm{Out}_i,\
 \operatorname{Permitted}(\omega,\mathrm{Lim}_i)
 \bigr],
 \end{aligned}
 \label{eq:ppu-eligibility}
\end{equation}
where $\mathrm{Cal}_i\succeq\mathrm{Cal}(\omega)$ indicates that node calibration and software state meet or supersede the request, checked field by field across units, coordinate frames, temporal resolution, uncertainty, and missingness.

\paragraph{Human PPU.}
Appendix~\ref{sec:human-ppu-contract} lists the streams, permission record, acquisition records, and output fields of capture and replay workloads.

\paragraph{Virtual PPU.}
A virtual workload pins the simulator or model version, robot and fixture assets, collision geometry, material and contact parameters, actuator and transmission configuration, solver settings, integration step and substeps, initial-state distribution, policy or reference checkpoint, random seeds, and the physical observations used for calibration. The scenario states which parameters are fixed, sampled, or estimated, and the simulator's range of applicability. A tendon-driven hand adds routing geometry, tendon compliance, actuator limits, and transmission friction where modeled; a learned model adds its checkpoint, training-data lineage, and uncertainty estimate.

\paragraph{Robotic PPU.}
The local runtime first checks hardware health, fixture state, sensors, calibration, and reset completion. The run record holds the policy version, controller settings, sensor streams, command trace, and human interventions. Reset restores the declared initial conditions within measured tolerances and passes health checks before the next trial. When the cell state after an interrupted run is uncertain, the system reconciles the run and verifies the state instead of repeating a possibly non-idempotent action. The ledger records reset time, manual intervention, consumables, wear-related maintenance, and failed or aborted runs.

\subsection{Example declaration: Christmas tree tier snag diagnosis}
\label{sec:workload-example}
Table~\ref{tab:workload-spec} declares the handcrafted Christmas tree tier snag diagnosis of Section~\ref{sec:workload-declaration} as one machine-readable Physical Interaction Case; the operations field resolves to eligible nodes, and the budget field keeps separate source ceilings. Beyond structural schema checks, automated validation enforces six cross-field invariants: only physical human captures and robot trials add new physical event IDs; virtual rollouts are never labeled as real observations; CyberPhysics-Diag never reads qualification or sealed splits; verified certification requires a sealed confirmation evaluation item; planned cases carry no filled robot-trial results; and every expected contact maps to a declared skill phase while unknown physical parameters remain explicitly unassigned.

\begin{table}[tbp]
\centering
\caption{Illustrative CyberStudio workload declaration for the CyberDex Christmas tree tier snag diagnosis. The second column gives the corresponding component of Equation~\eqref{eq:ppu-workload}.}
\label{tab:workload-spec}
\small
\begin{tabular}{@{}>{\ttfamily}l c >{\raggedright\arraybackslash}p{.66\linewidth}@{}}
\toprule
\rowcolor{TableHeadBg}\tabhead{Field} & \tabhead{Symbol} & \tabhead{Example value} \\
\midrule
goal & $g$ & Separate reference, policy, and contact-model causes of a tree-tier dowel snag observed on hardware \\
conditions & $\chi$ & Target embodiment $b(\omega)$: CyberDex hardware revision, tendon-routing version, and robot-side CyberGlove installation, with their required calibration $\mathrm{Cal}(\omega)$; craft-stand and tree-tier family with declared bore-clearance and offset ranges \\
operations & $o$ & \texttt{human.replay} of eligible withdrawal-and-realignment intervals; \texttt{virtual.sweep} over bore clearance, offset, wood--felt friction, and tendon parameters with a pinned simulator and seeds; \texttt{robotic.execute} on development craft stands only \\
inputs & $\mathcal I$ & Policy checkpoint, CyberDex model version, tree-tier and stand assets, eligible Human PPU episode identifiers \\
outputs & $\mathcal Y$ & Contact-event sequence over $\mathcal C$, tier pose in palm and stand frames, seating depth, stand force, tendon telemetry, terminal status, and resource ledger \\
acceptance & $\kappa$ & Diagnostic decision rule; capability claims use Equation~\eqref{eq:insertion-acceptance} on sealed held-out craft stands \\
budget & $\mathbf B$ & Separate ceilings for GPU-hours, cell-hours, and operator minutes \\
\bottomrule
\end{tabular}
\end{table}

\subsection{Node execution lifecycle}
\label{sec:workload-lifecycle}
Figure~\ref{fig:ppu-lifecycle} gives the node states:

\begin{equation}
 \texttt{REQUESTED}\rightarrow\texttt{VALIDATED}
 \rightarrow\texttt{PREPARED}\rightarrow\texttt{RUNNING}
 \rightarrow\texttt{CHECKED}\rightarrow\texttt{COMMITTED}.
 \label{eq:ppu-state}
\end{equation}
Validation checks the manifest, schema, versions, permissions, and acceptance rule. Preparation verifies consent and streams for capture, assets and settings for simulation, or calibration and reset for a robot trial. The node commits the result after checking clocks, checksums, completeness, and terminal status.

\paragraph{Terminal states and retries.}
The terminal status $\sigma$ in Equation~\eqref{eq:operator} records six outcomes. A \emph{task success} meets the acceptance rule. A \emph{task failure} misses it during valid execution. An \emph{invalid run} records a prespecified setup or instrumentation defect and follows the exclusion and rerun protocol. A \emph{safety abort} ends execution and counts as a failed eligible attempt. \emph{Resource exhaustion} and \emph{infrastructure error} identify unfinished work. The ledger charges all six outcomes. A physical retry receives a new run ID and an event ID for each new interaction. A replay or virtual retry keeps its input IDs and records its own cost.

\paragraph{Result envelope.}
The result envelope records the workload, PPU and node IDs, input and configuration versions, output IDs, lineage, ledger, quality checks, terminal status, and human interventions.

\subsection{Rollout Intelligence trace and execution protocols}
\label{sec:rollout-trace}

Every Virtual and Robotic PPU rollout returns the seven layers in Table~\ref{tab:rollout-layers}. Each field records its source class, units, clock, and validity. Hardware records carry solver fields as inapplicable. Simulated contact forces carry the model version. A missing sensor channel has its own mask.

\begin{table}[tbp]
\centering
\caption{Seven-layer Rollout Intelligence trace returned by Virtual and Robotic PPU executions.}
\label{tab:rollout-layers}
\small
\setlength{\tabcolsep}{4pt}
\begin{tabular}{@{}>{\raggedright\arraybackslash}p{.18\linewidth}>{\raggedright\arraybackslash}p{.76\linewidth}@{}}
\toprule
\rowcolor{TableHeadBg}\tabhead{Trace layer} & \tabhead{Fields where applicable} \\
\midrule
Observation & Raw sensory streams, state estimates, occlusion/validity masks, native timestamps \\
Action & Policy output, low-level control commands, control frequency, actuator/tension limits \\
Dynamics & Object and hand poses, velocities, accelerations, applied force/torque, mechanical energy \\
Contact & Contact patches, normal/tangential forces, slip indicators, contact-phase event sequence \\
Numerical & Penetration depth, constraint residuals, solver warnings, \emph{effective} runtime engine parameters \\
Outcome & Task predicates, stage completion, failure/recovery labels, elapsed wall-clock and cell time \\
Provenance & Checkpoint, case and asset hashes, source-family ID, random seed, engine and calibration versions \\
\bottomrule
\end{tabular}
\end{table}

\textbf{Reference Replay} matches a physical boundary condition and compares the resulting object response to its measurement (Equation~\eqref{eq:lphys}). The manifest distinguishes a commanded position, an imposed constraint, and a measured applied force. \textbf{Diagnostic Rollout} changes a declared factor on development cases. \textbf{Evaluation Rollout} uses a frozen checkpoint and a sealed case family (Equation~\eqref{eq:svalid}). The trace records horizon and feedback for one-step prediction, open-loop multi-step prediction, and closed-loop control.

\subsection{Cluster-level run reconciliation}
\label{sec:run-reconciliation}
After a lost worker lease or a local interlock trip, the control plane reads the cell's authoritative log. A deterministic virtual job can run again from pinned inputs after charging the interrupted attempt. A physical node enters \texttt{RECONCILING} until the cell is ready for another contact. The local runtime commits buffered telemetry and marks incomplete artifacts. For a tool run, it verifies de-energization, cooling clearance, and fixture integrity. An explicit reset restores the declared initial state and the operator signs off where the local protocol requires it. The next trial receives a new run ID and physical event ID (Section~\ref{sec:pcc-deployment}).

\subsection{Worked handoff: Christmas tree tier snag diagnosis from the CyberGlove perspective}
\label{sec:handoff-example}
Consider a development case in which the assembly command continues, depth plateaus, and stand force rises (Figure~\ref{fig:ppu-jam-contract}). The stand records net fixture load during tier--dowel contact. The glove senses contact between the fingers and the tier. A change in glove activation alone leaves both a redistribution of finger load and a rotation of the part in the grasp plausible. Synchronize independent tier pose to the hand and stand frames. Rotation relative to the palm before the force rise favors an unstable grasp. A stable in-hand pose accompanied by a force rise at collar contact favors misalignment at the dowel. Timing intervals that overlap either sequence leave the order unresolved.

A simple peg-in-hole reference isolates the alignment question. In a paired virtual test, fix the peg in its grasp, match the tier's initial offset and bore clearance, and replay the approach and withdrawal. Repeating the test with the grasp free allows rotation as well as rim contact. If the two trajectories diverge only after in-hand rotation, request a synchronized object-pose and glove measurement on a development stand. If the fixed-grasp replay already misses contact depth, check the bore geometry and stand calibration before changing the policy. The subsequent recovery comparison uses the tree tier and kit conditions declared in Table~\ref{tab:workload-spec}. Each derivative retains the source interval, clocks, masks, and model version. The example traces illustrate the decision rule.

\section{Experimental Protocols}
\label{sec:protocol-details}

This appendix specifies the comparisons, diagnostic protocol, and staged validation behind Section~\ref{sec:experiments}.

\subsection{Designs of the twelve comparisons}
\label{sec:module-experiments}

\subsubsection{RQ1: evidence and transfer}
\label{sec:designs-rq1}
\begin{enumerate}[label=\textbf{E\arabic*.},widest=12,series=exps]
\item \textbf{CyberGlove qualification (prerequisite for H2).} \emph{Signal audit} of every recorded session, anchored by two ten-hour bilateral electronics-assembly shifts at 200~Hz, totaling 40.0 glove-hours (28,815,581 zero-loss scans; Table~\ref{tab:glove-field-ledger}): verify sequence continuity, clock stability, hourly jitter bounds, and validity/saturation masks, while keeping explicit clock transforms and resampling tags for any earlier mixed-rate (40~Hz/200~Hz) sessions before pooling. Each segment starts with a 10-second hands-free tare, a per-channel, per-hand press test verifies channel identity, saturated samples are right-censored, and invalid samples are missing. \emph{Mounting study:} an independent reference-load apparatus loads the same glove design on a rigid backing, a human hand, and CyberDex, with glove units and mounting order randomized to separate device from embodiment variation. Loads progress from tare and single-region loading to pinch, stable grasp, and controlled slip and release, characterizing baseline, repeated donning, force response, hysteresis, contact angle, cross-talk, sampling delay, and saturation. CyberDex with and without the glove quantifies effects on friction, range of motion, and tendon load. Human--Virtual pairs are qualified first; Virtual--Robotic and Human--Robotic pairs follow cell qualification and approval of the physical protocol. \emph{Primary endpoint:} channel detection F1 and onset and offset error in milliseconds with clock uncertainty. \emph{Also report:} calibration residual and repeatability; force calibration only against a traceable reference load.

\item \textbf{Tactile representation and CyberScribe annotation grounding (H2).} \emph{Arms:} five Human PPU representations: (i) visual-only CyberScribe annotation with no tactile input; (ii) raw ADC channels with validity masks; (iii) per-channel baseline-relative activation; (iv) contact-event probabilities and temporal phases fused with CyberScribe; (v) the contact-semantic objective of Equation~\eqref{eq:contact-consistency}. \emph{Held fixed:} original sessions and participant and session partitions. \emph{Primary endpoint:} contact-event and occluded action-boundary precision, recall, and F1 against independently adjudicated events, with onset and offset timing error. \emph{Also report:} region classification only after the E1 press test; force error in newtons only after force calibration.

\item \textbf{Contact- and tendon-aware retargeting (H2).} \emph{Arms:} (i) direct landmark-to-joint fitting and (ii) palm- and object-relative feature retargeting, both kinematic-only; (iii) retargeting with masked raw tactile channels; (iv) contact-semantic retargeting over the vocabulary $\mathcal C$; (v) arm (iv) with tendon-feasibility optimization. \emph{Held fixed:} Human PPU episodes, CyberDex model, object assets, and optimization budget. Each command sequence is replayed through the Virtual CyberDex controller from several prespecified initial fixture states. \emph{Primary endpoints:} (a) the fraction of eligible source segments that yield an executable CyberDex reference, meaning a successful constrained replay, with optimization failures and segments without a feasible reference kept in the denominator; (b) after CyberDex qualification, held-out CyberDex recovery of one fixed learner trained on each reference set under matched robot-hour and training-compute budgets. \emph{Also report:} contact-sequence order and timing against Table~\ref{tab:insertion-contact-sequence}, fingertip, palm, and object pose error, joint- and tendon-limit violations, and processing time per usable reference; after qualification, whether human-derived contact events predict the robot's measured contact phase.

\item \textbf{Human replay contribution (H1).} \emph{Arms:} task-local robot data; task-local robot data plus provenance-filtered human replay; a compute-matched repeat-sampling control on the task-local set. \emph{Held fixed:} robot-hour and training-compute budgets, virtual data, learner, and evaluation protocol. \emph{Primary endpoint:} held-out CyberDex recovery success on new objects and conditions (Equation~\eqref{eq:insertion-acceptance} on recovery trials); a decrease relative to task-local data counts as negative transfer. \emph{Pre-hardware endpoint:} the same contrast on the Virtual CyberDex with virtual task-local data, reported as a model-conditioned screen (\ref{rule:sim}).

\item \textbf{Virtual rollout, semantic amplification, and Sim2Sim contribution (H1).} \emph{Arms:} task-local robot data; plus semantic-guided Virtual CyberDex rollouts filtered by $\operatorname{SemEq}(\cdot)=1$ and tendon feasibility (Equation~\eqref{eq:sem-amp}) with cross-backend Sim2Sim screening; plus the same number of unguided randomized rollouts; an update-matched control that replays the task-local records. \emph{Held fixed:} robot-hour and training-compute budgets, human data, and learner. \emph{Primary endpoint:} held-out CyberDex recovery success; a decrease relative to task-local data counts as negative transfer from model bias. \emph{Pre-hardware endpoint:} as in E4. \emph{Also report:} cross-solver discrepancy rate, perturbation degradation, and scenario coverage.

\item \textbf{Combined sources across analytical RL and CyberWM R2S2R (H1).} \emph{Arms:} robot-only refinement on task-local robot data; imitation on human-derived references, analytical Virtual CyberDex RL, and physical post-training; imitation plus CyberWM pessimistic R2S2R with Embodiment Adapter $e_b$ (Equation~\eqref{eq:wm-pessimistic}) and physical post-training; and the same pipeline without the virtual stage. \emph{Held fixed:} robot-hour and training-compute budgets, reference set, architecture, checkpoint family, and environment settings, with each backend version recorded. \emph{Primary endpoint:} held-out recovery within the time and force limits. \emph{Pre-hardware endpoint:} as in E4. \emph{Also report:} peak force, time to seat, grasp losses, handheld tool trigger-force separation and thermal-interlock compliance ($T_j^+\le T_{\lim}$), protective stops, stage-wise failure attribution across Stages~1--3, and performance by offset and clearance band, with each stage's GPU-hours and robot-hours charged separately. CyberWM is scored separately offline by 10- and 30-step 6D pose error, contact-onset timing error, slip-detection F1, and 11-channel tactile waveform correlation on held-out sequences.
\end{enumerate}

\subsubsection{RQ2: orchestration}
\label{sec:designs-rq2}
\begin{enumerate}[label=\textbf{E\arabic*.},widest=12,resume*=exps]
\item \textbf{Targeted calibration and Physics Exam (H3).} \emph{Arms:} CyberPhysics-Diag residual- or information-guided physical trial selection (ablation across default parameters, visual-geometry calibration, trajectory calibration, and tactile/contact calibration); a stratified random calibration schedule. \emph{Held fixed:} robot-hour budget and the fitted simulation model, including contact and tendon parameters, with effective runtime solver snapshots logged. \emph{Primary endpoint:} held-out physical residual $L_{\rm phys}$ (Equation~\eqref{eq:lphys}) and transition prediction error on an independent calibration test set, reported alongside evidence coverage. \emph{Also report:} error decomposition (Equation~\eqref{eq:sim-error-decomp}) and downstream recovery.

\item \textbf{Adaptive experiment selection and algorithm composition (H4).} \emph{Arms:} CyberAgent selection among candidate Robotic PPU trials (paired with logged modular algorithm-composition updates across Real2Sim, Sim2Sim, and CyberWM where admissible); a fixed expert schedule on a static pipeline; a feasible stratified-random schedule. Independent campaigns start from the same checkpoint family and the same record of simulated success paired with hardware tier snagging. \emph{Held fixed:} candidate trial conditions, robot-hour budget, human and virtual workloads (identical across arms), evaluation cadence, and safety gates. Schedules are assigned at the campaign or cell-block level, with interference accounted for when campaigns share queues. \emph{Primary endpoint:} held-out capability improvement per allocated robot-hour, including setup, reset, and aborted runs. \emph{Also report:} operator minutes, elapsed time, reproducibility of the experiment record, and failure-classification accuracy on a separately adjudicated subset.

\item \textbf{Cross-task memory (H5).} \emph{Arms:} sequential training on task families with shared memory, task-local memory, or a shared replay pool without relevance filtering. \emph{Held fixed:} initial models and per-task data ceilings. \emph{Primary endpoint:} additional robot-hours of physical data to reach the threshold on later tasks. \emph{Also report:} elapsed time to threshold, negative transfer and effects of incompatible embodiments.
\end{enumerate}

\subsubsection{RQ3: scaling and economics}
\label{sec:designs-rq3}

\paragraph{E10. Evidence-driven allocation to confirmed qualification (H6).}
\emph{Arms.} The adaptive arm ranks eligible Human, Virtual, and Robotic PPU jobs from the evidence accumulated in its campaign. The fixed arm follows a prespecified resource mix and job order, with identical admissibility checks and fallback rules. Randomize campaigns within matched task, site, and capacity blocks; where shared queues can interfere, isolate capacity or randomize whole capacity blocks. A robotic-only schedule is a separate sensitivity comparison.

\emph{Held fixed.} Share the starting checkpoint, task and fixture distributions, job eligibility, resource ceilings, qualification cadence, stopping rules, and cost boundary. Reserve the confirmation fixtures before fitting and open them only after freezing the first qualifying checkpoint. End the campaign at the independent verdict or the preregistered horizon. Keep confirmation outcomes outside policy selection.

\emph{Primary endpoint.} Compare the mean of Equation~\eqref{eq:e10-time} across assigned campaigns at the unit of randomization. Record release, first qualification, and independent verdict separately. Assign $H$ for no confirmed qualification by $H$, including budget exhaustion before qualification, failed confirmation, or a verdict after the horizon. Apply the preregistered decision margin to the arm difference and its uncertainty.

\emph{Also report.} Report time to independent verdict by verdict status, the fraction with no verdict at $H$, and the fraction with confirmed qualification. Itemize spend at first qualification and total spend through campaign stop or $H$, including confirmation, setup, and unsuccessful work. Report safety stops by arm.

\begin{enumerate}[label=\textbf{E\arabic*.},widest=12,start=11]
\item \textbf{Parallel robotic throughput (H7).} \emph{Arms:} a planned sequence of robot-cell counts starting from one qualified CyberDex robot cell, for a task family with automated reset and a shared fixture protocol; calendar blocks replicated per configuration. \emph{Held fixed:} per-cell task distributions, reset procedure, fixture protocol, supervision rules, and evaluation rules. \emph{Primary endpoint:} supervision minutes per valid trial as a function of cell count. H7 is supported if the upper confidence bound of the ratio between the largest cell count and the single cell lies below a prespecified scaling margin; a ratio consistent with one corresponds to one-for-one growth and the failure condition. \emph{Also report:} valid trials per calendar hour, reset and maintenance time, and invalid-run fraction.

\item \textbf{Multidimensional scaling, marginal diversity, and equal-cost portfolios (H8).} \emph{Arms:} (a) a factorial design crossing planned low and high levels of human sessions, virtual scenarios, and robotic groups; (b) equal-cost portfolios: one mixed portfolio and one single-source portfolio per source, each with the same total cost under the resource ledger and Equation~\eqref{eq:cost}. \emph{Held fixed:} training compute, learner, and sealed CyberPhysics-Eval protocol. \emph{Primary endpoints:} for (a), the interaction contrasts of Equation~\eqref{eq:interaction}; for (b), the held-out physically valid capability difference ($S_{\rm valid}$, Equation~\eqref{eq:svalid}) between the mixed portfolio and the best single-source portfolio, identified on the development partition before the final partition opens, with uncertainty via source-family cluster bootstrap. \emph{Also report:} repetition versus diversity returns $R_n, R_D$ and $U(\Delta D)$ (Equation~\eqref{eq:data-utility}), the five-source false-saturation audit (Section~\ref{sec:data-value-saturation}), a test of Equation~\eqref{eq:scaling} against alternatives, and the fit of Equation~\eqref{eq:wearable-scaling} on the human axis.
\end{enumerate}

\subsection{Worked protocol: from tier--dowel snag to the next test}
\label{sec:jam-protocol}

Consider a diagnostic pair: a CyberDex policy seats the handcrafted Christmas tree tier in simulation, and the corresponding hardware trial snags on the trunk dowel tip. Both records share a scenario identifier with the intended initial pose, grasp, craft-stand and calibration versions, policy checkpoint, and timing. The Robotic PPU record preserves the measured tier pose, stand force trace, robot-side glove channels, tendon telemetry, protective-stop status, and sensor provenance; the Virtual PPU record carries the simulator version and the assumed contact and tendon parameters. Appendix~\ref{sec:handoff-example} interprets the glove and stand signals of this pair; the discrepancy selects which cause the next workload tests.

\paragraph{Change the reference, the learner, or the experiment schedule.}
For E3, the Human PPU retrieves eligible withdrawal and realignment examples, and the Virtual PPU compares CyberScribe with and without contact and tendon constraints on those episodes, pairing feasibility and contact timing over the E3 denominator. For E5 and E6, a Virtual PPU sweeps the same initial offsets over a fixed reference set, and Robotic PPUs compare recovery at matched conditions. If the reference is feasible but the policy still fails, the policy's recovery after perturbation is compared with the reference's feasibility under that perturbation.

For E7 and E8, CyberAgent proposes the next admissible test from the diagnostic record. If simulated outcomes are sensitive to the assumed fingertip--tier friction, a targeted Robotic PPU trial tests whether simulated and measured grasp transitions agree there, scored as in E7. Each step logs the selection rationale, budget charged, and evidence that changes the next decision; diagnostic outcomes enter experience memory with their source and permitted use.

\paragraph{Score the next decision and the final capability separately.}
Scheduling is scored per campaign with the E8 endpoint: the gain from the starting to the final frozen checkpoint on the common robotic protocol per allocated robot-hour, with gain and hours also reported separately. Scheduled qualification looks use a reserved qualification partition under the prespecified sequential rule; the final confirmation set stays sealed (\ref{rule:independence}).

\subsection{Staged validation plan}
\label{sec:staged-validation}

\paragraph{Stage 0: acquisition and annotation audit.}
The field audit covers two bilateral shifts, 40.0 glove-hours, and 28,815,581 scans at a nominal 200~Hz (Table~\ref{tab:glove-field-ledger}). The visual review covers 18 recordings totaling 4.18~h. E1 adds physical channel registration and calibration against reference loads.

\paragraph{Stage 1: one traceable replay-to-simulation case.}
The \href{https://github.com/CyberOrigin2077/From-GPU-to-PPU/tree/308fd116c4e9ad264545dcc8c8c2f36b51ff87d9/validation/stage1}{Stage 1 verification bundle} contains a versioned synthetic fixture, a deterministic virtual contact model, and an expected trace. Its record uses the workbench fields for operation, field classes, and lineage. Replay preserves sample IDs and masks invalid samples. The simulation links to the reference it consumes, while the workbench marks contextual links as references. The verifier checks the checksum and reproduces the expected record. The bundle contributes zero physical observations.

The measured-data check requires authorized CyberGlove intervals and independent annotations. Freeze source IDs, clocks, masks, split, and labels before replay. Report event eligibility, timing uncertainty, and agreement at the prespecified tolerance, and repeat the pinned virtual run.

\paragraph{Stage 2: target-hardware qualification.}
Qualify one robot cell for repeatable setup, timing, measurement, reset, and protective stopping. Define separate source budgets and a held-out physical acceptance protocol (Section~\ref{sec:hardware-acceptance}), then compare a fixed and an evidence-driven workload schedule (E10). Report failures, interventions, and uncertainty alongside time and cost to capability.

\subsection{Sensitivity analyses, censoring, and reporting}
\label{sec:protocol-reporting}

\paragraph{Preregistration and randomization.}
Pilot runs estimate variance and qualify equipment; sample size, replication, budgets, decision margins, and the multiplicity strategy are preregistered before the final test set opens. Policy order is randomized within feasible blocks (fixture instance, clearance band, cell, day), and uncertainty is estimated at the unit of randomization. Where feasible, three further comparisons are reported outside E1--E12: egocentric video alone versus multimodal human recordings, model-based versus model-free policy refinement, and transfer within versus across embodiments, each under matched resources and on disjoint evaluation instances.

\paragraph{Exclusions, stops, and censoring.}
A protective stop during eligible execution counts as an unsuccessful trial under Equation~\eqref{eq:insertion-acceptance} and is also reported separately. Instrumentation failures that make scoring impossible stay in the audit and follow a prespecified exclusion and rerun procedure; results are reported with and without disputed exclusions when admissible. Budget exhaustion, qualification failure, and failed confirmation are reported separately; E10 keeps all assigned campaigns in its restricted-time endpoint. Release evidence lists every checkpoint, fixture and calibration version, source episode, run manifest, and disallowed or aborted attempt.

\par\vspace{14pt}
\makeatletter
\addtocontents{toc}{\protect\let\protect\l@section\protect\ttl@savedsection}
\makeatother
\bibliographystyle{unsrtnat}
\renewcommand{\bibsection}{\reporthead{References}\section*{References}\addcontentsline{toc}{section}{References}}
\begingroup
\raggedright
\small
\linespread{.97}\selectfont
\setlength{\parskip}{0pt}
\setlength{\bibsep}{1.5pt plus .5pt minus .2pt}
\bibliography{references}

\begin{thebibliography}{75}
\providecommand{\natexlab}[1]{#1}
\providecommand{\url}[1]{\texttt{#1}}
\expandafter\ifx\csname urlstyle\endcsname\relax
  \providecommand{\doi}[1]{doi: #1}\else
  \providecommand{\doi}{doi: \begingroup \urlstyle{rm}\Url}\fi

\bibitem[{NVIDIA}(2026)]{nvidiaCudaGuide}
{NVIDIA}.
\newblock {CUDA} programming guide.
\newblock NVIDIA documentation, version 13.5, 2026.
\newblock URL \url{https://docs.nvidia.com/cuda/cuda-programming-guide/}.
\newblock Accessed December 2026.

\bibitem[Kaplan et~al.(2020)Kaplan, McCandlish, Henighan, Brown, Chess, Child,
  Gray, Radford, Wu, and Amodei]{kaplan2020scaling}
Jared Kaplan, Sam McCandlish, Tom Henighan, Tom~B. Brown, Benjamin Chess, Rewon
  Child, Scott Gray, Alec Radford, Jeffrey Wu, and Dario Amodei.
\newblock Scaling laws for neural language models.
\newblock arXiv:2001.08361, 2020.

\bibitem[Hoffmann et~al.(2022)Hoffmann, Borgeaud, Mensch,
  et~al.]{hoffmann2022compute}
Jordan Hoffmann, Sebastian Borgeaud, Arthur Mensch, et~al.
\newblock Training compute-optimal large language models.
\newblock In \emph{Advances in Neural Information Processing Systems},
  volume~35, pages 30016--30030, 2022.
\newblock \doi{10.52202/068431-2176}.

\bibitem[{Open X-Embodiment Collaboration} et~al.(2024){Open X-Embodiment
  Collaboration}, O'Neill, Rehman, et~al.]{oneill2023openx}
{Open X-Embodiment Collaboration}, Abby O'Neill, Abdul Rehman, et~al.
\newblock {Open X-Embodiment}: Robotic learning datasets and {RT-X} models.
\newblock In \emph{Proceedings of the IEEE International Conference on Robotics
  and Automation (ICRA)}, pages 6892--6903, 2024.
\newblock \doi{10.1109/ICRA57147.2024.10611477}.

\bibitem[Khazatsky et~al.(2024)Khazatsky, Pertsch, Nair,
  et~al.]{khazatsky2024droid}
Alexander Khazatsky, Karl Pertsch, Suraj Nair, et~al.
\newblock {DROID}: A large-scale in-the-wild robot manipulation dataset.
\newblock In \emph{Proceedings of Robotics: Science and Systems (RSS)}, 2024.
\newblock \doi{10.15607/RSS.2024.XX.120}.

\bibitem[Black et~al.(2025{\natexlab{a}})Black, Brown, Darpinian,
  et~al.]{black2025pi05}
Kevin Black, Noah Brown, James Darpinian, et~al.
\newblock {$\pi_{0.5}$}: A vision-language-action model with open-world
  generalization.
\newblock In \emph{Proceedings of the 9th Conference on Robot Learning (CoRL)},
  volume 305 of \emph{Proceedings of Machine Learning Research}, pages 17--40,
  2025{\natexlab{a}}.
\newblock URL \url{https://proceedings.mlr.press/v305/black25a.html}.

\bibitem[Lin et~al.(2025)Lin, Hu, Sheng, Wen, You, and Gao]{lin2024datascaling}
Fanqi Lin, Yingdong Hu, Pingyue Sheng, Chuan Wen, Jiacheng You, and Yang Gao.
\newblock Data scaling laws in imitation learning for robotic manipulation.
\newblock In \emph{Proceedings of the International Conference on Learning
  Representations (ICLR)}, 2025.
\newblock URL \url{https://openreview.net/forum?id=pISLZG7ktL}.

\bibitem[Grauman et~al.(2024)Grauman, Westbury, Torresani,
  et~al.]{grauman2023egoexo}
Kristen Grauman, Andrew Westbury, Lorenzo Torresani, et~al.
\newblock {Ego-Exo4D}: Understanding skilled human activity from first- and
  third-person perspectives.
\newblock In \emph{Proceedings of the IEEE/CVF Conference on Computer Vision
  and Pattern Recognition (CVPR)}, pages 19383--19400, 2024.
\newblock \doi{10.1109/CVPR52733.2024.01834}.

\bibitem[Kareer et~al.(2025)Kareer, Patel, Punamiya, Mathur, Cheng, Wang,
  Hoffman, and Xu]{kareer2024egomimic}
Simar Kareer, Dhruv Patel, Ryan Punamiya, Pranay Mathur, Shuo Cheng, Chen Wang,
  Judy Hoffman, and Danfei Xu.
\newblock {EgoMimic}: Scaling imitation learning via egocentric video.
\newblock In \emph{Proceedings of the IEEE International Conference on Robotics
  and Automation (ICRA)}, pages 13226--13233, 2025.
\newblock \doi{10.1109/ICRA55743.2025.11127989}.

\bibitem[Makoviychuk et~al.(2021)Makoviychuk, Wawrzyniak, Guo, Lu, Storey,
  Macklin, Hoeller, Rudin, Allshire, Handa, and State]{makoviychuk2021isaac}
Viktor Makoviychuk, Lukasz Wawrzyniak, Yunrong Guo, Michelle Lu, Kier Storey,
  Miles Macklin, David Hoeller, Nikita Rudin, Arthur Allshire, Ankur Handa, and
  Gavriel State.
\newblock {Isaac Gym}: High performance {GPU} based physics simulation for
  robot learning.
\newblock In \emph{Proceedings of the Neural Information Processing Systems
  Track on Datasets and Benchmarks}, volume~1, 2021.
\newblock URL
  \url{https://datasets-benchmarks-proceedings.neurips.cc/paper/2021/hash/28dd2c7955ce926456240b2ff0100bde-Abstract-round2.html}.

\bibitem[Grauman et~al.(2022)Grauman, Westbury, Byrne,
  et~al.]{grauman2021ego4d}
Kristen Grauman, Andrew Westbury, Eugene Byrne, et~al.
\newblock {Ego4D}: Around the world in 3,000 hours of egocentric video.
\newblock In \emph{Proceedings of the IEEE/CVF Conference on Computer Vision
  and Pattern Recognition (CVPR)}, pages 18995--19012, 2022.
\newblock URL
  \url{https://openaccess.thecvf.com/content/CVPR2022/html/Grauman_Ego4D_Around_the_World_in_3000_Hours_of_Egocentric_Video_CVPR_2022_paper.html}.

\bibitem[Liu et~al.(2022)Liu, Liu, Jiang, Lyu, Wan, Shen, Liang, Fu, Wang, and
  Yi]{liu2022hoi4d}
Yunze Liu, Yun Liu, Che Jiang, Kangbo Lyu, Weikang Wan, Hao Shen, Boqiang
  Liang, Zhoujie Fu, He~Wang, and Li~Yi.
\newblock {HOI4D}: A {4D} egocentric dataset for category-level human-object
  interaction.
\newblock In \emph{Proceedings of the IEEE/CVF Conference on Computer Vision
  and Pattern Recognition (CVPR)}, pages 21013--21022, 2022.

\bibitem[Fan et~al.(2023)Fan, Taheri, Tzionas, Kocabas, Kaufmann, Black, and
  Hilliges]{fan2023arctic}
Zicong Fan, Omid Taheri, Dimitrios Tzionas, Muhammed Kocabas, Manuel Kaufmann,
  Michael~J. Black, and Otmar Hilliges.
\newblock {ARCTIC}: A dataset for dexterous bimanual hand-object manipulation.
\newblock In \emph{Proceedings of the IEEE/CVF Conference on Computer Vision
  and Pattern Recognition (CVPR)}, pages 12943--12954, 2023.

\bibitem[Chi et~al.(2024)Chi, Xu, Pan, Cousineau, Burchfiel, Feng, Tedrake, and
  Song]{chi2024umi}
Cheng Chi, Zhenjia Xu, Chuer Pan, Eric Cousineau, Benjamin Burchfiel, Siyuan
  Feng, Russ Tedrake, and Shuran Song.
\newblock {Universal Manipulation Interface}: In-the-wild robot teaching
  without in-the-wild robots.
\newblock In \emph{Proceedings of Robotics: Science and Systems (RSS)}, 2024.
\newblock \doi{10.15607/RSS.2024.XX.045}.

\bibitem[Wang et~al.(2024)Wang, Shi, Wang, Zhang, Fei-Fei, and
  Liu]{wang2024dexcap}
Chen Wang, Haochen Shi, Weizhuo Wang, Ruohan Zhang, Li~Fei-Fei, and C.~Karen
  Liu.
\newblock {DexCap}: Scalable and portable mocap data collection system for
  dexterous manipulation.
\newblock In \emph{Proceedings of Robotics: Science and Systems (RSS)}, 2024.
\newblock \doi{10.15607/RSS.2024.XX.043}.

\bibitem[Sundaram et~al.(2019)Sundaram, Kellnhofer, Li, Zhu, Torralba, and
  Matusik]{sundaram2019learning}
Subramanian Sundaram, Petr Kellnhofer, Yunzhu Li, Jun-Yan Zhu, Antonio
  Torralba, and Wojciech Matusik.
\newblock Learning the signatures of the human grasp using a scalable tactile
  glove.
\newblock \emph{Nature}, 569\penalty0 (7758):\penalty0 698--702, 2019.
\newblock \doi{10.1038/s41586-019-1234-z}.

\bibitem[Yuan et~al.(2017)Yuan, Dong, and Adelson]{yuan2017gelsight}
Wenzhen Yuan, Siyuan Dong, and Edward~H. Adelson.
\newblock {GelSight}: High-resolution robot tactile sensors for estimating
  geometry and force.
\newblock \emph{Sensors}, 17\penalty0 (12):\penalty0 2762, 2017.
\newblock \doi{10.3390/s17122762}.

\bibitem[Bhirangi et~al.(2024)Bhirangi, Pattabiraman, Erciyes, Cao,
  Hellebrekers, and Pinto]{bhirangi2024anyskin}
Raunaq Bhirangi, Venkatesh Pattabiraman, Enes Erciyes, Yifeng Cao, Tess
  Hellebrekers, and Lerrel Pinto.
\newblock {AnySkin}: Plug-and-play skin sensing for robotic touch.
\newblock arXiv:2409.08276, 2024.

\bibitem[Yin et~al.(2026)Yin, Qi, Wi, Kundu, Lambeta, Yang, Wang, Wu, Malik,
  and Hellebrekers]{yin2026osmo}
Jessica Yin, Haozhi Qi, Youngsun Wi, Sayantan Kundu, Mike Lambeta, William
  Yang, Changhao Wang, Tingfan Wu, Jitendra Malik, and Tess Hellebrekers.
\newblock {OSMO}: Open-source tactile glove for human-to-robot skill transfer.
\newblock \emph{IEEE Robotics and Automation Letters}, 11\penalty0
  (7):\penalty0 8347--8354, 2026.
\newblock \doi{10.1109/LRA.2026.3692034}.

\bibitem[{OpenAI} et~al.(2020){OpenAI}, Andrychowicz, Baker,
  et~al.]{openai2018hand}
{OpenAI}, Marcin Andrychowicz, Bowen Baker, et~al.
\newblock Learning dexterous in-hand manipulation.
\newblock \emph{The International Journal of Robotics Research}, 39\penalty0
  (1):\penalty0 3--20, 2020.
\newblock \doi{10.1177/0278364919887447}.

\bibitem[Shaw et~al.(2023)Shaw, Agarwal, and Pathak]{shaw2023leaphand}
Kenneth Shaw, Ananye Agarwal, and Deepak Pathak.
\newblock {LEAP Hand}: Low-cost, efficient, and anthropomorphic hand for robot
  learning.
\newblock In \emph{Proceedings of Robotics: Science and Systems (RSS)}, 2023.
\newblock \doi{10.15607/RSS.2023.XIX.089}.

\bibitem[Qin et~al.(2023)Qin, Yang, Huang, {Van Wyk}, Su, Wang, Chao, and
  Fox]{qin2023anyteleop}
Yuzhe Qin, Wei Yang, Binghao Huang, Karl {Van Wyk}, Hao Su, Xiaolong Wang,
  Yu-Wei Chao, and Dieter Fox.
\newblock {AnyTeleop}: A general vision-based dexterous robot arm-hand
  teleoperation system.
\newblock In \emph{Proceedings of Robotics: Science and Systems (RSS)}, 2023.
\newblock \doi{10.15607/RSS.2023.XIX.015}.

\bibitem[Cheng et~al.(2025)Cheng, Li, Yang, Yang, and
  Wang]{cheng2024opentelevision}
Xuxin Cheng, Jialong Li, Shiqi Yang, Ge~Yang, and Xiaolong Wang.
\newblock {Open-TeleVision}: Teleoperation with immersive active visual
  feedback.
\newblock In \emph{Proceedings of the 8th Conference on Robot Learning (CoRL)},
  volume 270 of \emph{Proceedings of Machine Learning Research}, pages
  2729--2749, 2025.
\newblock URL \url{https://proceedings.mlr.press/v270/cheng25b.html}.

\bibitem[Fu et~al.(2025)Fu, Zhao, Wu, Wetzstein, and Finn]{fu2024humanplus}
Zipeng Fu, Qingqing Zhao, Qi~Wu, Gordon Wetzstein, and Chelsea Finn.
\newblock {HumanPlus}: Humanoid shadowing and imitation from humans.
\newblock In \emph{Proceedings of the 8th Conference on Robot Learning (CoRL)},
  volume 270 of \emph{Proceedings of Machine Learning Research}, pages
  2828--2844, 2025.
\newblock URL \url{https://proceedings.mlr.press/v270/fu25a.html}.

\bibitem[{Torne Villasevil} et~al.(2024){Torne Villasevil}, Simeonov, Li, Chan,
  Chen, Gupta, and Agrawal]{torne2024rialto}
Marcel {Torne Villasevil}, Anthony Simeonov, Zechu Li, April Chan, Tao Chen,
  Abhishek Gupta, and Pulkit Agrawal.
\newblock Reconciling reality through simulation: A real-to-sim-to-real
  approach for robust manipulation.
\newblock In \emph{Proceedings of Robotics: Science and Systems (RSS)}, 2024.
\newblock \doi{10.15607/RSS.2024.XX.015}.

\bibitem[Pan et~al.(2025)Pan, Wang, Qi, Urain, Liu, Bharadhwaj, Sharma, Wu,
  Shi, Malik, and Hogan]{pan2025spider}
Chaoyi Pan, Changhao Wang, Haozhi Qi, Julen Urain, Zixi Liu, Homanga
  Bharadhwaj, Akash Sharma, Tingfan Wu, Guanya Shi, Jitendra Malik, and
  Francois Hogan.
\newblock {SPIDER}: Scalable physics-informed dexterous retargeting.
\newblock arXiv:2511.09484, 2025.

\bibitem[Todorov et~al.(2012)Todorov, Erez, and Tassa]{todorov2012mujoco}
Emanuel Todorov, Tom Erez, and Yuval Tassa.
\newblock {MuJoCo}: A physics engine for model-based control.
\newblock In \emph{IEEE/RSJ International Conference on Intelligent Robots and
  Systems (IROS)}, 2012.

\bibitem[Mittal et~al.(2025)Mittal, Roth, Tigue, Richard, Zhang,
  et~al.]{mittal2025isaaclab}
Mayank Mittal, Pascal Roth, James Tigue, Antoine Richard, Octi Zhang, et~al.
\newblock {Isaac Lab}: A {GPU}-accelerated simulation framework for multi-modal
  robot learning.
\newblock arXiv:2511.04831, 2025.

\bibitem[Tobin et~al.(2017)Tobin, Fong, Ray, Schneider, Zaremba, and
  Abbeel]{tobin2017domain}
Josh Tobin, Rachel Fong, Alex Ray, Jonas Schneider, Wojciech Zaremba, and
  Pieter Abbeel.
\newblock Domain randomization for transferring deep neural networks from
  simulation to the real world.
\newblock In \emph{Proceedings of the IEEE/RSJ International Conference on
  Intelligent Robots and Systems (IROS)}, pages 23--30, 2017.
\newblock \doi{10.1109/IROS.2017.8202133}.

\bibitem[Chebotar et~al.(2019)Chebotar, Handa, Makoviychuk, Macklin, Issac,
  Ratliff, and Fox]{chebotar2019closing}
Yevgen Chebotar, Ankur Handa, Viktor Makoviychuk, Miles Macklin, Jan Issac,
  Nathan Ratliff, and Dieter Fox.
\newblock Closing the sim-to-real loop: Adapting simulation randomization with
  real world experience.
\newblock In \emph{Proceedings of the IEEE International Conference on Robotics
  and Automation (ICRA)}, pages 8973--8979, 2019.

\bibitem[Mandlekar et~al.(2023)Mandlekar, Nasiriany, Wen, Akinola, Narang, Fan,
  Zhu, and Fox]{mandlekar2023mimicgen}
Ajay Mandlekar, Soroush Nasiriany, Bowen Wen, Iretiayo Akinola, Yashraj Narang,
  Linxi Fan, Yuke Zhu, and Dieter Fox.
\newblock {MimicGen}: A data generation system for scalable robot learning
  using human demonstrations.
\newblock In \emph{Conference on Robot Learning (CoRL)}, 2023.

\bibitem[Jiang et~al.(2025)Jiang, Xie, Lin, Xu, Wan, Mandlekar, Fan, and
  Zhu]{jiang2025dexmimicgen}
Zhenyu Jiang, Yuqi Xie, Kevin Lin, Zhenjia Xu, Weikang Wan, Ajay Mandlekar,
  Linxi Fan, and Yuke Zhu.
\newblock {DexMimicGen}: Automated data generation for bimanual dexterous
  manipulation via imitation learning.
\newblock In \emph{Proceedings of the IEEE International Conference on Robotics
  and Automation (ICRA)}, pages 16923--16930, 2025.
\newblock \doi{10.1109/ICRA55743.2025.11127809}.

\bibitem[Yang et~al.(2024)Yang, Du, Ghasemipour, Tompson, Kaelbling,
  Schuurmans, and Abbeel]{yang2024unisim}
Sherry Yang, Yilun Du, Kamyar Ghasemipour, Jonathan Tompson, Leslie Kaelbling,
  Dale Schuurmans, and Pieter Abbeel.
\newblock Learning interactive real-world simulators.
\newblock In \emph{Proceedings of the International Conference on Learning
  Representations (ICLR)}, 2024.

\bibitem[Hafner et~al.(2025)Hafner, Pasukonis, Ba, and
  Lillicrap]{hafner2023worldmodels}
Danijar Hafner, Jurgis Pasukonis, Jimmy Ba, and Timothy Lillicrap.
\newblock Mastering diverse control tasks through world models.
\newblock \emph{Nature}, 640\penalty0 (8059):\penalty0 647--653, 2025.
\newblock \doi{10.1038/s41586-025-08744-2}.

\bibitem[Liao et~al.(2026)Liao, Shao, Long, Zakka, Horowitz, Abbeel, and
  Sreenath]{liao2026supermimic}
Qiayuan Liao, Yiyang Shao, Junfeng Long, Kevin Zakka, Roberto Horowitz, Pieter
  Abbeel, and Koushil Sreenath.
\newblock {SuperMimic}: Scaling humanoid whole-body control with one
  differentiable world model.
\newblock arXiv:2610.28480, 2026.

\bibitem[{CumulusAlpha}(2026)]{dexsupermimic2026}
{CumulusAlpha}.
\newblock {Dex-Supermimic}: Reproduction of {SuperMimic} for dexterous hand
  manipulation tasks.
\newblock GitHub repository, 2026.
\newblock URL \url{https://github.com/CumulusAlpha/Dex-Supermimic}.
\newblock Accessed December 2026.

\bibitem[Yu et~al.(2020)Yu, Thomas, Yu, Ermon, Zou, Levine, Finn, and
  Ma]{yu2020mopo}
Tianhe Yu, Garrett Thomas, Lantao Yu, Stefano Ermon, James Zou, Sergey Levine,
  Chelsea Finn, and Tengyu Ma.
\newblock {MOPO}: Model-based offline policy optimization.
\newblock In \emph{Advances in Neural Information Processing Systems
  (NeurIPS)}, volume~33, 2020.

\bibitem[James et~al.(2020)James, Ma, Arrojo, and Davison]{james2020rlbench}
Stephen James, Zicong Ma, David~Rovick Arrojo, and Andrew~J. Davison.
\newblock {RLBench}: The robot learning benchmark \& learning environment.
\newblock \emph{IEEE Robotics and Automation Letters}, 5\penalty0 (2):\penalty0
  3019--3026, 2020.
\newblock \doi{10.1109/LRA.2020.2974707}.

\bibitem[Liu et~al.(2023)Liu, Zhu, Gao, Feng, Liu, Zhu, and
  Stone]{liu2023libero}
Bo~Liu, Yifeng Zhu, Chongkai Gao, Yihao Feng, Qiang Liu, Yuke Zhu, and Peter
  Stone.
\newblock {LIBERO}: Benchmarking knowledge transfer for lifelong robot
  learning.
\newblock In \emph{Advances in Neural Information Processing Systems (Datasets
  and Benchmarks Track)}, volume~36, 2023.
\newblock \doi{10.52202/075280-1939}.

\bibitem[Li et~al.(2023)Li, Zhang, Wong, Gokmen, Srivastava,
  Mart{\'\i}n-Mart{\'\i}n, Wang, Levine, Lingelbach, Sun,
  et~al.]{li2023behavior1k}
Chengshu Li, Ruohan Zhang, Josiah Wong, Cem Gokmen, Sanjana Srivastava, Roberto
  Mart{\'\i}n-Mart{\'\i}n, Chen Wang, Gabrael Levine, Michael Lingelbach,
  Jiankai Sun, et~al.
\newblock {BEHAVIOR-1K}: A benchmark for embodied {AI} with 1,000 everyday
  activities and realistic simulation.
\newblock In \emph{Proceedings of the 6th Conference on Robot Learning (CoRL)},
  volume 205 of \emph{Proceedings of Machine Learning Research}, pages 80--93,
  2023.

\bibitem[Nasiriany et~al.(2024)Nasiriany, Maddukuri, Zhang, Parikh, Lo, Joshi,
  Mandlekar, and Zhu]{nasiriany2024robocasa}
Soroush Nasiriany, Abhiram Maddukuri, Lance Zhang, Adeet Parikh, Aaron Lo,
  Abhishek Joshi, Ajay Mandlekar, and Yuke Zhu.
\newblock {RoboCasa}: Large-scale simulation of everyday tasks for generalist
  robots.
\newblock In \emph{Proceedings of Robotics: Science and Systems (RSS)}, 2024.

\bibitem[Tao et~al.(2025)Tao, Xiang, Shukla, Qin, Hinrichsen, Yuan, Bao, Lin,
  Liu, kai Chan, et~al.]{tao2025maniskill3}
Stone Tao, Fanbo Xiang, Arth Shukla, Yuzhe Qin, Xander Hinrichsen, Xiaodi Yuan,
  Chen Bao, Xinsong Lin, Yulin Liu, Tse kai Chan, et~al.
\newblock {ManiSkill3}: {GPU} parallelized robotics simulation and rendering
  for generalizable embodied {AI}.
\newblock arXiv:2410.00425, 2025.

\bibitem[Li et~al.(2025)Li, Hsu, Gu, Mees, Pertsch, Walke, Fu, Lunawat, Sieh,
  Kirmani, Levine, Wu, Finn, Su, Vuong, and Xiao]{li2024simpler}
Xuanlin Li, Kyle Hsu, Jiayuan Gu, Oier Mees, Karl Pertsch, Homer~Rich Walke,
  Chuyuan Fu, Ishikaa Lunawat, Isabel Sieh, Sean Kirmani, Sergey Levine, Jiajun
  Wu, Chelsea Finn, Hao Su, Quan Vuong, and Ted Xiao.
\newblock Evaluating real-world robot manipulation policies in simulation.
\newblock In \emph{Proceedings of the 8th Conference on Robot Learning (CoRL)},
  volume 270 of \emph{Proceedings of Machine Learning Research}, pages
  3705--3728, 2025.
\newblock URL \url{https://proceedings.mlr.press/v270/li25c.html}.

\bibitem[Lindley(1956)]{lindley1956information}
Dennis~V. Lindley.
\newblock On a measure of the information provided by an experiment.
\newblock \emph{The Annals of Mathematical Statistics}, 27\penalty0
  (4):\penalty0 986--1005, 1956.
\newblock \doi{10.1214/aoms/1177728069}.

\bibitem[Snoek et~al.(2012)Snoek, Larochelle, and Adams]{snoek2012practical}
Jasper Snoek, Hugo Larochelle, and Ryan~P. Adams.
\newblock Practical {Bayesian} optimization of machine learning algorithms.
\newblock In \emph{Advances in Neural Information Processing Systems},
  volume~25, 2012.
\newblock URL
  \url{https://papers.nips.cc/paper_files/paper/2012/hash/05311655a15b75fab86956663e1819cd-Abstract.html}.

\bibitem[Marco et~al.(2017)Marco, Berkenkamp, Hennig, Schoellig, Krause,
  Schaal, and Trimpe]{marco2017virtual}
Alonso Marco, Felix Berkenkamp, Philipp Hennig, Angela~P. Schoellig, Andreas
  Krause, Stefan Schaal, and Sebastian Trimpe.
\newblock Virtual vs.\ real: Trading off simulations and physical experiments
  in reinforcement learning with bayesian optimization.
\newblock In \emph{Proceedings of the IEEE International Conference on Robotics
  and Automation (ICRA)}, pages 1557--1563, 2017.
\newblock \doi{10.1109/ICRA.2017.7989186}.

\bibitem[Dean and Ghemawat(2004)]{dean2004mapreduce}
Jeffrey Dean and Sanjay Ghemawat.
\newblock {MapReduce}: Simplified data processing on large clusters.
\newblock In \emph{Proceedings of the 6th USENIX Symposium on Operating Systems
  Design and Implementation (OSDI)}, pages 137--150, 2004.
\newblock URL
  \url{https://www.usenix.org/conference/osdi-04/mapreduce-simplified-data-processing-large-clusters}.

\bibitem[Verma et~al.(2015)Verma, Pedrosa, Korupolu, Oppenheimer, Tune, and
  Wilkes]{verma2015borg}
Abhishek Verma, Luis Pedrosa, Madhukar~R. Korupolu, David Oppenheimer, Eric
  Tune, and John Wilkes.
\newblock Large-scale cluster management at {Google} with {Borg}.
\newblock In \emph{Proceedings of the Tenth European Conference on Computer
  Systems (EuroSys)}, pages 1--17, 2015.
\newblock \doi{10.1145/2741948.2741964}.

\bibitem[Moritz et~al.(2018)Moritz, Nishihara, Wang, Tumanov, Liaw, Liang,
  Elibol, Yang, Paul, Jordan, and Stoica]{moritz2018ray}
Philipp Moritz, Robert Nishihara, Stephanie Wang, Alexey Tumanov, Richard Liaw,
  Eric Liang, Melih Elibol, Zongheng Yang, William Paul, Michael~I. Jordan, and
  Ion Stoica.
\newblock {Ray}: A distributed framework for emerging {AI} applications.
\newblock In \emph{Proceedings of the 13th USENIX Symposium on Operating
  Systems Design and Implementation (OSDI)}, pages 561--577, 2018.
\newblock URL
  \url{https://www.usenix.org/conference/osdi18/presentation/moritz}.

\bibitem[Macenski et~al.(2022)Macenski, Foote, Gerkey, Lalancette, and
  Woodall]{macenski2022ros2}
Steve Macenski, Tully Foote, Brian Gerkey, Chris Lalancette, and William
  Woodall.
\newblock {Robot Operating System 2}: Design, architecture, and uses in the
  wild.
\newblock \emph{Science Robotics}, 7\penalty0 (66):\penalty0 eabm6074, 2022.
\newblock \doi{10.1126/scirobotics.abm6074}.

\bibitem[Cadene et~al.(2026)Cadene, Aliberts, Capuano, Aractingi, Zouitine,
  et~al.]{cadene2026lerobot}
Remi Cadene, Simon Aliberts, Francesco Capuano, Michel Aractingi, Adil
  Zouitine, et~al.
\newblock {LeRobot}: An open-source library for end-to-end robot learning.
\newblock arXiv:2602.22818, 2026.

\bibitem[Bauer et~al.(2022)Bauer, W{\"u}thrich, Widmaier, Buchholz, Stark,
  et~al.]{bauer2022challenge}
Stefan Bauer, Manuel W{\"u}thrich, Felix Widmaier, Annika Buchholz, Sebastian
  Stark, et~al.
\newblock {Real Robot Challenge}: A robotics competition in the cloud.
\newblock In \emph{Proceedings of the NeurIPS 2021 Competitions and
  Demonstrations Track}, volume 176 of \emph{Proceedings of Machine Learning
  Research}, pages 190--204, 2022.
\newblock URL \url{https://proceedings.mlr.press/v176/bauer22a.html}.

\bibitem[Zhou et~al.(2025)Zhou, Atreya, Tan, Pertsch, and
  Levine]{zhou2025autoeval}
Zhiyuan Zhou, Pranav Atreya, You~Liang Tan, Karl Pertsch, and Sergey Levine.
\newblock {AutoEval}: Autonomous evaluation of generalist robot manipulation
  policies in the real world.
\newblock In \emph{Proceedings of the 9th Conference on Robot Learning (CoRL)},
  volume 305 of \emph{Proceedings of Machine Learning Research}, pages
  1997--2017, 2025.
\newblock URL \url{https://proceedings.mlr.press/v305/zhou25a.html}.

\bibitem[Kalashnikov et~al.(2018)Kalashnikov, Irpan, Pastor, Ibarz, Herzog,
  Jang, Quillen, Holly, Kalakrishnan, Vanhoucke, and
  Levine]{kalashnikov2018qtopt}
Dmitry Kalashnikov, Alex Irpan, Peter Pastor, Julian Ibarz, Alexander Herzog,
  Eric Jang, Deirdre Quillen, Ethan Holly, Mrinal Kalakrishnan, Vincent
  Vanhoucke, and Sergey Levine.
\newblock Scalable deep reinforcement learning for vision-based robotic
  manipulation.
\newblock In \emph{Proceedings of the 2nd Conference on Robot Learning (CoRL)},
  volume~87 of \emph{Proceedings of Machine Learning Research}, pages 651--673,
  2018.
\newblock URL \url{https://proceedings.mlr.press/v87/kalashnikov18a.html}.

\bibitem[Zitkovich et~al.(2023)Zitkovich, Yu, Xu, et~al.]{brohan2023rt2}
Brianna Zitkovich, Tianhe Yu, Sichun Xu, et~al.
\newblock {RT-2}: Vision-language-action models transfer web knowledge to
  robotic control.
\newblock In \emph{Proceedings of the 7th Conference on Robot Learning (CoRL)},
  volume 229 of \emph{Proceedings of Machine Learning Research}, pages
  2165--2183, 2023.
\newblock URL \url{https://proceedings.mlr.press/v229/zitkovich23a.html}.

\bibitem[Kim et~al.(2025)Kim, Pertsch, Karamcheti, et~al.]{kim2024openvla}
Moo~Jin Kim, Karl Pertsch, Siddharth Karamcheti, et~al.
\newblock {OpenVLA}: An open-source vision-language-action model.
\newblock In \emph{Proceedings of the 8th Conference on Robot Learning (CoRL)},
  volume 270 of \emph{Proceedings of Machine Learning Research}, pages
  2679--2713, 2025.
\newblock URL \url{https://proceedings.mlr.press/v270/kim25c.html}.

\bibitem[Black et~al.(2025{\natexlab{b}})Black, Brown, Driess,
  et~al.]{black2024pi0}
Kevin Black, Noah Brown, Danny Driess, et~al.
\newblock {$\pi_0$}: A vision-language-action flow model for general robot
  control.
\newblock In \emph{Proceedings of Robotics: Science and Systems (RSS)},
  2025{\natexlab{b}}.
\newblock \doi{10.15607/RSS.2025.XXI.010}.

\bibitem[{Gemini Robotics Team} et~al.(2025){Gemini Robotics Team}, Abeyruwan,
  Ainslie, Alayrac, et~al.]{gemini2025robotics}
{Gemini Robotics Team}, Saminda Abeyruwan, Joshua Ainslie, Jean-Baptiste
  Alayrac, et~al.
\newblock {Gemini Robotics}: Bringing {AI} into the physical world.
\newblock arXiv:2503.20020, 2025.

\bibitem[Parada(2026)]{parada2026gemini25}
Carolina Parada.
\newblock {Gemini Robotics 2.5} accelerates real-world general dexterity.
\newblock Google DeepMind, 2026.
\newblock URL
  \url{https://deepmind.google/blog/gemini-robotics-2-5-accelerates-real-world-physical-intelligence/}.
\newblock Accessed December 2026.

\bibitem[Zhao et~al.(2023)Zhao, Kumar, Levine, and Finn]{zhao2023aloha}
Tony~Z. Zhao, Vikash Kumar, Sergey Levine, and Chelsea Finn.
\newblock Learning fine-grained bimanual manipulation with low-cost hardware.
\newblock In \emph{Proceedings of Robotics: Science and Systems (RSS)}, 2023.
\newblock \doi{10.15607/RSS.2023.XIX.016}.

\bibitem[Chi et~al.(2023)Chi, Feng, Du, Xu, Cousineau, Burchfiel, and
  Song]{chi2023diffusion}
Cheng Chi, Siyuan Feng, Yilun Du, Zhenjia Xu, Eric Cousineau, Benjamin C.~M.
  Burchfiel, and Shuran Song.
\newblock {Diffusion Policy}: Visuomotor policy learning via action diffusion.
\newblock In \emph{Proceedings of Robotics: Science and Systems (RSS)}, 2023.
\newblock \doi{10.15607/RSS.2023.XIX.026}.

\bibitem[Luo et~al.(2025)Luo, Xu, Wu, and Levine]{luo2025hilserl}
Jianlan Luo, Charles Xu, Jeffrey Wu, and Sergey Levine.
\newblock Precise and dexterous robotic manipulation via human-in-the-loop
  reinforcement learning.
\newblock \emph{Science Robotics}, 10:\penalty0 eads5033, 2025.

\bibitem[Ma et~al.(2024)Ma, Liang, Wang, Huang, Bastani, Jayaraman, Zhu, Fan,
  and Anandkumar]{ma2024eureka}
Yecheng~Jason Ma, William Liang, Guanzhi Wang, De-An Huang, Osbert Bastani,
  Dinesh Jayaraman, Yuke Zhu, Linxi Fan, and Anima Anandkumar.
\newblock {Eureka}: Human-level reward design via coding large language models.
\newblock In \emph{Proceedings of the International Conference on Learning
  Representations (ICLR)}, 2024.

\bibitem[Lu et~al.(2024)Lu, Lu, Lange, Foerster, Clune, and
  Ha]{lu2024aiscientist}
Chris Lu, Cong Lu, Robert~Tjarko Lange, Jakob Foerster, Jeff Clune, and David
  Ha.
\newblock The {AI} scientist: Towards fully automated open-ended scientific
  discovery.
\newblock arXiv:2408.06292, 2024.

\bibitem[Hu et~al.(2026)Hu, Mart{\'\i}n-Mart{\'\i}n, Stone, Duan, Jiang, and
  Shi]{hu2026simex}
Jiaheng Hu, Roberto Mart{\'\i}n-Mart{\'\i}n, Peter Stone, Rocky Duan, Zhenyu
  Jiang, and Guanya Shi.
\newblock {SimEX}: Simulation-integrated robotics {AutoResearch}.
\newblock arXiv:2609.38982, 2026.

\bibitem[Lu et~al.(2026)Lu, Wu, Kou, et~al.]{lu2026aspire}
Runyu Lu, Yubo Wu, Ethan Kou, et~al.
\newblock {ASPIRE}: Agentic {/Skills} discovery for robotics.
\newblock arXiv:2607.00272, 2026.

\bibitem[Kaelbling et~al.(1998)Kaelbling, Littman, and
  Cassandra]{kaelbling1998pomdp}
Leslie~Pack Kaelbling, Michael~L. Littman, and Anthony~R. Cassandra.
\newblock Planning and acting in partially observable stochastic domains.
\newblock \emph{Artificial Intelligence}, 101\penalty0 (1--2):\penalty0
  99--134, 1998.
\newblock \doi{10.1016/S0004-3702(98)00023-X}.

\bibitem[Cover and Thomas(2006)]{cover2006information}
Thomas~M. Cover and Joy~A. Thomas.
\newblock \emph{Elements of Information Theory}.
\newblock Wiley, second edition, 2006.

\bibitem[Lu et~al.(2025)Lu, Lin, Dou, Zeng, Deng, Liu, Cai, Yang, Zhang, Wang,
  and Liu]{lu2025dposerx}
Junzhe Lu, Jing Lin, Hongkun Dou, Ailing Zeng, Yue Deng, Xian Liu, Zhongang
  Cai, Lei Yang, Yulun Zhang, Haoqian Wang, and Ziwei Liu.
\newblock {DPoser-X}: Diffusion model as robust {3D} whole-body human pose
  prior.
\newblock In \emph{Proceedings of the IEEE/CVF International Conference on
  Computer Vision (ICCV)}, pages 9988--9997, 2025.
\newblock \doi{10.1109/ICCV51701.2025.00931}.

\bibitem[Potamias et~al.(2025)Potamias, Zhang, Deng, and
  Zafeiriou]{potamias2024wilor}
Rolandos~Alexandros Potamias, Jinglei Zhang, Jiankang Deng, and Stefanos
  Zafeiriou.
\newblock {WiLoR}: End-to-end {3D} hand localization and reconstruction
  in-the-wild.
\newblock In \emph{Proceedings of the IEEE/CVF Conference on Computer Vision
  and Pattern Recognition (CVPR)}, pages 12242--12254, 2025.
\newblock \doi{10.1109/CVPR52734.2025.01143}.

\bibitem[Romero et~al.(2017)Romero, Tzionas, and
  Black]{romero2017embodiedhands}
Javier Romero, Dimitrios Tzionas, and Michael~J. Black.
\newblock Embodied hands: Modeling and capturing hands and bodies together.
\newblock \emph{ACM Transactions on Graphics}, 36\penalty0 (6):\penalty0
  245:1--245:17, 2017.
\newblock \doi{10.1145/3130800.3130883}.

\bibitem[Ravi et~al.(2024)Ravi, Gabeur, Hu, Hu, Ryali, Ma, Khedr, R\"adle,
  et~al.]{ravi2024sam2}
Nikhila Ravi, Valentin Gabeur, Yuan-Ting Hu, Ronghang Hu, Chaitanya Ryali,
  Tengyu Ma, Haitham Khedr, Roman R\"adle, et~al.
\newblock {SAM 2}: Segment anything in images and videos, 2024.

\bibitem[Wen et~al.(2024)Wen, Yang, Kautz, and
  Birchfield]{wen2024foundationpose}
Bowen Wen, Wei Yang, Jan Kautz, and Stan Birchfield.
\newblock {FoundationPose}: Unified 6d pose estimation and tracking of novel
  objects.
\newblock In \emph{IEEE/CVF Conference on Computer Vision and Pattern
  Recognition (CVPR)}, 2024.

\bibitem[Murray et~al.(1994)Murray, Li, and Sastry]{murray1994mathematical}
Richard~M. Murray, Zexiang Li, and S.~Shankar Sastry.
\newblock \emph{A Mathematical Introduction to Robotic Manipulation}.
\newblock CRC Press, Boca Raton, FL, 1994.

\bibitem[Kumar et~al.(2021)Kumar, Fu, Pathak, and Malik]{kumar2021rma}
Ashish Kumar, Zipeng Fu, Deepak Pathak, and Jitendra Malik.
\newblock {RMA}: Rapid motor adaptation for legged robots.
\newblock In \emph{Robotics: Science and Systems (RSS)}, 2021.

\end{thebibliography}
\endgroup
\end{document}